\pdfoutput=1
\documentclass{article} %
\usepackage{iclr2027_conference,times}
\iclrfinalcopy %

\usepackage[utf8]{inputenc} %
\usepackage[T1]{fontenc}    %
\usepackage{hyperref}       %
\usepackage{url}            %
\usepackage{booktabs}       %
\usepackage{longtable}     %
\usepackage{amsfonts}       %
\usepackage{nicefrac}       %
\usepackage{microtype}      %
\usepackage{xcolor}         %
\definecolor{red}{rgb}{0,0,0}  %
\usepackage{placeins}
\usepackage{graphicx}
\usepackage{balance}  %
\usepackage[noend]{algorithmic}
\usepackage[ruled,lined,boxed,commentsnumbered]{algorithm2e}
\usepackage{amssymb}
\usepackage[many]{tcolorbox}
\usepackage{mdframed}
\usepackage{float}
\usepackage{subfloat}
\usepackage{subcaption}
\DeclareCaptionFont{red}{\color{red}}%
\usepackage{tikz-cd}
\usepackage{tikz}
\usetikzlibrary{arrows}
\usetikzlibrary{arrows.meta,positioning}
\usetikzlibrary{positioning,arrows,calc}
\usetikzlibrary{shapes,fit,shapes.misc}
\usetikzlibrary{quotes}
\usepackage{colortbl}
\tikzset{
 very thick,
   main/.style={draw, circle, minimum size=2mm, inner sep=0pt},
}

\usepackage{multirow}
\usepackage{adjustbox}
\usepackage{verbatim}
\usepackage{color}
\usepackage{comment}
\usepackage{enumitem}
\usepackage{hyphenat}
\usepackage{mathtools}
\usepackage{soul}
\soulregister{\cite}{7}  %
\usepackage{amsthm}
\usepackage{cancel}
\usepackage{tabularx}
\usepackage{ragged2e}
\usepackage{makecell}

\newcommand{\ignore}[1]{{}}

\newcommand{\mL}{\mathcal{L}}

\newcommand{\mV}{\mathcal{V}}

\newcommand{\mpathsep}{,\linebreak[1]\space}

\newtheorem{theorem}{Theorem}

\newtheorem{lemma}{Lemma}
\newtheorem{proposition}{Proposition}
\newtheorem{example}{Example}

\let\cite\citep   %

\renewcommand{\arraystretch}{1.2}

\newcolumntype{Z}[1]{>{\RaggedRight\arraybackslash}p{#1}}
\newcolumntype{Y}{>{\RaggedRight\arraybackslash}X}
\newcommand{\celltext}[1]{\parbox[t]{\linewidth}{\RaggedRight #1}}
\title{Information-based Invariance, Equivariance, and Expressivity for Graph Neural Networks}

\author{Jasmin Mousavi, Bishwash KC, Kellen Sullivan, Waiyanzaw Tin, \\
\textbf{Sang Tien Nguyen, Arash Termehchy, Amir Nayyeri, Weng-Keen Wong} \\
Oregon State University \\
\texttt{mousavij@oregonstate.edu}, \texttt{arash.termehchy@oregonstate.edu}
}
\begin{document}

\maketitle
\lhead{}  %

\begin{abstract}
Graph Neural Networks (GNNs) leverage the topology of graphs to learn informative representations.
It is known that the same information is often represented in nonisomorphic forms. 
In this paper, we postulate that GNNs should be invariant/equivariant and expressive with respect to these variations.
We introduce the notions of invariance/equivariance of GNNs with respect to these variations and prove that current GNN architectures are not invariant/equivariant to these variations. 
We propose a general approach to modify a GNN to make it invariant/equivariant to these variations.
We also generalize the current notion of expressivity to consider these variations and investigate the expressivity of the invariant/equivariant GNNs. Our empirical studies using multiple GNN architectures over real-world graphs indicate that our approach achieves perfect invariance/equivariance and robust accuracy for current GNNs without imposing significant time overhead.  
\end{abstract}

\section{Introduction}
\label{sec:introduction}
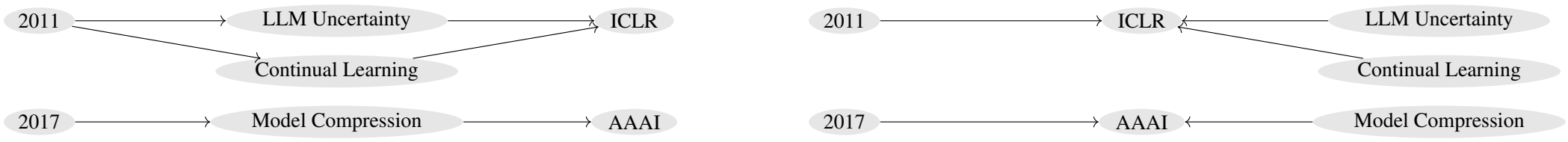
\begin{figure}[b]
\centering

\begin{minipage}[t]{0.49\textwidth}
\centering
\resizebox{\linewidth}{!}{%
\begin{tikzpicture}[
    node/.style={ellipse, fill=gray!20, inner xsep=2pt, inner ysep=1pt, align=center},
    arrow/.style={->}, 
    label/.style={midway, sloped, inner sep=2pt}
]

\useasboundingbox (-1,-1.28) rectangle (12,1.12);

\node[node] (2011) at (0,0.85) {2011};
\node[node] (2017) at (0,-0.85) {2017};

\node[node] (LLM) at (5,0.85) {LLM Uncertainty};
\node[node] (CL) at (5,0) {Continual Learning};
\node[node] (MC) at (5,-0.85) {Model Compression};

\node[node] (ICLR) at (10,0.85) {ICLR};
\node[node] (AAAI) at (10,-0.85) {AAAI};

\draw[arrow] (2011) -- (LLM);
\draw[arrow] (2011) -- (CL);
\draw[arrow] (2017) -- (MC);

\draw[arrow] (LLM) -- (ICLR);
\draw[arrow] (CL) -- (ICLR);
\draw[arrow] (MC) -- (AAAI);

\end{tikzpicture}%
}

\vspace{-3pt}
{\small \textbf{(a)} Fragments of a knowledge graph}
\label{fig:mvd-example1-bib}
\end{minipage}
\hfill
\begin{minipage}[t]{0.49\textwidth}
\centering
\resizebox{\linewidth}{!}{%
\begin{tikzpicture}[
    node/.style={ellipse, fill=gray!20, inner xsep=2pt, inner ysep=1pt, align=center},
    arrow/.style={->}, 
    label/.style={midway, sloped, inner sep=2pt}
]

\useasboundingbox (-1,-1.28) rectangle (12,1.12);

\node[node] (2011b) at (0,0.85) {2011};
\node[node] (2017b) at (0,-0.85) {2017};

\node[node] (ICLRb) at (5,0.85) {ICLR};
\node[node] (AAAIb) at (5,-0.85) {AAAI};

\node[node] (LLMb) at (10,0.85) {LLM Uncertainty};
\node[node] (CLb) at (10,0) {Continual Learning};
\node[node] (MCb) at (10,-0.85) {Model Compression};

\draw[arrow] (2011b) -- (ICLRb);
\draw[arrow] (2017b) -- (AAAIb);

\draw[arrow] (LLMb) -- (ICLRb);
\draw[arrow] (CLb) -- (ICLRb);
\draw[arrow] (MCb) -- (AAAIb);

\end{tikzpicture}%
}

\vspace{-3pt}
{\small \textbf{(b)} Mappings of the graph fragments in (a)}
\label{fig:mvd-example2-bib}
\end{minipage}

\vspace{-7pt}
\caption{Example of two knowledge graphs whose node labels are \textit{year}, \textit{paper}, and \textit{venue}.}
\label{fig:mvd-example-bib}
\end{figure}

Graph data from a wide variety of fields such as chemistry, biology, sociology, transportation, and computer science are now readily available. With this abundance of graph data, there has been great interest in analyzing it for useful patterns, leading to a flurry of activity in the area of graph learning and in particular Graph Neural Networks (GNNs) \cite{hamilton2020graph}. 
Learning representations for graphs is closely connected to the problem of graph isomorphism. Naturally, we want the learned representations to be invariant (or equivariant) under graph isomorphisms \cite{masci2016geometric,hamilton2020graph,10.5555/3666122.3667627} and, ideally, to be fully expressive---assigning distinct representations to non-isomorphic graphs \cite{Morris2019WLNeural,xu2019how}. %
Consequently, many graph representation algorithms, such as GNNs, can be viewed as heuristics for graph isomorphism. In particular, message passing neural networks (MPNNs) are closely related to the well-known Weisfeiler-Leman (WL) test for graph isomorphism. %

However, in several types of graphs, such as knowledge graphs and biological networks, we need to work with a more general notion of equivalence than graph isomorphism---one that renders much of the theory above not immediately applicable \cite{10.14778/3611479.3611506,10.14778/3797919.3797943,infopreserve:XML,Arenas:2006:NTX:1228268.1228284,10.1145/1055558.1055573,10.1145/3035918.3035923,23dae15374ab427591974751b9203d91,Trivodaliev:PlosONE:2014,doyle1984,https://doi.org/10.1002/jgt.3190130202,Wood2021}. 
Here, two graphs are considered equivalent if they represent the same information, even if they are far from being isomorphic.
Figure~\ref{fig:mvd-example-bib} shows two non-isomorphic knowledge graphs that represent essentially the same information, i.e., relationships between a set of objects, in non-isomorphic structures. 
The prevalence of non-isomorphic but informationally equivalent graphs is well established in knowledge and data management. 
For example, graph data can be represented in equivalent but non-isomorphic variations using a process called normalization/denormalization \cite{10.14778/3611479.3611506,10.14778/3797919.3797943,NormalizationGraphVLDBJ25,Arenas:2006:NTX:1228268.1228284,10.1007/s00778-007-0063-0}. 
Due to their prevalence, these mappings are taught in undergraduate/graduate knowledge management courses. 
As another example, organic compounds, e.g., ADP and ATP, are sometimes represented as vertices and other times as edges in metabolic networks \cite{23dae15374ab427591974751b9203d91}, resulting in non-isomorphic graphs with the same information.
Similar problems appear in encode protein annotations \cite{Trivodaliev:PlosONE:2014}.
In the field of circuit design where circuits are represented as graphs, certain transformations of circuit graphs, such as $\Delta$-$Y$ or generally star-mesh, result in non-isomorphic but equivalent circuit graphs \cite{doyle1984,https://doi.org/10.1002/jgt.3190130202}.
Generally, the AI and knowledge representation communities have long recognized that the same information can appear in non-isomorphic structures \cite{Jaeger1996,10.5555/1622467.1622477,10.1145/1734714.1734716}.

In this paper, we introduce the notions of invariance/equivariance and expressivity for GNNs with respect to these information-based equivalences. We show that the current popular GNN architectures are not invariance/equivariance to this type of equivalence. Thus, GNNs may deliver accurate results in some styles of graph representation and perform poorly in others. 
As GNNs applications grow rapidly, they will face more variations in graph representations, increasing the impact of this shortcoming on the effectiveness of GNNs.
Because graph learning spans diverse settings %
and types of architectures, designing invariant/equivariant architectures for each is impractical. Instead, we build theoretically grounded plug-in tools that make current GNNs invariant/equivariant with respect to these equivalences by relatively small changes to their architectures.
We study the expressivity of the resulting architectures and prove that our changes do not reduce the expressivity of GNNs and strictly increase their expressivity in some cases. 
{\color{red}{Our extensive empirical studies using multiple architectures over real-world graphs indicate that our approach achieves perfect invariance/equivariance and robust accuracy for current GNNs without imposing significant time overhead.}}

\section{Information Equivalence}
\label{sec:repindep}

\noindent{\bf Basics.}
Let $\mV \subset \mathbf{N}$ be countably finite sets of node ids. 
A {\em directed graph} $G$ on $\mV$ is a tuple $(V, E)$ where $V \subset \mV$ ($V \neq \emptyset$) and $E \subseteq V \times V$. By abuse of notation, we show the set of nodes and edges of $G$ as $V(G)$ and $E(G)$, respectively.
Each node in a graph is associated with a single member in a finite set of {\it labels} $\mL$. 
Such labels are commonly available in our applications of interest, particularly in knowledge and biological graphs. For the rest of the paper, we assume that the nodes have always labels (labeled graphs). Our results also apply to graphs without labels by assuming all nodes have the same label. We denote the edge from node $u$ with the label $L_1$ to node $v$ with the label $L_2$ as $(L_1(u), L_2(v))$.
We also associate each node with a vector in $\mathbb{R}^d$, i.e., its features. 
The graph $G=(V, E)$ is undirected provided that if $(u, v) \in E$, then $(v, u) \in E$. In this paper, we assume that the graphs are directed. Our results extend to undirected graphs.
Two graphs are {\bf isomorphic} if there is a bijection between their nodes that preserves the features and labels of each node and the edges between nodes.
Given the graphs $P$ and $G$, a {\bf homomorphism} from $P$ to $G$ is a mapping from nodes in $P$ to the nodes $G$ that preserves node labels and adjacency (edges). Each {\it occurrence} of $P$ in $G$ is the homomorphism image of $P$ in $G$. We use $hom(P,G)$ to denote the set of occurrences of $P$ in $G$.

{\bf Mappings.}
Let $\mathcal{G}$ denote the family of graphs and let $\tau:\mathcal{G}\to\mathcal{G}$ be a bijection. 
A graph $G\in \mathcal{G}$ is called \textbf{$\tau$-equivalent} to a graph $H \in \mathcal{G}$ if  $G = \tau(H)$.
An example of bijection mapping is {\it permutation}: let $\mathcal{G}^n$ be the set of graphs with $n$ nodes.
Let $[n]$ denote the set $\{1 \ldots n\}$. Without loss of generality, we assume that for graph $G \in \mathcal{G}^n$, we have $V=[n]$. The permutation $\pi:\mathcal{G}^n \rightarrow \mathcal{G}^n$ establishes a bijection from $[n]$ to $[n]$ on the node ids, which preserves the node labels, features, and edges between the nodes, i.e., $G$ and $\pi(G)$ are isomorphic.
The $\tau$-equivalence captures equivalence beyond permutation. 
For example, let $\mathcal{G}$ be the set of all (finite) graphs with a single label $l$. Consider the mapping $\delta$ that is a bijection on nodes and preserves the node ids,labels, and features and for every two nodes $v, u \in V(G)$ if $(l(v),l(u)) \in E(G)$, we have $(l(u),l(v)) \in E(\delta(G))$, i.e., $\delta$ reverses the directions of the edges of $G$. 
$\delta$ is bijective since for each $G$ there is one and only one $\tau(G)$ so $G$ and $\delta(G)$ are $\delta$-equivalent. Similarly, the mapping $\delta'$ in the set of all graphs with labels $\{l_1, l_2\}$ which is a bijection on the nodes and preserves their id/label/features and reverses the edges from the nodes with the label $l_1$ to the nodes with the label $l_2$ and retains all other edges and their directions is bijective.

\begin{example}
\label{example:bijection}
Figure~\ref{fig:mvd-example-bib} shows fragments of two graphs on the relationships between papers, venues, and their years. The graph in Figure~\ref{fig:mvd-example-bib}(a) connects the year of a venue to the papers published in the venue, while the graph in Figure~\ref{fig:mvd-example-bib}(b) connects these years directly to the venues. Intuitively, the information represented in each graph can be recovered from the other one. More precisely, let $\mathcal{G}$ be the set of all connected graphs with labels $\{\text{paper},\text{venue},\text{year}\}$ with at least one node from each label. Let $\beta: \mathcal{G}\rightarrow\mathcal{G}$ map each node $v \in V(G)$ to one and only one node $\beta(v) \in V(\beta(G))$ such that $v$ and $\beta(v)$ have the same node id/label/features. For every $u,v,w \in V(G)$ if we have edges $(year(u), paper(v))$ and $(paper(v), venue(w))$ in $G$, $\beta$ maps them to $(year(\beta(u)), venue(\beta(w)))$ and $(paper(\beta(v)), venue(\beta(w)))$. $\beta$ preserves all other edges between $v \in V(G)$ and $\beta(v)$ that do not satisfy the preceding condition in $G$. It is easy to see that $\beta$ is bijective.
\end{example}

{\bf Representing Mappings.}
Since mappings often modify the structure of the graph, we are interested in the case where mappings are defined via a collection of \textbf{switchings} specified by pairs of labeled (pattern) graphs,  
\(
\tau = \{(P_i, P'_i)\}_{i=1}^t
\),  
where there is a bijection between the nodes in $P_i$ and $P'_i$ that preserves the node id and label.  
Then $\tau(G)$ is obtained by replacing all occurrences of $P_i$ in $G$ with $P'_i$ for every $i\in[t]$.
More precisely, graph $G$ is mapped to graph $H$ by switching $(P_i, P'_i)$ if and only if there is bijection $b_i$ between the sets of subgraphs $hom(P_i,G)$ and $hom(P'_i,H)$ such that for every $g \in hom(P_i,G)$, there is a bijection between nodes of $g$ and $b_i(g)$ that preserve node ids, labels, and features. 
Given mapping $\tau=\{(P_i, P'_i)\}_{i=1}^t$, the graph $G$ is mapped to graph $H$ using $\tau$ iff $G$ is mapped to $H$ using every $(P_i, P'_i)$ and each node in $G$ ($H$) appears in at least one occurrence of a graph $P_i$ ($P'_i$). For example, the mapping $\delta$ explained above, which reverses the directions of the edges of a graph, is represented by a single switching $(P_1, P'_1)$ where $P_1$ is $(l(v),l(u))$ and $P'_1$ is $(l(u),l(v))$.
We can also define a set of switchings for the mapping $\delta'$ described above in the set of graphs with the node labels $l_1$ and $l_2$ by the set of switchings $\{(P_i, P'_i)\}_{i=1}^4$ where $P_1$ is $(l_1(v),l_2(u))$, $P'_1$ is $(l_2(u),l_1(v))$ and other switchings retain all other edges.

\begin{example}
\label{example:switching}
  Consider the graphs in Figure~\ref{fig:mvd-example-bib} and the mapping $\beta$ in Example~\ref{example:bijection}. A switching in $\beta$ is $(P_1, P'_1)$, where $P_1$ is the graph with edges $(year(u), paper(v))$ and $(paper(v), venue(w))$ and $P'_1$ is the graph with edges $(year(u), venue(w))$ and $(paper(v), venue(w))$.  
\end{example}
\begin{proposition}
\label{proposition:switchings}
Every set of switchings over a family of graphs $\mathcal{G}$ defines a unique bijection on $\mathcal{G}$.
\end{proposition}
Intuitively, the condition of mappings under switching ensures that the nodes in the occurrences of two distinct patterns $P_i$ and $P_j$ of $\tau$ in $G \in \mathcal{G}$ are mapped to same nodes in $\tau(G)$ and avoids creating non-recoverable duplicates. 
Switchings arise frequently in graph applications and theory: $\Delta$--$Y$ transforms~\cite{doyle1984,https://doi.org/10.1002/jgt.3190130202}, Whitney twisting~\cite{whitney1933,whitneyClassification,MOFFATT2021102133,SMITH2019277}, Seidel switching~\cite{seidel1976,lint1966}, Godsil–McKay switching (yielding cospectral graphs)~\cite{godsil1982,haemers1995}, and edge flips in triangulations.
Also, normalization/denormalization mappings can be expressed using switchings \cite{Arenas:2006:NTX:1228268.1228284,10.1007/s00778-007-0063-0}. They also appear in biological knowledge bases \cite{Wood2021}.
We have the following for the first components of distinct switchings in $\tau$.
\begin{proposition}
\label{proposition:equivalence}
Given bijective mapping $\tau=\{(P_i, P'_i)\}_{i=1}^t$, for all $i \neq j$, if $P_i$ is isomorphic to $P_j$, then $P'_i$ is isomorphic to $P'_j$.
\end{proposition}

Switchings $\tau=\{(P_i, P'_i)\}_{i=1}^t$ is {\it minimal} if there is no switching $i \neq j$ where there are isomorphisms between $P_i$ ($P'_i$) and $P_j$ ($P'_j$) that preserve labels. In this paper, we consider only minimal switchings. We refer to bijective mappings as mappings and consider only mappings represented by switchings.

{\bf {\color{red}{Composition of Mappings.}}}
Given a given set of mappings $\mathcal{T}$ on $\mathcal{G}$, the compositions of the mappings in $\mathcal{T}$ can generate new mappings. For example, consider the IMDb movie dataset shown in Figure~\ref{fig:schema-variations} and the mapping $\tau_{Actor}$ that drops the edge between every node with {\it Actor} label to its adjacent node with {\it Movie} label and connects the node to its {\it Link} node (Figure~\ref{fig:schema-variations}(a) to Figure~\ref{fig:schema-variations}(c)). 
Let mapping $\tau_{Director}$ apply the same transformation to every node with label {\it Director} (Figure~\ref{fig:schema-variations}(a) to Figure~\ref{fig:schema-variations}(d)). 
We can compose these mappings to create the mapping from Figure~\ref{fig:schema-variations}(a) to Figure~\ref{fig:schema-variations}(b). Ideally, we would like to design architectures that are not only invariance/equivaraince over mappings in $\mathcal{T}$ but also the ones obtained by the unobserved mapping obtained by composing given mappings in $\mathcal{T}$.
It could be challenging, as the number of compositions of a set of input mappings $\mathcal{T}$ generally grows exponentially with size $\mathcal{T}$.
\begin{proposition}
\label{proposition:closedSwitching}
Given mapping $\tau=\{(P_i, P'_i)\}_{i=1}^t$ and $\sigma=\{(S_i, S'_i)\}_{i=1}^u$ over a family of graphs $\mathcal{G}$, $\tau^{-1}$ and the composition of $\tau$ and $\sigma$ ($\tau \circ \sigma$) can be expressed using sets of switchings.
We can also express the mapping $\iota$ that maps every graph in $\mathcal{G}$ to an isomorphic graph preserving node id/label/ features using a set of switchings.
\end{proposition}
The proof of Proposition~\ref{proposition:closedSwitching} also provides the methods to compute composition, inverse, and $\iota$. Given a set of mappings $\mathcal{T}$ on $\mathcal{G}$ that is closed under inverse, let $\Gamma^{\mathcal{T}}$ be a set of all mappings constructed from mappings in $\mathcal{T}$ using (finite) compositions union with $\iota$ on $\mathcal{G}$. 
\begin{theorem}
\label{theorem:group:switching}
$\Gamma^{\mathcal{T}}$ is a group with composition on $\mathcal{G}$.
\end{theorem}
As permutations and (non-permutation) mappings preserve the information in the graph, we would like to design architectures that are invariant/equivariant to both permutations and sets of switchings. Let $\mathcal{G}^n$ denote the set of graphs with $n$ nodes, and $\Pi^n$ be the set of all permutations on $\mathcal{G}^n$. $\mathcal{G} \subseteq \mathcal{G}^n$ is {\it closed under isomorphism} if for every $G \in \mathcal{G}$ and for all $H$ isomorphic to $G$, $H \in \mathcal{G}$. 
Given an isomorphic-closed $\mathcal{G} \subseteq \mathcal{G}^n$ and a set of mappings $\mathcal{T}$ on $\mathcal{G}$, let $\Phi_n^{\mathcal{T}}= <\Gamma^{\mathcal{T}} \cup \Pi^n>$ be the set of all compositions of mappings in $\Gamma^{\mathcal{T}}$ and permutations in $\Pi^n$. We have the following.

\begin{theorem}
\label{theorem:group:switching:permutation}
$\Phi_n^{\mathcal{T}}$ is a group with composition on $\mathcal{G}$.
\end{theorem}

The action of group $\Phi_n^{\mathcal{T}}$ on the set $\mathcal{G}$ is a function from $\Phi_n^{\mathcal{T}}$ and $\mathcal{G}$ to $\mathcal{G}$. The orbit of a graph $G \in \mathcal{G}$ is the set of graphs obtained by the action of every member of $\Phi_n^{\mathcal{T}}$ to $G$. Graphs $H$ and $J$ are {\it $\Phi_n^{\mathcal{T}}$-equivalent} (equivalent) if they belong to the orbit of the same graph. Since $\Phi_n^{\mathcal{T}}$ is a group, $\Phi_n^{\mathcal{T}}$-equivalence is an equivalence relation in $\mathcal{G}$ and partitions $\mathcal{G}$ into equivalence classes.

Invariant DNNs are designed for a priorly known group of transformations in their domains, e.g., GNN for permutation or CNN for translation. Similarly, the input mappings $\mathcal{T}$ in group $\Phi_n^{\mathcal{T}}$ are acquired from the domain, e.g., the fact that the relationships between nodes of some types are symmetric will introduce the mapping that reverses the direction of the edges between those nodes in the graph. There are also methods to infer some mappings from the data \cite{10.14778/3611479.3611506,10.14778/3797919.3797943,NormalizationGraphVLDBJ25,Arenas:2006:NTX:1228268.1228284,10.1007/s00778-007-0063-0}.
In this paper, we use the set of input mappings $\mathcal{T}$ to design architectures that are invariant to both mappings in $\mathcal{T}$ and unseen mappings in $\Gamma^{\mathcal{T}}$ ($\Phi_n^{\mathcal{T}}$). 
We introduce a modular and principled method to inject these domain invariances and knowledge in graph learning.

\section{Invariance \& Equivariance}
\label{section:invariance}
{\bf Representation Learning.} 
GNNs learn low-dimensional representations of graphs that should exhibit properties expressed in the graph. The learned representation is often expressed as $m > 0$-dimension feature vectors on the nodes in the graph. Given the graph $G=(V,E)$ of $n$ nodes with a matrix representation that encodes its label and feature information $A \in \mathbb{R}^{n \times n \times (d+1)}$, we denote the learning of the representation by the function $f$ from $\mathbb{R}^{n \times n \times (d+1)}$ to $\mathbb{R}^{n \times m}$. For each node $v \in V$ with id $i$, the row $i$ in $\mathbb{R}^{n \times m}$ contains the learned representation for $v$. Sometimes, GNNs learn a scalar value for the input, e.g., graph classification so  
GNN is a function from $\mathbb{R}^{n \times n \times (d+1)}$ to $\mathbb{R}$. 

{\bf $\tau$-Invariance/Equivariance.} 
The definition of mapping over graphs naturally extends to their matrix representations.
Given the mapping $\tau$, a function $f: \mathbb{R}^{n \times n \times (d+1)} \rightarrow \mathbb{R}^{n \times m}$ is {\bf $\tau$-invariant} if $f(\tau(A)) = f(A)$ for every $A \in \mathcal{R}^{n \times n \times d+1}$, i.e., the transformation of the input does not affect the learned representation. The definition naturally extends to the functions that map the input matrix to $\mathbb{R}$.
Each permutation on the family of graphs with $n$ nodes can be represented by a $1\times n$ matrix \cite{maron2018invariant}. Let matrix $P$ represent the permutation mapping $\pi$. Let mapping $\tau = \pi \circ \rho$ where $\pi$ and $\rho$ are a permutation and a non-permutation mapping, respectively.   
The function $f: \mathbb{R}^{n \times n \times (d+1)} \rightarrow \mathbb{R}^{n \times m}$ is {\bf $\tau$-equivariant} if $f( \tau * A) = \pi * f(A)$ for every $A \in \mathcal{R}^{n \times n \times d}$, i.e., the output is transformed when the input is transformed. 
If $f$ is both $\tau$-invariant and $\tau$-equivariant, we call $f$ $\tau$-invariant/equivariant.
To simplify our exposition, unless otherwise noted, we state our definitions and results for invariance. They naturally extend to equivariance.
Following the definition of mappings, if $f$ is $\tau$-invariant, it will be $\tau^{-1}$-invariant. Since mappings are bijective, $\tau$-invariance is preserved under the composition of mappings. Let $\tau$ be a mapping on an isomorphism-closed set $\mathcal{G} \subseteq \mathcal{G}^n$. Since permutations are bijective, if $f$ is invariant with respect to permutation $\pi \in \Pi^n$ and $\tau$-invariant, it is invariant over $\tau \circ \pi$. 
Generally, given group $\Phi_n^{\mathcal{T}}$ on $\mathcal{G}$, function $f$ is $\Phi_n^{\mathcal{T}}$-invariant ($\Phi_n^{\mathcal{T}}$-equivariant) if it is  $\tau$-invariant ($\tau$-equivariant) for all $\tau$ in $\Phi_n^{\mathcal{T}}$.
Following the properties of invariance with respect to inverse and composition, $f$ is $\Phi_n^{\mathcal{T}}$-invariant if it is $\tau$-invariant for every $\tau$ in $\mathcal{T}$ and $\Pi^n$. 
Since prominent GNNs are invariant to permutations ($\Pi^n$) \cite{hamilton2020graph} and due to the properties of invariance under composition, to show that they are $\tau$-invariant for $\tau \in \Phi_n^{\mathcal{T}}$, it is sufficient to show that they are $\tau$-invariant to (non-permutation) mappings in $\mathcal{T}$.

\noindent{\bf $\tau$-Invariance/Equivariance of Current Architectures.}
There are various neural architectures for learning graph representations \cite{ju2025surveygraphneuralnetworks}. 
{\it Message passing neural networks} (MPNN) are a prominent architecture for GNN's that use the graph structure to learn representations \cite{hamilton2020graph}.   
Let \( h_v^{(l)} \) represent the feature of node \( v \) at layer \( l \).  
Given GNN $f$, graph $G$, and $v \in V(G)$, let $\mathcal{M}^f(G,v)$ be a permutation equivariant function that returns a non-empty and proper subset of $V(G)$. %
Many node-centric architectures $f$ extend Equation~\ref{equation:MPNN} by sharing information between each node $v \in V(G)$ and $\mathcal{M}^f(G,v)$ in each layer. 
Each layer of an MPNN is composed of two learnable functions, the permutation invariant aggregate function and the update function:
\begin{equation}
\label{equation:MPNNExtended}
   h_v^{(l+1)} = \text{UPDATE}\left(
    h_v^{(l)},
    \text{AGGREGATE}\left( \{ h_u^{(l)} : u \in \mathcal{M}^f(G,v) \} \right)
    \right).
\end{equation}
$\mathcal{M}^f(G,v)$ is often defined using the structural properties of the connections between $v$ and $u \in \mathcal{M}^f(G,v)$, e.g., nodes on all simple or shortest paths from $v$ whose lengths are at most $K > 0$ \cite{michel2023path,graziani2024path,sun2022beyond} or $k \leq K$-hop neighbors of $v$ where $K=1$ recovers {\it basic MPNN}
\cite{nikolentzos2020khop,pmlr-v97-abu-el-haija19a,NEURIPS2022_1ece70d2}. %

Given architecture $f$, mapping $\tau$, graph $G$, and node $v \in V(G)$, let UPDATE and AGGREGATE return different results for $\mathcal{M}^f(G,v)$ and $\mathcal{M}^f(\tau(G),v)$ if $\mathcal{M}^f(G,v)$ $\cap$ $\mathcal{M}^f(\tau(G),v) = \emptyset$ and $|\mathcal{M}^f(\tau(G),v)|$ $\neq$ $|\mathcal{M}^f(\tau(G),v)|$. These are mild conditions and are often satisfied by typical AGGREGATE and UPDATE functions. In this case, we have the following result.

\begin{proposition}
\label{proposition:MPNN-Ivariance}
Consider the architecture $f$ with $\mathcal{M}^f(G,v)$ in Equation~\ref{equation:MPNNExtended}. There is a mapping $\tau$ such that $f$ is not $\tau$-invariant/equivariant.
\end{proposition}
This result extends to MPNN architectures that learn and aggregate representations of subgraphs ({\it Subgraph MPNN})
\cite{NEURIPS2021_b8b2926b} %
and those that learn representations for tuples of nodes {\it Higher-order MPNN} \cite{morris2020weisfeiler} (Details in Appendix~\ref{appendix:currentInvariance}). 
We use GNN and MPNN interchangeably.

\section{$\tau$-Invariant/Equivariant GNNs} 
\label{section:design}

To create a $\tau$-invariant GNN for all mapping $\tau$ in $\Phi_n^{\mathcal{T}}$, one approach is to produce $\tau(G)$ and average the output of $f$ on $G$ and $\tau(G)$ \cite{wang2025comprehensivesurveydataaugmentation}. 
An alternative is canonicalization: represent all equivalent graphs in a common form \cite{10.5555/3737916.3739864}, e.g., union of all $\tau(G)$. 
{\color{red}{
These methods require creating and materializing all $\tau(G)$, which requires finding all homomorphism mappings from switchings in $\Phi_n^{\mathcal{T}}$ to $G$. This is often very time-consuming due to the NP-hardness of the subgraph homomorphism. In particular, training over the unoin of $\tau(G)$ (canonicalization) may require high storage overhead for large graphs. They also require manual data conversion, which most users do not know how to do.
}}
Next, we explain our approach to achieve invariance.

\subsection{Structural Bias}
We first present a general approach to defining hypothesis spaces based on the structure of the graph that generalizes how many (node-centric) GNNs define their hypothesis spaces. This enables us to instill invariance for a large set of GNNs. 
A {\it rooted graph} $G^v=(V,E)$ is a graph with a single distinguished node $v \in V$. The definitions of isomorphism and homomorphism for rooted graphs $G^v$ and $G^u$ extend their definitions for graphs by always mapping $v$ to $u$. 
The {\bf structural bias} of GNN $f$ is a finite and non-empty set of rooted and connected graphs $\mathcal{S}^f$ such that there are no two graphs $S, S' \in \mathcal{S}^f$ where $S$ and $S'$ are isomorphic. 
Intuitively, $f$ shares information between nodes in the occurrences of graphs in $\mathcal{S}^f$ in $G$ \cite{10.5555/3737916.3739700,pmlr-v119-nguyen20c,10.5555/3692070.3692957}. 

\begin{example}
\label{example:structuralbias}
Consider the MPNN in Equation~\ref{equation:MPNNExtended} that shares the information of each node with its 1-hop neighbors \cite{DBLP:journals/corr/KipfW16,xu2019how,wang2019heterogeneous}.
The structural bias of the MPNN architecture (Equation~\ref{equation:MPNNExtended}) over directed graphs where all nodes share the same label $l$ has a single rooted graph $(l(\mathbf{u}),l(w))$ with root $\mathbf{u}$. 
As another example, GNNs based on meta-paths \cite{fu2020magnn,wang2023sehgnn} learn the representation of a node by sharing and aggregating information over all nodes in a set of paths that start from the node. The structural bias for these methods is a set of rooted paths. For example, a structural bias for these methods in Figure~\ref{fig:mvd-example-bib}(a) is $\{(year(\mathbf{u}), paper(w), venue(z)))\}$ with root $\mathbf{u}$.
\end{example}

The graphs in the structural bias of an algorithm are significantly smaller than $G$ \cite{10.5555/3737916.3739700,pmlr-v119-nguyen20c}. %
Given graph $G$, let $G^v$ be a rooted version of $G$ for a $v \in V(G)$. Each layer of a GNN with structural bias $\mathcal{S}^f$ has three learnable permutation-invariant functions of pattern-aggregation (PAGG), total-aggregation (TAGG), and update such that for every $S^u\in\mathcal{S}^f$:
\begin{equation}
\label{equation:generic}
   h_v^{(l+1)} = \text{UPDATE}\left(
    h_v^{(l)},
    \text{TAGG}\left(\{\{ ( \text{PAGG} (hom(S^u,G^v), S^u), S^u) \}\} \right)
    \right).
\end{equation}
The PAGG function generalizes the aggregation function in MPNNs (Equation~\ref{equation:MPNNExtended}): it maps the information of the set of occurrences of graph $S^u \in \mathcal{S}^f$ in $G^v$ for each node $v \in V(G)$ and $S^u$ to a vector in $\mathbb{R}^{m}$. The TAGG function maps the results of PAGG for all patterns in $\mathcal{S}^f$ (a multi-set of vectors in $\mathbb{R}^{m}$) to a vector in $\mathbb{R}^{m}$. 
The UPDATE function is similar to that in Equation~\ref{equation:MPNNExtended}.
The exact instantiations of $\mathcal{S}^f$, PAGG, TAGG, and UPDATE depend on the specific GNN.

The definition of structural bias captures the inductive bias of using the structure of the graph to share information in many GNNs \cite{10.5555/3737916.3739700,pmlr-v119-nguyen20c,Bouritsas_2023,10.5555/3692070.3692957,barcelo2021graph}. %
Consider again the MPNN in Example~\ref{example:structuralbias} that shares information of a node with its 1-hop neighbors.
For each node $v\in G$, the set of subgraphs $hom(S^u,G^v)$ contains every path of one edge from $v$ to all its neighbors, which enables PAGG to access the information of 1-hop neighbors of $v$. 
The PAGG function is the AGGREGATE function in Equation~\ref{equation:MPNNExtended}. Since $\mathcal{S}^f$ has only one graph, TAGG maps a set with a single vector $\mathbf{v}$ to $\mathbf{v}$. The UPDATE function is the same as the one in Equation~\ref{equation:MPNN}. Details on how Equation~\ref{equation:generic} generalizes other types of GNNs are in Appendix~\ref{section:AppendixStructuralBias}.
We do not use this abstraction to implement GNNs as more efficient implementations for a fixed structural bias are often possible e.g., MPNNs in Example~\ref{example:structuralbias}.

Because mapping $\tau$ modifies the structure of the graph $G$, the pattern of information propagation of a GNN $f$ may vary between $G$ and $\tau(G)$, therefore, $f$ may not be $\tau$-invariant. Intuitively, we would like $f$ to have a structural bias that for every pattern of information propagation in $G$ there is an equivalent pattern in $\tau(G)$. 
Formally, let the mapping $\tau$ for rooted graphs naturally extend its definition for graphs by mapping the roots of the graphs, i.e., $\tau(G^v) = \tau(G)^{\tau(v)}$. Given mapping $\tau$, bijection $b_\tau: \mathcal{S}^f \rightarrow \mathcal{S}^f$ is {\bf isomorphism-preserving} such that for all $G$ and $v\in V(G)$, there is a bijection between $hom(S^u, G^v)$ and $hom(b_\tau(S^u), \tau(G^v))$ that maps every member of $hom(S^u, G^v)$ to an isomorphic member in $hom(b_\tau(S^u), \tau(G^v))$ where the mapping preserves node ids/labels/features.

\begin{lemma}
\label{lemma:correspondence}
Given mapping $\tau$, a GNN $f$ with pattern aggregation function PAGG is $\tau$-invariant if there is an isomorphism-preserving mapping $b_\tau$ such that $\text{PAGG}(hom(S^u,G^v), S^u)$ $=$ $\text{PAGG} (hom(b_\tau(S^u),\tau(G^v)), b_\tau(S^u))$ for every $G^v$.
\end{lemma}

If we have an isomorphism-preserving mapping on $\mathcal{S}^f$, following Lemma~\ref{lemma:correspondence}, the PAGG function will get essentially the same information. Thus, without significantly restricting possible instantiations of PAGG, we can achieve invariance. However, since $\tau$ modifies the topology of the graph, it is not possible to achieve $\tau$-invariance with the current approaches to structural bias in GNNs without using PAGG functions that return the same results for non-equivalent patterns, which is often not desirable.

\begin{proposition} 
\label{proposition:impossible}
For every GNN $f$ with structural bias $\mathcal{S}^f$, there exists a mapping $\tau$ that admits no isomorphism-preserving mapping ($b_\tau: \mathcal{S}^f\to \mathcal{S}^f$). 
\end{proposition}

\subsection{Extending Structural Bias with Conditional Graphs}

Following Proposition~\ref{proposition:impossible}, we should modify the current approach to structural bias to achieve invariance/equivariance. Ideally, we should change the structural bias in such a way that preserves its original one so as not to miss an accurate hypothesis. We should also not expand its structural bias significantly to keep the time overhead limited. 
To do so, we take into account how a mapping modifies a graph and reflect that information in the structural bias. That is, for each $S^u \in \mathcal{S}^f$, for each $h \in hom(S^u,G^v)$, we find a $h'$ in $\tau(G^v)$ such that $h$ and $h'$ are isomorphic to have exactly the same pattern of information propagation. We then find a structure $R^w$ where $hom(R^w,G^v)$ represents exactly the set of all such $h'$. If we add $R^w$ to $\mathcal{S}^f$ for every $S^u$ %
we obtain an isomorphism-preserving mapping. There are two challenges to address in this approach: first, we should identify $R^w$ and then ensure that this algorithm converges without adding too many members to $\mathcal{S}^f$. 

\noindent{\bf Conditional Graphs.} To address the first challenge, we generalize the idea of structural bias based on exact pattern homomorphism.
More precisely, for each $S^u:(V^S,E^S) \in \mathcal{S}^f$, let $E^S$ have two mutually exclusive and collectively exhaustive subsets: {\it context edges} ($E^S_C$) and {\it propagation edges} ($E^S_P$). We call the rooted subgraphs of $S^u$ whose sets of edges are $E^C_S$ and $E^P_S$ the {\it context subgraph} ($S^u_C$) and the {\it propagation subgraph} ($S^u_P$), respectively. $S^u_P$ and $S^u_C$ share the same root, and $V(S^u_P) \subseteq V(S^u_C)$. In this case, we call $S^u$ a {\it conditional graph} (CG). For the rest of this section, we assume that a structural bias is a set of CGs.

\noindent{\bf Information Propagation Using CG.} Given GNN $f$, we modify Equation~\ref{equation:generic} so that for the rooted graph $G^v$ and CG $S^u$, $f$ checks the existence of the context subgraph $S_C^u$ in $G^v$ and uses the propagation subgraph $S_P^u$ to share information between $v$ and other nodes in $G^v$. More precisely, given the rooted graph $G^v$ and the CG $S^u$, let $g_C \in hom(S^u_C, G^v)$ be an occurrence of $S^u_C$ in $G^v$ using the homomorphism mapping $\mathbf{h}$. Let $g_P$ be a graph homomorphic to $S^u_P$ created by $\mathbf{h}$. Since $V(S_P^u) \subseteq S_C^u)$, we can always generate such a $g_P$ for every $\mathbf{h}$. We denote the set of generated graphs using all $\mathbf{h}$ from $S_C^u$ to $G^v$ as $pom(S^u, G^v)$.
We use $pom(S^u, G^v)$ instead of $hom(S^u, G^v)$ as the first argument of PAGG in Equation~\ref{equation:generic}. 
In current structural biases, we have $S^u = S^u_C= S^u_P$ for $S^u \in \mathcal{S}^f$, therefore, structural biases with CGs generalize current structural biases.

\begin{example}
A CG for a GNN that shares information between 2-hop neighbors in Figure~\ref{fig:mvd-example-bib}(b) is $R^u_C: (year(\mathbf{u}), venue(v)),$ $(paper(w), venue(v))$ and $R^u_P:(year(\mathbf{u}), paper(w))$. For every homomorphism of $R^u_C$ in Figure~\ref{fig:mvd-example-bib}(b), the GNN propagates information between the nodes in $R^u_P$.
\end{example}

\subsection{Modifying Structural Bias}
\label{section:minimalchange}
Given the mapping $\tau$, we propose an algorithm that modifies the structural bias of a GNN $f$ to a set of CGs $\mathcal{S}_\tau^f$. For each switching $(P_i,P'_i) \in \tau$, $1 \leq i \leq t$, and each $S^u \in \mathcal{S}^f$, it follows three main steps.

\noindent{\bf 1. Mapping Structural Bias Using Switchings.}
Assume that there is an isomorphism mapping from a switching $P_i$ to a connected subgraph of $S^u \in \mathcal{S}^f$ that preserves the node labels. In this case, we can capture how $(P_i,P'_i)$ modifies $S^u$ by treating $S^u$ as an input graph and applying $(P_i,P'_i)$ to $S^u$ to generate a new graph $R_i^u$. The algorithm adds $S^u$ and $R_i^u$ to $\mathcal{S}_\tau^f$, where all edges in $S^u$ and $R_i^u$ are both context and propagation edges.
For example, consider a switching that reverses the direction of all edges in an input graph (ignoring labels for simplicity): $P_1 = (x,y)$ and $P'_1= (y,x)$ and the structural bias for the MPNN that shares the information of each node with its 1-hop neighbors: $S^u = (\mathbf{u},w)$. Applying the switching in this case, we will add $S^u = (\mathbf{u},w)$ and $R_1^u = (w,\mathbf{u})$ to $\mathcal{S}_\tau^f$. 

\noindent{\bf 2. Using Switchings as Context Subgraphs.}
If there is no isomorphism mapping from $P_i$ to any subgraph of $S^u$, the above step cannot accurately represent how a mapping modifies structural bias. For example, consider the switching in Figure~\ref{fig:mvd-example-bib} and the structural bias explained in the preceding paragraph. Because there is no isomorphism mapping from the switching to a subgraph of the member in the structural bias, we cannot use the previous step to represent how the input structural bias must be modified based on the switching. 
Hence, we use the switchings as context subgraphs and represent the input structural biases as propagation subgraphs in these contexts.
More precisely, we construct the set of structural biases $\mathbf{R}_i^f = \bigcup_{v \in V(P_i)} \{P^v_i, P'^v_i\}$. The new structural bias must preserve the original method of propagating information represented by $S^u$. For every $R^w \in \mathbf{R}_i^f$, let $b$ be an isomorphism mapping from $S^u$ to $R^w$ that preserves the node labels. We mark the edge $(y,z)$ in $R^w$ as propagation edges if $(b^{-1}(y), b^{-1}(z))$ exists in $S^u$. All edges in $S^u$ and members of $\mathbf{R}_i^f$ are marked as context edges. After this step, each $\mathbf{R}_i^f$ contains the original method of propagating information in $S^u$. We add $\{S^u\}\cup \mathbf{R}_i^f$ to $\mathcal{S}_\tau^f$ and mark all edges in $S^u$ as context and propagation.  

\noindent{\bf 3. Mapping Information Propagation Patterns.}
In the preceding step, $\mathbf{R}_i^f$ has not yet captured how information propagation should be modified according to switching $(P_i, P'_i)$. Thus, we add new rooted graphs to $\mathbf{R}_i^f$ as follows. Let $p_i$ be the node id and label preserving mapping from $P_i$ to $P'_i$ (explained in Section~\ref{sec:repindep}). For every $R^u \in \mathbf{R}_i^f$ with the context graph $P'^u_i$, we add a rooted graph to $\mathcal{S}_\tau^f$ with the context graph $P^u_i$ and propagation edges $(y,z)$ iff there is a propagation edge $(p_i(y),p_i(z))$ in $R^u$. This step ensures that the modified structural bias contains the propagation patterns represented by $P'^u_i$ for graphs that contain $P^u_i$. 
Similarly, for each $R^u \in \mathbf{R}_i^f$ with the context graph $P^u_i$, we add a rooted graph to $\mathcal{S}_\tau^f$ whose context graph is $P'^u_i$ and has a propagation edge $(y,z)$ iff there is a propagation edge $(p_i^{-1}(y),p_i^{-1}(z))$ in $R^u$.

The definition of isomorphic CGs extends the definition of isomorphism for rooted graphs that preserves context and propagation types of edges. 
\begin{theorem}
\label{theorem:transform}
{\color{red}{GNN $f$ with structural bias $\mathcal{S}_\tau^{f}$ is $\tau$-invariant}}.
\end{theorem}

{\color{red}{
$\mathcal{S}_\tau^{f}$ does not have redundant CGs with respect to isomorphism. That is, it does not contain isomorphic CGs or a CG $S^u$ where we can achieve invariance using a non-empty subgraph of $S^u$ instead of $S^u$ in $\mathcal{S}_\tau^{f}$.}}
More precisely, for structural biases $\mathcal{S}$ and $\mathcal{S'}$, we define $\mathcal{S} \preceq \mathcal{S'}$ if for every $S^u \in \mathcal{S}$ there is a $S'^w \in \mathcal{S'}$ such that there is an isomorphism mapping from $S^u$ to a subgraph of $S'^w$ that preserves the node labels and the type of edges (context/propagation). {\color{red}{We have $\mathcal{S} \prec \mathcal{S'}$ if $\mathcal{S} \preceq \mathcal{S'}$ and $\mathcal{S'} \not\preceq \mathcal{S}$.}} In the following, we assume that every CG in a structural bias has at least one propagation edge; otherwise, the GNN ignores graph structure.

\begin{proposition}
\label{proposition:minimal-main}
Given GNN $f$ and mapping $\tau$, there is no structural bias $\mathcal{S'}$ such that $f$ is $\tau$-invariant using $\mathcal{S'}$ and $\mathcal{S'} \prec \mathcal{S}_\tau^f$. 
\end{proposition}
{\color{red}{Due to this property, our approach avoids some unnecessary message passing.}}

The resulting structural bias is also {\it complete}: if the original GNN $f$ learns representation of every node in graph $G$, $f$ using $\mathcal{S}^f_\tau$ also learns the representation of every node in $G$ (Details in Appendix~\ref{section:minimality}).

The algorithm requires to compute sub-graph isomorphism between graphs used in the structural bias and switchings. These graphs usually have a very few nodes and often in rather simple forms, e.g., paths. Hence, these isomorphisms can be computed efficiently. Ignoring those steps, the time complexity of the algorithm for GNN $f$ and mapping $\tau$ is quadratic in the cardinality of $\mathcal{S}^f$ and the number of switchings in $\tau$. These are also often quite small. For example, the cardinality of structural bias (ignoring labels) in MPNN that shares information between 1-hop neighbors is one.

\noindent{\bf {\color{red}{Computing Structural Bias for $\Phi_n^{\mathcal{T}}$}}.}
Given input mappings $\mathcal{T}$, to construct an invariant structural bias in the group $\Phi_n^{\mathcal{T}}$, we should first create $\Gamma^{\mathcal{T}}$ by computing the composition of all mappings in $\mathcal{T}$ and repeat the algorithm for each $\tau \in \Gamma^{\mathcal{T}}$. This could be time-consuming as the size of $\Gamma^{\mathcal{T}}$ may grow exponentially with the size of $\mathcal{T}$. We avoid computing and modifying the structural bias based on all mappings in $\Gamma^{\mathcal{T}}$ by observing that many mappings modify different parts of the input graphs and/or do not affect each other's actions. Consider again the mappings $\tau_{Actor}$ (Figure~\ref{fig:schema-variations}(a) to Figure~\ref{fig:schema-variations}(c)) and $\tau_{Director}$ (Figure~\ref{fig:schema-variations}(a) to Figure~\ref{fig:schema-variations}(d)). The action of their composition (Figure~\ref{fig:schema-variations}(a) to Figure~\ref{fig:schema-variations}(b)) on a graph can be obtained by computing the union of the action of $\tau_{Actor}$ and $\tau_{Director}$. 
Formally, let $shom(G,H)$ be the set of all homomorphism images (occurrences) from every connected subgraph with at least two nodes in $G$ to $H$. Given mappings $\tau=\{(P_i, P'_i)\}_{i=1}^t$ and $\kappa=\{(Q_j, Q'_j)\}_{j=1}^m$, switchings $(P_i, P'_i)$ and $(Q_j, Q'_j)$ are {\it disjoint} if $shom(P_i,Q_j)=$ $shom(P_i,Q'_j)=\emptyset$.
Intuitively, disjoint switchings modify completely different parts of the graph.
The switching $(P_i, P'_i)$ is {\it independent} of  $(Q_j, Q'_j)$ if there is a bijective mapping $b$ between $shom(P_i,Q_j)$ and $shom(P_i,Q'_j)$ such that for all $G \in shom(P_i,Q_j)$, $G$ and $b(G)$ are isomorphic. The isomorphism preserves the node labels. 
If $(P_i, P'_i)$ is independent of $(Q_j, Q'_j)$, they can modify common portions of the graph, but $(Q_j, Q'_j)$ does not affect the outcome of $(P_i, P'_i)$. For example, the switching in $\tau_{Actor}$ is independent of the switching in  $\tau_{Director}$.
If all switchings of $\tau$ ($\kappa$) are disjoint or independent of all switchings of $\kappa$ ($\tau$), $\tau$ and $\kappa$ they are {\it mutually independent}.

\begin{proposition}
\label{proposition:composition-union-structuralBias}
If mappings $\tau$ and $\kappa$ are mutually independent, $\tau\circ\kappa(G)$ $=$ $\tau(G) \cup \kappa(G)$.
\end{proposition}
We avoid computing the composition of the disjoint or mutually independent mappings in $\mathcal{T}$ as the algorithm naturally includes the union of their applications in structural bias by processing each individual mapping.

\section{$\tau$-Expressivity}
\label{section:expressivity}
Another important desirable property with respect to an equivalence relation between graphs is for GNN $f$ to learn distinct representations over non-equivalent graphs, i.e., {\it expressivity} \cite{xu2019how,Morris2019WLNeural}. Current works define this property by considering the equivalence under permutations (isomorphism). 
Since both permutation and switchings preserve the information in graphs, we define expressivity based on both.
Formally, consider the isomorphism-closed set of graphs $\mathcal{G} \subseteq \mathcal{G}^n$ and the set of mappings $\mathcal{T}$ on $\mathcal{G}$ that is closed under inverse and composition.  
$f$ is {\bf more $\tau$-expressive} than $f'$ ($f'\preceq_{\tau} f$) if $f'(G) \neq f'(H)$, then $f(G) \neq f(H)$ for all graphs $G \neq \rho(H)$ for all $\rho \in \Phi_n^{\mathcal{T}}$. 
$f$ is {\bf strictly more $\tau$-expressive} than $f'$ ($f' \prec_{\tau} f$) if $f$ is more $\tau$-expressive than $f'$ and there are $G$ and $H \neq \rho(G)$ for all $\rho \in \Phi_n^{\mathcal{T}}$ such that $f(G) \neq f(H)$ and $f'(G) = f'(H)$.

\noindent{\bf Maintaining Expressivity.}
It might reduce the $\tau$-expressivity of a GNN to modify its structural bias. For example, if we modify the MPNN in Equation~\ref{equation:generic} to ignore the structure of the graph and aggregate the representation of all nodes in the input graph with $v$ in each layer, the resulting GNN is invariant to all mappings $\tau$. Nevertheless, this GNN will have poor $\tau$-expressivity as it learns the same representation for all non-equivalent graphs. Hence, it is important to ensure that the modifications to the structural bias in the algorithm of Section~\ref{section:minimalchange} of a given GNN do not reduce its expressivity.  Given a GNN $f$ with structural bias $\mathcal{S}^f$, we would like to know whether the GNN $f_{\tau}$ ($f$ with structural bias $\mathcal{S}^f_\tau$) is (at least) as expressive as $f$ for every mapping $\tau$. 
{\color{red}{
Following standard and established assumptions in the theoretical analysis of expressivity with regard to isomorphism \cite{xu2019how,Morris2019WLNeural,geerts2022expressiveness}, we assume that the functions $\text{PAGG}$, $\text{TAGG}$, and $\text{UPDATE}$ in Equation~\ref{equation:generic} in the input GNN to the algorithm in Section~\ref{section:minimalchange} are injective.}} 

\begin{theorem}
\label{theorem:expressivityMPNN}
{\color{red}{
For all mappings $\tau$ and GNN $f$,  if the functions $\text{PAGG}$, $\text{TAGG}$, and $\text{UPDATE}$ in Equation~\ref{equation:generic} are injective, 
we have $f \preceq_\tau f_\tau$. %
Also, there is a mapping $\tau$ and GNN $f$ such that $f \prec_\tau f_\tau$.}}
\end{theorem}

Another question is if $\tau$-invariance maintains the relative expressivity of $f$. Let $f \preceq f'$ denote that $f'$ is more expressive than $f$ only with respect to isomorphism.
\begin{proposition}
\label{proposition:relativeExpressivity}
Given mapping $\tau$ and GNNs $f$ and $f'$ such that $f \preceq f'$, we have $f_\tau \preceq_{\tau} f'_\tau$. 
\end{proposition}

\section{Empirical Study}
\label{sec:experiment}

\noindent {\bf Datasets \& Variants.}
We use DBLP (bibliography) and IMDb (movies) from \cite{fu2020magnn}, WN18RR (standard link prediction dataset derived from WordNet) \cite{dettmers2018conve}, Freebase (knowledge graph) \cite{bollacker2008freebase}{\color{red}{, and OGBN-MAG \cite{hu2020ogb} to test scale (Appendix~\ref{sec:appendix-results})}}. %
We use the properties of the datasets to infer their mappings \cite{10.14778/3611479.3611506,10.14778/3797919.3797943}.
Figure~\ref{fig:schema-variations} shows the mappings for IMDb; details for others are in Appendix~\ref{sec:appendix-datasets}.

\begin{figure*}[t]
\vspace{-16pt}
\centering

\tikzset{
    schema node/.style={
        draw,
        ellipse,
        minimum width=0.55cm,
        minimum height=0.45cm,
        inner sep=0.2pt,
        align=center,
        font=\tiny
    },
    schema edge/.style={
        draw,
        line width=0.38pt
    }
}

\centering
\resizebox{0.85\textwidth}{!}{%
\begin{tikzpicture}[x=1cm,y=1cm]

\def\xA{0.00}
\def\xB{3.40}
\def\xC{6.80}
\def\xD{10.20}

\begin{scope}[shift={(\xA,0)}]
    \node[schema node] (A) at (0.00,-0.10) {Actor};
    \node[schema node] (M) at (0.93,-0.10) {Movie};
    \node[schema node] (D) at (2.03,-0.10) {Director};
    \node[schema node] (L) at (0.93, 0.56) {Link};
    \node[schema node] (Y) at (0.93,-0.76) {Year};

    \draw[schema edge] (A) -- (M);
    \draw[schema edge] (M) -- (D);
    \draw[schema edge] (M) -- (L);
    \draw[schema edge] (Y) -- (M);

    \node[font=\scriptsize] at (1.03,-1.28) {\textbf{(a)} IMDb1};
\end{scope}

\begin{scope}[shift={(\xB,0)}]
    \node[schema node] (A) at (0.00,-0.10) {Actor};
    \node[schema node] (M) at (0.93,-0.10) {Movie};
    \node[schema node] (D) at (2.03,-0.10) {Director};
    \node[schema node] (L) at (0.93, 0.56) {Link};
    \node[schema node] (Y) at (0.93,-0.76) {Year};

    \draw[schema edge] (L) -- (A);
    \draw[schema edge] (L) -- (M);
    \draw[schema edge] (L) -- (D);
    \draw[schema edge] (Y) -- (M);

    \node[font=\scriptsize] at (1.03,-1.28) {\textbf{(b)} IMDb2};
\end{scope}

\begin{scope}[shift={(\xC,0)}]
    \node[schema node] (A) at (0.00,-0.10) {Actor};
    \node[schema node] (M) at (0.93,-0.10) {Movie};
    \node[schema node] (D) at (2.03,-0.10) {Director};
    \node[schema node] (L) at (0.93, 0.56) {Link};
    \node[schema node] (Y) at (0.93,-0.76) {Year};

    \draw[schema edge] (A) -- (L);
    \draw[schema edge] (L) -- (M);
    \draw[schema edge] (M) -- (D);
    \draw[schema edge] (Y) -- (M);

    \node[font=\scriptsize] at (1.03,-1.28) {\textbf{(c)} IMDb3};
\end{scope}

\begin{scope}[shift={(\xD,0)}]
    \node[schema node] (A) at (0.00,-0.10) {Actor};
    \node[schema node] (M) at (0.93,-0.10) {Movie};
    \node[schema node] (D) at (2.03,-0.10) {Director};
    \node[schema node] (L) at (0.93, 0.56) {Link};
    \node[schema node] (Y) at (0.93,-0.76) {Year};

    \draw[schema edge] (A) -- (M);
    \draw[schema edge] (M) -- (L);
    \draw[schema edge] (L) -- (D);
    \draw[schema edge] (Y) -- (M);

    \node[font=\scriptsize] at (1.03,-1.28) {\textbf{(d)} IMDb4};
\end{scope}

\end{tikzpicture}%
}

\vspace{-6pt}
\caption{Mappings for IMDb.}
\label{fig:schema-variations}
\vspace{-10pt}
\end{figure*}
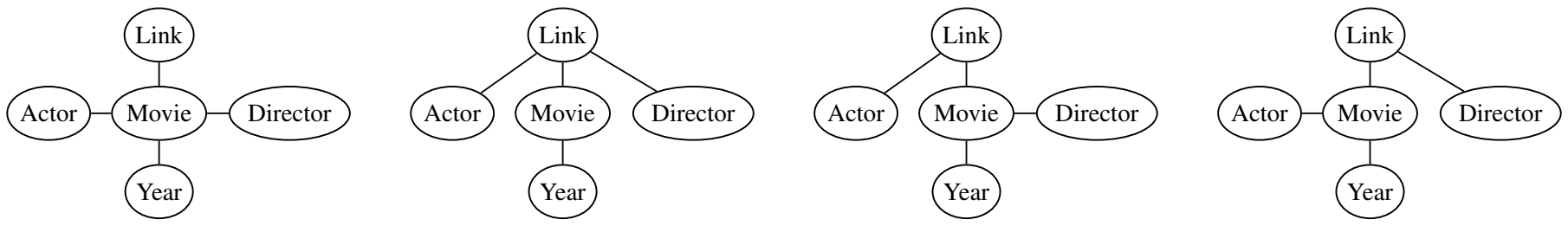

\begin{table}[t]
\centering
\small
\setlength{\tabcolsep}{2.2pt}
\renewcommand{\arraystretch}{1.0}   %
\setlength{\aboverulesep}{0.1ex}
\setlength{\belowrulesep}{0.1ex}
\captionsetup{font=small, justification=raggedright, singlelinecheck=false}
\resizebox{\columnwidth}{!}{%
\begin{tabular}{llcccccccccccccccc}
\toprule
\multirow{2}{*}{Task} & \multirow{2}{*}{Model} & \multicolumn{4}{c}{Micro-F1 $\uparrow$} & \multicolumn{4}{c}{$\Delta$Micro-F1 $\downarrow$} & \multicolumn{4}{c}{Kendall-$\tau$ $\uparrow$} & \multicolumn{4}{c}{Time (min) $\downarrow$} \\
\cmidrule(lr){3-6} \cmidrule(lr){7-10} \cmidrule(lr){11-14} \cmidrule(lr){15-18}
 & & Orig & Aug & Univ & Inv & Orig & Aug & Univ & Inv & Orig & Aug & Univ & Inv & Orig & Aug & Univ & Inv \\
IMDb-NC & RGCN & 63.05\textsubscript{$\pm$1.12} & 60.47\textsubscript{$\pm$1.61} & \textbf{65.35\textsubscript{$\pm$0.89}} & 65.31\textsubscript{$\pm$1.07} & 4.82 & 1.55 & 0.00 & \textbf{0.00} & 0.784 & 0.945 & 1.000 & \textbf{1.000} & 0.74 & \textbf{0.23} & 0.70 & 0.70 \\
IMDb-NC & SlotGAT & 65.52\textsubscript{$\pm$0.70} & 64.71\textsubscript{$\pm$1.61} & 65.19\textsubscript{$\pm$1.02} & \textbf{66.11\textsubscript{$\pm$1.45}} & 0.68 & 0.96 & 0.00 & \textbf{0.00} & 0.798 & 0.931 & 1.000 & \textbf{1.000} & 0.66 & \textbf{0.62} & 0.90 & 0.89 \\
IMDb-NC & MAGNN & 62.20\textsubscript{$\pm$0.82} & 61.92\textsubscript{$\pm$1.21} & \textbf{63.20\textsubscript{$\pm$0.60}} & 63.08\textsubscript{$\pm$1.17} & 1.04 & 1.48 & 0.00 & \textbf{0.00} & 0.720 & 0.941 & 1.000 & \textbf{1.000} & \textbf{2.68} & 4.04 & 4.04 & 4.34 \\
IMDb-NC & SeHGNN & 63.84\textsubscript{$\pm$1.43} & 62.76\textsubscript{$\pm$1.29} & 64.31\textsubscript{$\pm$0.39} & \textbf{65.35\textsubscript{$\pm$0.64}} & 1.19 & 0.52 & 0.00 & \textbf{0.00} & 0.646 & 0.937 & 1.000 & \textbf{1.000} & 1.41 & 3.36 & 3.50 & \textbf{1.07} \\
IMDb-NC & PAIN & 56.18\textsubscript{$\pm$0.49} & 55.89\textsubscript{$\pm$0.43} & \textbf{58.13\textsubscript{$\pm$0.83}} & \textbf{58.13\textsubscript{$\pm$0.83}} & 1.32 & 2.47 & 0.00 & \textbf{0.00} & 0.748 & 0.903 & 1.000 & \textbf{1.000} & \textbf{28.57} & 38.67 & 48.97 & 48.65 \\
IMDb-NC & PathNet & 59.91\textsubscript{$\pm$0.50} & \textbf{60.07\textsubscript{$\pm$1.17}} & 59.29\textsubscript{$\pm$1.18} & {\color{red}59.29\textsubscript{$\pm$1.18}} & 0.52 & 0.16 & 0.00 & \textbf{0.00} & 0.858 & 0.996 & 1.000 & \textbf{1.000} & 5.45 & \textbf{5.38} & 5.63 & {\color{red}5.61} \\
\midrule
Freebase-NC & RGCN & 68.55\textsubscript{$\pm$0.62} & \textbf{69.06\textsubscript{$\pm$0.43}} & 68.64\textsubscript{$\pm$0.31} & 68.95\textsubscript{$\pm$0.47} & 0.61 & 0.19 & 0.00 & \textbf{0.00} & 0.723 & 0.982 & 1.000 & \textbf{1.000} & \textbf{11.65} & 12.45 & 20.42 & 25.35 \\
Freebase-NC & SlotGAT & \textbf{65.50\textsubscript{$\pm$0.95}} & 63.27\textsubscript{$\pm$0.61} & 63.96\textsubscript{$\pm$0.61} & 63.96\textsubscript{$\pm$0.61} & 1.24 & 5.13 & 0.00 & \textbf{0.00} & 0.551 & 0.768 & 1.000 & \textbf{1.000} & \textbf{266.41} & 325.17 & 606.09 & 606.82 \\
Freebase-NC & MAGNN & 60.77\textsubscript{$\pm$0.49} & 61.03\textsubscript{$\pm$0.26} & 60.21\textsubscript{$\pm$0.62} & \textbf{61.07\textsubscript{$\pm$0.93}} & 0.99 & 0.08 & 0.00 & \textbf{0.00} & 0.706 & 0.995 & 1.000 & \textbf{1.000} & \textbf{20.69} & 43.62 & 28.95 & 86.25 \\
Freebase-NC & SeHGNN & \textbf{67.04\textsubscript{$\pm$0.55}} & 65.38\textsubscript{$\pm$1.46} & 65.87\textsubscript{$\pm$0.41} & 66.37\textsubscript{$\pm$0.80} & 0.88 & 0.04 & 0.00 & \textbf{0.00} & 0.524 & 0.768 & 1.000 & \textbf{1.000} & \textbf{3.23} & 4.57 & 6.17 & 5.21 \\
Freebase-NC & PAIN & 57.11\textsubscript{$\pm$1.33} & 54.61\textsubscript{$\pm$1.51} & 54.75\textsubscript{$\pm$0.76} & {\color{red}\textbf{61.41\textsubscript{$\pm$1.13}}} & 8.02 & 3.29 & 0.00 & \textbf{0.00} & 0.562 & 0.868 & 1.000 & \textbf{1.000} & 127.52 & \textbf{123.22} & 131.16 & {\color{red}162.72} \\
Freebase-NC & PathNet & 60.31\textsubscript{$\pm$0.76} & 59.47\textsubscript{$\pm$0.50} & 57.03\textsubscript{$\pm$0.15} & {\color{red}\textbf{62.08\textsubscript{$\pm$0.83}}} & 4.55 & 5.68 & 0.00 & \textbf{0.00} & 0.669 & 0.827 & 1.000 & \textbf{1.000} & 32.86 & 25.24 & 43.53 & {\color{red}\textbf{23.42}} \\
\midrule
\multirow{2}{*}{Task} & \multirow{2}{*}{Model} & \multicolumn{4}{c}{MRR $\uparrow$} & \multicolumn{4}{c}{$\Delta$MRR $\downarrow$} & \multicolumn{4}{c}{Kendall-$\tau$ $\uparrow$} & \multicolumn{4}{c}{Time (min) $\downarrow$} \\
\cmidrule(lr){3-6} \cmidrule(lr){7-10} \cmidrule(lr){11-14} \cmidrule(lr){15-18}
 & & Orig & Aug & Univ & Inv & Orig & Aug & Univ & Inv & Orig & Aug & Univ & Inv & Orig & Aug & Univ & Inv \\
IMDb-LP & RGCN & 19.54\textsubscript{$\pm$5.38} & \textbf{21.36\textsubscript{$\pm$2.64}} & 17.66\textsubscript{$\pm$2.72} & 20.01\textsubscript{$\pm$0.47} & 2.18 & 1.17 & 0.00 & \textbf{0.00} & 0.536 & 0.747 & 1.000 & \textbf{1.000} & 3.69 & \textbf{1.90} & 3.49 & 3.72 \\
IMDb-LP & SlotGAT & 25.34\textsubscript{$\pm$1.07} & 25.35\textsubscript{$\pm$1.78} & \textbf{26.10\textsubscript{$\pm$0.66}} & 25.14\textsubscript{$\pm$0.88} & 2.06 & 0.17 & 0.00 & \textbf{0.00} & 0.436 & 0.886 & 1.000 & \textbf{1.000} & \textbf{0.62} & 0.93 & 1.08 & 0.91 \\
IMDb-LP & MAGNN & 28.49\textsubscript{$\pm$0.46} & 28.48\textsubscript{$\pm$0.43} & \textbf{29.22\textsubscript{$\pm$0.55}} & 28.45\textsubscript{$\pm$0.45} & 0.06 & 0.03 & 0.00 & \textbf{0.00} & 0.765 & 0.997 & 1.000 & \textbf{1.000} & 14.91 & \textbf{13.62} & 22.53 & 16.54 \\
IMDb-LP & CMPNN & 37.91\textsubscript{$\pm$0.90} & 38.09\textsubscript{$\pm$0.67} & \textbf{41.71\textsubscript{$\pm$0.61}} & {\color{red}\textbf{41.71\textsubscript{$\pm$0.61}}} & 7.22 & 6.62 & 0.00 & \textbf{0.00} & 0.782 & 0.800 & 1.000 & \textbf{1.000} & 12.19 & \textbf{11.65} & 13.54 & {\color{red}13.53} \\
\midrule
DBLP-LP & RGCN & 34.37\textsubscript{$\pm$1.70} & 33.19\textsubscript{$\pm$2.58} & \textbf{40.24\textsubscript{$\pm$6.06}} & \textbf{40.24\textsubscript{$\pm$6.06}} & 5.13 & 4.71 & 0.00 & \textbf{0.00} & 0.469 & 0.870 & 1.000 & \textbf{1.000} & \textbf{0.79} & 4.21 & 0.92 & 0.93 \\
DBLP-LP & SlotGAT & 55.12\textsubscript{$\pm$0.75} & 53.43\textsubscript{$\pm$1.51} & \textbf{55.65\textsubscript{$\pm$1.01}} & \textbf{55.65\textsubscript{$\pm$1.01}} & 1.43 & 0.37 & 0.00 & \textbf{0.00} & 0.664 & 0.963 & 1.000 & \textbf{1.000} & 2.79 & 6.67 & \textbf{2.49} & 2.62 \\
DBLP-LP & MAGNN & 35.19\textsubscript{$\pm$3.49} & 28.68\textsubscript{$\pm$2.65} & \textbf{40.14\textsubscript{$\pm$6.31}} & \textbf{40.14\textsubscript{$\pm$6.31}} & 10.99 & 0.01 & 0.00 & \textbf{0.00} & 0.486 & 0.999 & 1.000 & \textbf{1.000} & \textbf{90.57} & 95.82 & 110.65 & 111.48 \\
DBLP-LP & CMPNN & 61.59\textsubscript{$\pm$0.39} & 61.68\textsubscript{$\pm$0.56} & \textbf{61.94\textsubscript{$\pm$0.12}} & \textbf{61.94\textsubscript{$\pm$0.12}} & 0.63 & 0.17 & 0.00 & \textbf{0.00} & 0.742 & 0.839 & 1.000 & \textbf{1.000} & \textbf{258.32} & 292.00 & 285.81 & 286.25 \\
\midrule
WN18RR-LP & RGCN & \textbf{38.20\textsubscript{$\pm$0.41}} & 35.40\textsubscript{$\pm$1.25} & 37.61\textsubscript{$\pm$0.25} & 38.02\textsubscript{$\pm$0.19} & 3.14 & 4.74 & 0.00 & \textbf{0.00} & 0.239 & 0.635 & 1.000 & \textbf{1.000} & 39.79 & 322.77 & \textbf{38.35} & 42.11 \\
WN18RR-LP & SlotGAT & 36.57\textsubscript{$\pm$0.08} & 36.32\textsubscript{$\pm$0.16} & 36.35\textsubscript{$\pm$0.01} & \textbf{36.62\textsubscript{$\pm$0.17}} & 0.08 & 0.14 & 0.00 & \textbf{0.00} & 0.265 & 0.820 & 1.000 & \textbf{1.000} & 21.84 & \textbf{20.04} & 36.52 & 33.35 \\
WN18RR-LP & CMPNN & {\color{red}42.20\textsubscript{$\pm$1.51}} & {\color{red}34.38\textsubscript{$\pm$5.12}} & {\color{red}41.07\textsubscript{$\pm$0.43}} & \textbf{42.38\textsubscript{$\pm$0.95}} & {\color{red}3.66} & {\color{red}2.00} & 0.00 & \textbf{0.00} & {\color{red}0.665} & {\color{red}0.473} & 1.000 & \textbf{1.000} & {\color{red}394.08} & {\color{red}344.15} & {\color{red}990.81} & \textbf{162.72} \\
\bottomrule
\end{tabular}
}
\caption{
The published GNN (Orig), data augmentation (Aug), the universal graph (Univ), and our invariant version (Inv) of the same model, averaged over dataset variants, $\pm$ the mean seed-to-seed standard deviation.
$\Delta$ is the max--min spread across variants and $\tau$ the mean pairwise Kendall-$\tau$; the IMDb LP task is Movie--Director. \textbf{Bold} is the best of the four, ties included. Univ is excluded for $\Delta$ and $\tau$: it trains one model on one graph and is evaluated once, so both are trivial rather than measured, whereas Inv attains them across models trained separately per variant. Other metrics and per-variant scores are in Appendix~\ref{sec:appendix-results}.
{\color{red}{For CMPNN, PAIN, and PathNet, Inv is Invariant Reduced (Appendix~\ref{sec:appendix-mappings}).}}
}
\vspace{-18pt}   %
\label{tab:main-compact-results}
\end{table}

\noindent\textbf{Models \& Methods.}
We evaluate seven GNN architectures spanning diverse structural biases: relation-typed message passing (RGCN~\cite{schlichtkrull2018modeling}), source-conditioned path propagation (CMPNN~\cite{10.5555/3666122.3666988}), node-type-aware attention (SlotGAT~\cite{zhou2023slotgat}), metapath message passing (MAGNN~\cite{fu2020magnn}), pre-computed metapath channels (SeHGNN~\cite{wang2023sehgnn}), rooted paths (PAIN~\cite{graziani2024path}), and sampled walks (PathNet~\cite{sun2022beyond}).
This follows recent evidence \cite{yang2025heterogeneous} that performance gains are better explained by structural information than by architectural complexity alone. 
Following Section~\ref{section:minimalchange}, we construct invariant structural biases for these algorithms. 
For each model we compare four arms differing only in their structural input (Appendix~\ref{sec:appendix-methods}): the published GNN, unmodified (Orig); data augmentation (Aug), trained jointly on all variants \cite{gerken2022equivariance,chen2020grouptheoretic,zhao2021gaug}; the universal graph (Univ), trained on their union, i.e.\ canonicalization; and our invariant version (Inv), the only arm trained on a single variant.

\noindent\textbf{Metrics.}
We report degree of invariance, effectiveness, and efficiency. 
Effectiveness is Micro-F1 for node classification and MRR for link prediction, with $\Delta$ its max--min spread across variants; degree of invariance is Kendall-$\tau$ between the output-score rankings of every pair of variants, averaged over pairs, runs, and test instances ($1$ means identical rankings); efficiency is training time. Every number is a mean over variants and three runs. Other metrics and full definitions are in Appendix~\ref{sec:appendix:metrics}.

\noindent\textbf{Results \& Analysis.}
Table~\ref{tab:main-compact-results} reports invariance, effectiveness, and efficiency across seven structural biases: relation-typed message passing, node-type-aware attention, source-conditioned paths, metapaths, pre-computed channels, rooted paths, and sampled walks.
Our method consistently removes sensitivity to the non-isomorphic dataset variants under the reported aggregate. The original GNNs are far from invariant: their pairwise Kendall-$\tau$ ranges from $0.65$ to $0.86$ on IMDb-NC and $0.47$ to $0.74$ on DBLP-LP, and falls to {\color{red}{$0.24$--$0.67$}} on WN18RR-LP, where the mined mappings change the outputs most. The effectiveness spread agrees: the original {\color{red}{MAGNN moves by $11.0$ MRR points across the DBLP-LP variants}}. Aug raises the agreement but never removes it, reaching at most $\tau = 0.999$. For Inv, $\tau = 1$ follows from Theorem~\ref{theorem:transform} rather than being discovered: the compiled bias is identical on every variant, so the per-variant models have identical parameters. The measured $\tau = 1.000 \pm 0.000$ with zero spread, on every pair of variants of every dataset, checks that the implementation realizes the theory; what it leaves open, and the rest of this section tests, is whether such a bias can be compiled for architectures this different and what it costs. Univ is invariant too, but trivially, since it trains one model on one graph and needs every variant.

Invariance does not cost effectiveness and usually improves it: Inv improves on the published model in {\color{red}{$15$}} of the $23$ model--task cells and matches it within $0.2$ points in {\color{red}{$5$}} more, gaining {\color{red}{$5.9$ MRR points for RGCN}} and $5.0$ for MAGNN on DBLP-LP, and {\color{red}{$3.8$}} for CMPNN on IMDb-LP; the smaller differences elsewhere are within the seed-to-seed variation reported in the table. {\color{red}{Inv is identical to Univ wherever its compiled bias is the union of the variants and more accurate in {\color{red}{$11$}} of the other {\color{red}{$15$}} cells, by up to $6.7$ points (PAIN on Freebase-NC).}} {\color{red}{Of the three shortfalls, PathNet on IMDb-NC ($0.6$ points) is within its seed-to-seed variation and identical to Univ. The other two trace to the architecture rather than the mapping. Both are on Freebase-NC, where SlotGAT's single softmax and SeHGNN's fixed channel set are diluted by the dense shortcut compositions}} that the invariant bias must include, and where Univ, which carries the same information, does no better beyond the seed-to-seed variation.

The cost of invariance is the size of the compiled bias, {\color{red}{which can even be smaller than the input graph:}} CMPNN on WN18RR-LP trains {\color{red}{$2.4\times$ faster, almost four hours less}}, and RGCN and SeHGNN on IMDb-NC, {\color{red}{PathNet}} on Freebase-NC, and SlotGAT on DBLP-LP are also faster than the published model. Most remaining cells cost $1.1$ to $1.7\times$, seconds to minutes at their scale. The real cost is where the mined mappings materialize hundreds of millions of shortcut edges: $2.2\times$ for RGCN and SlotGAT and $4.2\times$ for MAGNN with the Union metapaths on Freebase-NC. Inv is at or below Univ's cost in most cells, and unlike Univ it never needs the other variants at all. %
Per-variant scores and the full analysis are in Appendix~\ref{sec:appendix-results}.

\section{{\color{red}{Conclusion}}}
The same information can be represented in various non-isomorphic graphs. Since current GNN architectures rely heavily on the topology of the input graphs to learn representations, they return different representations and consequently prediction results over representations of the same information. 
We formalize these variations of graphs as a group of mappings. 
We design an efficient approach to partially modify the inductive bias of a GNN architecture to make it invariant to an input group of mappings without transforming the input graph or changing the internal details of the GNN architecture. 
Thus, our approach can be used on a wide variety of GNN architectures. 
Our experiments on seven GNN architectures and five datasets show that our approach achieves exact invariance with robust accuracy for the published models usually at little extra cost.

\subsection*{AI Use Statement}
We have used generative AI tools to improve the presentation of the submission and to help with writing and debugging code.

\subsection*{Ethics Statement}
All datasets used in our study are publicly available. The authors declare that they do not have any conflicts of interest, which may affect the reported results. 
We do not expect any harmful result from the methods and algorithms proposed by this work.
Our proposed methods require full access to the underlying dataset and cannot be used to recover information on private data.

\subsection*{Reproducibility Statement}
We have reported the details of the datasets in Appendix~\ref{sec:appendix-datasets}, 
details of the models and their hyper-parameters in Appendix~\ref{sec:appendix-methods}, 
details on the implementation of our approach for each mode in Appendix~\ref{sec:appendix-mappings}, 
and the proofs to all formal results in Appendix~\ref{section:proofs}. The codes for all methods and models are available at \url{https://anonymous.4open.science/r/INV-GNN-12D9/README.md}.

\bibliographystyle{iclr2027_conference}
\bibliography{ref}
\newpage
\appendix
\section{Limitations}
\label{sec:limitations}

Our approach has two main limitations. 

First, there are bijective mappings that are expressed using more complex languages than switchings, e.g., graph languages based on first order logic with/out recursion \cite{infopreserve:XML,10.1145/1055558.1055573}. Since they are bijective and constitute a group, our framework extends to these mappings by redefining conditional graphs using a more complex language. In this paper, we focus on the ones expressed using switchings because we believe that there are frequent graph variations that can be expressed in the form of switching, e.g., data normalization or examples in \cite{Arenas:2006:NTX:1228268.1228284,23dae15374ab427591974751b9203d91,Trivodaliev:PlosONE:2014,https://doi.org/10.1002/jgt.3190130202,Wood2021}. Moreover, it is generally hard to define/check the bijectivity conditions for complex mappings on relational structures \cite{DBLP:journals/tods/FaginInverse}. More importantly, as the resulting conditional graphs become too expressive, the training may be inefficient. Hence, it requires more than the space and scope of a single paper to address the challenges of these mappings. Our work introduces a new direction for informational equivalence and opens the door for a much broader scope of future work.

Second, like current effort on equivariant learning over graphs, our formal framework targets exact and invertible mappings without any noise. 
The modified structural bias $\mathcal{S}_\tau^f$ is constructed so that the resulting GNN is invariant to the specified mapping $\tau$, {\color{red}{while containing no redundant conditional graphs (Proposition~\ref{proposition:minimal-main})}}. 
However, in some applications, exact invariance may be stronger than necessary. 
Certain transformations may preserve most, but not all, task-relevant information; enforcing full invariance to them could therefore reduce expressivity or obscure meaningful structural differences. 
A promising direction is to leverage this empirical observation and formalize the notion of approximately invariant mappings, where the model is encouraged to behave similarly across transformed variants without requiring identical behavior.
Our method can use incomplete and partial mappings to encode the given information in the structural bias. 
We expect that the resulting method outperforms the baseline GNN method over the same dataset. If the mappings are approximate, the induced structural bias by our method will propagate information across nodes as if there are noises in the input graph. 
The robustness of the resulting methods may also depend on the robustness of the underlying GNN to edge noises. Since our methods can be used in any GNN, we can use our method with GNNs that are robust to noise \cite{in2025robustgnn}. We expect the resulting model to outperform its underlying GNN as it uses additional information about some variations of the data in learning. 
Such an extension could provide a tunable trade-off between invariance and expressivity, allowing the model to retain useful sensitivity to transformations that are only partially semantics-preserving.

\section{Broader Impacts}
\label{sec:societal-impacts}

This work contributes to more reliable and reproducible graph learning by reducing dependence on incidental choices in graph representation. 
As graph data are increasingly used in scientific, engineering, social, and information systems, the same underlying information may be encoded using different schemas, node types, edge types, or relational structures. 
If model behavior changes substantially across such encodings, downstream conclusions may reflect representation artifacts rather than meaningful properties of the data. 
By inducing invariance with respect to specified mappings, our approach can make GNN-based predictions more stable across equivalent graph representations and support more consistent comparisons between models, datasets, and preprocessing pipelines.

The broader societal benefit is most relevant in domains where graph schemas are designed by humans or integrated from heterogeneous sources. 
In biomedical and scientific knowledge graphs, invariant mappings may reduce sensitivity to database-specific modeling conventions and improve the portability of learned models across resources. 
In infrastructure, transportation, and engineering networks, they may support more consistent analysis when systems are represented at different levels of abstraction. 
In recommender systems, fraud detection, and information retrieval, they may reduce unintended variation caused by schema design choices, making deployed systems easier to audit and reproduce.

Potential negative impacts may arise when invariant mappings are mis-specified or applied without sufficient domain validation. 
If a mapping is too broad, the resulting model may suppress task-relevant distinctions; if invariance metrics are treated as evidence of general fairness or correctness, they may obscure other sources of error or bias. 
This is particularly important in high-stakes graph applications involving biomedical, social, economic, or institutional data. 
Invariant mappings should therefore be documented, domain-justified, and evaluated together with task performance and subgroup-level analyses.

More generally, this work encourages a shift from evaluating GNNs only on fixed benchmark representations toward evaluating whether their predictions are stable under information-preserving changes in representation. 
Such evaluation can improve transparency by making explicit which mappings are assumed to preserve task-relevant information. 
The intended societal impact is therefore methodological: to support graph learning systems whose behavior is less tied to arbitrary encoding decisions and more aligned with the underlying information that the graph is meant to represent.

\section{Related Work}
\label{sec:related}

\noindent{\bf GNN Invariance \& Equivariance.}
In addition to the invariance/equivariance of GNNs with respect to the isomorphism \cite{maron2019universality,maron2018invariant,10.5555/3454287.3454924}, researchers have investigated the invariance / equivariance of GNNs to other types of permutations/isomorphisms. For example, the authors in \cite{thiede2021autobahn} and \cite{10.5555/3495724.3496031} have investigated the invariance/equivariance of GNNs with respect to automorphisms and isomorphisms in the local structures in the graph, respectively. Researchers have also investigated the properties of GNN that are approximately equivariant to a set of permutations \cite{10.5555/3666122.3667627}. 

\noindent{\bf Invariance \& Equivariance of Higher-Order Networks.}
There have also been investigations of the GNN invariance/equivariance with respect to permutations in higher-order networks, e.g., hyper-graphs where each edge may connect more than two nodes \cite{kim2022ehnn,hy2018predicting,papillon2023architectures,pmlr-v235-papamarkou24a,huang2024linkpredictionrelationalhypergraphs}, for which dedicated architectures and benchmarks continue to be developed \cite{li2025hypergraph}. Our work differs from this line of research in that we explore the invariance/equivariance of GNNs to variations other than permutations over graphs.

\noindent{\bf Geometric Graphs.}
Sometimes, graphs contain information about geometric objects, e.g., positions of objects in a 3D space (geometric graphs).
Researchers have proposed deep learning architectures for geometric graphs that are invariant/equivariant to equivalence-preserving geometrical variations, such as rotation or translation \cite{bronstein2021geometricdeeplearninggrids,schuett2017schnet,klicpera2020directional,joshi2023expressive,thomas2018tensor}. These variations are specific to geometrical domains, whereas we consider mappings that are applied in general graphs. Moreover, as opposed to our mappings, the aforementioned geometrical mappings do not modify the relationships between nodes/objects.

\noindent {\bf GNN Robustness Against Noise.} Several GNN architectures have been proposed to improve robustness against both node-level and graph-level noise \cite{xia2023learning, TIAN2020420}. 
Prior work primarily addresses robustness to adversarial attacks or out-of-distribution generalization, often under the assumption that one graph contains more or less information than another. 
In contrast, our work examines scenarios in which two graphs encode the \textit{same} information but differ in their topological structure.

\section{$\tau$-Invariance/Equivariance of Current Methods}
\label{appendix:currentInvariance}
\subsection{Message Passing Neural Networks}
There are various neural architectures for learning graph representations \cite{ju2025surveygraphneuralnetworks,hamilton2020graph,yang2020heterogeneous,dai2020survey,cao2022knowledge}. 
\textbf{Message passing neural networks (MPNN)} are a prominent architecture for GNN's that use the graph structure to learn representations \cite{hamilton2020graph}.   
Let \( h_v^{(l)} \) represent the feature of node \( v \) at layer \( l \).  
Each layer of an MPNN is composed of two learnable functions, the permutation invariant aggregate function and the update function:
\begin{equation}
\label{equation:MPNN}
   h_v^{(l+1)} = \text{UPDATE}\left(
    h_v^{(l)},
    \text{AGGREGATE}\left( \{ h_u^{(l)} : u \in \mathcal{N}(v) \} \right)
    \right).
\end{equation}
Repeated layers allow information to propagate through the graph.  
As (basic) MPNN has some limits in distinguishing non-isomorphic graphs (e.g., \cite{xu2019how}), researchers incorporate additional information on the structure of the graph, e.g., sets of paths \cite{fu2020magnn,Velingker23AfinityAwareGraphNetworks,Zhang23RethinkingExperssivePower}. or 
add a higher-order structure \cite{Morris2019WLNeural} to MPNNs. 
Due to the popularity of MPNNs, in this paper, we focus on these architectures. 

\subsection{$\tau$-Invariance/Equivariance of MPNNs}
Current MPNN-based architectures use the graph structure to learn the graph representation \cite{hamilton2020graph}. 
For example, the MPNN architecture in Equation~\ref{equation:MPNN} shares the information of each node $v$ with its neighbors in each layer \cite{velikovi2017graph,schlichtkrull2018modeling,kipf2016variational,conf/icml/GilmerSRVD17,xu2019how}. 
Given GNN $f$, graph $G$, and $v \in V(G)$, let $\mathcal{M}^f(G,v)$ be a permutation equivariant function that returns a non-empty and proper subset of $V(G)$, i.e., $\mathcal{M}^f(\pi(G),\pi(v)) = \pi(\mathcal{M}^f(G,v))$.
Many node-centric architectures $f$ extend Equation~\ref{equation:MPNN} by sharing information between each node $v \in V(G)$ and $\mathcal{M}^f(G,v)$ in each layer. 
\begin{equation}
\label{equation:MPNNExtended-app}
   h_v^{(l+1)} = \text{UPDATE}\left(
    h_v^{(l)},
    \text{AGGREGATE}\left( \{ h_u^{(l)} : u \in \mathcal{M}^f(G,v) \} \right)
    \right).
\end{equation}
$\mathcal{M}^f(G,v)$ is often defined using the structural properties of the connections between $v$ and $u \in \mathcal{M}^f(G,v)$. For example, some architectures set $\mathcal{M}^f(G,v)$ to (all) nodes on all simple or shortest paths from $v$ whose lengths are at most $K > 0$ \cite{michel2023path,graziani2024path,sun2022beyond}
and some methods set $\mathcal{M}^f(G,v)$ to $k \leq K$-hop neighbors of $v$ where $K=1$ recovers the basic MPNN   \cite{nikolentzos2020khop,pmlr-v97-abu-el-haija19a,wang2021multihop,pmlr-v162-papp22a,NEURIPS2022_1ece70d2}.
There are also architectures that define $\mathcal{M}^f(G,v)$ using homomorphism or isomorphism from a fixed set of (labeled) graphs $\mathbf{F}$: $v \cup \mathcal{M}^f(G,v)$ are the nodes of homomorphism (isomorphism) images from $H \in \mathbf{H}$ in $G$ \cite{10.5555/3737916.3739700,fu2020magnn,zhao2021heterogeneous,wang2023sehgnn}.
These methods may aggregate additional structural information about the nodes in $\mathcal{M}^f(G,v)$, e.g., their distances to $v$ \cite{graziani2024path}.
Since a bijective mapping $\tau$ modifies the structure of the graphs, e.g., the neighborhood structure of some nodes as in Figure~\ref{fig:mvd-example-bib}, $\mathcal{M}^f(G,v)$ and $\mathcal{M}^f(\tau(G),v)$ are often different. Hence, these architectures will share information between different sets of nodes in some $G$ and $\tau(G)$ and may not be $\tau$-invariant/equivariant. 
Given architecture $f$, mapping $\tau$, graph $G$, and node $v \in V(G)$, let UPDATE and AGGREGATE return different results for $\mathcal{M}^f(G,v)$ and $\mathcal{M}^f(\tau(G),v)$ if $\mathcal{M}^f(G,v)$ $\cap$ $\mathcal{M}^f(\tau(G),v) = \emptyset$ and $|\mathcal{M}^f(\tau(G),v)|$ $\neq$ $|\mathcal{M}^f(\tau(G),v)|$. These are mild conditions and are often satisfied by typical AGGREGATE and UPDATE functions. In this case, we have the following result.

\begin{proposition}
\label{proposition:MPNN-Ivariance-app}
Consider the architecture $f$ with $\mathcal{M}^f(G,v)$ in Equation~\ref{equation:MPNNExtended-app}. There is a bijective mapping $\tau$ such that $f$ is not $\tau$-invariant or $\tau$-equivariant.
\end{proposition}
{\bf Proof.}
If the graph is directed, we set $\tau$ to the bijective mapping that reverses the direction of the edges. We can choose $G$ so that we have $\mathcal{M}^f(G,v) \cap \mathcal{M}^f(\tau(G),v)$ $= \emptyset$ and $|\mathcal{M}^f(G,v)| \neq |\mathcal{M}^f(\tau(G),v)|$. $f$ will learn different representations for $G$ and $\tau(G)$ in each layer.
Assume that $G$ is not directed, i.e., if $(u,v) \in E(G)$ we have $(v,u) \in E(G)$. The mapping $\tau$ that complements the graph $G$, i.e., $(u,v) \in E(G)$ iff $(u,v) \notin E(\tau(G))$, is bijective. We can choose $G$ so that the degree of each $v$ in $G$ is not equal to its degree in $\tau(G)$. Since $\mathcal{M}^f(G,v) \cap \mathcal{M}^f(\tau(G),v)$ $= \emptyset$ and $|\mathcal{M}^f(G,v)| \neq |\mathcal{M}^f(\tau(G),v)|$, $f$ will learn different representations over $G$ and $\tau(G)$.
$\qed$

The proof of Proposition~\ref{proposition:MPNN-Ivariance-app} holds for both directed and undirected graphs, as well as labeled and unlabeled ones (all nodes share the same label).

{\bf Subgraph MPNNs.}
To improve the accuracy of node-centric GNNs, some GNNs partition the input graph into multiple subgraphs based on a fixed policy, learn the representation for each subgraph using the methods described in the preceding paragraph, and aggregate these representations 
\cite{NEURIPS2021_b8b2926b,Bevilacqua2021EquivariantSA,10.5555/3600270.3602545}. Since they use node-centric MPNNs to learn the representation of each subgraph, the result of Proposition~\ref{proposition:MPNN-Ivariance} extends to these  architectures.

\subsection{$\tau$-Invariance/Equivariance of Higher-order MPNN}
{\bf Higher-order MPNN} (HO-MPNN) learn representations for higher order structures \cite{Morris2019WLNeural,morris2020weisfeiler,11267259,lanzinger2024on,10.5555/3540261.3542517,10.5555/3666122.3666988}. Most notably. they extend the MPNN architecture to learn the representation for every tuple of $k > 1$ nodes in $V(G)$, $\bar{t}_k \in V(G)^k$. The initial representation of $\bar{t}_k$ encodes the relationship between its nodes in the graph. That is, let $G[\bar{t}_k]$ denote the induced subgraph of nodes in $\bar{t}_k$ in $G$. Tuples $\bar{t}_k$ and $\bar{t'}_k$ have identical initial representation iff there is an isomorphism mapping between $G[\bar{t}_k]$ and $G[\bar{t'}_k]$. Let $C(\bar{t}_k,u,j)$ denote the tuple in which node $v_j \in \bar{t}$ is replaced by node $u\in V(G)$, $1 \leq j \leq k$ and let $\mathcal{C}(\bar{t}_k)$ be the set of all $C(\bar{t}_k,u,j)$. In each layer, the HO-MPNN shares the information between the tuple $\bar{t}_k$ and the tuples in $\mathcal{C}(\bar{t}_k)$ using the UPDATE and AGGREGATION functions similar to Equation~\ref{equation:MPNN}. 

Since it often takes too long to learn representations using this approach due to the large number of tuples, some HO-MPNN share the information of each tuple with a subset of $\mathcal{C}(\bar{t}_k)$ where $u$ and $v_j$ are neighbors in $G$, i.e., {\bf local HO-MPNN} \cite{10.5555/3540261.3542517,10.5555/3666122.3666988}. In this paper. we refer to both variations as HO-MPNN.

Since the initial values of the tuples $\bar{t}_k$ reflect the structure of the graph and since bijective mappings $\tau$ modify this structure, these GNNs are not $\tau$-invariant. More precisely, assume that the UPDATE function returns a different value if at least one of its input elements is different. Also, assume that the AGGREGATION function returns a distinct value if at least one of the aggregated tuples is different. This is a mild condition that is satisfied by typical UPDATE and AVERAGE functions. We will have the following results for the HO-MPNN described above.

\begin{proposition}
\label{proposition:HOMPNN-Ivariancex-app}
There is a bijective mapping $\tau$ such that HO-MPNN $f$ is not $\tau$-invariant or $\tau$-equivariant.
\end{proposition}
\noindent{\bf Proof.}
Let $\bar{t}^G_k$ ($k>1$) denote a tuple of $k$ nodes on $G$.
We assume that $\tau$ does not permute the node ids. Our proof will extend to the cases where $\tau$ also permutes the node ids.
Since $\tau$ does not permute nodes, there is an identity mapping between tuples of $k$ nodes on $G$ and $\tau(G)$, i.e., for each $\bar{t}^G_k$ there is one and only one $\bar{t}^{\tau(G)}_k$ where $\bar{t}^G_k=\bar{t}^{\tau(G)}_k$.
We will use the same mapping used in the proof of Proposition~\ref{proposition:MPNN-Ivariance}. In both mappings, for every $\bar{t}^G_k$ $\bar{t}^\tau(G)_k$, $G[\bar{t}^G_k]$ is not isomorphic to $\tau(G)[\bar{t}^{\tau(G)}_k]$. Thus, in each layer, $f$ will learn a distinct representation for $G[\bar{t}^G_k]$ and $\tau(G)[\bar{t}^{\tau(G)}_k]$.
$\qed$

The proof of Proposition~\ref{proposition:HOMPNN-Ivariancex-app} covers graphs with/without directed edges and labels.

\section{Proofs}
\label{section:proofs}

\subsection{Proofs for Section~\ref{sec:repindep}}
\label{section:proofs-repindep}

\noindent{\bf Proof of Proposition~\ref{proposition:switchings}.}
Given the switching $\tau=\{P_i,P'_i\}_{i=1}^{t}$, we use the Chase algorithm from the data/graph transformation literature \cite{Barcelo:ICDT:13,fagin2005dataexchange} to implement the mapping for a given set of switching $\tau$. More precisely, to compute $\tau(G)$, Chase starts with an empty graph $G'_k$, $k=0$. In step $k > 0$, for each $\{P_i,P'_i\} \in \tau$, Chase finds every homomorphism image of $P_i$ in $G$ ($p_i$), computes the corresponding isomorphic subgraph to $P'_i$ based on switching $\{P_i,P'_i\}$, $p'_i$. The node id, label, and features of $p'_i$ is set using node id, label, and features of $p_i$ to satisfy the conditions of mappings under switchings in Section~\ref{sec:repindep}. It sets $G'_k=G'_k \cup p'_i$. The algorithm ends when there is no application of any switching left with $G'_k$ as output. We represent each switching $\{P_i,P'_i\}$ using a first order logic formula over $G$ in the form $\phi(\bar{x})\to\psi(\bar{y})$, where $\phi$ ($\psi$) is a conjunction of binary predicates. Each predicate in $\phi$ ($\psi$) corresponds to an edge in $P_i$ ($P'_i$) and expresses a relationship between two labeled nodes, e.g., $(R(x_1), S(x_2))$. Each variable $x \in \bar{x}$ and $y \in \bar{y}$ denotes a distinct node in $P_i$ ($P'_i$). Due to the definition of mappings under switchings, $\bar{y} = \bar{x}$ and all variables in $\phi$ and $\psi$ are universally quantified. The termination of the algorithm follows from Theorem 5.2 in \cite{Barcelo:ICDT:13}. The uniqueness follows from \cite{fagin2005dataexchange}. Since the conditions of a mapping expressed using a set of switching is symmetric, these results also hold for the switching $\{P'_i,P_i\}_{i=1}^{t}$ over $\tau(G)$ as input. Hence, $\tau$ defines a unique bijective mapping.
$\qed$

\noindent{\bf Proof of Proposition~\ref{proposition:equivalence}.}
If the conclusion does not hold, then the mapping $\tau$ will not be bijective. 
$\qed$

\noindent{\bf Proof of Proposition~\ref{proposition:closedSwitching}.}
From the definition of switchings, it follows that given the mapping $\tau=\{(P_i, P'_i)\}_{i=1}^t$, we can represent $\tau^{-1}$ as $\{(P'_i, P_i)\}_{i=1}^t$. 

Using the definition of switching and mapping simplification method in \cite{Barcelo:ICDT:13}, the set of switchings $\sigma$ is equivalent to the mapping $\sigma'$ where for each switching $(S_i, S'_i)$ in $\sigma$, $\sigma'$ has a set of pairs $(S_i, s'^k_i)$ such that each $s'^k_i$ is a distinct edge in $S'_i$ and the union of $s'^k_i$ is $S'_i$.
Although $\sigma'$ is equivalent to $\sigma$, it is not expressed as a set of switchings because there may not be a bijection between the nodes in some pairs of graphs in $\sigma'$.  
Next, we construct the switching for $\tau \circ \sigma$. First, for each switching $(P_j, P'_j)$ in $\tau$ and every $s'^k_{i}$ in $\sigma'$, let $p^m_j$ be a homomorphism image (preserving the labels) of $s'^k_{i}$ in $P_j$.
Let $\tau'$ be the mapping represented by replacing every homomorphism image of $s'^k_{i}$ in $P_i$ with $S_i$.
The mapping $\tau'$ describes the transformation of the graph, but it may not be a set of switchings because there may not be any bijection between the nodes in some of the pairs of graphs in $\tau'$. 
Let $(R,L)$ be such a pair. Let $f$ be function that maps nodes in $R$ to those in $L$. Let node $v$ in $R$ be the node that does not have any corresponding node in $L$ using $f$. Since $\tau \circ \sigma$ is bijective on $\mathcal{G}$, $\tau'$ must map a subgraph of $R$, $R' \subseteq R$, that contains $v$, therefore,  $R'$ must appear as the first component of a pair $(R',L')$ in $\tau'$. We replace $(R,L)$ in $\tau'$ with $(R,L \cup L')$ to create a switching. If we apply this for all uncovered nodes and pairs in $\tau'$, the result will be a set of switchings. 

{\color{red}{
Next, we show that give a family of graphs $\mathcal{G}$, there is a set of switchings $\iota$ on $\mathcal{G}$ where for all $G \in \mathcal{G}$, $G$ is isomorphic to $\iota(G)$ and $\iota$ preserves node ids, labels, and features.
The set of switchings $\tau= \{(P_i, P'_i)\}_{i=1}^t$ is equivalent to isomorphism mapping that preserve label and features if every $P_i$ is either a graph with a single node or a simple path with two nodes, $P_i$ is isomorphic to $P'_i$ where the isomorphism mapping preserves labels and features, and every node and edge in the input graph is isomorphic to a single $P_i$. 
Since every set of switchings preserves the node ids, the switching also preserves node ids.}}$\qed$

{\color{red}{\noindent{\bf Proof of Theorem~\ref{theorem:group:switching}.}}}
Given the family of graphs $\mathcal{G}$, let $\Psi$ be the set of all mappings created by compositions of the members in a set of distinct switchings $\mathcal{T}= \{\tau_i\}_{i=1}^{k}$ or their inverses. Since switchings are bijective, the inverse of the composition of two switchings $(\tau \circ \rho)^{-1}$ is the composition of their inverses  $\rho^{-1} \circ \tau^{-1}$. 
Hence, $\Psi \cup \iota$ is a group with composition operation on $\mathcal{G}$.$\qed$

{{\color{red}{\noindent{\bf Proof of Theorem~\ref{theorem:group:switching:permutation}.}}}}
Let $\mathcal{G}^n$ be the family of graphs with $n$ nodes. Given an isomorphism-closed set of graphs $\mathcal{G} \subseteq \mathcal{G}^n$, let $\Pi^n$ be the group of permutations with composition on $\mathcal{G}$. Let $\pi_{\mathbf{I}}$ be the permutation mapping on $\mathcal{G}$ that maps the id of each node to itself, i.e., the identity element in $\Pi^n$. 
Since every set of switchings preserves the node ids, $\iota$ (the identity element in $\Gamma^{\mathcal{T}}$) is equivalent to the identity mapping permutation that preserves node ids.
Since $\iota$ and $\pi_{\mathbf{I}}$ express the same mapping on $\mathcal{G}$, the set of compositions of mappings in $\Gamma^{\mathcal{T}}$ and $\Pi^n$ is a group with composition on $\mathcal{G}$.

\subsection{Proofs for Section~\ref{section:invariance}}

\noindent{\bf Proof of Proposition~\ref{proposition:MPNN-Ivariance}.}
If the graph is directed, we set $\tau$ to the bijective mapping that reverses the direction of the edges. We can choose $G$ so that we have $\mathcal{M}^f(G,v) \cap \mathcal{M}^f(\tau(G),v)$ $= \emptyset$ and $|\mathcal{M}^f(G,v)| \neq |\mathcal{M}^f(\tau(G),v)|$. $f$ will learn different representations for $G$ and $\tau(G)$ in each layer.
Assume that $G$ is not directed, i.e., if $(u,v) \in E(G)$ we have $(v,u) \in E(G)$. The mapping $\tau$ that complements the graph $G$, i.e., $(u,v) \in E(G)$ iff $(u,v) \notin E(\tau(G))$, is bijective. We can choose $G$ so that the degree of each $v$ in $G$ is not equal to its degree in $\tau(G)$. Since $\mathcal{M}^f(G,v) \cap \mathcal{M}^f(\tau(G),v)$ $= \emptyset$ and $|\mathcal{M}^f(G,v)| \neq |\mathcal{M}^f(\tau(G),v)|$, $f$ will learn different representations over $G$ and $\tau(G)$.
$\qed$

\subsection{Proofs for Section~\ref{section:design}}

\noindent{\bf Proof of the Lemma~\ref{lemma:correspondence}.}
Since the PAGG function in Equation~\ref{equation:generic} receives equal inputs on $G$ and $\tau(G)$, given the same initializations, in each layer, $f$ will learn the same representation on $G$ and $\tau(G)$.
$\qed$

\noindent{\bf Proof of Proposition~\ref{proposition:impossible}.}
Given GNN $f$, we construct a mapping $\tau$ where there is a switching $(P_i,P'_i)$, $1\leq i \leq t$, where $P_i$ is not isomorphic to $P'_i$ and $P_i$ and $P'_i$ do not belong to $\mathcal{S}^f$. An example of $\tau$ is the mapping shown in Figure~\ref{fig:mvd-example-bib} and MPNN that shares the information between 1-hop neighbors where $P_i$ and $P'_i$ are not isomorphic and do not belong to $\mathcal{S}^f$ of MPNN. If the structural bias contains $P_i$ and $P'_i$, we create another mapping by adding a single node to $P_i$ and $P'_i$.
$\qed$

\noindent{\bf Proof of Theorem~\ref{theorem:transform}.}
The mapping $b_\tau$ is isomorphism-preserving for CG $S^u$ if it is an isomorphism-preserving mapping with respect to $S_C^u$ as 
defined before and there is a bijection between $pom(S^u, G^v)$ and $pom(b_\tau(S^u), \tau(G^v))$ that maps every member of 
$pom(S^u, G^v)$ to an isomorphic member in $pom(b_\tau(S^u), \tau(G^v))$ where the isomorphism mapping preserves node ids/labels/features. 
For every $S^u$ in the input structural bias $\mathcal{S}^f$, the algorithm places one and only one CG $S^u$ where every edge is context and propagation. 
For every such CG $S^u$, the algorithm produces a CG such that there is an isomorphism-preserving mappings between them. 
Also, for each newly generated CG in step 2 $S^w$, the algorithm produces one and only one CG $S'^{w'}$ in step 3 such that there is an isomorphism-preserving mapping between $S^w$ and $S'^{w'}$. 
Since the algorithm does not generate any other types of CG, there is a isomorphism-preserving for every CG in $\mathcal{S}_\tau^f$.
Thus, $f$ using $\mathcal{S}_\tau^f$ will be $\tau$-invariant.
$\qed$

\noindent{\bf Proof of Proposition~\ref{proposition:minimal-main}.}
Since $\tau$ is minimal, there are no two switchings $(P_i,P'_i)$ $(P_j,P'_j)$, $i \neq j$ such that $P_i$ ($P'_i$) and $P_j$ ($P'_j$) are isomorphic. There are no two isomorphic graphs in $\mathcal{S}^f$. Thus, the steps of the algorithms are applied to each $S^u \in \mathcal{S}^f$ separately, and the algorithm does not generate isomorphic CGs. 

Suppose that we remove a CG $S^u$ from $\mathcal{S}^f_\tau$, then there will be no isomorphism-preserving mapping in $\mathcal{S}^f_\tau$. Let $G$ be a graph that has at least one occurrence of $S^u_C$. Then, the GNN will not be $\tau$-invariant on $G$ and $\tau(G)$. Additionally, if we remove any context or propagation edge from a $S \in \mathcal{S}^f_\tau$ there will be no $\mathcal{S}^f_\tau$.
$\qed$

\noindent{\bf {\color{red}{Proof of Proposition~\ref{proposition:composition-union-structuralBias}}}.}

Consider mappings $\tau=\{(P_i, P'_i)\}_{i=1}^t$ and $\kappa=\{(Q_j, Q'_j)\}_{j=1}^m$ on a family of graphs $\mathcal{G}$.
Let $p_i$ and $q_j$ be an occurrence of $P_i$ and $Q_j$ in $G$, respectively. We show that there is a (unique) corresponding occurrence of $P_i$, $p^{\kappa(G)}_i$ in $\kappa(G)$.
Let $q'_j$ be the occurrence of $Q'_j$ in $\kappa(G)$ that corresponds to $q_j$ in $G$. 
Let $\mathcal{P}_i$ denote the set of subgraphs in $P_i$ with occurrences in $shom(P_i,Qj)$.
If $shom(P_i,Qj)$ is empty, the switching $(P_i,P'_i)$ and $(Q_j, Q'_j)$ are disjoint. Hence, $(Q_j, Q'_j)$ does not modify $p_i$. Otherwise, because the homomorphism composition is a homomorphism, there are homomorphisms of all subgraphs in $\mathcal{P}_i$ to $q'_j$. We construct a homomorphism mapping $h_i$ that covers all subgraph nodes in $\mathcal{P}_i$ by computing the union of homomorphisms from $\mathcal{P}_i$ to $q'_j$. We repeat this step for other switchings in $\kappa$. If a switching is disjoint from $(P_i,P'_i)$, we do not modify the constructed homomorphism mapping $h_i$. Otherwise, we update $h_i$ and compute its union with the composed homomorphism from the switching. The final homomorphism $h_c$ maps $P_i$ to subgraphs of $q'_j$ in $\kappa(G)$. The union of these subgraphs is the intersection of $q'_j$ and $p^{\kappa(G)}_i$. The rest of $p^{\kappa(G)}_i$ has remained intact by $\kappa$ due to disjoint switchings in $\kappa$ or that no subgraphs in $shom(P_i,Q_j)$ and $shom(P_i,Q'_j)$ cover all nodes in $P_i$. These nodes correspond those in $p_i$ (the occurrence of $P_i$ in $G$) that are not modified by $\kappa$. Let the homomorphism mapping from these nodes in $P_i$ to $p_i$ be $h_p$. 
We can create a homomorphism from $P_i$ to $\kappa(G)$ ($p^{\kappa(G)}_i$) by computing the union of $h_c$ and $h_p$.
$\qed$

\subsection{Proofs for Section~\ref{section:expressivity}}

\noindent{\bf Proof of Theorem~\ref{theorem:expressivityMPNN}.}
To simplify our proof, we assume that all nodes in the graph share the same label and that none have any features. Our proof extends to other cases. 
Given the non-isomorphism mapping $\tau$, we have $\mathcal{S}^f \subset \mathcal{S_\tau}^f$. Thus, for a graph $G$ and each node $v \in V(G)$, the inputs to PAGG, TAGG, and UPDATE in each layer of $f_\tau$ are superset or equal to their inputs for $v$ in the same layer in $f$. Consider graph $G'$ where the results of TAGG and PAGG are different on $G$ and $G'$ in $f$. Thus, since PAGG, TAGG, and UPDATE are injective, for the same node initializations, their results will be different for $G$ and $G'$ in $f_\tau$.   %
Thus, $f_\tau$ is at least as expressive as $f$. 
{\color{red}{Since the labels or features of the nodes do not modify the injective property of the PAGG, TAGG, and UPDATE functions, the proof extends to graphs with features and (different) labels on nodes}}

To prove the second part, we also show that improving the structural bias using this algorithm enables $f_\tau$ to access more information about the graph that is not present in the original $f$ bias. That is, there are GNN $f$ and mapping $\tau$ such that $f_\tau$ is strictly more expressive than $f$. Consider the mapping $\delta$ that reverses the direction of all edges in the input graph. Assume that we use the algorithm in Section~\ref{section:minimalchange} to produce a $\delta$-invariant $f$ ($f_\delta$). $f_\delta$ will propagate the information in both directions of an edge. For example, consider the graphs $G$ and $H$ where $V(G) = V(H) = {1,2,3,4}$, $E(G)=$ $\{ (1,2), (3,2),\}$ and $E(H)=$ $\{ (1,2), (3,4),\}$. The MPNN that shares information only between 1-hop neighbors (1-WL) does not distinguish $G$ and $H$, but MPNN$_\delta$ does. 
$\qed$

\noindent{\bf Proof of Proposition~\ref{proposition:relativeExpressivity}.}
If $f \preceq f'$, we have $\mathcal{S}^f \subseteq \mathcal{S^{f'}}$. Given a mapping $\tau$, we will have $\mathcal{S}^{f_\tau} \subseteq \mathcal{S^{f'_\tau}}$, therefore; $f_\tau \preceq_{\tau} f'_\tau$. %
$\qed$

\section{More Details on Structural Bias}
\label{section:AppendixStructuralBias}

We explain how MPNN based on structural bias in Equation~\ref{equation:generic} generalizes multiple families of popular (node-centric) MPNN architectures. Some of these families cover only unlabeled graphs. Our formulation covers these cases by assigning the same label to all nodes. Some of them consider undirected graphs. Our abstraction generalizes these cases by directed edges in both directions between all two neighboring nodes in the graph.  

\noindent{\bf K-hop Message Passing.}
Some MPNN architectures share information between node $v \in V(G)$ and all its $0< k \leq K$-hop neighbors in $G$ \cite{nikolentzos2020khop,pmlr-v97-abu-el-haija19a,NEURIPS2022_1ece70d2,wang2021multihop,pmlr-v162-papp22a}. 
Since these methods ignore labels on the nodes, the structural bias for these architectures contains only one simple path of length (number of edges) $K$. In this case, the occurrences of the graph of the structural bias in the input graph are computed without the restriction of label-preservation.
The PAGG function varies according to the structural information shared between $v$ and its $k$-hop neighbors. For example, some methods share with $v$ the shortest distance of its $k$-hop neighbor, which might be less than $k$. The PAGG function has access to this information using its input. The exat function PAGG varies on the basis of the underlying architecture. The TAGG function is a function that maps a set of a single vector to the vector, and the UPDATE function will be the same as UPDATE in these architectures.

\noindent{\bf Path-based MPNNs.}
Some MPNNs share information of $v \in V(G)$ with all nodes in $V(G)$ whose shortest path to $v$ has a length shorter than or equal to $K > 0$ \cite{michel2023path,graziani2024path,sun2022beyond}. The structural bias in these methods is similar to the preceding family. They have PAGG functions different from those of the preceding family and extract different types of information from these paths.

\noindent{\bf MPNNs Based on Meta-Paths.}
Some MPNNs graphs share information between $v \in V(G)$ and all other nodes on a set of simple paths that start in $v$ with a given label $l_1$ and end with a node with a label $l_1$, and the node labels on each path follow a given sequence of labels $l_2, \ldots, l_k, \ldots, l_2$ (symmetric paths) \cite{fu2020magnn,wang2023sehgnn}. The structural bias for these families contains a set of paths where the labels at the nodes of each path follow the given sequence of labels $(l_1, l_2,\ldots, l_k, \ldots, l_2, l_1)$.

\noindent{\bf Homomorphism-based MPNNs}
Like our abstraction for structural bias, homomorphism-based MPNNs propagate and aggregate information by computing the occurrences of a set of fixed rooted graphs in the input graph \cite{10.5555/3737916.3739700}. For each occurrence of a graph in the structural bias in the input graph, the PAGG functions in these methods may require both the occurrence and the homomorphism mapping used to produce the occurrence. We can slightly modify Equation~\ref{equation:generic} and include both ocurrences and their homomorphism mappings as the input. Our results in the paper extend to these cases.

\noindent{\bf Different Structural Bias per Layer.}
Some algorithms use a different $\mathcal{S}$ in each layer \cite{10.5555/3737916.3739700}. Our definition of structural bias covers these cases by a distinct set of rooted pattern graphs for each layer in $\mathcal{S}$. 

\section{Completeness of Structural Bias}
\label{section:minimality}
We call a structural bias $\mathcal{S}^f$ {\it complete} if for every graph $G$ and every node $v \in G$ there is at least one $S^u \in \mathcal{S}^f$ such that $hom(S^u,G^v)$ is not empty. Intuitively, a complete structural bias for $\mathcal{G}$ ensures that the information for each node in the input graph $G$ is shared with some other nodes in $G$. It is often desirable for a structural bias to be complete, so GNN learns the representation for every node in the graph.  
If the original structural bias is complete, the algorithm generates a complete structural bias. %

\begin{proposition}
\label{proposition:complete-appx}
If $\mathcal{S}^f$ is complete, $\mathcal{S_\tau}^f$ is complete.
\end{proposition}
{\bf Proof.}
Since the algorithm preserves all original structural biases $\mathcal{S}^f$ (first step), and $\mathcal{S}^f$ is complete, $\mathcal{S}^f_\tau$ is complete.
$\qed$

\section{Experiment Details}\label{sec:experiment-details}
Code to run experiments can be found here: \url{https://anonymous.4open.science/r/INV-GNN-12D9/README.md}

\subsection{Datasets \& Mappings}
\label{sec:appendix-datasets}

We evaluate on {\color{red}{five}} datasets. In every case the variants are obtained by normalizing or denormalizing the graph with respect to a dependency that holds in the data \cite{10.14778/3611479.3611506,10.14778/3797919.3797943}, which is the process that Section~\ref{sec:repindep} represents as switchings; what differs is how the dependency is obtained. On IMDb and DBLP, the heterogeneous graphs of \cite{fu2020magnn}, {\color{red}{the dependency is a relationship between entities that holds in the data, a key or a functional dependency, and the switching is inferred from it following results in graph data transformation \cite{10.14778/3611479.3611506,10.14778/3797919.3797943,NormalizationGraphVLDBJ25,Arenas:2006:NTX:1228268.1228284,10.1007/s00778-007-0063-0}}}, so the semantics of the mapping are known exactly. On WN18RR and Freebase, knowledge graphs one to four orders of magnitude larger, no such schema is available and the candidate dependencies are enumerated from the data and filtered by an explicit criterion; these are also graphs in which the redundancies our mappings encode --- inverse relations, transitive and composed relations --- occur naturally \cite{sun2019rotate,hogan2014blank}. The two groups play complementary roles: the first lets us verify invariance against a mapping we can state in closed form, while the second tests whether the approach scales to large graphs with hundreds of relation types and whether it {\color{red}{works when the switchings are mined automatically rather than inferred from a known dependency}}. {\color{red}{OGBN-MAG~\cite{hu2020ogb}, the largest graph of the study, belongs to the first group: its switchings move a relation between the nodes that represent its edges and the authorship nodes of the papers, and they are {\color{red}{inferred from the same kind of dependency: every reified node has exactly one endpoint on each side, so it can be contracted back to its edge}}.}} In every dataset, the variants share the same nodes, features, labels, and train/validation/test splits; only the way relationships are encoded differs. Held-out target edges (link prediction) and held-out labels (node classification) are never used to construct a variant. Statistics are in Tables~\ref{tab:stats-imdb}--\ref{tab:stats-freebase}; the universal graph of each dataset, denoted $\bigcup_i \mathrm{D}_i$, contains the edges of all of its variants (Figure~\ref{fig:invariant-schema-variations}); for WN18RR it also contains additional mined relations, as described below.

\begin{figure*}[t]
\centering

\tikzset{
    schema node/.style={
        draw,
        ellipse,
        minimum width=0.55cm,
        minimum height=0.45cm,
        inner sep=0.2pt,
        align=center,
        font=\tiny
    },
    schema edge/.style={
        draw,
        line width=0.38pt
    }
}

\resizebox{0.78\textwidth}{!}{%
\begin{tikzpicture}[x=1cm,y=1cm]

\def\xA{0.00}
\def\xB{3.20}
\def\xC{6.40}

\begin{scope}[shift={(\xA,0)}]
    \node[schema node] (A)  at (0.00,-0.10) {Author};
    \node[schema node] (P)  at (0.90,-0.10) {Paper};
    \node[schema node] (T)  at (1.80, 0.50) {Term};
    \node[schema node] (V)  at (1.80,-0.10) {Venue};
    \node[schema node] (Ar) at (1.80,-0.70) {Area};

    \draw[schema edge] (A) -- (P);
    \draw[schema edge] (P) -- (T);
    \draw[schema edge] (P) -- (V);
    \draw[schema edge] (P) -- (Ar);

    \node[font=\scriptsize] at (0.90,-1.10) {\textbf{(a)} DBLP1};
\end{scope}

\begin{scope}[shift={(\xB,0)}]
    \node[schema node] (A)  at (0.00,-0.10) {Author};
    \node[schema node] (P)  at (0.90,-0.10) {Paper};
    \node[schema node] (T)  at (1.80, 0.50) {Term};
    \node[schema node] (V)  at (1.80,-0.10) {Venue};
    \node[schema node] (Ar) at (1.80,-0.70) {Area};

    \draw[schema edge] (A) -- (P);
    \draw[schema edge] (P) -- (T);
    \draw[schema edge] (P) -- (V);
    \draw[schema edge] (V) -- (Ar);

    \node[font=\scriptsize] at (0.90,-1.10) {\textbf{(b)} DBLP2};
\end{scope}

\begin{scope}[shift={(\xC,0)}]
    \node[schema node] (A)  at (0.00,-0.10) {Author};
    \node[schema node] (P)  at (0.90,-0.10) {Paper};
    \node[schema node] (T)  at (1.80, 0.50) {Term};
    \node[schema node] (V)  at (1.80,-0.10) {Venue};
    \node[schema node] (Ar) at (1.80,-0.70) {Area};

    \draw[schema edge] (A) -- (P);
    \draw[schema edge] (P) -- (T);
    \draw[schema edge] (P) -- (V);
    \draw[schema edge] (A) -- (Ar);

    \node[font=\scriptsize] at (0.90,-1.10) {\textbf{(c)} DBLP3};
\end{scope}

\end{tikzpicture}%
}

\vspace{-0.55em}
\caption{Mappings for DBLP.}
\label{fig:dblp-schema-variations}
\vspace{-0.55em}
\end{figure*}
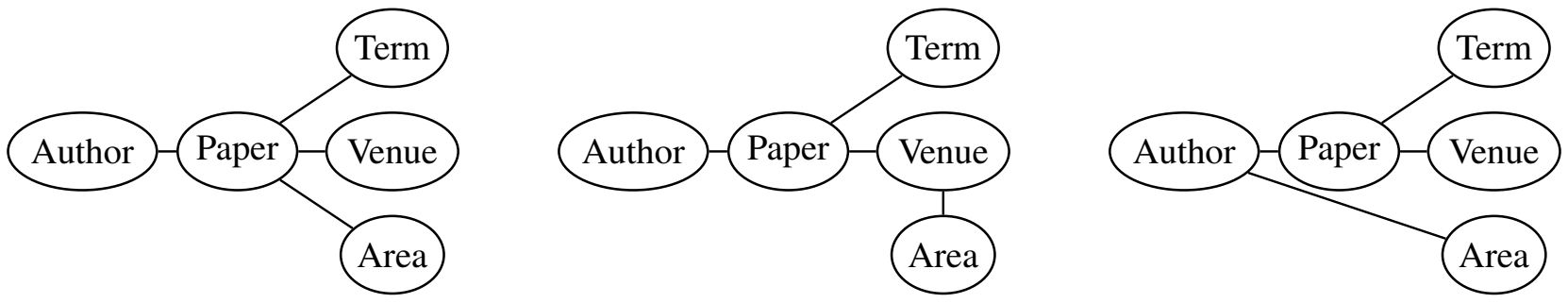

\noindent{\bf What licenses a switching.}
What the dependency has to do is the same in all {\color{red}{five}} cases: it must make the rewrite invertible occurrence by occurrence, which is the condition Section~\ref{sec:repindep} imposes on a switching, that the occurrences of $P$ in $G$ correspond one to one with the occurrences of $P'$ in $\tau(G)$. The datasets discharge it in three ways. IMDb uses a key: the link node is in one-to-one correspondence with the movie, so an attribute moved onto it can always be moved back (Figure~\ref{fig:schema-variations}, Table~\ref{tab:stats-imdb}). DBLP uses uniqueness within an occurrence: a paper has exactly one area, and for the one variant that does not record which occurrence an area belongs to, that dependency is supplied alongside the graph (Figure~\ref{fig:dblp-schema-variations}, Table~\ref{tab:stats-dblp}). WN18RR and Freebase only ever \emph{add} relations that the base graph already determines, so the inverse of the switching is to drop them again, and the criteria below decide which compositions qualify (Tables~\ref{tab:stats-wn18rr} and~\ref{tab:stats-freebase}). {\color{red}{On each of these two datasets, the mapping has two switchings, each relating the first variant to one of the others: on WN18RR, the inverse relations (WN18RR1 and WN18RR2) and the shortcut relations (WN18RR1 and WN18RR3), and on Freebase, the two-hop (Freebase1 and Freebase2) and the three-hop shortcut relations (Freebase1 and Freebase3). The mapping between the other two variants, WN18RR2 and WN18RR3 or Freebase2 and Freebase3, is a composition of the switchings that is not given to the algorithm, as the mapping between IMDb1 and IMDb2 is on IMDb.}} {\color{red}{OGBN-MAG uses functions: a node that represents an edge has one endpoint on each side, and every authorship node belongs to exactly one author and one paper, so a relation moved onto the authorship nodes can always be moved back (Table~\ref{tab:stats-ogbn-mag}).}}

\noindent{\bf IMDb.}
IMDb \cite{fu2020magnn} contains movies, directors, and actors; we add a \emph{year} node per release year and a \emph{link} node that is a one-to-one copy of each movie. The mapping relocates the two attribute relations, movie--director and movie--actor, between the movie and its link node: both stay on the movie (IMDb1), both move to the link node (IMDb2), the actor alone moves (IMDb3), or the director alone moves (IMDb4) (Figure~\ref{fig:schema-variations}(a)--(d)). Every variant keeps the movie--link and movie--year edges. This is a denormalization of the movie, with the link node playing the role of the movie's key. Movie--link is $1{:}1$ by construction, one link node per movie, so Link $\to$ Movie and Movie $\to$ Link are both functional dependencies. An occurrence of the switching is therefore a single movie with its link node and its attribute edge, and each of the two nodes determines the other. The relocation loses no information and is invertible from the graph alone: nothing outside the occurrence is needed to decide which movie an attribute attached to a link node belongs to. Movie features are a 3{,}008-dimensional bag of words over plot keywords; the features of the other node types are the mean of their movies' features. Tasks: movie genre classification (3 classes) and Movie--Director link prediction (IMDb1 and IMDb3, the two variants in which the director stays attached to the movie).

\noindent{\bf DBLP.}
DBLP \cite{fu2020magnn} contains authors, papers, terms, and venues; we add an \emph{area} node per research area (four areas). The mapping attaches a paper's area to the paper (DBLP1), to its venue (DBLP2), or to its authors (DBLP3) (Figure~\ref{fig:dblp-schema-variations}). The task is Paper--Venue link prediction, ranked over all 20 venues. Area edges are only present for papers in the training set, since the area of a held-out paper would narrow down its venue.

The three variants are three normalizations of the same schema, and the dependencies in the data are what make each of them invertible. Every author carries exactly one of the four areas (Author $\to$ Area is $N{:}1$), and a paper's area is \emph{defined} as the area of its authors; the $866$ papers whose authors disagree are removed so that Paper $\to$ Area is $N{:}1$ as well. Each variant stores that single area in a different place, and all three can be inverted; what differs is what the inversion needs. DBLP1 attaches it to the paper and DBLP3 to the paper's authors, who all carry the same one, so both invert from the graph alone --- DBLP3 even though Paper--Author is $N{:}M$, since the composition Paper $\to$ Author $\to$ Area stays functional. DBLP2 attaches it to the paper's venue, whose area edges record the areas of the papers published there rather than the venue's own subject label, so Venue--Area is $N{:}M$ and the composition Paper $\to$ Venue $\to$ Area is $N{:}M$ with it. That composition is nonetheless \emph{unique within an occurrence}: an occurrence of this switching is one paper with its venue and its area, and the paper has exactly one area, so it is one-to-many only once occurrences are pooled over a venue. What DBLP2 omits is therefore not the value but which occurrence each of a venue's areas belongs to, and inverting it takes exactly that, the Paper $\to$ Area dependency, which we supply alongside the variant (Section~\ref{sec:appendix-mappings}).

\noindent{\bf WN18RR.}
WN18RR \cite{dettmers2018conve} is the standard link prediction benchmark derived from WordNet \cite{miller1995wordnet}: 40{,}943 entities of a single type and 11 relations, with the official training, validation, and test triples. The training triples form the graph of WN18RR1. We derive two variants by adding relations that encode information already present in the training graph. WN18RR2 adds, for every relation $r$, a named inverse relation $r^{-1}$ (e.g., \emph{hypernym} and \emph{hyponym}). WN18RR3 adds \emph{shortcut} relations: for every sequence of three relations $r_1;r_2;r_3$, we connect entity $u$ to entity $w$ by a new relation named $r_1;r_2;r_3$ whenever there is a path from $u$ to $w$ following $r_1$, $r_2$, and $r_3$; a sequence is kept if it has at least one such path in the training graph, which yields 526 shortcut relations. The universal graph contains the inverse and shortcut relations of both variants and, in addition, 1{,}539 shortcut relations for sequences that mix relations and their inverses; these are kept only when the resulting relation is reversible, i.e., it defines a one-to-one correspondence between groups of source and target entities, so that the paths it summarizes can be recovered from it. Every shortcut is mined from the training triples only; validation and test triples are never used. The task is link prediction on the official test triples with filtered ranking over all entities.

\noindent{\bf Freebase.}
Freebase \cite{bollacker2008freebase} is a large knowledge graph; we use the version of the Heterogeneous Graph Benchmark \cite{lv2021hgb} with 180{,}098 entities of eight types (book, film, music, sports, people, location, organization, business), 36 typed relations, and 1{,}057{,}688 edges. The task is genre classification of the 7{,}954 labelled books. Freebase1 is the original graph. As in WN18RR, the other variants add shortcut relations that summarize paths, here typed paths that pass through a book: Freebase2 adds one relation per kept two-hop sequence (6 relations) and Freebase3 one per kept three-hop sequence (22 relations). A sequence is kept only if no existing relation already connects the same pair of node types, so that each shortcut occupies a new position in the schema rather than adding edges to an existing relation; this matters for architectures whose information propagation is keyed on node-type pairs, e.g., SeHGNN and SlotGAT. The shortcut variants are large: Freebase3 has 447 million edges and the universal graph 493 million.

\noindent{\bf {\color{red}{OGBN-MAG}}.}
{\color{red}{OGBN-MAG~\cite{hu2020ogb} is the heterogeneous academic graph of the Open Graph Benchmark: $736{,}389$ papers, $1{,}134{,}649$ authors, $8{,}740$ institutions, and $59{,}965$ fields of study, connected by four relations (paper cites paper, author writes paper, author is affiliated with institution, paper has topic field of study; $21.1$ million edges). The task is to predict the venue of each paper ($349$ classes) under the time split of the benchmark: $629{,}571$ training papers published until 2017, $64{,}879$ validation papers from 2018, and $41{,}939$ test papers from 2019. Papers carry $128$-dimensional word2vec features; no other node type has features.
We build three variants by \emph{reifying} edges, i.e., by representing an edge between $u$ and $v$ by a node with one edge to $u$ and one edge to $v$. Reification is needed because our graphs carry labels and features on their nodes only (Section~\ref{sec:repindep}): an edge is a pair of nodes, and a relation is identified by the labels of its endpoints. A switching therefore rewrites patterns of labelled nodes and moves information only from one node to another. In the released graph, the information that a re-encoding moves, such as the institutions of an author or the fields of study of a paper, would have to be attached to the author--paper relation, i.e., to an edge. Reifying a relation turns its edges into labelled nodes, so that these re-encodings become switchings between patterns of labelled nodes; the authorship node plays the role of the link node of IMDb. OGBN-MAG1 reifies all four relations, so it has citation, authorship, affiliation, and topic-assignment nodes. OGBN-MAG2 replaces the affiliation nodes by attaching the institutions of each author to every authorship node of that author, and OGBN-MAG3 replaces the topic-assignment nodes by attaching the fields of study of each paper to every authorship node of that paper. The mapping therefore has two switchings: an affiliation node versus an authorship--institution edge, and a topic-assignment node versus an authorship--field-of-study edge; citation and authorship nodes are never switched. Both switchings are exact. A reified node has exactly one endpoint on each side, so it contracts back to its edge, and every authorship node belongs to exactly one author and one paper, while every author and every paper has at least one authorship node, so the institutions of an author and the fields of study of a paper are recovered from any of its authorship nodes. Each variant reproduces the four relations of the released graph exactly; the released graph is the input of the construction and is not one of the variants. The variants are larger than the other datasets of our study by an order of magnitude in nodes (Table~\ref{tab:stats-ogbn-mag}): up to $23.1$ million nodes, and up to $100.1$ million edges per variant and $128.5$ million in the universal graph.}}

\begin{table*}
\centering
\caption{Statistics of the IMDb variants. Node counts are the same in every variant; edge counts are undirected pairs per relation (M: movie, D: director, A: actor, L: link, Y: year). The held-out target pairs of each link prediction task are absent from the graph, hence the smaller M--D count in that column. Movie--Director uses IMDb1 and IMDb3 only.}
\label{tab:stats-imdb}
\renewcommand{\arraystretch}{1.15}
\scalebox{0.9}{
\begin{tabular}{|c|c|c|}
\hline
\multicolumn{3}{|c|}{\textbf{Nodes:} \# movie (M): 4,180 \quad \# director (D): 2,081 \quad \# actor (A): 5,257 \quad \# link (L): 4,180 \quad \# year (Y): 91} \\
\hline
\multirow{2}{*}{\textbf{Variant}}
& \multicolumn{2}{c|}{\textbf{Edges (task dependent)}} \\ \cline{2-3}
& \textbf{NC: Genre} & \textbf{LP: Movie--Director} \\
\hline
IMDb1
&
\begin{tabular}[c]{@{}c@{}}
M--D: 4,180 \\
M--A: 12,534 \\
M--L: 4,180 \\
M--Y: 4,177
\end{tabular}
&
\begin{tabular}[c]{@{}c@{}}
M--D: 2,926 \\
M--A: 12,534 \\
M--L: 4,180 \\
M--Y: 4,177
\end{tabular}
\\
\hline
IMDb2
&
\begin{tabular}[c]{@{}c@{}}
L--D: 4,180 \\
L--A: 12,534 \\
M--L: 4,180 \\
M--Y: 4,177
\end{tabular}
&
--
\\
\hline
IMDb3
&
\begin{tabular}[c]{@{}c@{}}
M--D: 4,180 \\
L--A: 12,534 \\
M--L: 4,180 \\
M--Y: 4,177
\end{tabular}
&
\begin{tabular}[c]{@{}c@{}}
M--D: 2,926 \\
L--A: 12,534 \\
M--L: 4,180 \\
M--Y: 4,177
\end{tabular}
\\
\hline
IMDb4
&
\begin{tabular}[c]{@{}c@{}}
L--D: 4,180 \\
M--A: 12,534 \\
M--L: 4,180 \\
M--Y: 4,177
\end{tabular}
&
--
\\
\hline
$\bigcup_{i \in \{1,2,3,4\}} \text{IMDb}_i$
&
\begin{tabular}[c]{@{}c@{}}
M--D: 4,180 \\
M--A: 12,534 \\
M--L: 4,180 \\
M--Y: 4,177 \\
L--D: 4,180 \\
L--A: 12,534
\end{tabular}
&
\begin{tabular}[c]{@{}c@{}}
M--D: 2,926 \\
M--A: 12,534 \\
M--L: 4,180 \\
M--Y: 4,177 \\
L--A: 12,534 \\
($i \in \{1,3\}$)
\end{tabular}
\\
\hline
\textbf{Supervision}
& \begin{tabular}[c]{@{}c@{}}2,926 / 418 / 836 movies \\ 3 classes\end{tabular}
& \begin{tabular}[c]{@{}c@{}}2,926 / 418 / 836 pairs \\ 19 negatives per pair\end{tabular} \\
\hline
\end{tabular}
}
\end{table*}

\begin{table}
\centering
\caption{Statistics of the DBLP variants for Paper--Venue link prediction. Edge counts are undirected pairs per relation (A: author, P: paper, T: term, V: venue, Ar: area). Held-out Paper--Venue pairs are absent from the graph; area edges exist for training papers only.}
\label{tab:stats-dblp}
\renewcommand{\arraystretch}{1.15}
\scalebox{0.9}{
\begin{tabular}{|c|c|}
\hline
\multicolumn{2}{|c|}{\begin{tabular}[c]{@{}c@{}}\textbf{Nodes:} \# author (A): 3,948 \quad \# paper (P): 13,462 \quad \# term (T): 8,642 \\ \# venue (V): 20 \quad \# area (Ar): 4\end{tabular}} \\
\hline
\textbf{Variant} & \textbf{Edges} \\
\hline
DBLP1
&
\begin{tabular}[c]{@{}c@{}}
A--P: 17,568 \\
P--T: 107,154 \\
P--V: 9,448 \\
P--Ar: 9,448
\end{tabular}
\\
\hline
DBLP2
&
\begin{tabular}[c]{@{}c@{}}
A--P: 17,568 \\
P--T: 107,154 \\
P--V: 9,448 \\
V--Ar: 75
\end{tabular}
\\
\hline
DBLP3
&
\begin{tabular}[c]{@{}c@{}}
A--P: 17,568 \\
P--T: 107,154 \\
P--V: 9,448 \\
A--Ar: 3,474
\end{tabular}
\\
\hline
$\bigcup_{i \in \{1,2,3\}} \text{DBLP}_i$
&
\begin{tabular}[c]{@{}c@{}}
A--P: 17,568 \\
P--T: 107,154 \\
P--V: 9,448 \\
P--Ar: 9,448 \\
V--Ar: 75 \\
A--Ar: 3,474
\end{tabular}
\\
\hline
\textbf{Supervision}
& \begin{tabular}[c]{@{}c@{}}9,448 / 1,348 / 2,666 pairs \\ ranked over all 20 venues\end{tabular} \\
\hline
\end{tabular}
}
\end{table}

\begin{table}
\centering
\caption{Statistics of the WN18RR variants for link prediction. All variants have 40,943 entities of a single type and contain the 11 base relations (the official training triples); the last column lists what each variant adds.}
\label{tab:stats-wn18rr}
\renewcommand{\arraystretch}{1.15}
\scalebox{0.9}{
\begin{tabular}{|c|c|c|c|}
\hline
\textbf{Variant} & \textbf{\# Relations} & \textbf{\# Edges} & \textbf{Added relations (edges)} \\
\hline
WN18RR1 & 11 & 86,835 & -- \\
\hline
WN18RR2 & 22 & 173,670 & 11 inverse relations (86,835) \\
\hline
WN18RR3 & 537 & 706,128 & 526 three-hop shortcut relations (619,293) \\
\hline
$\bigcup_{i \in \{1,2,3\}} \text{WN18RR}_i$ & 2,087 & 893,629 &
\begin{tabular}[c]{@{}c@{}}
11 inverse relations (86,835) \\
2,065 shortcut relations (719,959)
\end{tabular} \\
\hline
\textbf{Supervision}
& \multicolumn{3}{c|}{86,835 / 3,034 / 3,134 triples; filtered ranking over all 40,943 entities} \\
\hline
\end{tabular}
}
\end{table}

\begin{table}
\centering
\caption{Statistics of the Freebase variants for book genre classification. Node counts are the same in every variant. Every variant contains the 36 base relations; the last column lists the added shortcut relations.}
\label{tab:stats-freebase}
\renewcommand{\arraystretch}{1.15}
\scalebox{0.9}{
\begin{tabular}{|c|c|c|c|}
\hline
\multicolumn{4}{|c|}{\begin{tabular}[c]{@{}c@{}}\textbf{Nodes:} \# book: 40,402 \quad \# film: 19,427 \quad \# music: 82,351 \quad \# sports: 1,025 \\ \# people: 17,641 \quad \# location: 9,368 \quad \# organization: 2,731 \quad \# business: 7,153\end{tabular}} \\
\hline
\textbf{Variant} & \textbf{\# Relations} & \textbf{\# Edges} & \textbf{Added relations (edges)} \\
\hline
Freebase1 & 36 & 1,057,688 & -- \\
\hline
Freebase2 & 42 & 47,368,991 & 6 two-hop shortcut relations (46,311,303) \\
\hline
Freebase3 & 58 & 446,967,136 & 22 three-hop shortcut relations (445,909,448) \\
\hline
$\bigcup_{i \in \{1,2,3\}} \text{Freebase}_i$ & 64 & 493,278,439 & 28 shortcut relations (492,220,751) \\
\hline
\textbf{Supervision}
& \multicolumn{3}{c|}{7,954 labelled books, 4,772 / 1,591 / 1,591; 7 classes} \\
\hline
\end{tabular}
}
\end{table}

\begingroup\color{red}
\begin{table}
\centering\color{red}
\caption{Statistics of the OGBN-MAG variants for venue classification. Edges are directed: a reified node contributes one edge to each of its two endpoints. The last column lists the relation that replaces a reified node type.}
\label{tab:stats-ogbn-mag}
\renewcommand{\arraystretch}{1.15}
\scalebox{0.82}{
\begin{tabular}{|c|c|c|c|Z{4.3cm}|}
\hline
\multicolumn{5}{|c|}{\begin{tabular}[c]{@{}c@{}}\textbf{Nodes:} \# paper: 736,389 \quad \# author: 1,134,649 \quad \# institution: 8,740 \quad \# field of study: 59,965 \\ \# citation: 5,416,271 \quad \# authorship: 7,145,660 \quad \# affiliation: 1,043,998 \quad \# topic assignment: 7,505,078\end{tabular}} \\
\hline
\textbf{Variant} & \textbf{\# Types / rel.} & \textbf{\# Nodes} & \textbf{\# Edges} & \textbf{Added relation (edges)} \\
\hline
OGBN-MAG1 & 8 / 8 & 23,050,750 & 42,222,014 & -- \\
\hline
OGBN-MAG2 & 7 / 7 & 22,006,752 & 53,569,211 & authorship--institution (13,435,193) instead of affiliation nodes \\
\hline
OGBN-MAG3 & 7 / 7 & 15,545,672 & 100,060,753 & authorship--field of study (72,848,895) instead of topic-assignment nodes \\
\hline
$\bigcup_{i \in \{1,2,3\}} \text{OGBN-MAG}_i$ & 8 / 10 & 23,050,750 & 128,506,102 & both \\
\hline
\textbf{Supervision}
& \multicolumn{4}{c|}{736,389 papers, 629,571 / 64,879 / 41,939 (time split); 349 venues} \\
\hline
\end{tabular}
}
\end{table}
\endgroup

\subsection{Methods}
\label{sec:appendix-methods}

\noindent{\bf GNN architectures.}
We evaluate GNN architectures that differ in the structural object that determines how information is propagated, i.e., in their structural bias (Section~\ref{section:design}): RGCN~\cite{schlichtkrull2018modeling} (relation-typed local message passing), SlotGAT~\cite{zhou2023slotgat} (node-type-aware local attention), CMPNN~\cite{10.5555/3666122.3666988} (source- and relation-conditioned path propagation), MAGNN~\cite{fu2020magnn} (metapath-instance message passing), SeHGNN~\cite{wang2023sehgnn} (pre-computed metapath feature propagation), PAIN~\cite{graziani2024path} (path-based message passing), and PathNet~\cite{sun2022beyond} (sampled-path aggregation).
Node classification is run on IMDb and Freebase with RGCN, MAGNN, SlotGAT, SeHGNN, PAIN, and PathNet; link prediction on IMDb, DBLP, and WN18RR with RGCN, CMPNN, and SlotGAT, and additionally MAGNN on IMDb and DBLP (MAGNN's node-type metapaths degenerate on the single-type WN18RR graph). PAIN and PathNet are run on node classification only, since PathNet is designed for node classification and provides no link scoring. {\color{red}{On OGBN-MAG (venue classification), we run RGCN, MAGNN, SlotGAT, SeHGNN, PAIN, and PathNet.}}

\noindent{\bf RGCN.}
RGCN~\cite{schlichtkrull2018modeling} extends the graph convolutional network to multi-relational graphs. In each layer, a node aggregates normalized messages from its one-hop neighbors separately for every relation type, applies a relation-specific linear transformation (with basis decomposition to share parameters across relations), and sums the results. On IMDb and DBLP the relation types are the node-type pairs of the incident nodes; on WN18RR and Freebase they are the named relations of the knowledge graph. RGCN is our representative of purely local, relation-typed message passing. For link prediction, node representations from the encoder are scored with a dot-product (IMDb, DBLP) or relation-specific (WN18RR) decoder.

\noindent{\bf SlotGAT.}
SlotGAT~\cite{zhou2023slotgat} is a heterogeneous graph attention network that keeps the feature spaces of different node types separate. Every node maintains one representation \emph{slot} per node type; a message from a neighbor is written into the slot of the neighbor's type, and edge-type features enter the attention scores. After message passing, a learned slot attention combines the slots into the node's output representation. SlotGAT is our representative of local, node-type-aware attention.

\noindent{\bf CMPNN.}
CMPNN~\cite{10.5555/3666122.3666988} (conditional message passing) is designed for link prediction on knowledge graphs. Given a query $(h, r, ?)$, it computes representations of all nodes \emph{conditioned} on the source $h$ and the queried relation $r$: the source is marked by a boundary condition, messages are relation-specific (DistMult) and aggregated with PNA, and the score of a candidate tail is read from its conditioned representation. The propagation thus follows the relational paths that start at the source, in the style of NBFNet, and its expressive power matches the relational Weisfeiler--Leman test. CMPNN is our representative of source-conditioned path propagation.

\noindent{\bf MAGNN.}
MAGNN~\cite{fu2020magnn} propagates information along \emph{metapath instances}, i.e., concrete paths in the graph that follow a given sequence of node types. After a type-specific input projection, each instance is encoded from all of its nodes (we use the RotatE-style encoder), the instances of a metapath are aggregated with attention (intra-metapath aggregation), and the resulting per-metapath vectors are combined with a second attention (inter-metapath aggregation). MAGNN is our representative of metapath-instance message passing; the metapaths used for each dataset and variant are listed in Section~\ref{sec:appendix-mappings}.

\noindent{\bf SeHGNN.}
SeHGNN~\cite{wang2023sehgnn} avoids neighbor aggregation during training. For every metapath up to a maximum length, it pre-computes once, before training, the mean of the neighbors' raw features along that metapath (a product of row-normalized adjacency matrices), optionally together with label-propagation channels. Each such feature channel is projected and the channels are fused by a transformer over the channel dimension. SeHGNN is our representative of metapath-based feature propagation, in which the structural bias is materialized as a set of pre-computed feature channels rather than through message passing.

\noindent{\bf PAIN.}
PAIN~\cite{graziani2024path} (Path Isomorphism Network) aggregates, for every node, over the set of paths of bounded length that start at that node, encoding each path as a sequence of node representations. Its expressive power is characterized by the PATH-WL hierarchy, which is incomparable to the standard $k$-WL hierarchy and can count cycles. For node classification we replace its graph pooling by a node-wise classifier. PAIN is our representative of path-based message passing, and its structural bias is the set of rooted paths of bounded length.

\noindent{\bf PathNet.}
PathNet~\cite{sun2022beyond} samples walks that start at the target node with a maximal-entropy random walk (MERW), encodes every node of a walk by a distance-specific transformation of its shortest-path distance to the target, reads each walk with an LSTM, and combines the walk encodings with the node's own representation, so that the representation of a node depends on the structure of the paths around it rather than only on its neighbors' labels. The authors provide one version for heterophilous and one for homophilous graphs; since the labels of both of our node classification tasks are homophilous (a vote of the training labels two hops away predicts them well above the majority class), we use the homophilous version, which gates each walk encoding with a learned attention weight and averages over the walks, and, as in the authors' implementation, we draw a fresh set of walks in every epoch. PathNet is our representative of sampled-path aggregation, and its structural bias is the set of sampled rooted walks. {\color{red}{On OGBN-MAG, PathNet samples uniform random walks instead of the maximal-entropy random walks used on IMDb and Freebase; everything else is the configuration of Table~\ref{tab:hyperparams-freebase-nc}. The maximal-entropy walk concentrates on hub nodes: on OGBN-MAG1 it puts all of its probability on a path from a paper through a topic-assignment node to a single field of study, so no walk reaches another paper, and the universal graph, the invariant structural bias, and OGBN-MAG3 behave the same way. Uniform walks spread over all neighbours and reach about $5.4$ other papers per paper within four steps. On a pilot with $100{,}000$ papers and $250$ epochs, test accuracy was $13.98$ with maximal-entropy walks and $21.02$ with uniform walks.}}

\noindent{\bf Baselines and our approach.}
For every GNN architecture and task, we compare our approach against three baselines. Each of the four is trained on the same data with the same architecture, loss, optimizer, training budget, seeds, splits, labels, positive and negative pairs, and node features; they differ only in the structural input given to the GNN.
\begin{itemize}[leftmargin=*, itemsep=1pt, topsep=2pt]
\item \emph{Original} (baseline): the GNN as published, trained and evaluated separately on each dataset variant. This measures how much the outputs of current GNNs depend on the representation of the graph.
\item \emph{Universal graph (canonicalization) } $\bigcup_i \mathrm{D}_i$ (baseline): the GNN trained once on the universal graph of the dataset (Section~\ref{sec:appendix-datasets}, Figure~\ref{fig:invariant-schema-variations}). This is the canonicalization approach discussed in Section~\ref{section:design}: every variant is mapped to the same canonical graph, so a single model is trained and its invariance is trivial. It requires the edges of every variant to be available at training time and serves as a reference for the effectiveness that a canonical form can reach.
\item \emph{Augmentation} (baseline): the GNN trained jointly on all variants, i.e., the data augmentation approach discussed in Section~\ref{section:design}. One super-epoch is one epoch over every variant in a seeded random order with a single shared optimizer; the model is then evaluated on each variant. This is the standard non-architectural route to invariance: training on the orbit of $\tau$ is an averaging operation over that orbit \cite{chen2020grouptheoretic,zhao2023gdasurvey}, and it is the usual baseline against which invariant-by-construction models are measured \cite{gerken2022equivariance,nordenfors2025optimization}. Invariance is encouraged by the training data but not guaranteed \cite{lyle2020benefits,moskalev2023genuine}, which is why we report the invariance metrics of this arm rather than assuming them.
\item \emph{Invariant} (ours): the GNN with the invariant structural bias $\mathcal{S}^f_\tau$ of Section~\ref{section:minimalchange}, instantiated for the architecture as described in Section~\ref{sec:appendix-mappings}, trained and evaluated separately on each variant exactly as the original. Each model sees only its own variant, and invariance follows from Theorem~\ref{theorem:transform} rather than from the training data.
\end{itemize}

\noindent{\bf Training protocol.}
Every cell is run with three seeds (1566911444, 20241017, 20251017), and every reported number is the mean and population standard deviation over the three. Model selection and early stopping use the reported validation metric (Micro-F1 for node classification, MRR for link prediction), and the augmentation baseline selects on the mean over variants; its budget is the single-run budget divided by the number of variants, with the patience scaled in the same way. In link prediction, every held-out pair is ranked against a fixed candidate set that is identical across variants, methods, and models (Section~\ref{sec:appendix:metrics}). Following the convention of CMPNN, models that score a query with a query-dependent encoder (CMPNN, MAGNN, and SlotGAT on IMDb and DBLP) remove the training query's edge, together with any edge that is a copy of it in the variant (e.g., the movie's link node on IMDb, the paper's area edge on DBLP), from the message graph for the positive and every negative candidate, so that a training query is scored the way a held-out one is; RGCN's link prediction encoder is transductive and uses the full training graph. {\color{red}{On WN18RR, every CMPNN method uses the leak-aware mask of Section~\ref{sec:appendix-mappings}, which also hides the copies of the query edge in the variant: its inverse edge and every shortcut edge whose base-relation sequences in the training graph all use the query edge or its inverse; WN18RR1 has no such copies, so its Original is the published model.}}
PAIN and PathNet follow the same protocol. Each epoch makes one full-graph update using cross-entropy on the labeled training nodes, and the augmentation baseline makes one such update per variant in every super-epoch. For PAIN, the checkpoint is selected by validation Micro-F1, with validation loss breaking ties; early stopping uses the same metric, with no wall-clock limit, and the learning-rate schedule's patience is divided by the number of variants for augmentation, as the budget and the early-stopping patience are (75 super-epochs with patience 10 on IMDb, 33 with patience 6 on Freebase). PathNet is trained for a fixed 1,000 epochs (augmentation: 250 super-epochs on IMDb, 333 on Freebase) without early stopping, and the checkpoint with the best validation Micro-F1 is kept. Its walks are redrawn in every epoch from a generator seeded by the run's seed and the epoch, so models trained on the same walk graph see the same walks.

{\color{red}{On OGBN-MAG, only papers have input features: authors, institutions, and fields of study receive learned embeddings ($128$-dimensional for RGCN, $64$-dimensional for SlotGAT and MAGNN), and reified nodes only a learned embedding of their type (SlotGAT gives them a constant input, and PathNet gives every node other than a paper a fixed random vector drawn from $\mathcal{N}(0, 1/128)$ plus a learned type embedding). Where the size of the graph requires it, training departs from the Freebase settings (Table~\ref{tab:hyperparams-ogbn-mag}): RGCN samples $25 + 20$ neighbours in batches of $1{,}024$ papers, as in the benchmark's reference implementation; SlotGAT is trained on sampled mini-batches with weight decay $0$, since the weight decay tuned for about $150$ full-graph steps kept it close to a uniform prediction over the roughly $148{,}000$ sampled steps of an OGBN-MAG run; MAGNN uses batches of $256$ papers instead of $8$, and SeHGNN batches of $10{,}000$.}}

\noindent{\bf Hyper-parameters.}
Tables~\ref{tab:hyperparams-imdb-nc}--\ref{tab:hyperparams-freebase-nc} list the architecture, optimization, and stopping settings of every model, one table per dataset and task {\color{red}{(Table~\ref{tab:hyperparams-ogbn-mag} for OGBN-MAG)}}; they are the same for the three baselines and our approach.

\begin{table*}[t]
\centering
\caption{Hyper-parameters for IMDb node classification (features: 3,008-d pooled bag of words for every node type). Settings are identical for the original, universal-graph, and augmentation baselines and for our invariant approach. ``lr'' is the learning rate and ``wd'' the weight decay; the optimizer is Adam throughout.}
\label{tab:hyperparams-imdb-nc}
\renewcommand{\arraystretch}{1.1}
\scriptsize
\begin{tabular}{|l|Z{0.35\textwidth}|Z{0.245\textwidth}|Z{0.19\textwidth}|}
\hline
\textbf{Model} & \textbf{Architecture} & \textbf{Optimization} & \textbf{Selection / stopping} \\
\hline
\hline
RGCN & 2 layers; input/hidden/output 128; 8 bases; dropout 0.3; mean normalization & lr $2\times10^{-3}$, wd $10^{-5}$; full batch; cross-entropy; $\le 300$ epochs & val.\ Micro-F1; patience 50 \\
\hline
MAGNN & hidden 64; 8 heads; attention vector 128; RotatE0 instance encoder; dropout 0.5 & lr $5\times10^{-3}$, wd $10^{-3}$; mini-batches of 8 target movies; 100 sampled instances per (node, metapath); cross-entropy; $\le 100$ epochs & val.\ Micro-F1; patience 5 \\
\hline
SlotGAT & 2 hidden layers + 1 output layer; hidden 64; 8 heads; slot attention (dim.\ 3); edge-type features 64; feature dropout 0.5, attention dropout 0.2; LeakyReLU slope 0.05 & lr $5\times10^{-3}$, wd $10^{-4}$; full batch; $\le 300$ epochs & val.\ Micro-F1; patience 40 \\
\hline
SeHGNN & one pre-computed channel per metapath of length $\le 4$ plus label channels; per-type input projection; embedding/hidden 512; 2 projection layers; transformer fusion; 4 task layers; dropout 0.5 & lr $5\times10^{-3}$, wd $10^{-4}$; batch 10,000; $\le 200$ epochs & val.\ Micro-F1; patience 50 \\
\hline
PAIN & 1 layer; hidden 128; exact rooted simple paths of length 0--3; shared 2-layer LSTM with learned path-position embeddings and a root-neighbour marker; node-type embedding; sum aggregation; 2-layer node head; dropout 0 & lr $10^{-3}$, wd 0; full graph; cross-entropy; gradient-norm clip 5; lr halved after 20 epochs without validation-loss improvement (min $10^{-5}$); $\le 300$ epochs & val.\ Micro-F1, val.\ loss breaking ties; patience 40 \\
\hline
PathNet & homophilous version; hidden 64; 40 MERW walks $\times$ length 4, redrawn every epoch; exact shortest-path distance encoding; distance-specific linear + shared LSTM + walk gate, mean over walks; concatenated with the node's own projection; dropout 0.7 & lr $5\times10^{-3}$, wd $5\times10^{-4}$; full batch; cross-entropy; 1,000 epochs & val.\ Micro-F1; no early stopping \\
\hline
\hline
\end{tabular}
\end{table*}

\begin{table*}[t]
\centering
\caption{Hyper-parameters for IMDb link prediction (Movie--Director; 19 negatives per pair). Settings are identical for the original, universal-graph, and augmentation baselines and for our invariant approach. ``lr'' is the learning rate and ``wd'' the weight decay; the optimizer is Adam throughout.}
\label{tab:hyperparams-imdb-lp}
\renewcommand{\arraystretch}{1.1}
\scriptsize
\begin{tabular}{|l|Z{0.35\textwidth}|Z{0.245\textwidth}|Z{0.19\textwidth}|}
\hline
\textbf{Model} & \textbf{Architecture} & \textbf{Optimization} & \textbf{Selection / stopping} \\
\hline
\hline
RGCN & 3 layers; input 128, hidden/output 256; 16 bases; dropout 0.1; mean normalization; dot-product decoder; embedding regularization $10^{-6}$ & lr $2\times10^{-3}$, wd $10^{-5}$; full batch; pairwise loss over the 19 negatives; $\le 1000$ epochs & val.\ MRR; patience 200 \\
\hline
MAGNN & movie-side and target-side metapath groups; 3 averaged layers; hidden 64; 8 heads; attention vector 128; RotatE0; dropout 0.5; dot-product score & lr $5\times10^{-3}$, wd $10^{-3}$; batch 64 positives $\times$ 19 negatives; 100 sampled instances; negative log-sigmoid loss; $\le 100$ epochs & val.\ MRR; patience 10 \\
\hline
CMPNN & 6 layers; input/hidden 32; DistMult messages; PNA aggregation; layer normalization; short-cut connections; no node features & lr $10^{-3}$; batch 8 queries $\times$ 20 candidates; negative log-sigmoid loss; $\le 20$ epochs & val.\ MRR; patience 5 \\
\hline
SlotGAT & 2 hidden layers $\times$ 4 heads + 1 output layer (1 head); hidden 128; per-type input projections; concatenated-layer + LayerNorm readout; diagonal DistMult decoder & lr $10^{-3}$, wd 0; batch 512 positives $\times$ 19 negatives; negative log-sigmoid loss; $\le 400$ epochs & val.\ MRR; patience 20 \\
\hline
\hline
\end{tabular}
\end{table*}

\begin{table*}[t]
\centering
\caption{Hyper-parameters for DBLP link prediction (Paper--Venue; ranked over all 20 venues; featureless: learned embeddings / identity inputs). Settings are identical for the original, universal-graph, and augmentation baselines and for our invariant approach. ``lr'' is the learning rate and ``wd'' the weight decay; the optimizer is Adam throughout.}
\label{tab:hyperparams-dblp-lp}
\renewcommand{\arraystretch}{1.1}
\scriptsize
\begin{tabular}{|l|Z{0.35\textwidth}|Z{0.245\textwidth}|Z{0.19\textwidth}|}
\hline
\textbf{Model} & \textbf{Architecture} & \textbf{Optimization} & \textbf{Selection / stopping} \\
\hline
\hline
RGCN & 3 layers; input 128, hidden/output 256; 16 bases; dropout 0.1; mean normalization; learned node embeddings; dot-product decoder; embedding regularization $10^{-6}$ & lr $2\times10^{-3}$, wd $10^{-5}$; full batch; pairwise loss over the 19 negatives; $\le 1000$ epochs & val.\ MRR; patience 200 \\
\hline
MAGNN & paper-side and target-side metapath groups; 3 averaged layers; hidden 64; 8 heads; attention vector 128; RotatE0; dropout 0.5; sparse identity features per type; dot-product score & lr $5\times10^{-3}$, wd $10^{-3}$; batch 64 positives $\times$ 19 negatives; 100 sampled instances; negative log-sigmoid loss; $\le 100$ epochs & val.\ MRR; patience 10 \\
\hline
CMPNN & 6 layers; input/hidden 32; DistMult messages; PNA aggregation; layer normalization; short-cut connections; no node features & lr $10^{-3}$; batch 8 queries $\times$ 20 candidates; negative log-sigmoid loss; $\le 20$ epochs & val.\ MRR; patience 5 \\
\hline
SlotGAT & 2 hidden layers $\times$ 4 heads + 1 output layer (1 head); hidden 128; per-node embedding input; concatenated-layer + LayerNorm readout; diagonal DistMult decoder & lr $10^{-3}$, wd 0; batch 512 positives $\times$ 19 negatives (the other venues); negative log-sigmoid loss; $\le 400$ epochs & val.\ MRR; patience 20 \\
\hline
\hline
\end{tabular}
\end{table*}

\begin{table*}[t]
\centering
\caption{Hyper-parameters for WN18RR link prediction (filtered ranking over all entities; featureless). Settings are identical for the original, universal-graph, and augmentation baselines and for our invariant approach. ``lr'' is the learning rate and ``wd'' the weight decay; the optimizer is Adam throughout.}
\label{tab:hyperparams-wn18rr-lp}
\renewcommand{\arraystretch}{1.1}
\scriptsize
\begin{tabular}{|l|Z{0.35\textwidth}|Z{0.245\textwidth}|Z{0.19\textwidth}|}
\hline
\textbf{Model} & \textbf{Architecture} & \textbf{Optimization} & \textbf{Selection / stopping} \\
\hline
\hline
RGCN & hidden 200; 30 bases; edge dropout 0.4 (0.2 on self-loops); relation-specific decoder over the 11 base relations; full batch on 200k-edge chunks & lr $10^{-2}$, wd $10^{-2}$; 1 negative per positive; $\le 8000$ epochs, evaluated every 10 & val.\ filtered MRR; patience 500 \\
\hline
CMPNN & 6 layers; input/hidden 32; DistMult messages; sum aggregation; no node features & lr $5\times10^{-3}$; batch 64 queries; 32 negatives per positive; $\le 10$ epochs & val.\ filtered MRR; patience 3 \\
\hline
SlotGAT & single slot (one node type); 2 hidden layers $\times$ 4 heads + 1 output layer (1 head); hidden 128; concatenated-layer + LayerNorm readout; diagonal DistMult over the 11 base relations & lr $10^{-3}$, wd 0; batch 2,048 positives $\times$ 256 uniform negatives; negative log-sigmoid loss; $\le 400$ epochs & val.\ filtered MRR every 5 epochs; patience 8 evaluations \\
\hline
\hline
\end{tabular}
\end{table*}

\begin{table*}[t]
\centering
\caption{Hyper-parameters for Freebase node classification (featureless: learned per-type embeddings). Settings are identical for the original, universal-graph, and augmentation baselines and for our invariant approach. ``lr'' is the learning rate and ``wd'' the weight decay; the optimizer is Adam throughout.}
\label{tab:hyperparams-freebase-nc}
\renewcommand{\arraystretch}{1.1}
\scriptsize
\begin{tabular}{|l|Z{0.35\textwidth}|Z{0.245\textwidth}|Z{0.19\textwidth}|}
\hline
\textbf{Model} & \textbf{Architecture} & \textbf{Optimization} & \textbf{Selection / stopping} \\
\hline
\hline
RGCN & 2 layers with neighbor sampling (fan-out 4 + 4); embedding/hidden 128; 8 bases; dropout 0.3 & lr $2\times10^{-3}$, wd $10^{-5}$; batch 64; $\le 60$ epochs & val.\ Micro-F1; patience 20 \\
\hline
MAGNN & hidden 64; 8 heads; attention vector 128; RotatE0; dropout 0.5; sparse identity features per type & lr $5\times10^{-3}$, wd $10^{-3}$; mini-batches of 8 books; 100 sampled instances per (book, metapath); $\le 100$ epochs & val.\ Micro-F1; patience 5 \\
\hline
SlotGAT & 2 hidden layers + 1 output layer; hidden 64; 8 heads; slot attention (dim.\ 3); edge-type features 64; L2 readout; projected residual connections & lr $5\times10^{-3}$, wd $10^{-3}$; full graph; $\le 150$ epochs & select on val.\ Micro-F1, stop on val.\ loss; patience 25 \\
\hline
SeHGNN & relation-aware channels of length $\le 2$ over learned per-type embeddings, 500 sampled walks per (target, channel); embedding/hidden 256; 2 projection layers; 4 task layers; dropout 0.5 & lr $5\times10^{-3}$, wd $10^{-4}$; batch 1,024; $\le 100$ epochs & val.\ Micro-F1; patience 30 \\
\hline
PAIN & 1 layer; hidden 128; sampled rooted paths of length 0--3; shared 2-layer LSTM; sum aggregation; learned node-ID and node-type embeddings; 4 neighbours/relation, fanout 8, 256 paths/root; dropout 0 & lr $10^{-3}$, wd 0; full graph; cross-entropy; gradient-norm clip 5; lr halved after 10 epochs without validation-loss improvement (min $10^{-5}$); $\le 100$ epochs & val.\ Micro-F1, val.\ loss breaking ties; patience 20 \\
\hline
PathNet & homophilous version; hidden 64; 40 MERW walks $\times$ length 4, redrawn every epoch; exact shortest-path distance encoding; inputs: fixed seeded random 64-d node vectors plus a learned node-type embedding; dropout 0.7 & lr $5\times10^{-3}$, wd $5\times10^{-4}$; full batch over the target books; cross-entropy; 1,000 epochs & val.\ Micro-F1; no early stopping \\
\hline
\hline
\end{tabular}
\end{table*}

\begingroup\color{red}
\begin{table*}[t]
\centering\color{red}
\caption{Hyper-parameters for OGBN-MAG venue classification. Settings are identical for the original, universal-graph, and augmentation baselines and for our invariant approach; the augmentation baseline counts super-epochs (one pass over every variant) with its own budget: RGCN $20$ (patience $7$), SlotGAT $60$ ($25$), MAGNN $33$ ($2$), SeHGNN $200$ ($30$), PAIN $33$ ($6$), and PathNet $333$. ``lr'' is the learning rate and ``wd'' the weight decay; the optimizer is Adam throughout. Every run uses one NVIDIA V100-SXM3 GPU with 32\,GB of memory.}
\label{tab:hyperparams-ogbn-mag}
\renewcommand{\arraystretch}{1.1}
\scriptsize
\begin{tabular}{|l|Z{0.35\textwidth}|Z{0.245\textwidth}|Z{0.19\textwidth}|}
\hline
\textbf{Model} & \textbf{Architecture} & \textbf{Optimization} & \textbf{Selection / stopping} \\
\hline
\hline
RGCN & 2 layers with neighbor sampling (fan-out 25 + 20); embedding/hidden 128; 8 bases; dropout 0.3 & lr $2\times10^{-3}$, wd $10^{-5}$; batch 1,024; $\le 60$ epochs & val.\ accuracy; patience 20 \\
\hline
MAGNN & hidden 64; 8 heads; attention vector 128; RotatE0; dropout 0.5; 100 sampled instances per (paper, metapath), at most 500 stored & lr $5\times10^{-3}$, wd $10^{-3}$; mini-batches of 256 papers; $\le 100$ epochs & val.\ accuracy; patience 5 \\
\hline
SlotGAT & 2 layers; hidden 64; 8 heads; slot attention (dim.\ 3); edge-type features 64; feature/attention dropout 0.5/0.2; LeakyReLU slope 0.05; neighbor sampling (fan-out 8 + 8 per slot) & lr $5\times10^{-3}$, wd 0; batch 256; $\le 60$ epochs & select on val.\ accuracy, stop on val.\ loss; patience 25 \\
\hline
SeHGNN & channels of length $\le 2$ (label propagation $\le 2$), relation-aware or {\color{red}{type-collapsed}}; embedding 256; hidden 512; 2 projection layers; 4 task layers; dropout 0.5; input dropout 0.1 & lr $5\times10^{-3}$, wd $10^{-4}$; batch 10,000; $\le 200$ epochs & val.\ accuracy; patience 30 \\
\hline
PAIN & 1 layer; hidden 128; sampled rooted paths of length 0--3 from the papers; shared 2-layer LSTM; sum aggregation; 4 neighbours per node and relation, fanout 8, 256 paths per paper; dropout 0 & lr $10^{-3}$, wd 0; full graph; cross-entropy; gradient-norm clip 5; lr halved after 10 epochs without validation-loss improvement (min $10^{-5}$); $\le 100$ epochs & val.\ accuracy; patience 20 \\
\hline
PathNet & homophilous version; hidden 64; 40 uniform random walks $\times$ length 4 per paper, redrawn every epoch; exact shortest-path distance encoding; dropout 0.7 & lr $5\times10^{-3}$, wd $5\times10^{-4}$; full batch over the papers (in chunks of 8,192); cross-entropy; 1,000 epochs & val.\ accuracy; no early stopping \\
\hline
\end{tabular}
\end{table*}
\endgroup

\noindent{\bf Hardware and software.}
Unless stated otherwise, experiments were run on a single NVIDIA V100-SXM3 GPU with 32\,GB of memory per run, with 4 CPU cores (8 for RGCN on Freebase and WN18RR) and 16--128\,GB of host memory depending on the preprocessing; PAIN and PathNet used the same GPU. RGCN, MAGNN, SlotGAT, and SeHGNN use Python 3.11, PyTorch 2.4.0 (CUDA 12.4), and DGL 2.4.0; CMPNN uses PyTorch 2.0.1 (CUDA 11.8) with torchdrug 0.2.1 and torch\_scatter 2.1.2; PAIN uses Python 3.11.15 and PyTorch 2.13.0 (CUDA 12.6) without PyTorch Geometric or DGL; and PathNet uses Python 3.11 and PyTorch 2.4.0 (CUDA 12.4), without PyTorch Geometric or DGL. All runs use deterministic kernels (\texttt{torch.use\_deterministic\_algorithms}, a fixed cuBLAS workspace (\texttt{CUBLAS\_WORKSPACE\_CONFIG=:4096:8}), seeded generators, sorted edge insertion, and segment rather than atomic reductions in the invariant RGCN and CMPNN runners), which is what allows the invariance of our approach to be verified exactly: across the variants of a seed, the invariant models have identical per-epoch parameter hashes and identical final checkpoints, rather than merely similar outputs. {\color{red}{Determinism of this kind is tied to the hardware, so each bitwise check compares runs on the same hardware.}}

\subsection{Invariant Structural Biases per Architecture}
\label{sec:appendix-mappings}

The algorithm of Section~\ref{section:minimalchange} takes the structural bias $\mathcal{S}^f$ of a GNN $f$ and the mapping $\tau$ and returns the invariant structural bias $\mathcal{S}^f_\tau$, a set of conditional graphs. This section describes how $\mathcal{S}^f_\tau$ is materialized for each architecture, since different architectures consume their structural bias in different forms: as a typed edge list (RGCN, CMPNN, SlotGAT), as a set of metapaths (MAGNN), or as a set of pre-computed feature channels (SeHGNN). In every case the architecture, loss, and training protocol are unchanged (Section~\ref{sec:appendix-methods}); only this structural input differs between the original GNN and its invariant version. Table~\ref{tab:invariant-adaptations} summarizes the instantiations.

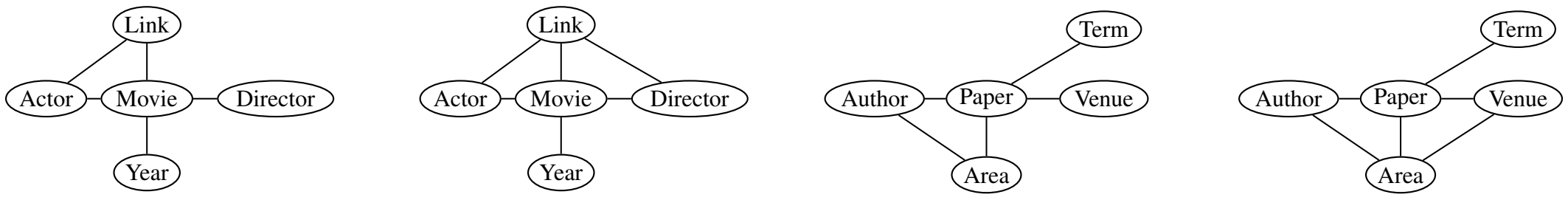
\begin{figure*}[t]
\centering

\tikzset{
    schema node/.style={
        draw,
        ellipse,
        minimum width=0.56cm,
        minimum height=0.32cm,
        inner sep=0.4pt,
        align=center,
        font=\tiny
    },
    schema edge/.style={
        draw,
        line width=0.38pt
    }
}

\resizebox{\textwidth}{!}{%
\begin{tikzpicture}[x=1cm,y=1cm]

\def\xA{0.00}
\def\xB{3.70}
\def\xC{7.40}
\def\xD{11.10}

\begin{scope}[shift={(\xA,0)}]
    \node[schema node] (A) at (0.00,-0.10) {Actor};
    \node[schema node] (M) at (0.90,-0.10) {Movie};
    \node[schema node] (D) at (2.05,-0.10) {Director};
    \node[schema node] (L) at (0.90, 0.56) {Link};
    \node[schema node] (Y) at (0.90,-0.76) {Year};

    \draw[schema edge] (A) -- (M);
    \draw[schema edge] (M) -- (D);
    \draw[schema edge] (L) -- (A);
    \draw[schema edge] (L) -- (M);
    \draw[schema edge] (Y) -- (M);

    \node[font=\scriptsize] at (0.98,-1.16) {\textbf{(a)} $\bigcup_{i \in \{1,3\}} \text{IMDb}_i$};
\end{scope}

\begin{scope}[shift={(\xB,0)}]
    \node[schema node] (A) at (0.00,-0.10) {Actor};
    \node[schema node] (M) at (0.90,-0.10) {Movie};
    \node[schema node] (D) at (2.05,-0.10) {Director};
    \node[schema node] (L) at (0.90, 0.56) {Link};
    \node[schema node] (Y) at (0.90,-0.76) {Year};

    \draw[schema edge] (A) -- (M);
    \draw[schema edge] (M) -- (D);
    \draw[schema edge] (L) -- (A);
    \draw[schema edge] (L) -- (M);
    \draw[schema edge] (L) -- (D);
    \draw[schema edge] (Y) -- (M);

    \node[font=\scriptsize] at (0.98,-1.16) {\textbf{(b)} $\bigcup_{i \in \{1,2,3,4\}} \text{IMDb}_i$};
\end{scope}

\begin{scope}[shift={(\xC,0)}]
    \node[schema node] (A)  at (0.00,-0.10) {Author};
    \node[schema node] (P)  at (1.00,-0.10) {Paper};
    \node[schema node] (T)  at (2.05, 0.52) {Term};
    \node[schema node] (V)  at (2.05,-0.10) {Venue};
    \node[schema node] (Ar) at (1.00,-0.78) {Area};

    \draw[schema edge] (A) -- (P);
    \draw[schema edge] (P) -- (T);
    \draw[schema edge] (P) -- (V);
    \draw[schema edge] (P) -- (Ar);
    \draw[schema edge] (A) -- (Ar);

    \node[font=\scriptsize] at (1.05,-1.16) {\textbf{(c)} $\bigcup_{i \in \{1,3\}} \text{DBLP}_i$};
\end{scope}

\begin{scope}[shift={(\xD,0)}]
    \node[schema node] (A)  at (0.00,-0.10) {Author};
    \node[schema node] (P)  at (1.00,-0.10) {Paper};
    \node[schema node] (T)  at (2.05, 0.52) {Term};
    \node[schema node] (V)  at (2.05,-0.10) {Venue};
    \node[schema node] (Ar) at (1.00,-0.78) {Area};

    \draw[schema edge] (A) -- (P);      %
    \draw[schema edge] (P) -- (T);
    \draw[schema edge] (P) -- (V);
    \draw[schema edge] (P) -- (Ar);
    \draw[schema edge] (A) -- (Ar);
    \draw[schema edge] (Ar) -- (V);

    \node[font=\scriptsize] at (1.05,-1.16) {\textbf{(d)} $\bigcup_{i \in \{1,2,3\}} \text{DBLP}_i$};
\end{scope}

\end{tikzpicture}%
}

\vspace{-0.35em}
\caption{Universal graphs for IMDb and DBLP.}
\label{fig:invariant-schema-variations}
\end{figure*}

\noindent{\bf Common construction.}
For every variant, a preprocessing step finds the occurrences of the context subgraph of each conditional graph in $\mathcal{S}^f_\tau$ and emits the corresponding propagation edges, each labelled by the \emph{semantic relation} it realizes (e.g., movie--director, whether the variant encodes it as a direct edge or through the link node). We call the resulting labelled edge multiset the \emph{compiled} structural bias of the variant. Three rules make the compiled bias identical across variants: (i) nodes that belong to a context subgraph but not to its propagation subgraph (\emph{skip nodes}, e.g., the link node on IMDb) license a propagation edge but contribute no features; (ii) several occurrences that realize the same propagation edge are collapsed into one (set semantics), so that a relation encoded by two paths in one variant and by one edge in another produces the same messages; (iii) wherever an architecture samples or caps occurrences, the sample is a deterministic function of the semantic identity of the edge rather than of the variant's layout. Under these rules, the compiled bias of every variant is identical (we verify this by hashing), and since supervision, initialization, and reduction order are also shared, the training trajectories of the invariant models are identical across variants. This is why the invariant rows of the result tables reach a Kendall-$\tau$ of exactly 1: the per-variant models have bitwise identical parameters, not merely similar outputs. The universal graphs of Figure~\ref{fig:invariant-schema-variations} are related to the compiled bias as follows. On DBLP, the compiled bias contains exactly the edges of the universal graph, so the invariant model and the universal-graph model compute the same function (their rows in the result tables coincide); the contribution of the invariant version is that each variant alone recovers it. Elsewhere the two differ: on IMDb node classification and Movie--Director the compiled bias contains propagation edges that no variant and no union materializes (link--year and link--director); on WN18RR and Freebase the compiled relations are labelled by the composition they realize rather than by the materialized shortcut; and for MAGNN and SeHGNN the invariant bias is a set of metapaths or channels, not a graph.

\noindent{\bf Reading the dependency, or supplying it.}
{\color{red}{Our algorithm}} reads the value a switching carries out of the variant's own edges whenever the dependency that licenses the switching survives in that variant. On IMDb and on DBLP1 and DBLP3 it does, so nothing further is needed. DBLP2 is the one variant in our datasets where it does not: the area sits on the venue, which carries the areas of all of its papers, so the context Paper $\to$ Venue $\to$ Area offers $3.96$ candidate areas and does not say which is the paper's own (Section~\ref{sec:appendix-datasets}). There {\color{red}{the algorithm}} is given the Paper $\to$ Area dependency explicitly, as a table over the training papers listing each paper's single area, derived from its authors' labels; we call this table the paper--area \emph{certificate}. It is used only to choose which candidate is the true one and is never added to the variant's edges or to the compiled structural bias, and it is built from training papers alone. %
The DBLP2 results are therefore invariant \emph{given} this dependency, which is a stronger requirement than the other variants make.

\noindent{\bf RGCN (Invariant).}
RGCN's structural bias is one rooted edge per relation type. Its invariant version runs the unchanged RGCN layer on the compiled semantic relations, with the relation-specific weights indexed by the semantic relation name, so the same weight is used for a relation regardless of how a variant encodes it. On IMDb, the compiled bias contains, for every attribute $X \in \{\text{director}, \text{actor}, \text{year}\}$, both the movie--$X$ and the link--$X$ relation on every variant, whichever of the two the variant materializes (the other is obtained through the link node as context). On DBLP, the paper--area relation is reconstructed on every variant through the variant's own encoding (directly, through the venue, or through the authors), restricted to the area that belongs to the paper's own block so that a venue shared by papers of several areas does not over-generate. On WN18RR, the semantic relations are the 11 base relations, their inverses, and the 2,065 mined compositions; on each variant a composition is read from the materialized shortcut edge when the variant has it and composed from the base relations otherwise (inverse steps are traversed as transposes where the variant has no inverse edges), and a materialized shortcut is checked against its composition. On Freebase, the semantic relations are the 36 base relations and the 28 two- and three-hop compositions through books that pass the selection criterion of Section~\ref{sec:appendix-datasets}, i.e.\ exactly the relation set of the universal graph ($64$ semantic relations, $128$ directed channels). They are evaluated per source node one block at a time and sampled with a deterministic fan-out of $4+4$ neighbors per layer, so that the $987$ million compiled edges are never materialized. Table~\ref{tab:compiled-bias} gives the sizes. {\color{red}{On OGBN-MAG, the compiled semantic relations are the $10$ relations of the three variants, i.e., the relation set of the universal graph ($128.5$ million directed edges), sampled with the fan-out of Table~\ref{tab:hyperparams-ogbn-mag}.}}

\noindent{\bf CMPNN (Invariant, {\color{red}{Invariant Reduced}}).}
CMPNN propagates along relational paths from the query source, so its structural bias is the set of typed edges it can traverse; identical labelled edge multisets therefore give identical path sets for every source. Its invariant version consumes the same compiled semantic relations as RGCN (the forward direction only, since CMPNN adds inverse edges itself), with the training query's edge and its copies masked for every candidate as described in Section~\ref{sec:appendix-methods}. Two details matter for exact invariance: duplicate edges are removed because CMPNN's PNA aggregation is sensitive to message counts, and messages are reduced with deterministic segment sums instead of atomic adds. {\color{red}{On WN18RR, the Invariant uses the 548 semantic relations that occur in at least one variant (11 base, 11 inverse, and 526 shortcut relations), i.e., 706,128 forward edges on every variant (86,835 base and 619,293 shortcut edges). A shortcut edge that was mined from the training triples can re-introduce a masked training query, so the Invariant is trained with a \emph{leak-aware} mask: for every training query, it also masks each shortcut edge whose base-relation sequences in the training graph all use the query edge or its inverse. \emph{Invariant Reduced} removes the semantic relations that CMPNN's paths already reach through the remaining ones. On WN18RR these are the inverse and shortcut relations: CMPNN adds inverse edges itself, and its six propagation layers compose the base relations along the paths that the shortcuts summarize. Its propagation edges are therefore the 11 base relations (86,835 edges) on every variant, and since it uses no shortcut edge, the leak-aware mask masks nothing beyond the query edge and its copies. On Movie--Director, Invariant Reduced drops the link--year and link--director relations, which a path reaches through the movie; on DBLP it is identical to the Invariant.}}

\noindent{\bf SlotGAT (Invariant).}
SlotGAT's structural bias is the set of typed one-hop edges, with each message written into the slot of the neighbor's type and the edge type entering the attention. Its invariant version receives a \emph{message plan}: the compiled propagation edges, typed by the semantic relation, so that the attention of every node normalizes over the same multiset of (slot, message) pairs on every variant. On IMDb, direct movie--$X$ contexts and two-hop movie--link--$X$ contexts are mapped to the same semantic message, giving 15 message types and 107,713 messages per variant. On Freebase, the plan reproduces, for the 129 channels of the relation family, one message per (destination, channel, source) record of the universal graph without materializing the dense compositions (750.5 million messages). Because the published SlotGAT layer uses non-deterministic scatter operations, the message plan runs on our deterministic port of the same architecture (the same computation to floating-point precision and the same parameter count; segment softmax instead of atomic adds). Every reported SlotGAT row uses the port, on IMDb node classification as well as on Freebase and the link prediction tasks. {\color{red}{On OGBN-MAG, the message plan types the same $10$ compiled relations and is sampled with a fan-out of $8+8$ per slot.}}

\noindent{\bf MAGNN (Invariant + Intersect, Invariant + Union).}
MAGNN's structural bias is its set of metapaths. A switching changes which node-type sequence realizes a semantic relation (movie--director--movie on IMDb1 becomes movie--link--director--link--movie on IMDb2), so the original metapath sets differ per variant (Tables~\ref{tab:imdb-metapaths} and \ref{tab:dblp-metapaths}). The invariant version uses \emph{skip metapaths}: a metapath is matched on the variant's graph including the intermediate nodes, but the skip nodes, written $(X)$, are dropped from the stored instance, so the encoded instance (endpoints and non-skip intermediates) is the same on every variant. We report two invariant metapath sets. \emph{Intersect} contains one skip metapath per semantic relation incident to the target node type, i.e., the metapaths of the variant in which every relation is a direct edge, realized on every other variant through skip nodes; this is the smallest set produced by the algorithm. \emph{Union} adds the long forms whose interior nodes exist on every variant (e.g., M-L-D-L-M, which passes through the link node on every IMDb variant){\color{red}{, which are informative on all of them}}. On DBLP, Union is the set that matters for accuracy: the query paper's own area edges are masked, so the area reaches the query only through P-A-Ar-A-P. Instances are enumerated with set semantics and capped at 500 per (source node, metapath) with a cap keyed on the semantic identity; the resulting instance tables are byte-identical across variants. On Freebase, the semantic relations are the 26 relations incident to books in the relation family (8 base and 18 shortcut compositions); Intersect uses the 26 skip metapaths $\text{Book} \xrightarrow{r} X \xrightarrow{r^{-1}} \text{Book}$ (a composition is traversed through its interior nodes as skip nodes on a variant that does not materialize it), and Union adds the 18 long forms with real interior nodes, for 44 metapaths. The original sets have 8, 12, 22, and 26 metapaths on Freebase1, Freebase2, Freebase3, and the universal graph, respectively. {\color{red}{On OGBN-MAG we report the union of the variants' own metapaths, $8$ metapaths that coincide with the set of the universal graph (Table~\ref{tab:ogbn-mag-metapaths}).}}

\noindent{\bf SeHGNN (Invariant, Invariant + relation-aware).}
SeHGNN's structural bias is the set of pre-computed feature channels, one per type path of length at most $K$ from the target type. Its invariant version applies the unchanged channel operator (a product of row-normalized adjacency matrices) to the compiled semantic relations instead of the physical ones, so each channel is a deterministic function of the compiled bias and is bit-identical across variants; skip types contribute connectivity but no features. Because SeHGNN parameterizes each channel separately, channels that are $\tau$-equivalent but not isomorphic (a path and its image through the link node) would otherwise be computed twice; the invariant channel set therefore contains one representative per class: on IMDb, the type paths over the schema $\{\text{movie}, \text{director}, \text{actor}, \text{year}\}$ realized on the semantic relations, with the link type excluded, giving 25 channels plus 13 label-propagation channels on every variant, against 41/27/32/32 (+21/9/14/14 label) channels on IMDb1--4 and 101 (+31) on the universal graph. On IMDb every pair of node types carries exactly one relation, so a channel per type path and a channel per relation-typed path coincide and a single SeHGNN version is reported. On Freebase, up to nine relations connect the same pair of node types (e.g., book and music), and the published SeHGNN merges them into one step; we therefore report both the published, type-collapsed channels (73 channels on every variant, the universal graph, and the invariant version) and \emph{relation-aware} channels in which every semantic relation is its own step (rows marked ``+ relation-aware'': 91/159/443 channels on Freebase1--3, 597 on the universal graph, and 511 for the invariant version, namely the channels that occur in at least one variant's own channel set, i.e., the union of the variants' structural biases mapped through the switchings; the 86 remaining compositions of the universal graph occur in no variant). Channels on Freebase are estimated with 500 sampled walks per (target, channel), seeded by the semantic identity of the channel. Table~\ref{tab:sehgnn-channels} lists the channel counts. {\color{red}{On OGBN-MAG, channels have length at most $2$, in both the type-collapsed and the relation-aware form, and the invariant channel set is the union of the variants' own channel sets, which equals the set of the universal graph ($15$ relation-aware channels and $11$ type-collapsed channels, Table~\ref{tab:sehgnn-channels}). The only pair of channels related by a switching is a paper's fields of study reached through its topic-assignment nodes and through its authorship nodes; keeping only the former gives the channel set of OGBN-MAG2.}}

\noindent{\bf PAIN (Invariant, {\color{red}{Invariant Reduced}}).}
PAIN's structural bias is the multiset of rooted simple paths of length at most three, each encoded by a shared LSTM and summed at its root. Its invariant version leaves the PAIN layers and the path encoder unchanged and alters only what the paths are enumerated on: each variant's conditional graphs are compiled to semantic relations first, and the paths are enumerated over those, with skip nodes licensing a relation but contributing no features. On IMDb node classification the movie--link edge pairs each movie with its link node, so an attribute edge attached to either endpoint licenses both the movie--$X$ and the link--$X$ semantic relation on every variant, and all rooted simple paths of length zero to three are enumerated exactly. On Freebase the semantic relations are the 36 base relations and the 28 compositions of Section~\ref{sec:appendix-datasets}, a composition being reconstructed from its base-relation sequence on a variant that does not materialize its shortcut. Endpoints are evaluated one source block at a time so that the dense semantic graph is never materialized, and since exhaustive enumeration is infeasible the paths are sampled deterministically, keyed on the semantic identity of the relation rather than on the variant's layout: at most four neighbours per source and relation, fan-out eight, and 256 paths per root. {\color{red}{\emph{Invariant Reduced} removes the semantic relations that PAIN's paths already reach through the remaining ones: on IMDb, the link--year relation, which a path reaches through the movie, so that Invariant Reduced coincides with the universal graph even though it is compiled from each variant separately; on Freebase, the 28 compositions, which leaves the 36 base relations; and on OGBN-MAG, where the Invariant contains every switched relation in both of its forms, the relations through the affiliation and topic-assignment nodes, since a path reaches an author's institutions and a paper's topics through their authorship nodes, which leaves 6 relations.}} {\color{red}{On OGBN-MAG, paths are sampled as on Freebase, with the papers as the only roots: the Invariant has $125.2$ million rooted paths ($170.0$ per paper), Invariant Reduced $95.4$ million ($129.6$), and the Originals $45.0$, $53.4$, and $84.6$ million on OGBN-MAG1--3.}}

\noindent{\bf PathNet (Invariant, {\color{red}{Invariant Reduced}}).}
PathNet's structural bias is the set of walks sampled from each target node, with every walked node encoded by its distance to the target. Its invariant version runs the unchanged walk sampler and PathNet encoder on the same compiled semantic relations as RGCN, with the relation types dropped since PathNet does not use them. Because the walks are a deterministic function of the walk graph, the seed, and the epoch, every variant yields the same walks in every epoch and hence the same model. {\color{red}{As for PAIN, \emph{Invariant Reduced} removes the semantic relations that PathNet's walks already reach through the remaining ones: the link--year relation on IMDb (Invariant Reduced then coincides with the universal graph), the 28 compositions on Freebase, which leaves the 36 base relations, and the relations through the affiliation and topic-assignment nodes on OGBN-MAG, which leaves 6 relations.}}

\noindent{\bf {\color{red}{Invariant and Invariant Reduced.}}}
{\color{red}{CMPNN, PAIN, and PathNet do not read a relation edge by edge but along paths: CMPNN composes the relations over six propagation layers, PAIN enumerates rooted paths of length at most three, and PathNet samples walks of length four. A semantic relation that is the composition of other relations (a shortcut on WN18RR and Freebase) or that projects a relation across a node (link--year on IMDb) is therefore reached anyway, through its constituent relations, within the model's horizon. Keeping it adds no information that the model cannot compute, but it changes what is aggregated or sampled; Invariant Reduced removes such relations and is still compiled identically from every variant. Whether this helps depends on how dense the removed relations are and on whether the model samples under a fixed budget. On Freebase, the compositions make up $99.8\%$ of the edges, and they crowd the $256$ sampled paths per root of PAIN and the $40$ walks per target of PathNet out of the base relations: Invariant Reduced is more accurate than the Invariant by $7.5$ points for PAIN ($61.41$ against $53.91$) and by $5.0$ for PathNet ($62.08$ against $57.11$), at least as accurate as every Original variant, and it stays above the Invariant at every message budget (Section~\ref{sec:appendix-budget}); it also builds PathNet's walks in $6$ seconds instead of $33$ minutes. On WN18RR, the $526$ shortcut relations add $619{,}293$ edges to CMPNN's $86{,}835$ base edges and a parameter per relation, while its propagation layers already compose the base relations: Invariant Reduced is more accurate ($42.38$ against $41.01$ MRR), five times faster to train ($163$ against $828$ minutes), and needs no masking of shortcut edges. On IMDb, the projected link--year relation triples PAIN's rooted paths ($32.4$ against $11.2$ million) and its time per epoch, and Invariant Reduced is again more accurate ($58.13$ against $56.62$). Where the removed relations are few, the two versions are equally accurate within the seed-to-seed variation: PathNet on IMDb ($59.29$ against $59.97$) and CMPNN on Movie--Director ($41.71$ against $42.28$), where the extra relations shorten the paths from a link node to its movie's year and director.}} {\color{red}{Table~\ref{tab:main-compact-results} reports Invariant Reduced for all three models on every task, as a fixed rule rather than a choice per cell. Validation supports this rule: averaged over the variants and seeds, the validation score of Invariant Reduced is at least that of the Invariant in every cell except PAIN on IMDb, where it is $0.08$ points lower.}} {\color{red}{RGCN and SlotGAT have no reduced version: each of their layers reads one hop with parameters per relation, so a relation they do not see as an edge is not recomposed within a layer.}}

\begin{table}
\centering
\caption{How the invariant structural bias $\mathcal{S}^f_\tau$ is materialized for each architecture. In every case the architecture, loss, and training protocol are unchanged; only the structural input differs.}
\label{tab:invariant-adaptations}
\small
\begin{tabular}{Z{0.11\linewidth} Z{0.30\linewidth} Z{0.47\linewidth}}
\toprule
Architecture & Structural bias & Invariant version (as reported) \\
\midrule
RGCN & typed one-hop edges (relation-specific weights) & compiled semantic relations; weights indexed by semantic relation \\
CMPNN & relational paths from the query source & compiled semantic relations (forward direction), duplicates removed, deterministic reductions; {\color{red}{on WN18RR, the 548 relations occurring in some variant, with a leak-aware mask; Reduced: without the relations the paths already reach}} \\
SlotGAT & typed one-hop edges into per-type slots & message plan of compiled propagation edges typed by semantic relation, on a deterministic port of the layer \\
MAGNN & set of metapaths & skip metapaths: Intersect (one per semantic relation) and Union (adds long forms with real interior nodes) \\
SeHGNN & pre-computed channels, one per type path & channels computed on the compiled semantic relations with skip types excluded; on Freebase also relation-aware channels restricted to those occurring in some variant \\
PAIN & rooted simple paths of bounded length & paths enumerated on the compiled semantic relations; exact on IMDb, deterministically sampled by semantic identity on Freebase, with skip nodes as context only; {\color{red}{Reduced: without the relations the paths already reach}} \\
PathNet & sampled rooted walks around the target node & walks sampled on the compiled semantic relations, relation types dropped; unchanged sampler and encoder; {\color{red}{Reduced: without the relations the walks already reach}} \\
\bottomrule
\end{tabular}
\end{table}

\begin{table}
\centering
\caption{Compiled invariant structural bias consumed by RGCN, CMPNN, and SlotGAT: relation types and directed edges per variant of the original graphs, and of the compiled bias, which is identical on every variant.}
\label{tab:compiled-bias}
\footnotesize
\begin{tabular}{@{}l r r r r@{}}
\toprule
& \multicolumn{2}{c}{Original (per variant)} & \multicolumn{2}{c}{Compiled (every variant)} \\
\cmidrule(lr){2-3}\cmidrule(lr){4-5}
Dataset / task & relations & edges & relations & edges \\
\midrule
IMDb, NC & 8 & 50,142 & 14 & 91,924 \\
IMDb, Movie--Director & 8 & 47,634 & 14 & 86,908 \\
DBLP, Paper--Venue & 8 & 268,490--287,236 & 12 & 294,334 \\
WN18RR & 11 / 22 / 537 & 86,835 / 173,670 / 706,128 & 2,087 & 893,629 \\
Freebase & 36 / 42 / 58 & $1.06\,\mathrm{M}$ / $47.4\,\mathrm{M}$ / $447.0\,\mathrm{M}$ & 64 & $986.6\,\mathrm{M}$ \\
{\color{red}{OGBN-MAG}} & {\color{red}{8 / 7 / 7}} & {\color{red}{$42.2\,\mathrm{M}$ / $53.6\,\mathrm{M}$ / $100.1\,\mathrm{M}$}} & {\color{red}{10}} & {\color{red}{$128.5\,\mathrm{M}$}} \\
\bottomrule
\end{tabular}
\end{table}

\begin{table}
\centering
\caption{SeHGNN feature channels, with label-propagation channels in parentheses. Original counts are listed per variant (IMDb1--4, Freebase1--3{\color{red}{, OGBN-MAG1--3}}).}
\label{tab:sehgnn-channels}
\small
\setlength{\tabcolsep}{4pt}
\begin{tabular}{l l c c c}
\toprule
Dataset & Channels & Original & Universal Graph & Invariant \\
\midrule
IMDb & per type path, $K \le 4$ & 41 (21) / 27 (9) / 32 (14) / 32 (14) & 101 (31) & 25 (13) \\
Freebase & type-collapsed, $K \le 2$ & 73 / 73 / 73 & 73 & 73 \\
Freebase & relation-aware, $K \le 2$ & 91 / 159 / 443 & 597 & 511 \\
{\color{red}{OGBN-MAG}} & {\color{red}{type-collapsed, $K \le 2$}} & {\color{red}{9 (3) / 10 (3) / 7 (2)}} & {\color{red}{11 (3)}} & {\color{red}{11 (3)}} \\
{\color{red}{OGBN-MAG}} & {\color{red}{relation-aware, $K \le 2$}} & {\color{red}{13 (6) / 14 (6) / 11 (5)}} & {\color{red}{15 (6)}} & {\color{red}{15 (6)}} \\
\bottomrule
\end{tabular}
\end{table}

\begin{table*}
\centering
\caption{MAGNN metapaths on IMDb, written as node-type sequences (M: movie, D: director, A: actor, L: link, Y: year); a parenthesized node $(X)$ is a skip node, traversed but excluded from the encoded instance. The sets shown are the movie-side sets, used for node classification; Movie--Director (IMDb1 and IMDb3 only) adds the director-side metapaths DMD and, in the invariant sets, D(M)L(M)D.}
\label{tab:imdb-metapaths}
\footnotesize
\setlength{\tabcolsep}{3pt}
\renewcommand{\arraystretch}{1.15}
\begin{tabularx}{\textwidth}{@{}Z{0.11\textwidth}YYY@{}}
\toprule
\textbf{Variant} & \textbf{Original} & \textbf{Invariant + Intersect} & \textbf{Invariant + Union} \\
\midrule
IMDb1
& \celltext{MDM\mpathsep MAM\mpathsep MLM\mpathsep MYM}
& \celltext{MDM\mpathsep MAM\mpathsep MLM\mpathsep MYM}
& \celltext{MDM\mpathsep MAM\mpathsep MLM\mpathsep MYM\mpathsep ML(M)D(M)LM\mpathsep ML(M)A(M)LM\mpathsep ML(M)Y(M)LM}
\\
\addlinespace
IMDb2
& \celltext{MLDLM\mpathsep MLALM\mpathsep MLM\mpathsep MYM}
& \celltext{M(L)D(L)M\mpathsep M(L)A(L)M\mpathsep MLM\mpathsep MYM}
& \celltext{M(L)D(L)M\mpathsep M(L)A(L)M\mpathsep MLM\mpathsep MYM\mpathsep MLDLM\mpathsep MLALM\mpathsep ML(M)Y(M)LM}
\\
\addlinespace
IMDb3
& \celltext{MDM\mpathsep MLALM\mpathsep MLM\mpathsep MYM}
& \celltext{MDM\mpathsep M(L)A(L)M\mpathsep MLM\mpathsep MYM}
& \celltext{MDM\mpathsep M(L)A(L)M\mpathsep MLM\mpathsep MYM\mpathsep ML(M)D(M)LM\mpathsep MLALM\mpathsep ML(M)Y(M)LM}
\\
\addlinespace
IMDb4
& \celltext{MLDLM\mpathsep MAM\mpathsep MLM\mpathsep MYM}
& \celltext{M(L)D(L)M\mpathsep MAM\mpathsep MLM\mpathsep MYM}
& \celltext{M(L)D(L)M\mpathsep MAM\mpathsep MLM\mpathsep MYM\mpathsep MLDLM\mpathsep ML(M)A(M)LM\mpathsep ML(M)Y(M)LM}
\\
\addlinespace
$\bigcup_i \text{IMDb}_i$
& \celltext{MDM\mpathsep MAM\mpathsep MLM\mpathsep MYM\mpathsep MLDLM\mpathsep MLALM}
& --
& --
\\
\bottomrule
\end{tabularx}
\end{table*}

\begin{table*}
\centering
\caption{MAGNN metapaths on DBLP for Paper--Venue link prediction (P: paper, A: author, T: term, V: venue, Ar: area; $(X)$ is a skip node). The paper-side metapaths are listed; every set also contains the venue-side metapaths VPV and VPAPV.}
\label{tab:dblp-metapaths}
\footnotesize
\setlength{\tabcolsep}{3pt}
\renewcommand{\arraystretch}{1.15}
\begin{tabularx}{\textwidth}{@{}Z{0.11\textwidth}YYY@{}}
\toprule
\textbf{Variant} & \textbf{Original} & \textbf{Invariant + Intersect} & \textbf{Invariant + Union} \\
\midrule
DBLP1
& \celltext{PAP\mpathsep PTP\mpathsep PVP\mpathsep PArP}
& \celltext{PAP\mpathsep PTP\mpathsep PVP\mpathsep PArP}
& \celltext{PAP\mpathsep PTP\mpathsep PVP\mpathsep PArP\mpathsep PA(P)Ar(P)AP\mpathsep PV(P)Ar(P)VP}
\\
\addlinespace
DBLP2
& \celltext{PAP\mpathsep PTP\mpathsep PVP\mpathsep PVArVP}
& \celltext{PAP\mpathsep PTP\mpathsep PVP\mpathsep P(V)Ar(V)P}
& \celltext{PAP\mpathsep PTP\mpathsep PVP\mpathsep P(V)Ar(V)P\mpathsep PA(P)(V)Ar(V)(P)AP\mpathsep PVArVP}
\\
\addlinespace
DBLP3
& \celltext{PAP\mpathsep PTP\mpathsep PVP\mpathsep PAArAP}
& \celltext{PAP\mpathsep PTP\mpathsep PVP\mpathsep P(A)Ar(A)P}
& \celltext{PAP\mpathsep PTP\mpathsep PVP\mpathsep P(A)Ar(A)P\mpathsep PAArAP\mpathsep PV(P)(A)Ar(A)(P)VP}
\\
\addlinespace
$\bigcup_i \text{DBLP}_i$
& \celltext{PAP\mpathsep PTP\mpathsep PVP\mpathsep PArP\mpathsep PAArAP\mpathsep PVArVP}
& --
& --
\\
\bottomrule
\end{tabularx}
\end{table*}

\begingroup\color{red}
\begin{table}
\centering\color{red}
\caption{MAGNN metapaths on OGBN-MAG (P: paper, A: author, I: institution, F: field of study, C: citation, E: authorship, T: topic assignment). A metapath starts at a paper, follows reified nodes up to the first non-reified node, and returns along the same node types; citations are followed from the citing to the cited paper.}
\label{tab:ogbn-mag-metapaths}
\small
\begin{tabular}{l l c}
\toprule
Arm & Metapaths & \# \\
\midrule
Original, OGBN-MAG1 & PCP, PCPCP, PEP, PEAEP, PTP, PTFTP & 6 \\
Original, OGBN-MAG2 & PCP, PCPCP, PEP, PEAEP, PEIEP, PTP, PTFTP & 7 \\
Original, OGBN-MAG3 & PCP, PCPCP, PEP, PEAEP, PEFEP & 5 \\
Universal Graph & PCP, PCPCP, PEP, PEAEP, PEIEP, PEFEP, PTP, PTFTP & 8 \\
Invariant (every variant) & PCP, PCPCP, PEP, PEAEP, PEIEP, PEFEP, PTP, PTFTP & 8 \\
\bottomrule
\end{tabular}
\end{table}
\endgroup

\subsection{Metrics}\label{sec:appendix:metrics}

Every number in the result tables is computed from the raw test outputs of the runs (class logits for node classification, candidate-score matrices for link prediction), with one definition per metric shared by all models. We report effectiveness, degree of invariance, and efficiency.

\noindent{\bf Setup.}
Let $\mathcal{V} = \{G^{(1)}, \ldots, G^{(m)}\}$ be the variants of a dataset (IMDb1--4, DBLP1--3, WN18RR1--3, Freebase1--3) and $R = 3$ the number of seeds. We write $s^{(v,r)}(x, c)$ for the score that the model trained on variant $v$ with seed $r$ assigns to output $c$ for instance $x$. For node classification, $\mathcal{X}$ is the set of labelled test nodes, identical in every variant, with $C$ classes. For link prediction, $\mathcal{Q}$ is the set of test queries $(h, r, ?)$, each with a true answer $t_q$ and a candidate set $\mathcal{C}(q)$ that is \emph{identical across variants, models, and methods}: on IMDb the true tail and $19$ uniformly sampled directors; on DBLP the true venue and the other $19$ venues; on WN18RR every entity, filtered by the other known true answers, for the ranking metrics, and the true entity plus $50$ fixed negatives for the classification and invariance metrics. Every WN18RR test triple yields a tail-corrupted and a head-corrupted query.

\noindent{\bf Effectiveness.}
For node classification we report Accuracy, macro-averaged Precision and Recall, Macro-F1, and Micro-F1 in their standard form over the predictions $\hat{y}_x = \arg\max_c s(x, c)$, with
\[
\text{Macro-F1} = \frac{1}{C} \sum_{c=1}^{C} \frac{2\,\text{Precision}_c \cdot \text{Recall}_c}{\text{Precision}_c + \text{Recall}_c},
\qquad
\text{Micro-F1} = \frac{2 P_\mu R_\mu}{P_\mu + R_\mu},
\]
where $P_\mu$ and $R_\mu$ pool true and false positives over classes. The task is single-label, so Micro-F1 equals Accuracy and the two columns coincide.

For link prediction we report Hits@1, Hits@3, and MRR, computed from the rank of the true answer among its candidates,
\[
r_q = 1 + \bigl|\{c \in \mathcal{C}(q) : s(q, c) > s(q, t_q)\}\bigr| + \tfrac{1}{2}\,\bigl|\{c \in \mathcal{C}(q) \setminus \{t_q\} : s(q, c) = s(q, t_q)\}\bigr|,
\]
so that ties receive their expected rank under a random tie-break rather than a best or a worst case; $r_q$ may be fractional. On WN18RR, Hits@$k$ and MRR instead use the standard filtered ranking over all entities, in which a tie counts against the true entity.
For reference, random scores over $20$ distinct candidates give MRR $= 0.180$, Hits@1 $= 0.050$, and Hits@3 $= 0.150$.

We also report Precision, Recall, and F1, treating every (query, candidate) pair as a binary instance with label $\mathbf{1}[c = t_q]$ and prediction $\mathbf{1}[\sigma(s(q, c)) \ge 0.5]$ and pooling over all pairs. Unlike the ranking metrics, these depend on where a model's scores fall relative to the threshold, which the training objectives do not calibrate; they are therefore comparable across the methods of one model but not across models. Where a model's scores concentrate on one side of the threshold, the three columns saturate and the ranking metrics are the informative ones.

\noindent{\bf Degree of invariance.}
For each pair of variants $u < v$ and each seed, we compare the outputs of the two models on the same test instances and the same candidate sets. The per-instance agreement is Kendall's $\tau_b$ between the two score vectors, which accounts for ties; two identical vectors count as $1$ even where $\tau_b$ is undefined. The tables report
\[
\text{Kendall-}\tau^{\,u,v} = \frac{1}{R} \sum_{r=1}^{R} \frac{1}{|\mathcal{X}|} \sum_{x \in \mathcal{X}} \tau^{u,v,r}_x
\]
for every pair of variants, as mean $\pm$ standard deviation over seeds, and the main text reports the mean over pairs. A value of $1$ means that the two models rank the outputs of every test instance identically. Because the per-instance $\tau_b$ over $C = 3$ classes takes only the values $\{-1, -\tfrac{1}{3}, \tfrac{1}{3}, 1\}$, the IMDb node classification values are coarser than the link prediction ones.

For link prediction we additionally ask whether the two models succeed at top-$k$ on the \emph{same} queries: Kendall-$\tau$@$k$ is $\tau_b$ between the two models' vectors of per-query Hits@$k$ indicators, $k \in \{1, 3\}$. It equals $1$ exactly when the two vectors are identical and is undefined, and reported as missing, when either is constant. Because it correlates sparse indicator vectors its value is coupled to the Hits@$k$ base rate, so for models near chance it typically falls below the full-ranking Kendall-$\tau$.

{\color{red}{Kendall-$\tau$ compares rankings and does not measure how far the outputs move. We therefore also compare the output probabilities $p$ under which each model is trained: the softmax over the classes for node classification and the sigmoid of each candidate's score for link prediction. For a pair of variants $u < v$ and seed $r$, the \emph{maximum absolute difference} is $\max_{x \in \mathcal{X}} \max_{c} |p^{u,r}_{x,c} - p^{v,r}_{x,c}|$ and the \emph{mean absolute difference} is $\frac{1}{|\mathcal{X}|\,C_x} \sum_{x \in \mathcal{X}} \sum_{c} |p^{u,r}_{x,c} - p^{v,r}_{x,c}|$, where $c$ ranges over the $C_x$ classes of a test node or the candidates of a test query (rows aligned as for Kendall-$\tau$). The tables report both as mean $\pm$ standard deviation over the $R$ seeds. Both lie in $[0, 1]$ and are $0$ exactly when the two models give identical probabilities, which the invariant models do on every pair of variants.}}

Not every method has invariance rows. The original and invariant methods train one model per variant, so their rows compare two models; the augmentation method trains one model per seed, and its rows compare that model's outputs when it is given variant $u$ against variant $v$; the universal-graph method trains a single model on a single graph, so its invariance is trivially $1$ and no row is shown. For the invariant method the value of $1$ is exact rather than approximate, since the models trained on different variants have identical parameters (Section~\ref{sec:appendix-mappings}).

\noindent{\bf Efficiency.}
All four quantities are taken from each run's own record. \emph{Training time} is the wall-clock time of the training loop, including validation passes and checkpointing and excluding preprocessing and test inference (the main text reports it in minutes); \emph{epochs} is the number of epochs trained until early stopping, where one super-epoch of the augmentation method counts as one epoch per variant; \emph{parameters} is the size of all trainable tensors in MiB at their stored precision; and \emph{peak GPU memory} is the maximum allocated on the GPU (\texttt{torch.cuda.max\_memory\_allocated}) over the training loop and, separately, over test inference. All runs used the same GPU model (Section~\ref{sec:appendix-methods}), so times are comparable across methods within a model; across models they also reflect different implementations and frameworks.

{\color{red}{\emph{Preprocessing} is the cost of building the input that a model reads before training: the wall-clock time, the peak memory of the process (RAM), and the size of the stored result, measured once per method and variant on CPU (on OGBN-MAG, by the training job before its first epoch), and checked to reproduce exactly the input of the reported runs. We count each model's own preprocessing only: where a model reads semantic relations compiled for RGCN (CMPNN, SlotGAT for link prediction, and PathNet), that compilation is not included. RGCN, MAGNN, SeHGNN, and PAIN build their input offline: the typed edges, the metapath instances, the feature channels, and the rooted paths, respectively, from the physical graph for the Original and the Universal Graph and from the compiled structural bias for the invariant versions. CMPNN and SlotGAT build their message graphs and message plans, and PathNet its walk graph with the two-hop index it uses, at the start of training; for these, the store is the size in memory of what is built. On WN18RR, the leak-aware runs of CMPNN additionally build the index of the edges to mask with each training query, and its Invariant derives its 548 relations from the variant's compiled semantic relations. For SeHGNN's relation-aware invariant version on Freebase, the store is the 597-channel store from which its 511 channels are selected. The Augmentation method trains on the inputs of the Originals, so its preprocessing is theirs summed over the variants (RAM: the maximum), except where it builds a joint input of its own (RGCN on DBLP and WN18RR) or where its startup builds the inputs of all variants in one process (SlotGAT on IMDb). Where several variants were built in one process (PAIN's invariant versions on IMDb), time and store are divided by the number of variants.}}

\noindent{\bf Reporting.}
Every cell is the mean $\pm$ population standard deviation over the three seeds. Effectiveness tables have one row per variant for the original, augmentation, and invariant methods (the augmentation rows evaluate the one shared model on each variant's graph) and one row for the universal graph; efficiency tables have one row per variant for the original and invariant methods and one row each for the augmentation and universal-graph methods; invariance tables have one row per pair of variants. Main-text values are the means of the corresponding variant rows, or of the pair rows for invariance. The spread of a metric $M$ is $\Delta M = \max_v \bar{M}_v - \min_v \bar{M}_v$, where $\bar{M}_v$ is the seed-mean of the row of variant $v$.

\subsection{Extended Results \& Analysis}
\label{sec:appendix-results}

\begin{table*}[t]
\centering
\caption{RGCN: node classification results (IMDb, Freebase, {\color{red}OGBN-MAG}). Mean $\pm$ standard deviation over three seeds.}
\label{tab:rgcn-nc-results}
\adjustbox{scale=0.58,max width=\textwidth}{%
\begin{tabular}{|l|l|l|c|c|c|c|c|}
\noalign{\hrule height 1.2pt}
\textbf{Dataset} & \textbf{Method} & \textbf{Variant} & \textbf{Accuracy} & \textbf{Precision} & \textbf{Recall} & \textbf{Micro-F1} & \textbf{Macro-F1} \\
\hline
\multirow{14}{*}{IMDb} & \multirow{4}{*}{Original} & IMDb1 & 0.6515 $\pm$ 0.0171 & 0.6554 $\pm$ 0.0169 & 0.6507 $\pm$ 0.0182 & 0.6515 $\pm$ 0.0171 & 0.6518 $\pm$ 0.0175 \\
 &  & IMDb2 & 0.6033 $\pm$ 0.0030 & 0.6089 $\pm$ 0.0064 & 0.6000 $\pm$ 0.0022 & 0.6033 $\pm$ 0.0030 & 0.6018 $\pm$ 0.0028 \\
 &  & IMDb3 & 0.6491 $\pm$ 0.0157 & 0.6578 $\pm$ 0.0123 & 0.6465 $\pm$ 0.0187 & 0.6491 $\pm$ 0.0157 & 0.6492 $\pm$ 0.0171 \\
 &  & IMDb4 & 0.6180 $\pm$ 0.0089 & 0.6225 $\pm$ 0.0103 & 0.6156 $\pm$ 0.0102 & 0.6180 $\pm$ 0.0089 & 0.6164 $\pm$ 0.0091 \\
\cline{2-8}
 & \multirow{2}{*}{\shortstack{Universal Graph\\$\bigcup_{i \in \{1,2,3,4\}} \text{IMDb}_i$}} & \multirow{2}{*}{$\bigcup_i \text{IMDb}_i$} & \multirow{2}{*}{0.6535 $\pm$ 0.0089} & \multirow{2}{*}{0.6595 $\pm$ 0.0111} & \multirow{2}{*}{0.6522 $\pm$ 0.0080} & \multirow{2}{*}{0.6535 $\pm$ 0.0089} & \multirow{2}{*}{0.6541 $\pm$ 0.0089} \\
 &  &  &  &  &  &  &  \\
\cline{2-8}
 & \multirow{4}{*}{Augmentation} & IMDb1 & 0.6136 $\pm$ 0.0186 & 0.6221 $\pm$ 0.0180 & 0.6092 $\pm$ 0.0203 & 0.6136 $\pm$ 0.0186 & 0.6123 $\pm$ 0.0204 \\
\end{tabular}}
\end{table*}

\begin{table*}[t]
\centering
\caption{RGCN: node classification degree of invariance (IMDb, Freebase, {\color{red}OGBN-MAG}). Mean $\pm$ standard deviation over seeds of the pairwise Kendall-$\tau$ {\color{red}{and of the maximum and mean absolute difference of the output probabilities (Max and Mean $|\Delta p|$)}} for each pair of variants; {\color{red}{the Universal Graph maps every variant to a single input graph (their union)}}, so its invariance is trivial.}
\label{tab:rgcn-nc-invariance}
\adjustbox{scale=0.58,max width=\textwidth}{%
\begin{tabular}{|l|l|l|c|c|c|}
\noalign{\hrule height 1.2pt}
\textbf{Dataset} & \textbf{Method} & \textbf{Comparison} & \textbf{Kendall-$\tau$} & {\color{red}\textbf{Max $|\Delta p|$}} & {\color{red}\textbf{Mean $|\Delta p|$}} \\
\hline
\multirow{24}{*}{IMDb} & \multirow{6}{*}{Original} & IMDb1 vs. IMDb2 & 0.7350 $\pm$ 0.0779 & {\color{red}0.9047 $\pm$ 0.1246} & {\color{red}0.1231 $\pm$ 0.0339} \\
 &  & IMDb1 vs. IMDb3 & 0.8740 $\pm$ 0.0715 & {\color{red}0.5868 $\pm$ 0.2943} & {\color{red}0.0509 $\pm$ 0.0296} \\
 &  & IMDb1 vs. IMDb4 & 0.8022 $\pm$ 0.0746 & {\color{red}0.8857 $\pm$ 0.1096} & {\color{red}0.1005 $\pm$ 0.0381} \\
 &  & IMDb2 vs. IMDb3 & 0.7344 $\pm$ 0.0730 & {\color{red}0.9134 $\pm$ 0.1062} & {\color{red}0.1438 $\pm$ 0.0141} \\
 &  & IMDb2 vs. IMDb4 & 0.8227 $\pm$ 0.0674 & {\color{red}0.9154 $\pm$ 0.1039} & {\color{red}0.0639 $\pm$ 0.0268} \\
 &  & IMDb3 vs. IMDb4 & 0.7379 $\pm$ 0.0261 & {\color{red}0.9101 $\pm$ 0.0659} & {\color{red}0.1319 $\pm$ 0.0060} \\
\cline{2-6}
 & \multirow{6}{*}{\shortstack{Universal Graph\\$\bigcup_{i \in \{1,2,3,4\}} \text{IMDb}_i$}} & IMDb1 vs. IMDb2 & \multirow{6}{*}{\shortstack{$1.000 \pm 0.0000$\\(trivial)}} & \multirow{6}{*}{\shortstack{{\color{red}$0.000 \pm 0.0000$}\\{\color{red}(trivial)}}} & \multirow{6}{*}{\shortstack{{\color{red}$0.000 \pm 0.0000$}\\{\color{red}(trivial)}}} \\
\end{tabular}}
\end{table*}

\begin{table*}[t]
\centering
\caption{RGCN: node classification efficiency (IMDb, Freebase, {\color{red}OGBN-MAG}). One row per trained model; mean $\pm$ standard deviation over three seeds. Preprocessing: wall time (s), peak RAM (GiB), and store size (GiB) of building the model's input {\color{red}{(Section~\ref{sec:appendix:metrics})}}.}
\label{tab:rgcn-nc-efficiency}
\adjustbox{scale=0.58,max width=\textwidth}{%
\begin{tabular}{|l|l|l|c|c|c|c|c|c|c|c|}
\noalign{\hrule height 1.2pt}
\multirow{2}{*}{\textbf{Dataset}} & \multirow{2}{*}{\textbf{Method}} & \multirow{2}{*}{\textbf{Variant}} & \multirow{2}{*}{\textbf{\shortstack{Train\\Time (s)}}} & \multirow{2}{*}{\textbf{Epochs}} & \multirow{2}{*}{\textbf{\shortstack{Parameter\\(MiB)}}} & \multicolumn{2}{c|}{\textbf{Peak GPU (MiB)}} & \multicolumn{3}{c|}{\textbf{Preprocessing}} \\
\cline{7-8} \cline{9-11}
 &  &  &  &  &  & \textbf{Train} & \textbf{Infer.} & \textbf{Time (s)} & \textbf{RAM} & \textbf{Store} \\
\hline
\multirow{11}{*}{IMDb} & \multirow{4}{*}{Original} & IMDb1 & 40.90 $\pm$ 0.52 & 62.00 $\pm$ 0.82 & 2.60 $\pm$ 0.00 & 638.11 $\pm$ 0.00 & 490.90 $\pm$ 0.00 & {\color{red}3.26} & {\color{red}1.13} & {\color{red}0.18} \\
  &  & IMDb2 & 52.23 $\pm$ 14.17 & 79.33 $\pm$ 21.70 & 2.60 $\pm$ 0.00 & 637.54 $\pm$ 0.00 & 490.72 $\pm$ 0.00 & {\color{red}3.14} & {\color{red}1.13} & {\color{red}0.18} \\
  &  & IMDb3 & 40.50 $\pm$ 0.76 & 61.33 $\pm$ 1.25 & 2.60 $\pm$ 0.00 & 637.61 $\pm$ 0.00 & 491.23 $\pm$ 0.15 & {\color{red}3.10} & {\color{red}1.13} & {\color{red}0.18} \\
  &  & IMDb4 & 43.36 $\pm$ 2.03 & 65.67 $\pm$ 3.09 & 2.60 $\pm$ 0.00 & 638.38 $\pm$ 0.19 & 491.73 $\pm$ 0.59 & {\color{red}3.20} & {\color{red}1.13} & {\color{red}0.18} \\
\cline{2-11}
  & \multirow{2}{*}{\shortstack{Universal Graph\\$\bigcup_{i \in \{1,2,3,4\}} \text{IMDb}_i$}} & \multirow{2}{*}{$\bigcup_i \text{IMDb}_i$} & \multirow{2}{*}{42.04 $\pm$ 1.23} & \multirow{2}{*}{61.33 $\pm$ 1.89} & \multirow{2}{*}{2.60 $\pm$ 0.00} & \multirow{2}{*}{714.75 $\pm$ 0.00} & \multirow{2}{*}{492.08 $\pm$ 0.00} & \multirow{2}{*}{{\color{red}3.31}} & \multirow{2}{*}{{\color{red}1.14}} & \multirow{2}{*}{{\color{red}0.18}} \\
 &  &  &  &  &  &  & &  &  &  \\
\end{tabular}}\end{table*}

\begin{table*}[t]
\centering
\caption{RGCN: link prediction results (IMDb (Movie--Director), DBLP, WN18RR). Mean $\pm$ standard deviation over three seeds.}
\label{tab:rgcn-lp-results}
\adjustbox{scale=0.58,max width=\textwidth}{%
\begin{tabular}{|l|l|l|c|c|c|c|c|c|}
\noalign{\hrule height 1.2pt}
\textbf{Dataset} & \textbf{Method} & \textbf{Variant} & \textbf{Precision} & \textbf{Recall} & \textbf{F1} & \textbf{Hits@1} & \textbf{Hits@3} & \textbf{MRR} \\
\hline
\multirow{8}{*}{IMDb (Movie--Director)} & \multirow{2}{*}{Original} & IMDb1 & 0.0843 $\pm$ 0.0250 & 0.0534 $\pm$ 0.0697 & 0.0441 $\pm$ 0.0512 & 0.0191 $\pm$ 0.0228 & 0.1846 $\pm$ 0.1266 & 0.1845 $\pm$ 0.0498 \\
 &  & IMDb3 & 0.0719 $\pm$ 0.0267 & 0.2105 $\pm$ 0.1992 & 0.0684 $\pm$ 0.0507 & 0.0363 $\pm$ 0.0471 & 0.2129 $\pm$ 0.1036 & 0.2063 $\pm$ 0.0579 \\
\cline{2-9}
 & \multirow{2}{*}{\shortstack{Universal Graph\\$\bigcup_{i \in \{1,3\}} \text{IMDb}_i$}} & \multirow{2}{*}{$\bigcup_i \text{IMDb}_i$} & \multirow{2}{*}{0.0584 $\pm$ 0.0094} & \multirow{2}{*}{0.2456 $\pm$ 0.1811} & \multirow{2}{*}{0.0636 $\pm$ 0.0389} & \multirow{2}{*}{0.0108 $\pm$ 0.0051} & \multirow{2}{*}{0.1663 $\pm$ 0.0959} & \multirow{2}{*}{0.1766 $\pm$ 0.0272} \\
 &  &  &  &  &  &  &  &  \\
\cline{2-9}
 & \multirow{2}{*}{Augmentation} & IMDb1 & 0.0660 $\pm$ 0.0114 & 0.2169 $\pm$ 0.1582 & 0.0813 $\pm$ 0.0543 & 0.0355 $\pm$ 0.0451 & 0.2743 $\pm$ 0.0183 & 0.2194 $\pm$ 0.0322 \\
 &  & IMDb3 & 0.0502 $\pm$ 0.0111 & 0.4163 $\pm$ 0.3194 & 0.0701 $\pm$ 0.0471 & 0.0255 $\pm$ 0.0285 & 0.2580 $\pm$ 0.0236 & 0.2077 $\pm$ 0.0206 \\
\cline{2-9}
 & \multirow{2}{*}{Invariant} & IMDb1 & 0.0778 $\pm$ 0.0135 & 0.2771 $\pm$ 0.1994 & 0.0810 $\pm$ 0.0570 & 0.0052 $\pm$ 0.0023 & 0.2628 $\pm$ 0.0006 & 0.2001 $\pm$ 0.0047 \\
\end{tabular}}
\end{table*}

\begin{table*}[t]
\centering
\caption{RGCN: link prediction degree of invariance (IMDb (Movie--Director), DBLP, WN18RR). Mean $\pm$ standard deviation over seeds of the pairwise Kendall-$\tau$ {\color{red}{and of the maximum and mean absolute difference of the output probabilities (Max and Mean $|\Delta p|$)}} for each pair of variants; {\color{red}{the Universal Graph maps every variant to a single input graph (their union)}}, so its invariance is trivial.}
\label{tab:rgcn-lp-invariance}
\adjustbox{scale=0.58,max width=\textwidth}{%
\begin{tabular}{|l|l|l|c|c|c|c|c|}
\noalign{\hrule height 1.2pt}
\textbf{Dataset} & \textbf{Method} & \textbf{Comparison} & \textbf{Kendall-$\tau$} & \textbf{Kendall-$\tau$@1} & \textbf{Kendall-$\tau$@3} & {\color{red}\textbf{Max $|\Delta p|$}} & {\color{red}\textbf{Mean $|\Delta p|$}} \\
\hline
\multirow{8}{*}{IMDb (Movie--Director)} & \multirow{2}{*}{Original} & \multirow{2}{*}{IMDb1 vs. IMDb3} & \multirow{2}{*}{0.5363 $\pm$ 0.2498} & \multirow{2}{*}{0.5803 $\pm$ 0.3148} & \multirow{2}{*}{0.4595 $\pm$ 0.3720} & \multirow{2}{*}{{\color{red}0.3130 $\pm$ 0.1587}} & \multirow{2}{*}{{\color{red}0.0977 $\pm$ 0.0880}} \\
 &  &  &  &  & &  &  \\
\cline{2-8}
 & \multirow{2}{*}{\shortstack{Universal Graph\\$\bigcup_{i \in \{1,3\}} \text{IMDb}_i$}} & \multirow{2}{*}{IMDb1 vs. IMDb3} & \multirow{2}{*}{\shortstack{$1.000 \pm 0.0000$\\(trivial)}} & \multirow{2}{*}{\shortstack{$1.000 \pm 0.0000$\\(trivial)}} & \multirow{2}{*}{\shortstack{$1.000 \pm 0.0000$\\(trivial)}} & \multirow{2}{*}{\shortstack{{\color{red}$0.000 \pm 0.0000$}\\{\color{red}(trivial)}}} & \multirow{2}{*}{\shortstack{{\color{red}$0.000 \pm 0.0000$}\\{\color{red}(trivial)}}} \\
 &  &  &  &  & &  &  \\
\cline{2-8}
 & \multirow{2}{*}{Augmentation} & \multirow{2}{*}{IMDb1 vs. IMDb3} & \multirow{2}{*}{0.7469 $\pm$ 0.2246} & \multirow{2}{*}{0.7974 $\pm$ 0.1435} & \multirow{2}{*}{0.8231 $\pm$ 0.1763} & \multirow{2}{*}{{\color{red}0.0449 $\pm$ 0.0207}} & \multirow{2}{*}{{\color{red}0.0089 $\pm$ 0.0078}} \\
 &  &  &  &  & &  &  \\
\cline{2-8}
 & \multirow{2}{*}{Invariant} & \multirow{2}{*}{IMDb1 vs. IMDb3} & \multirow{2}{*}{1.0000 $\pm$ 0.0000} & \multirow{2}{*}{1.0000 $\pm$ 0.0000} & \multirow{2}{*}{1.0000 $\pm$ 0.0000} & \multirow{2}{*}{{\color{red}0.0000 $\pm$ 0.0000}} & \multirow{2}{*}{{\color{red}0.0000 $\pm$ 0.0000}} \\
\end{tabular}}
\end{table*}

\begin{table*}[t]
\centering
\caption{RGCN: link prediction efficiency (IMDb (Movie--Director), DBLP, WN18RR). One row per trained model; mean $\pm$ standard deviation over three seeds. Preprocessing: wall time (s), peak RAM (GiB), and store size (GiB) of building the model's input {\color{red}{(Section~\ref{sec:appendix:metrics})}}.}
\label{tab:rgcn-lp-efficiency}
\adjustbox{scale=0.58,max width=\textwidth}{%
\begin{tabular}{|l|l|l|c|c|c|c|c|c|c|c|}
\noalign{\hrule height 1.2pt}
\multirow{2}{*}{\textbf{Dataset}} & \multirow{2}{*}{\textbf{Method}} & \multirow{2}{*}{\textbf{Variant}} & \multirow{2}{*}{\textbf{\shortstack{Train\\Time (s)}}} & \multirow{2}{*}{\textbf{Epochs}} & \multirow{2}{*}{\textbf{\shortstack{Parameter\\(MiB)}}} & \multicolumn{2}{c|}{\textbf{Peak GPU (MiB)}} & \multicolumn{3}{c|}{\textbf{Preprocessing}} \\
\cline{7-8} \cline{9-11}
 &  &  &  &  &  & \textbf{Train} & \textbf{Infer.} & \textbf{Time (s)} & \textbf{RAM} & \textbf{Store} \\
\hline
\multirow{7}{*}{IMDb (Movie--Director)} & \multirow{2}{*}{Original} & IMDb1 & 204.83 $\pm$ 14.62 & 222.00 $\pm$ 5.35 & 10.85 $\pm$ 0.00 & 1166.37 $\pm$ 0.00 & 583.45 $\pm$ 0.00 & {\color{red}3.97} & {\color{red}1.13} & {\color{red}0.18} \\
  &  & IMDb3 & 238.12 $\pm$ 31.68 & 243.67 $\pm$ 24.55 & 10.85 $\pm$ 0.00 & 1166.28 $\pm$ 0.00 & 583.15 $\pm$ 0.00 & {\color{red}4.00} & {\color{red}1.13} & {\color{red}0.18} \\
\cline{2-11}
  & \multirow{2}{*}{\shortstack{Universal Graph\\$\bigcup_{i \in \{1,3\}} \text{IMDb}_i$}} & \multirow{2}{*}{$\bigcup_i \text{IMDb}_i$} & \multirow{2}{*}{209.62 $\pm$ 8.81} & \multirow{2}{*}{227.00 $\pm$ 5.10} & \multirow{2}{*}{10.85 $\pm$ 0.00} & \multirow{2}{*}{1331.87 $\pm$ 0.58} & \multirow{2}{*}{584.48 $\pm$ 0.28} & \multirow{2}{*}{{\color{red}4.12}} & \multirow{2}{*}{{\color{red}1.14}} & \multirow{2}{*}{{\color{red}0.18}} \\
 &  &  &  &  &  &  & &  &  &  \\
\cline{2-11}
  & Augmentation & IMDb1,3 & 114.06 $\pm$ 5.71 & 211.33 $\pm$ 7.36 & 10.85 $\pm$ 0.00 & 1353.58 $\pm$ 0.27 & 770.24 $\pm$ 0.41 & {\color{red}7.97} & {\color{red}1.13} & {\color{red}0.36} \\
\cline{2-11}
 & \multirow{2}{*}{Invariant} & IMDb1 & 217.77 $\pm$ 24.83 & 226.33 $\pm$ 21.85 & 10.85 $\pm$ 0.00 & 1439.42 $\pm$ 0.57 & 582.91 $\pm$ 0.12 & {\color{red}6.52} & {\color{red}1.16} & {\color{red}0.18} \\
\end{tabular}}\end{table*}

\begin{table*}[t]
\centering
\caption{SlotGAT: node classification results (IMDb, Freebase, {\color{red}OGBN-MAG}). Mean $\pm$ standard deviation over three seeds.}
\label{tab:slotgat-nc-results}
\adjustbox{scale=0.58,max width=\textwidth}{%
\begin{tabular}{|l|l|l|c|c|c|c|c|}
\noalign{\hrule height 1.2pt}
\textbf{Dataset} & \textbf{Method} & \textbf{Variant} & \textbf{Accuracy} & \textbf{Precision} & \textbf{Recall} & \textbf{Micro-F1} & \textbf{Macro-F1} \\
\hline
\multirow{14}{*}{IMDb} & \multirow{4}{*}{Original} & IMDb1 & 0.6507 $\pm$ 0.0039 & 0.6562 $\pm$ 0.0045 & 0.6502 $\pm$ 0.0056 & 0.6507 $\pm$ 0.0039 & 0.6511 $\pm$ 0.0044 \\
 &  & IMDb2 & 0.6575 $\pm$ 0.0084 & 0.6645 $\pm$ 0.0038 & 0.6551 $\pm$ 0.0111 & 0.6575 $\pm$ 0.0084 & 0.6574 $\pm$ 0.0092 \\
 &  & IMDb3 & 0.6571 $\pm$ 0.0006 & 0.6622 $\pm$ 0.0027 & 0.6559 $\pm$ 0.0014 & 0.6571 $\pm$ 0.0006 & 0.6582 $\pm$ 0.0009 \\
 &  & IMDb4 & 0.6555 $\pm$ 0.0153 & 0.6591 $\pm$ 0.0175 & 0.6553 $\pm$ 0.0132 & 0.6555 $\pm$ 0.0153 & 0.6556 $\pm$ 0.0153 \\
\cline{2-8}
 & \multirow{2}{*}{\shortstack{Universal Graph\\$\bigcup_{i \in \{1,2,3,4\}} \text{IMDb}_i$}} & \multirow{2}{*}{$\bigcup_i \text{IMDb}_i$} & \multirow{2}{*}{0.6519 $\pm$ 0.0102} & \multirow{2}{*}{0.6531 $\pm$ 0.0112} & \multirow{2}{*}{0.6545 $\pm$ 0.0062} & \multirow{2}{*}{0.6519 $\pm$ 0.0102} & \multirow{2}{*}{0.6527 $\pm$ 0.0095} \\
 &  &  &  &  &  &  &  \\
\cline{2-8}
 & \multirow{4}{*}{Augmentation} & IMDb1 & 0.6435 $\pm$ 0.0122 & 0.6455 $\pm$ 0.0112 & 0.6449 $\pm$ 0.0137 & 0.6435 $\pm$ 0.0122 & 0.6442 $\pm$ 0.0132 \\
\end{tabular}}
\end{table*}

\begin{table*}[t]
\centering
\caption{SlotGAT: node classification degree of invariance (IMDb, Freebase, {\color{red}OGBN-MAG}). Mean $\pm$ standard deviation over seeds of the pairwise Kendall-$\tau$ {\color{red}{and of the maximum and mean absolute difference of the output probabilities (Max and Mean $|\Delta p|$)}} for each pair of variants; {\color{red}{the Universal Graph maps every variant to a single input graph (their union)}}, so its invariance is trivial.}
\label{tab:slotgat-nc-invariance}
\adjustbox{scale=0.58,max width=\textwidth}{%
\begin{tabular}{|l|l|l|c|c|c|}
\noalign{\hrule height 1.2pt}
\textbf{Dataset} & \textbf{Method} & \textbf{Comparison} & \textbf{Kendall-$\tau$} & {\color{red}\textbf{Max $|\Delta p|$}} & {\color{red}\textbf{Mean $|\Delta p|$}} \\
\hline
\multirow{24}{*}{IMDb} & \multirow{6}{*}{Original} & IMDb1 vs. IMDb2 & 0.7937 $\pm$ 0.0246 & {\color{red}0.4818 $\pm$ 0.0113} & {\color{red}0.0483 $\pm$ 0.0046} \\
 &  & IMDb1 vs. IMDb3 & 0.7602 $\pm$ 0.0360 & {\color{red}0.4908 $\pm$ 0.0035} & {\color{red}0.0551 $\pm$ 0.0063} \\
 &  & IMDb1 vs. IMDb4 & 0.8131 $\pm$ 0.0289 & {\color{red}0.4820 $\pm$ 0.0072} & {\color{red}0.0443 $\pm$ 0.0069} \\
 &  & IMDb2 vs. IMDb3 & 0.8161 $\pm$ 0.0209 & {\color{red}0.4791 $\pm$ 0.0065} & {\color{red}0.0441 $\pm$ 0.0044} \\
 &  & IMDb2 vs. IMDb4 & 0.8147 $\pm$ 0.0248 & {\color{red}0.4783 $\pm$ 0.0093} & {\color{red}0.0468 $\pm$ 0.0047} \\
 &  & IMDb3 vs. IMDb4 & 0.7924 $\pm$ 0.0287 & {\color{red}0.4726 $\pm$ 0.0270} & {\color{red}0.0497 $\pm$ 0.0062} \\
\cline{2-6}
 & \multirow{6}{*}{\shortstack{Universal Graph\\$\bigcup_{i \in \{1,2,3,4\}} \text{IMDb}_i$}} & IMDb1 vs. IMDb2 & \multirow{6}{*}{\shortstack{$1.000 \pm 0.0000$\\(trivial)}} & \multirow{6}{*}{\shortstack{{\color{red}$0.000 \pm 0.0000$}\\{\color{red}(trivial)}}} & \multirow{6}{*}{\shortstack{{\color{red}$0.000 \pm 0.0000$}\\{\color{red}(trivial)}}} \\
\end{tabular}}
\end{table*}

\begin{table*}[t]
\centering
\caption{SlotGAT: node classification efficiency (IMDb, Freebase, {\color{red}OGBN-MAG}). One row per trained model; mean $\pm$ standard deviation over three seeds. Preprocessing: wall time (s), peak RAM (GiB), and store size (GiB) of building the model's input {\color{red}{(Section~\ref{sec:appendix:metrics})}}.}
\label{tab:slotgat-nc-efficiency}
\adjustbox{scale=0.58,max width=\textwidth}{%
\begin{tabular}{|l|l|l|c|c|c|c|c|c|c|c|}
\noalign{\hrule height 1.2pt}
\multirow{2}{*}{\textbf{Dataset}} & \multirow{2}{*}{\textbf{Method}} & \multirow{2}{*}{\textbf{Variant}} & \multirow{2}{*}{\textbf{\shortstack{Train\\Time (s)}}} & \multirow{2}{*}{\textbf{Epochs}} & \multirow{2}{*}{\textbf{\shortstack{Parameter\\(MiB)}}} & \multicolumn{2}{c|}{\textbf{Peak GPU (MiB)}} & \multicolumn{3}{c|}{\textbf{Preprocessing}} \\
\cline{7-8} \cline{9-11}
 &  &  &  &  &  & \textbf{Train} & \textbf{Infer.} & \textbf{Time (s)} & \textbf{RAM} & \textbf{Store} \\
\hline
\multirow{11}{*}{IMDb} & \multirow{4}{*}{Original} & IMDb1 & 37.74 $\pm$ 7.79 & 55.67 $\pm$ 6.80 & 14.68 $\pm$ 0.00 & 4173.73 $\pm$ 0.80 & 2274.81 $\pm$ 0.80 & {\color{red}19.58} & {\color{red}1.44} & {\color{red}$<$0.01} \\
    &  & IMDb2 & 39.82 $\pm$ 2.44 & 53.00 $\pm$ 3.27 & 14.68 $\pm$ 0.00 & 4171.56 $\pm$ 0.00 & 2196.46 $\pm$ 0.00 & {\color{red}11.83} & {\color{red}1.39} & {\color{red}$<$0.01} \\
    &  & IMDb3 & 40.16 $\pm$ 2.77 & 57.67 $\pm$ 8.73 & 14.68 $\pm$ 0.00 & 4172.02 $\pm$ 0.00 & 2194.16 $\pm$ 0.00 & {\color{red}12.41} & {\color{red}1.44} & {\color{red}$<$0.01} \\
    &  & IMDb4 & 39.93 $\pm$ 9.25 & 56.00 $\pm$ 5.89 & 14.68 $\pm$ 0.00 & 4171.46 $\pm$ 0.00 & 2196.50 $\pm$ 0.00 & {\color{red}11.72} & {\color{red}1.44} & {\color{red}$<$0.01} \\
\cline{2-11}
   & \multirow{2}{*}{\shortstack{Universal Graph\\$\bigcup_{i \in \{1,2,3,4\}} \text{IMDb}_i$}} & \multirow{2}{*}{$\bigcup_i \text{IMDb}_i$} & \multirow{2}{*}{53.80 $\pm$ 3.97} & \multirow{2}{*}{52.00 $\pm$ 4.90} & \multirow{2}{*}{14.68 $\pm$ 0.00} & \multirow{2}{*}{5632.68 $\pm$ 1.80} & \multirow{2}{*}{2709.32 $\pm$ 0.77} & \multirow{2}{*}{{\color{red}12.88}} & \multirow{2}{*}{{\color{red}1.39}} & \multirow{2}{*}{{\color{red}$<$0.01}} \\
 &  &  &  &  &  &  & &  &  &  \\
\end{tabular}}\end{table*}

\begin{table*}[t]
\centering
\caption{SlotGAT: link prediction results (IMDb (Movie--Director), DBLP, WN18RR). Mean $\pm$ standard deviation over three seeds.}
\label{tab:slotgat-lp-results}
\adjustbox{scale=0.58,max width=\textwidth}{%
\begin{tabular}{|l|l|l|c|c|c|c|c|c|}
\noalign{\hrule height 1.2pt}
\textbf{Dataset} & \textbf{Method} & \textbf{Variant} & \textbf{Precision} & \textbf{Recall} & \textbf{F1} & \textbf{Hits@1} & \textbf{Hits@3} & \textbf{MRR} \\
\hline
\multirow{8}{*}{IMDb (Movie--Director)} & \multirow{2}{*}{Original} & IMDb1 & 0.1221 $\pm$ 0.0123 & 0.1120 $\pm$ 0.0223 & 0.1148 $\pm$ 0.0082 & 0.1144 $\pm$ 0.0089 & 0.2659 $\pm$ 0.0205 & 0.2637 $\pm$ 0.0149 \\
 &  & IMDb3 & 0.1054 $\pm$ 0.0082 & 0.0981 $\pm$ 0.0373 & 0.0966 $\pm$ 0.0174 & 0.0933 $\pm$ 0.0045 & 0.2408 $\pm$ 0.0065 & 0.2431 $\pm$ 0.0066 \\
\cline{2-9}
 & \multirow{2}{*}{\shortstack{Universal Graph\\$\bigcup_{i \in \{1,3\}} \text{IMDb}_i$}} & \multirow{2}{*}{$\bigcup_i \text{IMDb}_i$} & \multirow{2}{*}{0.1139 $\pm$ 0.0042} & \multirow{2}{*}{0.0993 $\pm$ 0.0213} & \multirow{2}{*}{0.1051 $\pm$ 0.0126} & \multirow{2}{*}{0.1112 $\pm$ 0.0045} & \multirow{2}{*}{0.2612 $\pm$ 0.0123} & \multirow{2}{*}{0.2610 $\pm$ 0.0066} \\
 &  &  &  &  &  &  &  &  \\
\cline{2-9}
 & \multirow{2}{*}{Augmentation} & IMDb1 & 0.1078 $\pm$ 0.0248 & 0.1866 $\pm$ 0.0432 & 0.1307 $\pm$ 0.0115 & 0.1148 $\pm$ 0.0148 & 0.2532 $\pm$ 0.0225 & 0.2543 $\pm$ 0.0190 \\
 &  & IMDb3 & 0.1073 $\pm$ 0.0223 & 0.1691 $\pm$ 0.0331 & 0.1267 $\pm$ 0.0082 & 0.1120 $\pm$ 0.0126 & 0.2444 $\pm$ 0.0192 & 0.2526 $\pm$ 0.0167 \\
\cline{2-9}
 & \multirow{2}{*}{Invariant} & IMDb1 & 0.1246 $\pm$ 0.0231 & 0.0793 $\pm$ 0.0118 & 0.0956 $\pm$ 0.0098 & 0.0901 $\pm$ 0.0049 & 0.2508 $\pm$ 0.0137 & 0.2514 $\pm$ 0.0088 \\
\end{tabular}}
\end{table*}

\begin{table*}[t]
\centering
\caption{SlotGAT: link prediction degree of invariance (IMDb (Movie--Director), DBLP, WN18RR). Mean $\pm$ standard deviation over seeds of the pairwise Kendall-$\tau$ {\color{red}{and of the maximum and mean absolute difference of the output probabilities (Max and Mean $|\Delta p|$)}} for each pair of variants; {\color{red}{the Universal Graph maps every variant to a single input graph (their union)}}, so its invariance is trivial.}
\label{tab:slotgat-lp-invariance}
\adjustbox{scale=0.58,max width=\textwidth}{%
\begin{tabular}{|l|l|l|c|c|c|c|c|}
\noalign{\hrule height 1.2pt}
\textbf{Dataset} & \textbf{Method} & \textbf{Comparison} & \textbf{Kendall-$\tau$} & \textbf{Kendall-$\tau$@1} & \textbf{Kendall-$\tau$@3} & {\color{red}\textbf{Max $|\Delta p|$}} & {\color{red}\textbf{Mean $|\Delta p|$}} \\
\hline
\multirow{8}{*}{IMDb (Movie--Director)} & \multirow{2}{*}{Original} & \multirow{2}{*}{IMDb1 vs. IMDb3} & \multirow{2}{*}{0.4358 $\pm$ 0.0459} & \multirow{2}{*}{0.4241 $\pm$ 0.0658} & \multirow{2}{*}{0.5140 $\pm$ 0.0489} & \multirow{2}{*}{{\color{red}0.9989 $\pm$ 0.0012}} & \multirow{2}{*}{{\color{red}0.0671 $\pm$ 0.0208}} \\
 &  &  &  &  & &  &  \\
\cline{2-8}
 & \multirow{2}{*}{\shortstack{Universal Graph\\$\bigcup_{i \in \{1,3\}} \text{IMDb}_i$}} & \multirow{2}{*}{IMDb1 vs. IMDb3} & \multirow{2}{*}{\shortstack{$1.000 \pm 0.0000$\\(trivial)}} & \multirow{2}{*}{\shortstack{$1.000 \pm 0.0000$\\(trivial)}} & \multirow{2}{*}{\shortstack{$1.000 \pm 0.0000$\\(trivial)}} & \multirow{2}{*}{\shortstack{{\color{red}$0.000 \pm 0.0000$}\\{\color{red}(trivial)}}} & \multirow{2}{*}{\shortstack{{\color{red}$0.000 \pm 0.0000$}\\{\color{red}(trivial)}}} \\
 &  &  &  &  & &  &  \\
\cline{2-8}
 & \multirow{2}{*}{Augmentation} & \multirow{2}{*}{IMDb1 vs. IMDb3} & \multirow{2}{*}{0.8860 $\pm$ 0.0192} & \multirow{2}{*}{0.8874 $\pm$ 0.0317} & \multirow{2}{*}{0.9063 $\pm$ 0.0154} & \multirow{2}{*}{{\color{red}0.5955 $\pm$ 0.0615}} & \multirow{2}{*}{{\color{red}0.0278 $\pm$ 0.0071}} \\
 &  &  &  &  & &  &  \\
\cline{2-8}
 & \multirow{2}{*}{Invariant} & \multirow{2}{*}{IMDb1 vs. IMDb3} & \multirow{2}{*}{1.0000 $\pm$ 0.0000} & \multirow{2}{*}{1.0000 $\pm$ 0.0000} & \multirow{2}{*}{1.0000 $\pm$ 0.0000} & \multirow{2}{*}{{\color{red}0.0000 $\pm$ 0.0000}} & \multirow{2}{*}{{\color{red}0.0000 $\pm$ 0.0000}} \\
\end{tabular}}
\end{table*}

\begin{table*}[t]
\centering
\caption{SlotGAT: link prediction efficiency (IMDb (Movie--Director), DBLP, WN18RR). One row per trained model; mean $\pm$ standard deviation over three seeds. Preprocessing: wall time (s), peak RAM (GiB), and store size (GiB) of building the model's input {\color{red}{(Section~\ref{sec:appendix:metrics})}}.}
\label{tab:slotgat-lp-efficiency}
\adjustbox{scale=0.58,max width=\textwidth}{%
\begin{tabular}{|l|l|l|c|c|c|c|c|c|c|c|}
\noalign{\hrule height 1.2pt}
\multirow{2}{*}{\textbf{Dataset}} & \multirow{2}{*}{\textbf{Method}} & \multirow{2}{*}{\textbf{Variant}} & \multirow{2}{*}{\textbf{\shortstack{Train\\Time (s)}}} & \multirow{2}{*}{\textbf{Epochs}} & \multirow{2}{*}{\textbf{\shortstack{Parameter\\(MiB)}}} & \multicolumn{2}{c|}{\textbf{Peak GPU (MiB)}} & \multicolumn{3}{c|}{\textbf{Preprocessing}} \\
\cline{7-8} \cline{9-11}
 &  &  &  &  &  & \textbf{Train} & \textbf{Infer.} & \textbf{Time (s)} & \textbf{RAM} & \textbf{Store} \\
\hline
\multirow{7}{*}{IMDb (Movie--Director)} & \multirow{2}{*}{Original} & IMDb1 & 37.75 $\pm$ 7.82 & 48.33 $\pm$ 10.14 & 21.33 $\pm$ 0.00 & 5369.56 $\pm$ 0.00 & 2363.86 $\pm$ 0.00 & {\color{red}3.86} & {\color{red}0.70} & {\color{red}$<$0.01} \\
  &  & IMDb3 & 36.41 $\pm$ 9.05 & 46.67 $\pm$ 11.81 & 21.33 $\pm$ 0.00 & 5369.56 $\pm$ 0.00 & 2364.17 $\pm$ 0.43 & {\color{red}3.58} & {\color{red}0.70} & {\color{red}$<$0.01} \\
\cline{2-11}
   & \multirow{2}{*}{\shortstack{Universal Graph\\$\bigcup_{i \in \{1,3\}} \text{IMDb}_i$}} & \multirow{2}{*}{$\bigcup_i \text{IMDb}_i$} & \multirow{2}{*}{64.83 $\pm$ 19.57} & \multirow{2}{*}{49.00 $\pm$ 5.10} & \multirow{2}{*}{21.33 $\pm$ 0.00} & \multirow{2}{*}{6898.24 $\pm$ 0.41} & \multirow{2}{*}{2880.82 $\pm$ 0.54} & \multirow{2}{*}{{\color{red}3.90}} & \multirow{2}{*}{{\color{red}0.71}} & \multirow{2}{*}{{\color{red}$<$0.01}} \\
 &  &  &  &  &  &  & &  &  &  \\
\cline{2-11}
  & Augmentation & IMDb1,3 & 55.66 $\pm$ 8.98 & 52.00 $\pm$ 4.32 & 21.33 $\pm$ 0.00 & 5371.07 $\pm$ 0.38 & 2366.58 $\pm$ 0.36 & {\color{red}7.22} & {\color{red}0.69} & {\color{red}$<$0.01} \\
\cline{2-11}
   & \multirow{2}{*}{Invariant} & IMDb1 & 54.86 $\pm$ 6.68 & 49.67 $\pm$ 7.41 & 21.33 $\pm$ 0.00 & 7715.22 $\pm$ 0.79 & 3172.96 $\pm$ 0.60 & {\color{red}3.84} & {\color{red}0.72} & {\color{red}$<$0.01} \\
\end{tabular}}\end{table*}

\begin{table*}[t]
\centering
\caption{CMPNN: link prediction results (IMDb (Movie--Director), DBLP, WN18RR). Mean $\pm$ standard deviation over three seeds.}
\label{tab:cmpnn-lp-results}
\adjustbox{scale=0.58,max width=\textwidth}{%
\begin{tabular}{|l|l|l|c|c|c|c|c|c|}
\noalign{\hrule height 1.2pt}
\textbf{Dataset} & \textbf{Method} & \textbf{Variant} & \textbf{Precision} & \textbf{Recall} & \textbf{F1} & \textbf{Hits@1} & \textbf{Hits@3} & \textbf{MRR} \\
\hline
\multirow{10}{*}{IMDb (Movie--Director)} & \multirow{2}{*}{Original} & IMDb1 & 0.0979 $\pm$ 0.0050 & 0.7835 $\pm$ 0.0269 & 0.1740 $\pm$ 0.0073 & 0.2604 $\pm$ 0.0071 & 0.4394 $\pm$ 0.0264 & 0.4152 $\pm$ 0.0109 \\
 &  & IMDb3 & 0.0893 $\pm$ 0.0028 & 0.7951 $\pm$ 0.0182 & 0.1605 $\pm$ 0.0042 & 0.1707 $\pm$ 0.0057 & 0.3724 $\pm$ 0.0139 & 0.3430 $\pm$ 0.0072 \\
\cline{2-9}
 & \multirow{2}{*}{\shortstack{Universal Graph\\$\bigcup_{i \in \{1,3\}} \text{IMDb}_i$}} & \multirow{2}{*}{$\bigcup_i \text{IMDb}_i$} & \multirow{2}{*}{0.0985 $\pm$ 0.0056} & \multirow{2}{*}{0.7959 $\pm$ 0.0295} & \multirow{2}{*}{0.1751 $\pm$ 0.0083} & \multirow{2}{*}{0.2576 $\pm$ 0.0023} & \multirow{2}{*}{0.4426 $\pm$ 0.0190} & \multirow{2}{*}{0.4171 $\pm$ 0.0061} \\
 &  &  &  &  &  &  &  &  \\
\cline{2-9}
 & \multirow{2}{*}{Augmentation} & IMDb1 & 0.0972 $\pm$ 0.0003 & 0.7967 $\pm$ 0.0076 & 0.1732 $\pm$ 0.0004 & 0.2580 $\pm$ 0.0091 & 0.4362 $\pm$ 0.0132 & 0.4140 $\pm$ 0.0093 \\
 &  & IMDb3 & 0.0911 $\pm$ 0.0009 & 0.7628 $\pm$ 0.0290 & 0.1628 $\pm$ 0.0010 & 0.1750 $\pm$ 0.0060 & 0.3796 $\pm$ 0.0104 & 0.3478 $\pm$ 0.0041 \\
\cline{2-9}
 & \multirow{2}{*}{{\color{red}Invariant}} & IMDb1 & 0.1020 $\pm$ 0.0066 & 0.7504 $\pm$ 0.0531 & 0.1792 $\pm$ 0.0088 & 0.2608 $\pm$ 0.0045 & 0.4625 $\pm$ 0.0104 & 0.4228 $\pm$ 0.0066 \\
\end{tabular}}
\end{table*}

\begin{table*}[t]
\centering
\caption{CMPNN: link prediction degree of invariance (IMDb (Movie--Director), DBLP, WN18RR). Mean $\pm$ standard deviation over seeds of the pairwise Kendall-$\tau$ {\color{red}{and of the maximum and mean absolute difference of the output probabilities (Max and Mean $|\Delta p|$)}} for each pair of variants; {\color{red}{the Universal Graph maps every variant to a single input graph (their union)}}, so its invariance is trivial.}
\label{tab:cmpnn-lp-invariance}
\adjustbox{scale=0.58,max width=\textwidth}{%
\begin{tabular}{|l|l|l|c|c|c|c|c|}
\noalign{\hrule height 1.2pt}
\textbf{Dataset} & \textbf{Method} & \textbf{Comparison} & \textbf{Kendall-$\tau$} & \textbf{Kendall-$\tau$@1} & \textbf{Kendall-$\tau$@3} & {\color{red}\textbf{Max $|\Delta p|$}} & {\color{red}\textbf{Mean $|\Delta p|$}} \\
\hline
\multirow{10}{*}{IMDb (Movie--Director)} & \multirow{2}{*}{Original} & \multirow{2}{*}{IMDb1 vs. IMDb3} & \multirow{2}{*}{0.7819 $\pm$ 0.0238} & \multirow{2}{*}{0.5066 $\pm$ 0.0189} & \multirow{2}{*}{0.4818 $\pm$ 0.0287} & \multirow{2}{*}{{\color{red}0.7444 $\pm$ 0.0193}} & \multirow{2}{*}{{\color{red}0.0770 $\pm$ 0.0045}} \\
 &  &  &  &  & &  &  \\
\cline{2-8}
 & \multirow{2}{*}{\shortstack{Universal Graph\\$\bigcup_{i \in \{1,3\}} \text{IMDb}_i$}} & \multirow{2}{*}{IMDb1 vs. IMDb3} & \multirow{2}{*}{\shortstack{$1.000 \pm 0.0000$\\(trivial)}} & \multirow{2}{*}{\shortstack{$1.000 \pm 0.0000$\\(trivial)}} & \multirow{2}{*}{\shortstack{$1.000 \pm 0.0000$\\(trivial)}} & \multirow{2}{*}{\shortstack{{\color{red}$0.000 \pm 0.0000$}\\{\color{red}(trivial)}}} & \multirow{2}{*}{\shortstack{{\color{red}$0.000 \pm 0.0000$}\\{\color{red}(trivial)}}} \\
 &  &  &  &  & &  &  \\
\cline{2-8}
 & \multirow{2}{*}{Augmentation} & \multirow{2}{*}{IMDb1 vs. IMDb3} & \multirow{2}{*}{0.7996 $\pm$ 0.0552} & \multirow{2}{*}{0.5459 $\pm$ 0.0508} & \multirow{2}{*}{0.5478 $\pm$ 0.0683} & \multirow{2}{*}{{\color{red}0.7204 $\pm$ 0.0094}} & \multirow{2}{*}{{\color{red}0.0281 $\pm$ 0.0029}} \\
 &  &  &  &  & &  &  \\
\cline{2-8}
 & \multirow{2}{*}{{\color{red}Invariant}} & \multirow{2}{*}{IMDb1 vs. IMDb3} & \multirow{2}{*}{1.0000 $\pm$ 0.0000} & \multirow{2}{*}{1.0000 $\pm$ 0.0000} & \multirow{2}{*}{1.0000 $\pm$ 0.0000} & \multirow{2}{*}{{\color{red}0.0000 $\pm$ 0.0000}} & \multirow{2}{*}{{\color{red}0.0000 $\pm$ 0.0000}} \\
\end{tabular}}
\end{table*}

\begin{table*}[t]
\centering
\caption{CMPNN: link prediction efficiency (IMDb (Movie--Director), DBLP, WN18RR). One row per trained model; mean $\pm$ standard deviation over three seeds. Preprocessing: wall time (s), peak RAM (GiB), and store size (GiB) of building the model's input {\color{red}{(Section~\ref{sec:appendix:metrics})}}.}
\label{tab:cmpnn-lp-efficiency}
\adjustbox{scale=0.58,max width=\textwidth}{%
\begin{tabular}{|l|l|l|c|c|c|c|c|c|c|c|}
\noalign{\hrule height 1.2pt}
\multirow{2}{*}{\textbf{Dataset}} & \multirow{2}{*}{\textbf{Method}} & \multirow{2}{*}{\textbf{Variant}} & \multirow{2}{*}{\textbf{\shortstack{Train\\Time (s)}}} & \multirow{2}{*}{\textbf{Epochs}} & \multirow{2}{*}{\textbf{\shortstack{Parameter\\(MiB)}}} & \multicolumn{2}{c|}{\textbf{Peak GPU (MiB)}} & \multicolumn{3}{c|}{\textbf{Preprocessing}} \\
\cline{7-8} \cline{9-11}
 &  &  &  &  &  & \textbf{Train} & \textbf{Infer.} & \textbf{Time (s)} & \textbf{RAM} & \textbf{Store} \\
\hline
\multirow{9}{*}{IMDb (Movie--Director)} & \multirow{2}{*}{Original} & IMDb1 & 660.61 $\pm$ 239.16 & 12.67 $\pm$ 4.64 & 0.33 $\pm$ 0.00 & 3637.63 $\pm$ 0.00 & 613.21 $\pm$ 0.00 & {\color{red}11.61} & {\color{red}0.76} & {\color{red}$<$0.01} \\
  &  & IMDb3 & 802.61 $\pm$ 50.77 & 15.33 $\pm$ 0.94 & 0.33 $\pm$ 0.00 & 3637.63 $\pm$ 0.00 & 613.22 $\pm$ 0.00 & {\color{red}4.43} & {\color{red}0.76} & {\color{red}$<$0.01} \\
\cline{2-11}
   & \multirow{2}{*}{\shortstack{Universal Graph\\$\bigcup_{i \in \{1,3\}} \text{IMDb}_i$}} & \multirow{2}{*}{$\bigcup_i \text{IMDb}_i$} & \multirow{2}{*}{812.46 $\pm$ 254.59} & \multirow{2}{*}{14.33 $\pm$ 4.50} & \multirow{2}{*}{0.33 $\pm$ 0.00} & \multirow{2}{*}{4235.33 $\pm$ 0.00} & \multirow{2}{*}{665.72 $\pm$ 0.00} & \multirow{2}{*}{{\color{red}5.81}} & \multirow{2}{*}{{\color{red}0.77}} & \multirow{2}{*}{{\color{red}$<$0.01}} \\
 &  &  &  &  &  &  & &  &  &  \\
\cline{2-11}
  & Augmentation & IMDb1,3 & 699.08 $\pm$ 99.16 & 13.33 $\pm$ 1.89 & 0.33 $\pm$ 0.00 & 3640.93 $\pm$ 0.00 & 617.18 $\pm$ 0.00 & {\color{red}16.04} & {\color{red}0.76} & {\color{red}$<$0.01} \\
\cline{2-11}
   & \multirow{2}{*}{{\color{red}Invariant}} & IMDb1 & 764.02 $\pm$ 242.36 & 12.67 $\pm$ 4.03 & 0.33 $\pm$ 0.00 & 4571.96 $\pm$ 0.00 & 695.10 $\pm$ 0.00 & {\color{red}4.65} & {\color{red}0.76} & {\color{red}$<$0.01} \\
\end{tabular}}\end{table*}

\begin{table*}[t]
\centering
\caption{MAGNN: node classification results (IMDb, Freebase, {\color{red}OGBN-MAG}). Mean $\pm$ standard deviation over three seeds.}
\label{tab:magnn-nc-results}
\adjustbox{scale=0.58,max width=\textwidth}{%
\begin{tabular}{|l|l|l|c|c|c|c|c|}
\noalign{\hrule height 1.2pt}
\textbf{Dataset} & \textbf{Method} & \textbf{Variant} & \textbf{Accuracy} & \textbf{Precision} & \textbf{Recall} & \textbf{Micro-F1} & \textbf{Macro-F1} \\
\hline
\multirow{18}{*}{IMDb} & \multirow{4}{*}{Original} & IMDb1 & 0.6248 $\pm$ 0.0073 & 0.6345 $\pm$ 0.0142 & 0.6215 $\pm$ 0.0068 & 0.6248 $\pm$ 0.0073 & 0.6239 $\pm$ 0.0067 \\
 &  & IMDb2 & 0.6272 $\pm$ 0.0065 & 0.6353 $\pm$ 0.0018 & 0.6262 $\pm$ 0.0074 & 0.6272 $\pm$ 0.0065 & 0.6280 $\pm$ 0.0071 \\
 &  & IMDb3 & 0.6192 $\pm$ 0.0015 & 0.6244 $\pm$ 0.0042 & 0.6201 $\pm$ 0.0016 & 0.6192 $\pm$ 0.0015 & 0.6192 $\pm$ 0.0024 \\
 &  & IMDb4 & 0.6168 $\pm$ 0.0176 & 0.6206 $\pm$ 0.0166 & 0.6168 $\pm$ 0.0182 & 0.6168 $\pm$ 0.0176 & 0.6180 $\pm$ 0.0176 \\
\cline{2-8}
 & \multirow{2}{*}{\shortstack{Universal Graph\\$\bigcup_{i \in \{1,2,3,4\}} \text{IMDb}_i$}} & \multirow{2}{*}{$\bigcup_i \text{IMDb}_i$} & \multirow{2}{*}{0.6320 $\pm$ 0.0060} & \multirow{2}{*}{0.6398 $\pm$ 0.0070} & \multirow{2}{*}{0.6300 $\pm$ 0.0065} & \multirow{2}{*}{0.6320 $\pm$ 0.0060} & \multirow{2}{*}{0.6321 $\pm$ 0.0064} \\
 &  &  &  &  &  &  &  \\
\cline{2-8}
 & \multirow{4}{*}{Augmentation} & IMDb1 & 0.6248 $\pm$ 0.0143 & 0.6314 $\pm$ 0.0179 & 0.6240 $\pm$ 0.0146 & 0.6248 $\pm$ 0.0143 & 0.6256 $\pm$ 0.0154 \\
\end{tabular}}
\end{table*}

\begin{table*}[t]
\centering
\caption{MAGNN: node classification degree of invariance (IMDb, Freebase, {\color{red}OGBN-MAG}). Mean $\pm$ standard deviation over seeds of the pairwise Kendall-$\tau$ {\color{red}{and of the maximum and mean absolute difference of the output probabilities (Max and Mean $|\Delta p|$)}} for each pair of variants; {\color{red}{the Universal Graph maps every variant to a single input graph (their union)}}, so its invariance is trivial.}
\label{tab:magnn-nc-invariance}
\adjustbox{scale=0.58,max width=\textwidth}{%
\begin{tabular}{|l|l|l|c|c|c|}
\noalign{\hrule height 1.2pt}
\textbf{Dataset} & \textbf{Method} & \textbf{Comparison} & \textbf{Kendall-$\tau$} & {\color{red}\textbf{Max $|\Delta p|$}} & {\color{red}\textbf{Mean $|\Delta p|$}} \\
\hline
\multirow{30}{*}{IMDb} & \multirow{6}{*}{Original} & IMDb1 vs. IMDb2 & 0.6871 $\pm$ 0.0269 & {\color{red}0.8336 $\pm$ 0.0329} & {\color{red}0.1232 $\pm$ 0.0034} \\
 &  & IMDb1 vs. IMDb3 & 0.6837 $\pm$ 0.0205 & {\color{red}0.9233 $\pm$ 0.0109} & {\color{red}0.1325 $\pm$ 0.0128} \\
 &  & IMDb1 vs. IMDb4 & 0.8033 $\pm$ 0.0787 & {\color{red}0.6077 $\pm$ 0.1910} & {\color{red}0.0777 $\pm$ 0.0308} \\
 &  & IMDb2 vs. IMDb3 & 0.7105 $\pm$ 0.0192 & {\color{red}0.8777 $\pm$ 0.0234} & {\color{red}0.1181 $\pm$ 0.0067} \\
 &  & IMDb2 vs. IMDb4 & 0.7259 $\pm$ 0.0900 & {\color{red}0.7529 $\pm$ 0.0636} & {\color{red}0.1078 $\pm$ 0.0286} \\
 &  & IMDb3 vs. IMDb4 & 0.7108 $\pm$ 0.0226 & {\color{red}0.8897 $\pm$ 0.0238} & {\color{red}0.1270 $\pm$ 0.0170} \\
\cline{2-6}
 & \multirow{6}{*}{\shortstack{Universal Graph\\$\bigcup_{i \in \{1,2,3,4\}} \text{IMDb}_i$}} & IMDb1 vs. IMDb2 & \multirow{6}{*}{\shortstack{$1.000 \pm 0.0000$\\(trivial)}} & \multirow{6}{*}{\shortstack{{\color{red}$0.000 \pm 0.0000$}\\{\color{red}(trivial)}}} & \multirow{6}{*}{\shortstack{{\color{red}$0.000 \pm 0.0000$}\\{\color{red}(trivial)}}} \\
\end{tabular}}
\end{table*}

\begin{table*}[t]
\centering
\caption{MAGNN: node classification efficiency (IMDb, Freebase, {\color{red}OGBN-MAG}). One row per trained model; mean $\pm$ standard deviation over three seeds. Preprocessing: wall time (s), peak RAM (GiB), and store size (GiB) of building the model's input {\color{red}{(Section~\ref{sec:appendix:metrics})}}.}
\label{tab:magnn-nc-efficiency}
\adjustbox{scale=0.58,max width=\textwidth}{%
\begin{tabular}{|l|l|l|c|c|c|c|c|c|c|c|}
\noalign{\hrule height 1.2pt}
\multirow{2}{*}{\textbf{Dataset}} & \multirow{2}{*}{\textbf{Method}} & \multirow{2}{*}{\textbf{Variant}} & \multirow{2}{*}{\textbf{\shortstack{Train\\Time (s)}}} & \multirow{2}{*}{\textbf{Epochs}} & \multirow{2}{*}{\textbf{\shortstack{Parameter\\(MiB)}}} & \multicolumn{2}{c|}{\textbf{Peak GPU (MiB)}} & \multicolumn{3}{c|}{\textbf{Preprocessing}} \\
\cline{7-8} \cline{9-11}
 &  &  &  &  &  & \textbf{Train} & \textbf{Infer.} & \textbf{Time (s)} & \textbf{RAM} & \textbf{Store} \\
\hline
\multirow{15}{*}{IMDb} & \multirow{4}{*}{Original} & IMDb1 & 108.07 $\pm$ 6.36 & 6.33 $\pm$ 0.47 & 3.94 $\pm$ 0.00 & 319.13 $\pm$ 0.16 & 320.10 $\pm$ 0.24 & {\color{red}11.04} & {\color{red}0.88} & {\color{red}0.19} \\
  &  & IMDb2 & 217.29 $\pm$ 24.05 & 10.33 $\pm$ 1.25 & 3.94 $\pm$ 0.00 & 310.50 $\pm$ 0.09 & 311.20 $\pm$ 0.56 & {\color{red}5.40} & {\color{red}0.89} & {\color{red}0.19} \\
  &  & IMDb3 & 178.28 $\pm$ 11.81 & 9.33 $\pm$ 0.47 & 3.94 $\pm$ 0.00 & 311.92 $\pm$ 0.14 & 312.84 $\pm$ 0.06 & {\color{red}5.48} & {\color{red}0.89} & {\color{red}0.19} \\
  &  & IMDb4 & 139.57 $\pm$ 26.21 & 7.33 $\pm$ 1.25 & 3.94 $\pm$ 0.00 & 317.62 $\pm$ 0.16 & 318.20 $\pm$ 0.51 & {\color{red}5.30} & {\color{red}0.88} & {\color{red}0.19} \\
\cline{2-11}
 & \multirow{2}{*}{\shortstack{Universal Graph\\$\bigcup_{i \in \{1,2,3,4\}} \text{IMDb}_i$}} & \multirow{2}{*}{$\bigcup_i \text{IMDb}_i$} & \multirow{2}{*}{242.31 $\pm$ 26.55} & \multirow{2}{*}{8.67 $\pm$ 0.94} & \multirow{2}{*}{3.94 $\pm$ 0.00} & \multirow{2}{*}{320.02 $\pm$ 0.22} & \multirow{2}{*}{319.84 $\pm$ 0.72} & \multirow{2}{*}{{\color{red}5.80}} & \multirow{2}{*}{{\color{red}0.89}} & \multirow{2}{*}{{\color{red}0.19}} \\
 &  &  &  &  &  &  & &  &  &  \\
\end{tabular}}\end{table*}

\begin{table*}[t]
\centering
\caption{MAGNN: link prediction results (IMDb (Movie--Director), DBLP, WN18RR). Mean $\pm$ standard deviation over three seeds.}
\label{tab:magnn-lp-results}
\adjustbox{scale=0.58,max width=\textwidth}{%
\begin{tabular}{|l|l|l|c|c|c|c|c|c|}
\noalign{\hrule height 1.2pt}
\textbf{Dataset} & \textbf{Method} & \textbf{Variant} & \textbf{Precision} & \textbf{Recall} & \textbf{F1} & \textbf{Hits@1} & \textbf{Hits@3} & \textbf{MRR} \\
\hline
\multirow{10}{*}{IMDb (Movie--Director)} & \multirow{2}{*}{Original} & IMDb1 & 0.0867 $\pm$ 0.0012 & 0.7755 $\pm$ 0.0295 & 0.1560 $\pm$ 0.0014 & 0.1077 $\pm$ 0.0068 & 0.2763 $\pm$ 0.0122 & 0.2846 $\pm$ 0.0055 \\
 &  & IMDb3 & 0.0867 $\pm$ 0.0008 & 0.7775 $\pm$ 0.0096 & 0.1560 $\pm$ 0.0011 & 0.1100 $\pm$ 0.0080 & 0.2747 $\pm$ 0.0066 & 0.2852 $\pm$ 0.0037 \\
\cline{2-9}
 & \multirow{2}{*}{\shortstack{Universal Graph\\$\bigcup_{i \in \{1,3\}} \text{IMDb}_i$}} & \multirow{2}{*}{$\bigcup_i \text{IMDb}_i$} & \multirow{2}{*}{0.0873 $\pm$ 0.0009} & \multirow{2}{*}{0.7683 $\pm$ 0.0215} & \multirow{2}{*}{0.1568 $\pm$ 0.0010} & \multirow{2}{*}{0.1172 $\pm$ 0.0076} & \multirow{2}{*}{0.2855 $\pm$ 0.0083} & \multirow{2}{*}{0.2922 $\pm$ 0.0055} \\
 &  &  &  &  &  &  &  &  \\
\cline{2-9}
 & \multirow{2}{*}{Augmentation} & IMDb1 & 0.0874 $\pm$ 0.0007 & 0.7751 $\pm$ 0.0167 & 0.1571 $\pm$ 0.0015 & 0.1089 $\pm$ 0.0043 & 0.2751 $\pm$ 0.0117 & 0.2850 $\pm$ 0.0043 \\
 &  & IMDb3 & 0.0875 $\pm$ 0.0007 & 0.7751 $\pm$ 0.0167 & 0.1572 $\pm$ 0.0014 & 0.1089 $\pm$ 0.0043 & 0.2751 $\pm$ 0.0117 & 0.2847 $\pm$ 0.0042 \\
\cline{2-9}
 & \multirow{2}{*}{\shortstack{Invariant\\+ Union}} & IMDb1 & 0.0822 $\pm$ 0.0008 & 0.7500 $\pm$ 0.0142 & 0.1481 $\pm$ 0.0011 & 0.1085 $\pm$ 0.0031 & 0.2727 $\pm$ 0.0096 & 0.2845 $\pm$ 0.0045 \\
\end{tabular}}
\end{table*}

\begin{table*}[t]
\centering
\caption{MAGNN: link prediction degree of invariance (IMDb (Movie--Director), DBLP, WN18RR). Mean $\pm$ standard deviation over seeds of the pairwise Kendall-$\tau$ {\color{red}{and of the maximum and mean absolute difference of the output probabilities (Max and Mean $|\Delta p|$)}} for each pair of variants; {\color{red}{the Universal Graph maps every variant to a single input graph (their union)}}, so its invariance is trivial.}
\label{tab:magnn-lp-invariance}
\adjustbox{scale=0.58,max width=\textwidth}{%
\begin{tabular}{|l|l|l|c|c|c|c|c|}
\noalign{\hrule height 1.2pt}
\textbf{Dataset} & \textbf{Method} & \textbf{Comparison} & \textbf{Kendall-$\tau$} & \textbf{Kendall-$\tau$@1} & \textbf{Kendall-$\tau$@3} & {\color{red}\textbf{Max $|\Delta p|$}} & {\color{red}\textbf{Mean $|\Delta p|$}} \\
\hline
\multirow{10}{*}{IMDb (Movie--Director)} & \multirow{2}{*}{Original} & \multirow{2}{*}{IMDb1 vs. IMDb3} & \multirow{2}{*}{0.7646 $\pm$ 0.0227} & \multirow{2}{*}{0.4620 $\pm$ 0.0306} & \multirow{2}{*}{0.5805 $\pm$ 0.0507} & \multirow{2}{*}{{\color{red}0.4759 $\pm$ 0.0117}} & \multirow{2}{*}{{\color{red}0.0590 $\pm$ 0.0125}} \\
 &  &  &  &  & &  &  \\
\cline{2-8}
 & \multirow{2}{*}{\shortstack{Universal Graph\\$\bigcup_{i \in \{1,3\}} \text{IMDb}_i$}} & \multirow{2}{*}{IMDb1 vs. IMDb3} & \multirow{2}{*}{\shortstack{$1.000 \pm 0.0000$\\(trivial)}} & \multirow{2}{*}{\shortstack{$1.000 \pm 0.0000$\\(trivial)}} & \multirow{2}{*}{\shortstack{$1.000 \pm 0.0000$\\(trivial)}} & \multirow{2}{*}{\shortstack{{\color{red}$0.000 \pm 0.0000$}\\{\color{red}(trivial)}}} & \multirow{2}{*}{\shortstack{{\color{red}$0.000 \pm 0.0000$}\\{\color{red}(trivial)}}} \\
 &  &  &  &  & &  &  \\
\cline{2-8}
 & \multirow{2}{*}{Augmentation} & \multirow{2}{*}{IMDb1 vs. IMDb3} & \multirow{2}{*}{0.9972 $\pm$ 0.0039} & \multirow{2}{*}{1.0000 $\pm$ 0.0000} & \multirow{2}{*}{0.9940 $\pm$ 0.0085} & \multirow{2}{*}{{\color{red}0.0252 $\pm$ 0.0356}} & \multirow{2}{*}{{\color{red}0.0016 $\pm$ 0.0023}} \\
 &  &  &  &  & &  &  \\
\cline{2-8}
 & \multirow{2}{*}{\shortstack{Invariant\\+ Union}} & \multirow{2}{*}{IMDb1 vs. IMDb3} & \multirow{2}{*}{1.0000 $\pm$ 0.0000} & \multirow{2}{*}{1.0000 $\pm$ 0.0000} & \multirow{2}{*}{1.0000 $\pm$ 0.0000} & \multirow{2}{*}{{\color{red}0.0000 $\pm$ 0.0000}} & \multirow{2}{*}{{\color{red}0.0000 $\pm$ 0.0000}} \\
\end{tabular}}
\end{table*}

\begin{table*}[t]
\centering
\caption{MAGNN: link prediction efficiency (IMDb (Movie--Director), DBLP, WN18RR). One row per trained model; mean $\pm$ standard deviation over three seeds. Preprocessing: wall time (s), peak RAM (GiB), and store size (GiB) of building the model's input {\color{red}{(Section~\ref{sec:appendix:metrics})}}.}
\label{tab:magnn-lp-efficiency}
\adjustbox{scale=0.58,max width=\textwidth}{%
\begin{tabular}{|l|l|l|c|c|c|c|c|c|c|c|}
\noalign{\hrule height 1.2pt}
\multirow{2}{*}{\textbf{Dataset}} & \multirow{2}{*}{\textbf{Method}} & \multirow{2}{*}{\textbf{Variant}} & \multirow{2}{*}{\textbf{\shortstack{Train\\Time (s)}}} & \multirow{2}{*}{\textbf{Epochs}} & \multirow{2}{*}{\textbf{\shortstack{Parameter\\(MiB)}}} & \multicolumn{2}{c|}{\textbf{Peak GPU (MiB)}} & \multicolumn{3}{c|}{\textbf{Preprocessing}} \\
\cline{7-8} \cline{9-11}
 &  &  &  &  &  & \textbf{Train} & \textbf{Infer.} & \textbf{Time (s)} & \textbf{RAM} & \textbf{Store} \\
\hline
\multirow{9}{*}{IMDb (Movie--Director)} & \multirow{2}{*}{Original} & IMDb1 & 1026.61 $\pm$ 117.68 & 26.67 $\pm$ 3.30 & 6.00 $\pm$ 0.00 & 2627.84 $\pm$ 29.70 & 1260.06 $\pm$ 0.35 & {\color{red}5.26} & {\color{red}0.89} & {\color{red}0.19} \\
  &  & IMDb3 & 762.92 $\pm$ 124.22 & 19.00 $\pm$ 3.27 & 6.00 $\pm$ 0.00 & 2595.40 $\pm$ 25.85 & 1258.39 $\pm$ 0.76 & {\color{red}5.86} & {\color{red}0.89} & {\color{red}0.19} \\
\cline{2-11}
 & \multirow{2}{*}{\shortstack{Universal Graph\\$\bigcup_{i \in \{1,3\}} \text{IMDb}_i$}} & \multirow{2}{*}{$\bigcup_i \text{IMDb}_i$} & \multirow{2}{*}{1351.86 $\pm$ 383.20} & \multirow{2}{*}{28.33 $\pm$ 7.76} & \multirow{2}{*}{6.00 $\pm$ 0.00} & \multirow{2}{*}{2963.13 $\pm$ 29.24} & \multirow{2}{*}{1350.82 $\pm$ 0.54} & \multirow{2}{*}{{\color{red}5.69}} & \multirow{2}{*}{{\color{red}0.89}} & \multirow{2}{*}{{\color{red}0.19}} \\
 &  &  &  &  &  &  & &  &  &  \\
\cline{2-11}
  & Augmentation & IMDb1,3 & 817.43 $\pm$ 181.02 & 19.33 $\pm$ 4.11 & 6.00 $\pm$ 0.00 & 2597.52 $\pm$ 9.79 & 1261.78 $\pm$ 0.89 & {\color{red}11.12} & {\color{red}0.89} & {\color{red}0.38} \\
\cline{2-11}
 & \multirow{2}{*}{\shortstack{Invariant\\+ Union}} & IMDb1 & 1008.42 $\pm$ 49.78 & 12.33 $\pm$ 0.47 & 6.02 $\pm$ 0.00 & 4599.08 $\pm$ 12.44 & 1685.47 $\pm$ 0.43 & {\color{red}6.39} & {\color{red}0.93} & {\color{red}0.21} \\
\end{tabular}}\end{table*}

\begin{table*}[t]
\centering
\caption{SeHGNN: node classification results (IMDb, Freebase, {\color{red}OGBN-MAG}). Mean $\pm$ standard deviation over three seeds.}
\label{tab:sehgnn-nc-results}
\adjustbox{scale=0.58,max width=\textwidth}{%
\begin{tabular}{|l|l|l|c|c|c|c|c|}
\noalign{\hrule height 1.2pt}
\textbf{Dataset} & \textbf{Method} & \textbf{Variant} & \textbf{Accuracy} & \textbf{Precision} & \textbf{Recall} & \textbf{Micro-F1} & \textbf{Macro-F1} \\
\hline
\multirow{14}{*}{IMDb} & \multirow{4}{*}{Original} & IMDb1 & 0.6336 $\pm$ 0.0039 & 0.6335 $\pm$ 0.0038 & 0.6352 $\pm$ 0.0028 & 0.6336 $\pm$ 0.0039 & 0.6339 $\pm$ 0.0031 \\
 &  & IMDb2 & 0.6388 $\pm$ 0.0157 & 0.6453 $\pm$ 0.0143 & 0.6369 $\pm$ 0.0170 & 0.6388 $\pm$ 0.0157 & 0.6380 $\pm$ 0.0172 \\
 &  & IMDb3 & 0.6356 $\pm$ 0.0187 & 0.6417 $\pm$ 0.0165 & 0.6341 $\pm$ 0.0201 & 0.6356 $\pm$ 0.0187 & 0.6358 $\pm$ 0.0204 \\
 &  & IMDb4 & 0.6455 $\pm$ 0.0189 & 0.6473 $\pm$ 0.0206 & 0.6465 $\pm$ 0.0182 & 0.6455 $\pm$ 0.0189 & 0.6461 $\pm$ 0.0197 \\
\cline{2-8}
 & \multirow{2}{*}{\shortstack{Universal Graph\\$\bigcup_{i \in \{1,2,3,4\}} \text{IMDb}_i$}} & \multirow{2}{*}{$\bigcup_i \text{IMDb}_i$} & \multirow{2}{*}{0.6431 $\pm$ 0.0039} & \multirow{2}{*}{0.6456 $\pm$ 0.0052} & \multirow{2}{*}{0.6433 $\pm$ 0.0026} & \multirow{2}{*}{0.6431 $\pm$ 0.0039} & \multirow{2}{*}{0.6435 $\pm$ 0.0037} \\
 &  &  &  &  &  &  &  \\
\cline{2-8}
 & \multirow{4}{*}{Augmentation} & IMDb1 & 0.6256 $\pm$ 0.0134 & 0.6268 $\pm$ 0.0127 & 0.6263 $\pm$ 0.0144 & 0.6256 $\pm$ 0.0134 & 0.6255 $\pm$ 0.0150 \\
\end{tabular}}
\end{table*}

\begin{table*}[t]
\centering
\caption{SeHGNN: node classification degree of invariance (IMDb, Freebase, {\color{red}OGBN-MAG}). Mean $\pm$ standard deviation over seeds of the pairwise Kendall-$\tau$ {\color{red}{and of the maximum and mean absolute difference of the output probabilities (Max and Mean $|\Delta p|$)}} for each pair of variants; {\color{red}{the Universal Graph maps every variant to a single input graph (their union)}}, so its invariance is trivial.}
\label{tab:sehgnn-nc-invariance}
\adjustbox{scale=0.58,max width=\textwidth}{%
\begin{tabular}{|l|l|l|c|c|c|}
\noalign{\hrule height 1.2pt}
\textbf{Dataset} & \textbf{Method} & \textbf{Comparison} & \textbf{Kendall-$\tau$} & {\color{red}\textbf{Max $|\Delta p|$}} & {\color{red}\textbf{Mean $|\Delta p|$}} \\
\hline
\multirow{24}{*}{IMDb} & \multirow{6}{*}{Original} & IMDb1 vs. IMDb2 & 0.6653 $\pm$ 0.0496 & {\color{red}0.7492 $\pm$ 0.0006} & {\color{red}0.1082 $\pm$ 0.0127} \\
 &  & IMDb1 vs. IMDb3 & 0.6334 $\pm$ 0.0473 & {\color{red}0.7480 $\pm$ 0.0011} & {\color{red}0.1190 $\pm$ 0.0176} \\
 &  & IMDb1 vs. IMDb4 & 0.6433 $\pm$ 0.0395 & {\color{red}0.7496 $\pm$ 0.0002} & {\color{red}0.1157 $\pm$ 0.0164} \\
 &  & IMDb2 vs. IMDb3 & 0.6007 $\pm$ 0.0368 & {\color{red}0.7484 $\pm$ 0.0006} & {\color{red}0.1282 $\pm$ 0.0123} \\
 &  & IMDb2 vs. IMDb4 & 0.5978 $\pm$ 0.0304 & {\color{red}0.7495 $\pm$ 0.0002} & {\color{red}0.1305 $\pm$ 0.0085} \\
 &  & IMDb3 vs. IMDb4 & 0.7382 $\pm$ 0.0301 & {\color{red}0.7451 $\pm$ 0.0030} & {\color{red}0.0824 $\pm$ 0.0070} \\
\cline{2-6}
 & \multirow{6}{*}{\shortstack{Universal Graph\\$\bigcup_{i \in \{1,2,3,4\}} \text{IMDb}_i$}} & IMDb1 vs. IMDb2 & \multirow{6}{*}{\shortstack{$1.000 \pm 0.0000$\\(trivial)}} & \multirow{6}{*}{\shortstack{{\color{red}$0.000 \pm 0.0000$}\\{\color{red}(trivial)}}} & \multirow{6}{*}{\shortstack{{\color{red}$0.000 \pm 0.0000$}\\{\color{red}(trivial)}}} \\
\end{tabular}}
\end{table*}

\begin{table*}[t]
\centering
\caption{SeHGNN: node classification efficiency (IMDb, Freebase, {\color{red}OGBN-MAG}). One row per trained model; mean $\pm$ standard deviation over three seeds. Preprocessing: wall time (s), peak RAM (GiB), and store size (GiB) of building the model's input {\color{red}{(Section~\ref{sec:appendix:metrics})}}.}
\label{tab:sehgnn-nc-efficiency}
\adjustbox{scale=0.58,max width=\textwidth}{%
\begin{tabular}{|l|l|l|c|c|c|c|c|c|c|c|}
\noalign{\hrule height 1.2pt}
\multirow{2}{*}{\textbf{Dataset}} & \multirow{2}{*}{\textbf{Method}} & \multirow{2}{*}{\textbf{Variant}} & \multirow{2}{*}{\textbf{\shortstack{Train\\Time (s)}}} & \multirow{2}{*}{\textbf{Epochs}} & \multirow{2}{*}{\textbf{\shortstack{Parameter\\(MiB)}}} & \multicolumn{2}{c|}{\textbf{Peak GPU (MiB)}} & \multicolumn{3}{c|}{\textbf{Preprocessing}} \\
\cline{7-8} \cline{9-11}
 &  &  &  &  &  & \textbf{Train} & \textbf{Infer.} & \textbf{Time (s)} & \textbf{RAM} & \textbf{Store} \\
\hline
\multirow{11}{*}{IMDb} & \multirow{4}{*}{Original} & IMDb1 & 111.34 $\pm$ 8.53 & 95.67 $\pm$ 7.59 & 217.72 $\pm$ 0.00 & 7560.26 $\pm$ 0.00 & 4054.34 $\pm$ 0.38 & {\color{red}15.68} & {\color{red}1.15} & {\color{red}0.22} \\
  &  & IMDb2 & 74.05 $\pm$ 17.27 & 101.67 $\pm$ 25.49 & 139.35 $\pm$ 0.00 & 4587.53 $\pm$ 0.00 & 2627.56 $\pm$ 0.46 & {\color{red}6.40} & {\color{red}1.04} & {\color{red}0.18} \\
  &  & IMDb3 & 75.57 $\pm$ 6.09 & 84.00 $\pm$ 7.48 & 169.50 $\pm$ 0.00 & 5718.25 $\pm$ 0.00 & 3150.51 $\pm$ 0.00 & {\color{red}8.33} & {\color{red}1.04} & {\color{red}0.19} \\
  &  & IMDb4 & 76.55 $\pm$ 4.10 & 86.67 $\pm$ 5.56 & 169.50 $\pm$ 0.00 & 5716.87 $\pm$ 0.00 & 3151.04 $\pm$ 0.41 & {\color{red}13.19} & {\color{red}1.09} & {\color{red}0.21} \\
\cline{2-11}
 & \multirow{2}{*}{\shortstack{Universal Graph\\$\bigcup_{i \in \{1,2,3,4\}} \text{IMDb}_i$}} & \multirow{2}{*}{$\bigcup_i \text{IMDb}_i$} & \multirow{2}{*}{210.09 $\pm$ 18.07} & \multirow{2}{*}{87.00 $\pm$ 7.79} & \multirow{2}{*}{428.60 $\pm$ 0.00} & \multirow{2}{*}{16839.21 $\pm$ 0.00} & \multirow{2}{*}{9336.17 $\pm$ 0.74} & \multirow{2}{*}{{\color{red}25.51}} & \multirow{2}{*}{{\color{red}1.25}} & \multirow{2}{*}{{\color{red}0.26}} \\
 &  &  &  &  &  &  & &  &  &  \\
\end{tabular}}\end{table*}

\begin{table*}[t]
\centering
\caption{PAIN: node classification results (IMDb, Freebase, {\color{red}OGBN-MAG}). Mean $\pm$ standard deviation over three seeds.}
\label{tab:pain-nc-results}
\adjustbox{scale=0.58,max width=\textwidth}{%
\begin{tabular}{|l|l|l|c|c|c|c|c|}
\noalign{\hrule height 1.2pt}
\textbf{Dataset} & \textbf{Method} & \textbf{Variant} & \textbf{Accuracy} & \textbf{Precision} & \textbf{Recall} & \textbf{Micro-F1} & \textbf{Macro-F1} \\
\hline
\multirow{18}{*}{IMDb} & \multirow{4}{*}{Original} & IMDb1 & 0.5670 $\pm$ 0.0054 & 0.5744 $\pm$ 0.0132 & 0.5660 $\pm$ 0.0061 & 0.5670 $\pm$ 0.0054 & 0.5667 $\pm$ 0.0049 \\
 &  & IMDb2 & 0.5538 $\pm$ 0.0026 & 0.5594 $\pm$ 0.0015 & 0.5547 $\pm$ 0.0039 & 0.5538 $\pm$ 0.0026 & 0.5547 $\pm$ 0.0027 \\
 &  & IMDb3 & 0.5594 $\pm$ 0.0039 & 0.5645 $\pm$ 0.0052 & 0.5607 $\pm$ 0.0036 & 0.5594 $\pm$ 0.0039 & 0.5602 $\pm$ 0.0040 \\
 &  & IMDb4 & 0.5670 $\pm$ 0.0078 & 0.5679 $\pm$ 0.0078 & 0.5705 $\pm$ 0.0081 & 0.5670 $\pm$ 0.0078 & 0.5676 $\pm$ 0.0084 \\
\cline{2-8}
 & \multirow{2}{*}{\shortstack{Universal Graph\\$\bigcup_{i \in \{1,2,3,4\}} \text{IMDb}_i$}} & \multirow{2}{*}{$\bigcup_i \text{IMDb}_i$} & \multirow{2}{*}{0.5813 $\pm$ 0.0083} & \multirow{2}{*}{0.5831 $\pm$ 0.0081} & \multirow{2}{*}{0.5822 $\pm$ 0.0128} & \multirow{2}{*}{0.5813 $\pm$ 0.0083} & \multirow{2}{*}{0.5809 $\pm$ 0.0106} \\
 &  &  &  &  &  &  &  \\
\cline{2-8}
 & \multirow{4}{*}{Augmentation} & IMDb1 & 0.5690 $\pm$ 0.0044 & 0.5746 $\pm$ 0.0064 & 0.5675 $\pm$ 0.0032 & 0.5690 $\pm$ 0.0044 & 0.5683 $\pm$ 0.0059 \\
\end{tabular}}
\end{table*}

\begin{table*}[t]
\centering
\caption{PAIN: node classification degree of invariance (IMDb, Freebase, {\color{red}OGBN-MAG}). Mean $\pm$ standard deviation over seeds of the pairwise Kendall-$\tau$ {\color{red}{and of the maximum and mean absolute difference of the output probabilities (Max and Mean $|\Delta p|$)}} for each pair of variants; {\color{red}{the Universal Graph maps every variant to a single input graph (their union)}}, so its invariance is trivial.}
\label{tab:pain-nc-invariance}
\adjustbox{scale=0.58,max width=\textwidth}{%
\begin{tabular}{|l|l|l|c|c|c|}
\noalign{\hrule height 1.2pt}
\textbf{Dataset} & \textbf{Method} & \textbf{Comparison} & \textbf{Kendall-$\tau$} & {\color{red}\textbf{Max $|\Delta p|$}} & {\color{red}\textbf{Mean $|\Delta p|$}} \\
\hline
\multirow{30}{*}{IMDb} & \multirow{6}{*}{Original} & IMDb1 vs. IMDb2 & 0.7270 $\pm$ 0.0670 & {\color{red}0.9877 $\pm$ 0.0089} & {\color{red}0.1070 $\pm$ 0.0012} \\
 &  & IMDb1 vs. IMDb3 & 0.7156 $\pm$ 0.0156 & {\color{red}0.9741 $\pm$ 0.0274} & {\color{red}0.1084 $\pm$ 0.0082} \\
 &  & IMDb1 vs. IMDb4 & 0.7618 $\pm$ 0.0508 & {\color{red}0.9838 $\pm$ 0.0053} & {\color{red}0.0793 $\pm$ 0.0170} \\
 &  & IMDb2 vs. IMDb3 & 0.7834 $\pm$ 0.0496 & {\color{red}0.8644 $\pm$ 0.0423} & {\color{red}0.0727 $\pm$ 0.0196} \\
 &  & IMDb2 vs. IMDb4 & 0.7440 $\pm$ 0.0521 & {\color{red}0.9399 $\pm$ 0.0329} & {\color{red}0.0858 $\pm$ 0.0065} \\
 &  & IMDb3 vs. IMDb4 & 0.7586 $\pm$ 0.0291 & {\color{red}0.9301 $\pm$ 0.0228} & {\color{red}0.0848 $\pm$ 0.0061} \\
\cline{2-6}
 & \multirow{6}{*}{\shortstack{Universal Graph\\$\bigcup_{i \in \{1,2,3,4\}} \text{IMDb}_i$}} & IMDb1 vs. IMDb2 & \multirow{6}{*}{\shortstack{$1.000 \pm 0.0000$\\(trivial)}} & \multirow{6}{*}{\shortstack{{\color{red}$0.000 \pm 0.0000$}\\{\color{red}(trivial)}}} & \multirow{6}{*}{\shortstack{{\color{red}$0.000 \pm 0.0000$}\\{\color{red}(trivial)}}} \\
\end{tabular}}
\end{table*}

\begin{table*}[t]
\centering
\caption{PAIN: node classification efficiency (IMDb, Freebase, {\color{red}OGBN-MAG}). One row per trained model; mean $\pm$ standard deviation over three seeds. Augmentation epochs count variant-epochs. Preprocessing: wall time (s), peak RAM (GiB), and store size (GiB) of building the model's input {\color{red}{(Section~\ref{sec:appendix:metrics})}}.}
\label{tab:pain-nc-efficiency}
\adjustbox{scale=0.58,max width=\textwidth}{%
\begin{tabular}{|l|l|l|c|c|c|c|c|c|c|c|}
\noalign{\hrule height 1.2pt}
\multirow{2}{*}{\textbf{Dataset}} & \multirow{2}{*}{\textbf{Method}} & \multirow{2}{*}{\textbf{Variant}} & \multirow{2}{*}{\textbf{\shortstack{Train\\Time (s)}}} & \multirow{2}{*}{\textbf{Epochs}} & \multirow{2}{*}{\textbf{\shortstack{Parameter\\(MiB)}}} & \multicolumn{2}{c|}{\textbf{Peak GPU (MiB)}} & \multicolumn{3}{c|}{\textbf{Preprocessing}} \\
\cline{7-8} \cline{9-11}
 &  &  &  &  &  & \textbf{Train} & \textbf{Infer.} & \textbf{Time (s)} & \textbf{RAM} & \textbf{Store} \\
\hline
\multirow{15}{*}{IMDb} & \multirow{4}{*}{Original} & IMDb1 & 2682.83 $\pm$ 480.09 & 104.00 $\pm$ 19.03 & 3.18 $\pm$ 0.00 & 6050.09 $\pm$ 0.00 & 3850.81 $\pm$ 0.00 & {\color{red}63.89} & {\color{red}1.76} & {\color{red}1.26} \\
  &  & IMDb2 & 894.90 $\pm$ 73.06 & 95.67 $\pm$ 8.01 & 3.18 $\pm$ 0.00 & 5946.01 $\pm$ 0.00 & 3823.70 $\pm$ 0.00 & {\color{red}23.13} & {\color{red}1.07} & {\color{red}0.56} \\
  &  & IMDb3 & 1129.47 $\pm$ 40.07 & 88.67 $\pm$ 3.09 & 3.18 $\pm$ 0.00 & 6014.74 $\pm$ 0.00 & 3854.88 $\pm$ 0.00 & {\color{red}29.15} & {\color{red}1.20} & {\color{red}0.71} \\
  &  & IMDb4 & 2149.16 $\pm$ 190.42 & 102.33 $\pm$ 8.65 & 3.18 $\pm$ 0.00 & 6032.84 $\pm$ 0.00 & 3852.23 $\pm$ 0.00 & {\color{red}46.62} & {\color{red}1.56} & {\color{red}1.06} \\
\cline{2-11}
 & \multirow{2}{*}{\shortstack{Universal Graph\\$\bigcup_{i \in \{1,2,3,4\}} \text{IMDb}_i$}} & \multirow{2}{*}{$\bigcup_i \text{IMDb}_i$} & \multirow{2}{*}{2938.44 $\pm$ 573.83} & \multirow{2}{*}{82.33 $\pm$ 15.54} & \multirow{2}{*}{3.18 $\pm$ 0.00} & \multirow{2}{*}{6043.38 $\pm$ 0.00} & \multirow{2}{*}{3846.70 $\pm$ 0.00} & \multirow{2}{*}{{\color{red}85.31}} & \multirow{2}{*}{{\color{red}2.19}} & \multirow{2}{*}{{\color{red}1.68}} \\
 &  &  &  &  &  &  & &  &  &  \\
\end{tabular}}\end{table*}

\begin{table*}[t]
\centering
\caption{PathNet: node classification results (IMDb, Freebase, {\color{red}OGBN-MAG}). Mean $\pm$ standard deviation over three seeds.}
\label{tab:pathnet-nc-results}
\adjustbox{scale=0.58,max width=\textwidth}{%
\begin{tabular}{|l|l|l|c|c|c|c|c|}
\noalign{\hrule height 1.2pt}
\textbf{Dataset} & \textbf{Method} & \textbf{Variant} & \textbf{Accuracy} & \textbf{Precision} & \textbf{Recall} & \textbf{Micro-F1} & \textbf{Macro-F1} \\
\hline
\multirow{18}{*}{IMDb} & \multirow{4}{*}{Original} & IMDb1 & 0.6009 $\pm$ 0.0030 & 0.6041 $\pm$ 0.0014 & 0.6030 $\pm$ 0.0055 & 0.6009 $\pm$ 0.0030 & 0.6019 $\pm$ 0.0031 \\
 &  & IMDb2 & 0.5993 $\pm$ 0.0043 & 0.6056 $\pm$ 0.0061 & 0.6000 $\pm$ 0.0029 & 0.5993 $\pm$ 0.0043 & 0.6013 $\pm$ 0.0049 \\
 &  & IMDb3 & 0.5957 $\pm$ 0.0078 & 0.6012 $\pm$ 0.0055 & 0.5963 $\pm$ 0.0100 & 0.5957 $\pm$ 0.0078 & 0.5969 $\pm$ 0.0071 \\
 &  & IMDb4 & 0.6005 $\pm$ 0.0049 & 0.6045 $\pm$ 0.0010 & 0.6023 $\pm$ 0.0076 & 0.6005 $\pm$ 0.0049 & 0.6016 $\pm$ 0.0034 \\
\cline{2-8}
 & \multirow{2}{*}{\shortstack{Universal Graph\\$\bigcup_{i \in \{1,2,3,4\}} \text{IMDb}_i$}} & \multirow{2}{*}{$\bigcup_i \text{IMDb}_i$} & \multirow{2}{*}{0.5929 $\pm$ 0.0118} & \multirow{2}{*}{0.5974 $\pm$ 0.0131} & \multirow{2}{*}{0.5929 $\pm$ 0.0111} & \multirow{2}{*}{0.5929 $\pm$ 0.0118} & \multirow{2}{*}{0.5932 $\pm$ 0.0126} \\
 &  &  &  &  &  &  &  \\
\cline{2-8}
 & \multirow{4}{*}{Augmentation} & IMDb1 & 0.6005 $\pm$ 0.0117 & 0.6082 $\pm$ 0.0109 & 0.6011 $\pm$ 0.0127 & 0.6005 $\pm$ 0.0117 & 0.6033 $\pm$ 0.0119 \\
\end{tabular}}
\end{table*}

\begin{table*}[t]
\centering
\caption{PathNet: node classification degree of invariance (IMDb, Freebase, {\color{red}OGBN-MAG}). Mean $\pm$ standard deviation over seeds of the pairwise Kendall-$\tau$ {\color{red}{and of the maximum and mean absolute difference of the output probabilities (Max and Mean $|\Delta p|$)}} for each pair of variants; {\color{red}{the Universal Graph maps every variant to a single input graph (their union)}}, so its invariance is trivial.}
\label{tab:pathnet-nc-invariance}
\adjustbox{scale=0.58,max width=\textwidth}{%
\begin{tabular}{|l|l|l|c|c|c|}
\noalign{\hrule height 1.2pt}
\textbf{Dataset} & \textbf{Method} & \textbf{Comparison} & \textbf{Kendall-$\tau$} & {\color{red}\textbf{Max $|\Delta p|$}} & {\color{red}\textbf{Mean $|\Delta p|$}} \\
\hline
\multirow{30}{*}{IMDb} & \multirow{6}{*}{Original} & IMDb1 vs. IMDb2 & 0.8743 $\pm$ 0.0029 & {\color{red}0.5742 $\pm$ 0.0540} & {\color{red}0.0786 $\pm$ 0.0103} \\
 &  & IMDb1 vs. IMDb3 & 0.8131 $\pm$ 0.1721 & {\color{red}0.4547 $\pm$ 0.3131} & {\color{red}0.0674 $\pm$ 0.0519} \\
 &  & IMDb1 vs. IMDb4 & 0.9232 $\pm$ 0.0430 & {\color{red}0.4291 $\pm$ 0.1351} & {\color{red}0.0422 $\pm$ 0.0185} \\
 &  & IMDb2 vs. IMDb3 & 0.7985 $\pm$ 0.1615 & {\color{red}0.5462 $\pm$ 0.2164} & {\color{red}0.0920 $\pm$ 0.0552} \\
 &  & IMDb2 vs. IMDb4 & 0.8830 $\pm$ 0.0491 & {\color{red}0.5629 $\pm$ 0.2362} & {\color{red}0.0697 $\pm$ 0.0337} \\
 &  & IMDb3 vs. IMDb4 & 0.8554 $\pm$ 0.1821 & {\color{red}0.3758 $\pm$ 0.3207} & {\color{red}0.0520 $\pm$ 0.0535} \\
\cline{2-6}
 & \multirow{6}{*}{\shortstack{Universal Graph\\$\bigcup_{i \in \{1,2,3,4\}} \text{IMDb}_i$}} & IMDb1 vs. IMDb2 & \multirow{6}{*}{\shortstack{$1.000 \pm 0.0000$\\(trivial)}} & \multirow{6}{*}{\shortstack{{\color{red}$0.000 \pm 0.0000$}\\{\color{red}(trivial)}}} & \multirow{6}{*}{\shortstack{{\color{red}$0.000 \pm 0.0000$}\\{\color{red}(trivial)}}} \\
\end{tabular}}
\end{table*}

\begin{table*}[t]
\centering
\caption{PathNet: node classification efficiency (IMDb, Freebase, {\color{red}OGBN-MAG}). One row per trained model; mean $\pm$ standard deviation over three seeds. Augmentation epochs count variant-epochs. Preprocessing: wall time (s), peak RAM (GiB), and store size (GiB) of building the model's input {\color{red}{(Section~\ref{sec:appendix:metrics})}}.}
\label{tab:pathnet-nc-efficiency}
\adjustbox{scale=0.58,max width=\textwidth}{%
\begin{tabular}{|l|l|l|c|c|c|c|c|c|c|c|}
\noalign{\hrule height 1.2pt}
\multirow{2}{*}{\textbf{Dataset}} & \multirow{2}{*}{\textbf{Method}} & \multirow{2}{*}{\textbf{Variant}} & \multirow{2}{*}{\textbf{\shortstack{Train\\Time (s)}}} & \multirow{2}{*}{\textbf{Epochs}} & \multirow{2}{*}{\textbf{\shortstack{Parameter\\(MiB)}}} & \multicolumn{2}{c|}{\textbf{Peak GPU (MiB)}} & \multicolumn{3}{c|}{\textbf{Preprocessing}} \\
\cline{7-8} \cline{9-11}
 &  &  &  &  &  & \textbf{Train} & \textbf{Infer.} & \textbf{Time (s)} & \textbf{RAM} & \textbf{Store} \\
\hline
\multirow{15}{*}{IMDb} & \multirow{4}{*}{Original} & IMDb1 & 332.53 $\pm$ 0.91 & 1000.00 $\pm$ 0.00 & 0.93 $\pm$ 0.00 & 6709.32 $\pm$ 0.00 & 5518.99 $\pm$ 0.00 & {\color{red}1.91} & {\color{red}0.80} & {\color{red}0.02} \\
   &  & IMDb2 & 319.24 $\pm$ 1.77 & 1000.00 $\pm$ 0.00 & 0.93 $\pm$ 0.00 & 6709.32 $\pm$ 0.00 & 5518.99 $\pm$ 0.00 & {\color{red}2.09} & {\color{red}0.80} & {\color{red}0.02} \\
   &  & IMDb3 & 326.32 $\pm$ 0.84 & 1000.00 $\pm$ 0.00 & 0.93 $\pm$ 0.00 & 6709.32 $\pm$ 0.00 & 5518.99 $\pm$ 0.00 & {\color{red}1.74} & {\color{red}0.80} & {\color{red}0.02} \\
   &  & IMDb4 & 330.74 $\pm$ 0.55 & 1000.00 $\pm$ 0.00 & 0.93 $\pm$ 0.00 & 6709.32 $\pm$ 0.00 & 5518.99 $\pm$ 0.00 & {\color{red}2.08} & {\color{red}0.80} & {\color{red}0.02} \\
\cline{2-11}
    & \multirow{2}{*}{\shortstack{Universal Graph\\$\bigcup_{i \in \{1,2,3,4\}} \text{IMDb}_i$}} & \multirow{2}{*}{$\bigcup_i \text{IMDb}_i$} & \multirow{2}{*}{337.50 $\pm$ 0.70} & \multirow{2}{*}{1000.00 $\pm$ 0.00} & \multirow{2}{*}{0.93 $\pm$ 0.00} & \multirow{2}{*}{6709.32 $\pm$ 0.00} & \multirow{2}{*}{5518.99 $\pm$ 0.00} & \multirow{2}{*}{{\color{red}2.83}} & \multirow{2}{*}{{\color{red}0.81}} & \multirow{2}{*}{{\color{red}0.02}} \\
 &  &  &  &  &  &  & &  &  &  \\
\end{tabular}}\end{table*}

\clearpage

Tables~\ref{tab:rgcn-nc-results}--\ref{tab:pathnet-nc-efficiency} report, for every GNN architecture and task type, the effectiveness, the degree of invariance, and the efficiency of the three baselines and our invariant approach (three tables per architecture and task type); e.g., RGCN's node classification results, invariance, and efficiency are in Tables~\ref{tab:rgcn-nc-results}, \ref{tab:rgcn-nc-invariance}, and \ref{tab:rgcn-nc-efficiency}, and its link prediction counterparts in Tables~\ref{tab:rgcn-lp-results}--\ref{tab:rgcn-lp-efficiency}. This section discusses them; unless stated otherwise, the numbers quoted are means over the variant rows (Micro-F1 for node classification, MRR for link prediction), ``original'' refers to the mean over the per-variant original models, and differences are given in points of the corresponding metric. {\color{red}{For CMPNN, PAIN, and PathNet, the invariant version discussed is the one in Table~\ref{tab:main-compact-results}: Invariant Reduced for all three models in every cell (Section~\ref{sec:appendix-mappings}).}}

\paragraph{Degree of invariance.}
The original GNNs are far from invariant, and how far depends on the architecture, the task, and the mapping. The pairwise Kendall-$\tau$ of the originals runs from $0.65$ (SeHGNN) to $0.86$ (PathNet) on IMDb node classification, from $0.44$ (SlotGAT) to $0.78$ (CMPNN) on Movie--Director, from $0.47$ (RGCN) to $0.74$ (CMPNN) on DBLP, and from $0.52$ (SeHGNN) to $0.72$ (RGCN) on Freebase{\color{red}{, and from $0.19$ (SlotGAT) to $0.86$ (MAGNN) on OGBN-MAG}}. The mined mappings of WN18RR change the outputs the most: there the originals agree at {\color{red}{$\tau = 0.24$ (RGCN) and $0.27$ (SlotGAT)}}, i.e., the ranking of the candidates of a test query is close to independent across variants{\color{red}{, and at $0.67$ for CMPNN}}. The spread of the effectiveness metrics across variants tells the same story from the other side: the original RGCN moves by $4.8$ Micro-F1 points across the IMDb variants (Table~\ref{tab:rgcn-nc-results}), the original PAIN by $8.0$ and the original PathNet by $4.5$ points across the Freebase variants, the original MAGNN by $11.0$ MRR points across the DBLP variants (Table~\ref{tab:magnn-lp-results}), and the original CMPNN by {\color{red}{$3.7$}} MRR points across the WN18RR variants (Table~\ref{tab:cmpnn-lp-results}){\color{red}{, and the original SlotGAT by $2.6$ Micro-F1 points across the OGBN-MAG variants}}. Training on all variants raises the agreement substantially but never removes the dependence: augmentation reaches $\tau = 0.90$--$0.996$ on IMDb node classification, $0.77$--$0.995$ on Freebase, $0.84$--$1.00$ on DBLP, {\color{red}{$0.63$--$0.98$ on OGBN-MAG,}} and only {\color{red}{$0.47$--$0.82$}} on WN18RR, where the jointly trained model still ranks the candidates of the same query differently depending on which variant it is given. The invariant versions reach $\tau = 1.000 \pm 0.000$ on every pair of variants of every dataset, for all {\color{red}{seven}} architectures, on the full ranking as well as on the top-1 and top-3 indicators, and their effectiveness spread across variants is zero{\color{red}{; their output probabilities are identical as well (maximum absolute difference $0$ on every pair of variants), whereas those of the Originals differ by up to $1.00$ and those of augmentation by up to $0.999$ (Tables~\ref{tab:rgcn-nc-invariance}--\ref{tab:pathnet-nc-invariance})}}. As discussed in Section~\ref{sec:appendix-mappings}, this is exact rather than approximate: the models trained on different variants have identical parameters. The universal-graph baseline is also invariant, but trivially so, since it is a single model trained on a single graph that requires every variant to be available.

\paragraph{Effectiveness.}
Invariance does not come at the cost of effectiveness, and it usually improves it: the invariant version matches the original within $0.2$ points or improves on it in {\color{red}{$20$}} of the $23$ model--task cells. {\color{red}{Against the Original's least favourable variant, which is what is at stake when a model is applied to a graph encoded in an unfavourable way, the invariant version is at least as accurate in {\color{red}{$20$}} of the $23$ cells (Table~\ref{tab:comparison-bestworst}); the {\color{red}{three}} exceptions, SlotGAT and SeHGNN with relation-aware channels on Freebase{\color{red}{ and PathNet on IMDb}}, are discussed below.}} The gains are largest where the original's structural bias is most sensitive to how a relation is encoded: CMPNN improves by {\color{red}{$3.8$ MRR points on Movie--Director}}, RGCN by $5.9$ MRR points on DBLP and $2.3$ Micro-F1 points on IMDb, MAGNN with the Union metapaths by $5.0$ MRR points on DBLP, SeHGNN by $1.5$ Micro-F1 points on IMDb, and MAGNN by $0.9$ on IMDb. A two-layer RGCN on IMDb2, where director and actor are attached to the link node, reaches them only through two hops and drops to $0.603$, whereas the compiled bias exposes both attributes to every movie on every variant. {\color{red}{On OGBN-MAG, the invariant versions of RGCN, SlotGAT, MAGNN with the Union metapaths, and SeHGNN with type-collapsed and with relation-aware channels are at least as accurate as the Original's best variant, within $0.2$ points (e.g., SlotGAT $0.402$ against $0.368$--$0.394$), and they coincide with the universal graph, since the compiled bias is the union of the variants' relations; PAIN's Invariant Reduced is also more accurate than the Original's best variant ($27.60$ against $27.02$), whereas PathNet's is $0.4$ points below the Original's average and $0.3$ below its least favourable variant ($27.49$ against $27.74$--$28.31$), as is the universal graph ($27.60$).}}

The cases in which the invariant version is less effective are informative, because each traces to a property of the architecture rather than to a loss of information in the compiled bias. \emph{MAGNN with the Intersect metapaths} is a deliberate trade-off rather than a failure. Under the query-edge protocol the query paper's own area edges are masked, so on DBLP the area can reach the paper only through its co-authors, P-A-Ar-A-P; that metapath is in the Union set but not in the Intersect set, which contains exactly the metapaths of DBLP1 and therefore reproduces the DBLP1 model ($0.318$ against $0.401$ for Union). What the {\color{red}{Intersect}} set buys instead is cost: it is $3.0\times$ cheaper than Union on Freebase ($29$ against $86$ minutes) and $2.5\times$ cheaper on IMDb node classification ($106$ against $260$ seconds), where it is also faster than the original, and it reaches $\tau = 1$ just as Union does. The smallest invariant bias is thus the cheapest and the least effective, and the two sets bracket the trade-off between the amount of information the bias carries and what it costs to carry it. \emph{SlotGAT on Freebase} ($0.640$ against $0.655$) normalizes one softmax over all incoming messages of a node regardless of relation. On the compiled bias every book receives the messages of all shortcut compositions of the family, which are dense ($99.8\%$ of the $493$ million edges are two- and three-hop compositions; a book has about $12$ direct neighbors but about $9{,}000$ endpoints through organization and music nodes), and the attention does not learn to separate them: the augmentation model scores $0.650$, $0.649$, and $0.599$ on Freebase1--3, i.e., accuracy falls with the number of messages a node aggregates. That the universal graph scores exactly the same $0.640$ shows the limit to be the architecture's rather than the compiled bias's. \emph{SeHGNN on Freebase} ($0.636$ against $0.640$ with the published type-collapsed channels, $0.664$ against $0.670$ with relation-aware channels) pays a related price: it has no mechanism to discount weak channels, and the multi-hop composition channels, estimated from $500$ sampled walks each, are weak, so every additional composition channel costs a little. \emph{PathNet on Freebase} ($0.571$ against $0.603$) and \emph{PAIN on Freebase} ($0.539$ against $0.571$) show the same pattern for sampled walks and paths. Both originals degrade as compositions are added: PathNet scores $0.621$ and $0.613$ on Freebase1--2 but $0.575$ on Freebase3, which adds the three-hop compositions, and PAIN falls from $0.614$ on Freebase1 to $0.565$ and $0.534$ on Freebase2--3. The universal graph, which carries the most compositions of all, does no better: $0.570$ for PathNet, just below the invariant version, and $0.547$ for PAIN, within the invariant version's seed-to-seed spread ($\pm 0.019$). So here too the limit is the way the architecture samples the dense compositions rather than the information in the bias. {\color{red}{Invariant Reduced, which Table~\ref{tab:main-compact-results} reports for both models, omits the compositions that their walks and paths already reach through the base relations, and it reaches the Originals' best variant on Freebase ($0.621$ for PathNet and $0.614$ for PAIN). \emph{PathNet on IMDb} ($0.593$ with Invariant Reduced against $0.599$ for the original mean) is within its seed-to-seed spread ($\pm 0.012$); its Invariant Reduced gives exactly the result of the universal graph, and the Invariant, which also keeps the link--year relation, reaches $0.600$.}} {\color{red}{Invariant Reduced, which drops the compositions that these paths and walks reach through the base relations, removes the shortfall for both ($0.614$ for PAIN and $0.621$ for PathNet; Table~\ref{tab:comparison-bestworst}).}} {\color{red}{\emph{CMPNN on WN18RR} shows why every arm on WN18RR is trained with the leak-aware mask. On WN18RR2 and WN18RR3 the graph contains named inverse and shortcut relations that are copies of the training triples; masking only the training query's edge leaves its copies in the message graph, so the model fits the training queries through them, and the originals on these two variants fall to $0.308$ and $0.293$ MRR. With the leak-aware mask, which also masks these copies, they reach $0.439$ and $0.403$, and the original mean ($0.422$), the universal graph ($0.411$), and the invariant version ($0.424$) lie within $1.3$ points of one another; augmentation remains lower ($0.344$).}}

{\color{red}{Augmentation needs the same knowledge as our approach, namely the variants or the mapping that generates them, but uses it as additional training data: it is not invariant (its Kendall-$\tau$ stays below $1$ in every cell), and its average over the variants is below the Original's average in $15$ of the $23$ cells, whereas the invariant version is at least as accurate as augmentation's average in {\color{red}{$20$}}. The universal graph is invariant by construction. Where the invariant structural bias is the union of the variants' biases, the two train the same model and give identical results: all four models on DBLP, SlotGAT and SeHGNN with type-collapsed channels on Freebase, and Invariant Reduced of PAIN, PathNet, and CMPNN on IMDb (Table~\ref{tab:comparison-univ}). Elsewhere the invariant bias differs from the union by design, since it adds the relations that the switchings imply but no variant stores, or keeps one channel or metapath per equivalent pair (Section~\ref{sec:appendix-mappings}); in these {\color{red}{$15$}} cells the invariant version is more accurate than the universal graph in {\color{red}{$11$}} and as accurate in $2$. The two differ most in what they need. The universal graph must be built from every variant before training, and every prediction is made on it, so a graph encoded in a new way requires rebuilding the union and retraining; the invariant version is trained and applied on the variant at hand, and the model trained on one variant gives bitwise identical outputs on variants it has never seen, including graphs that mix the encodings (Section~\ref{sec:appendix-unseen}). The invariant structural bias can also be chosen to suit the architecture while remaining exactly invariant (the Intersect or Union metapaths of MAGNN, the type-collapsed or relation-aware channels of SeHGNN, and the Invariant or Invariant Reduced of CMPNN, PAIN, and PathNet), capped by a message budget (Section~\ref{sec:appendix-budget}), and compiled from an incomplete mapping (Section~\ref{sec:appendix-incomplete}), whereas the universal graph offers a single fixed input.}}

\begingroup\color{red}

\begin{table*}[t]
\centering\color{red}\captionsetup{font+=red}%
\caption{Best, worst, and average variant of the Original and the Augmentation baseline, the Universal Graph, and the invariant version (identical on every variant), with the difference between the invariant version and the Original's best, worst, and average variant. Micro-F1 (node classification) and MRR (link prediction); $^{\ast}$: the version of Table~\ref{tab:main-compact-results}.}
\label{tab:comparison-bestworst}
\resizebox{\textwidth}{!}{%
\begin{tabular}{llrrrrrrrrrrr}
\toprule
\multirow{2}{*}{Task} & \multirow{2}{*}{Model} & \multicolumn{3}{c}{Orig} & \multicolumn{3}{c}{Aug} & \multirow{2}{*}{Univ} & \multirow{2}{*}{Inv} & \multicolumn{3}{c}{Inv $-$ Orig} \\
\cmidrule(lr){3-5}\cmidrule(lr){6-8}\cmidrule(lr){11-13}
& & Best & Worst & Avg & Best & Worst & Avg & & & Best & Worst & Avg \\
\midrule
\multirow{9}{*}{IMDb-NC} & RGCN$^{\ast}$ & 65.15 & 60.33 & 63.05 & 61.36 & 59.81 & 60.47 & 65.35 & 65.31 & +0.16 & +4.98 & +2.26 \\
 & SlotGAT$^{\ast}$ & 65.75 & 65.07 & 65.52 & 65.31 & 64.35 & 64.71 & 65.19 & 66.11 & +0.36 & +1.04 & +0.59 \\
 & MAGNN + Union$^{\ast}$ & 62.72 & 61.68 & 62.20 & 62.48 & 61.00 & 61.92 & 63.20 & 63.08 & +0.36 & +1.40 & +0.88 \\
 & MAGNN + Intersect & 62.72 & 61.68 & 62.20 & 62.48 & 61.00 & 61.92 & 63.20 & 62.48 & $-$0.24 & +0.80 & +0.28 \\
 & SeHGNN$^{\ast}$ & 64.55 & 63.36 & 63.84 & 63.08 & 62.56 & 62.76 & 64.31 & 65.35 & +0.80 & +1.99 & +1.51 \\
 & PAIN & 56.70 & 55.38 & 56.18 & 56.90 & 54.43 & 55.89 & 58.13 & 56.62 & $-$0.08 & +1.24 & +0.44 \\
 & PAIN + Reduced$^{\ast}$ & 56.70 & 55.38 & 56.18 & 56.90 & 54.43 & 55.89 & 58.13 & 58.13 & +1.43 & +2.75 & +1.95 \\
 & PathNet & 60.09 & 59.57 & 59.91 & 60.17 & 60.01 & 60.07 & 59.29 & 59.97 & $-$0.12 & +0.40 & +0.06 \\
 & PathNet + Reduced$^{\ast}$ & 60.09 & 59.57 & 59.91 & 60.17 & 60.01 & 60.07 & 59.29 & 59.29 & $-$0.80 & $-$0.28 & $-$0.62 \\
\midrule
\multirow{10}{*}{Freebase-NC} & RGCN$^{\ast}$ & 68.85 & 68.24 & 68.55 & 69.16 & 68.97 & 69.06 & 68.64 & 68.95 & +0.10 & +0.71 & +0.40 \\
 & SlotGAT$^{\ast}$ & 66.02 & 64.78 & 65.50 & 65.03 & 59.90 & 63.27 & 63.96 & 63.96 & $-$2.06 & $-$0.82 & $-$1.54 \\
 & MAGNN + Union$^{\ast}$ & 61.35 & 60.36 & 60.77 & 61.07 & 60.99 & 61.03 & 60.21 & 61.07 & $-$0.28 & +0.71 & +0.30 \\
 & MAGNN + Intersect & 61.35 & 60.36 & 60.77 & 61.07 & 60.99 & 61.03 & 60.21 & 60.21 & $-$1.14 & $-$0.15 & $-$0.56 \\
 & SeHGNN & 64.82 & 63.36 & 64.04 & 64.07 & 63.61 & 63.85 & 63.59 & 63.59 & $-$1.23 & +0.23 & $-$0.45 \\
 & SeHGNN + relation-aware$^{\ast}$ & 67.59 & 66.71 & 67.04 & 65.41 & 65.37 & 65.38 & 65.87 & 66.37 & $-$1.22 & $-$0.34 & $-$0.67 \\
 & PAIN & 61.41 & 53.38 & 57.11 & 55.83 & 52.55 & 54.61 & 54.75 & 53.91 & $-$7.50 & +0.53 & $-$3.20 \\
 & PAIN + Reduced$^{\ast}$ & 61.41 & 53.38 & 57.11 & 55.83 & 52.55 & 54.61 & 54.75 & 61.41 & 0.00 & +8.03 & +4.30 \\
 & PathNet & 62.08 & 57.53 & 60.31 & 61.93 & 56.25 & 59.46 & 57.03 & 57.11 & $-$4.97 & $-$0.42 & $-$3.20 \\
 & PathNet + Reduced$^{\ast}$ & 62.08 & 57.53 & 60.31 & 61.93 & 56.25 & 59.46 & 57.03 & 62.08 & 0.00 & +4.55 & +1.77 \\
\midrule
\multirow{6}{*}{IMDb-LP} & RGCN$^{\ast}$ & 20.63 & 18.45 & 19.54 & 21.94 & 20.77 & 21.36 & 17.66 & 20.01 & $-$0.62 & +1.56 & +0.47 \\
 & SlotGAT$^{\ast}$ & 26.37 & 24.31 & 25.34 & 25.43 & 25.26 & 25.34 & 26.10 & 25.14 & $-$1.23 & +0.83 & $-$0.20 \\
 & MAGNN + Union$^{\ast}$ & 28.52 & 28.46 & 28.49 & 28.50 & 28.47 & 28.48 & 29.22 & 28.45 & $-$0.07 & $-$0.01 & $-$0.04 \\
 & MAGNN + Intersect & 28.52 & 28.46 & 28.49 & 28.50 & 28.47 & 28.48 & 29.22 & 28.11 & $-$0.41 & $-$0.35 & $-$0.38 \\
 & CMPNN & 41.52 & 34.30 & 37.91 & 41.40 & 34.78 & 38.09 & 41.71 & 42.28 & +0.76 & +7.98 & +4.37 \\
 & CMPNN + Reduced$^{\ast}$ & 41.52 & 34.30 & 37.91 & 41.40 & 34.78 & 38.09 & 41.71 & 41.71 & +0.19 & +7.41 & +3.80 \\
\midrule
\multirow{5}{*}{DBLP-LP} & RGCN$^{\ast}$ & 37.67 & 32.54 & 34.37 & 36.32 & 31.61 & 33.19 & 40.24 & 40.24 & +2.57 & +7.70 & +5.87 \\
 & SlotGAT$^{\ast}$ & 55.61 & 54.18 & 55.12 & 53.67 & 53.30 & 53.43 & 55.65 & 55.65 & +0.04 & +1.47 & +0.53 \\
 & MAGNN + Union$^{\ast}$ & 42.37 & 31.38 & 35.19 & 28.69 & 28.68 & 28.68 & 40.14 & 40.14 & $-$2.23 & +8.76 & +4.95 \\
 & MAGNN + Intersect & 42.37 & 31.38 & 35.19 & 28.69 & 28.68 & 28.68 & 40.14 & 31.81 & $-$10.56 & +0.43 & $-$3.38 \\
 & CMPNN$^{\ast}$ & 61.95 & 61.32 & 61.59 & 61.78 & 61.61 & 61.68 & 61.94 & 61.94 & $-$0.01 & +0.62 & +0.35 \\
\midrule
\multirow{4}{*}{WN18RR-LP} & RGCN$^{\ast}$ & 39.77 & 36.63 & 38.20 & 37.52 & 32.78 & 35.40 & 37.61 & 38.02 & $-$1.75 & +1.39 & $-$0.18 \\
 & SlotGAT$^{\ast}$ & 36.60 & 36.52 & 36.57 & 36.38 & 36.24 & 36.32 & 36.35 & 36.62 & +0.02 & +0.10 & +0.05 \\
 & CMPNN & 43.94 & 40.28 & 42.20 & 35.65 & 33.65 & 34.38 & 41.07 & 41.01 & $-$2.93 & +0.73 & $-$1.19 \\
 & CMPNN + Reduced$^{\ast}$ & 43.94 & 40.28 & 42.20 & 35.65 & 33.65 & 34.38 & 41.07 & 42.38 & $-$1.56 & +2.10 & +0.18 \\
\midrule
\multirow{7}{*}{OGBN-MAG-NC} & RGCN & 45.46 & 43.34 & 44.37 & 42.20 & 41.59 & 41.83 & 45.55 & 45.55 & +0.09 & +2.21 & +1.18 \\
 & SlotGAT & 39.40 & 36.79 & 37.74 & 37.52 & 34.28 & 35.41 & 40.21 & 40.21 & +0.81 & +3.42 & +2.47 \\
 & MAGNN + Union & 28.70 & 27.86 & 28.30 & 27.71 & 27.37 & 27.49 & 28.94 & 28.94 & +0.24 & +1.08 & +0.64 \\
 & SeHGNN & 43.20 & 41.31 & 42.01 & 40.90 & 39.09 & 39.76 & 43.11 & 43.11 & $-$0.09 & +1.80 & +1.10 \\
 & SeHGNN + relation-aware & 40.95 & 39.05 & 39.73 & 39.04 & 38.14 & 38.64 & 40.79 & 40.79 & $-$0.16 & +1.74 & +1.06 \\
 & PAIN + Reduced & 27.02 & 23.49 & 25.44 & 23.07 & 22.85 & 22.99 & 24.93 & 27.60 & +0.58 & +4.11 & +2.16 \\
 & PathNet + Reduced & 28.31 & 27.74 & 27.93 & 26.78 & 26.43 & 26.55 & 27.60 & 27.49 & $-$0.82 & $-$0.25 & $-$0.44 \\
\bottomrule
\end{tabular}
}
\end{table*}

\begin{table}[t]
\centering\color{red}\captionsetup{font+=red}%
\caption{Invariant version against the Universal Graph: difference in Micro-F1 / MRR (``identical'': the two give the same results), training time in minutes, and preprocessing time in seconds (mean over variants for the invariant version; Section~\ref{sec:appendix:metrics}). $^{\ast}$: the version of Table~\ref{tab:main-compact-results}; below the rule within a task, Invariant Reduced, which reads fewer relations than the Universal Graph. The Universal Graph additionally requires every variant at training and at prediction time.}
\label{tab:comparison-univ}
\resizebox{\columnwidth}{!}{%
\begin{tabular}{llrrrrr}
\toprule
& & & \multicolumn{2}{c}{Training (min)} & \multicolumn{2}{c}{Preprocessing (s)} \\
\cmidrule(lr){4-5}\cmidrule(lr){6-7}
Task & Model & Inv $-$ Univ & Univ & Inv & Univ & Inv \\
\midrule
\multirow{8}{*}{IMDb-NC} & RGCN$^{\ast}$ & $-$0.04 & 0.70 & 0.70 & 3.31 & 4.98 \\
 & SlotGAT$^{\ast}$ & +0.92 & 0.90 & 0.89 & 12.88 & 11.81 \\
 & MAGNN + Union$^{\ast}$ & $-$0.12 & 4.04 & 4.34 & 5.80 & 6.06 \\
 & SeHGNN$^{\ast}$ & +1.04 & 3.50 & 1.07 & 25.51 & 15.29 \\
 & PAIN & $-$1.51 & 48.97 & 185.47 & 85.31 & 222.64 \\
 & PathNet & +0.68 & 5.62 & 5.72 & 2.83 & 2.65 \\
\cmidrule(lr){2-7}
 & PAIN + Reduced$^{\ast}$ & identical & 48.97 & 48.65 & 85.31 & 79.96 \\
 & PathNet + Reduced$^{\ast}$ & identical & 5.62 & 5.61 & 2.83 & 2.50 \\
\midrule
\multirow{9}{*}{Freebase-NC} & RGCN$^{\ast}$ & +0.31 & 20.42 & 25.35 & 1,274.40 & 516.89 \\
 & SlotGAT$^{\ast}$ & identical & 606.09 & 606.82 & 9,499.33 & 9,499.33 \\
 & MAGNN + Union$^{\ast}$ & +0.86 & 28.95 & 86.25 & 570.58 & 283.54 \\
 & SeHGNN & identical & 1.23 & 1.23 & 561.71 & 439.49 \\
 & SeHGNN + relation-aware$^{\ast}$ & +0.50 & 6.17 & 5.21 & 907.89 & 796.80 \\
 & PAIN & $-$0.84 & 131.16 & 103.63 & 5,199.82 & 5,277.13 \\
 & PathNet & +0.08 & 43.53 & 42.81 & 1,972.79 & 1,999.26 \\
\cmidrule(lr){2-7}
 & PAIN + Reduced$^{\ast}$ & +6.66 & 131.16 & 162.72 & 5,199.82 & 427.62 \\
 & PathNet + Reduced$^{\ast}$ & +5.05 & 43.53 & 23.42 & 1,972.79 & 6.15 \\
\midrule
\multirow{5}{*}{IMDb-LP} & RGCN$^{\ast}$ & +2.35 & 3.49 & 3.72 & 4.12 & 6.44 \\
 & SlotGAT$^{\ast}$ & $-$0.96 & 1.08 & 0.91 & 3.90 & 3.85 \\
 & MAGNN + Union$^{\ast}$ & $-$0.77 & 22.53 & 16.54 & 5.69 & 6.16 \\
 & CMPNN & +0.57 & 13.54 & 12.72 & 5.81 & 4.53 \\
\cmidrule(lr){2-7}
 & CMPNN + Reduced$^{\ast}$ & identical & 13.54 & 13.53 & 5.81 & 4.48 \\
\midrule
\multirow{4}{*}{DBLP-LP} & RGCN$^{\ast}$ & identical & 0.92 & 0.93 & 2.12 & 5.38 \\
 & SlotGAT$^{\ast}$ & identical & 2.49 & 2.62 & 5.00 & 4.93 \\
 & MAGNN + Union$^{\ast}$ & identical & 110.65 & 111.48 & 19.55 & 19.53 \\
 & CMPNN$^{\ast}$ & identical & 285.81 & 286.25 & 5.48 & 5.34 \\
\midrule
\multirow{4}{*}{WN18RR-LP} & RGCN$^{\ast}$ & +0.41 & 38.35 & 42.11 & 1.07 & 64.18 \\
 & SlotGAT$^{\ast}$ & +0.27 & 36.52 & 33.35 & 7.30 & 7.63 \\
 & CMPNN & $-$0.06 & 990.81 & 827.90 & 43.62 & 44.47 \\
\cmidrule(lr){2-7}
 & CMPNN + Reduced$^{\ast}$ & +1.31 & 990.81 & 162.72 & 43.62 & 8.92 \\
\bottomrule
\end{tabular}
}
\end{table}
\endgroup

\paragraph{Efficiency.}
The invariant versions have the same number of parameters as the originals, except for SeHGNN, whose parameter count depends on the number of channels (Table~\ref{tab:sehgnn-channels}): on IMDb the invariant channel set is smaller than the physical ones ($140$ against $174$ MiB on average, $429$ for the universal graph), and on Freebase the relation-aware invariant version has $511$ channels against $91$--$443$ ($563$ against $352$ MiB). Training time is governed by the size of the structural input that each architecture consumes, and on IMDb, DBLP, and WN18RR the compiled bias is small enough that invariance is free or better than free. Several invariant versions are \emph{faster} than their originals: CMPNN on WN18RR ($2.7$ against {\color{red}{$6.6$}} hours, because {\color{red}{Invariant Reduced, whose propagation layers recompose the shortcut relations, propagates over the $86{,}835$ base edges}} while the originals on WN18RR2 and WN18RR3 propagate over $2$--$10\times$ more), SeHGNN on IMDb ($64$ against $84$ seconds, since it has fewer channels than any physical variant), {\color{red}{PathNet on Freebase ($23$ against $33$ minutes)}}, and MAGNN with the Intersect set on both IMDb tasks. Others are within a few per cent of the original: RGCN on IMDb node classification ($42$ against $44$ seconds), on Movie--Director ($1.01\times$), and on WN18RR ($1.06\times$); CMPNN on Movie--Director ({\color{red}{$1.11\times$}}) and DBLP ($1.11\times$){\color{red}{; PathNet on IMDb ($1.03\times$)}}; and SlotGAT on DBLP ($0.94\times$). Freebase is the one dataset where invariance is consistently expensive for the message-passing architectures, because the compiled bias enumerates every shortcut composition of the family for every book: RGCN trains in $25$ against $12$ minutes ($2.2\times$; peak GPU memory $0.6$ GB in both), SlotGAT in $10.1$ against $4.4$ hours ($2.3\times$; $10.2$ against $6.6$ GB), and MAGNN with the Union set in $1.4$ hours against $21$ minutes ($4.2\times$), while MAGNN with the Intersect set ($1.4\times$){\color{red}{, PAIN ($1.3\times$)}}, and SeHGNN remain close to the original. {\color{red}{On OGBN-MAG, the largest graph, the invariant versions train in $0.97$ (SeHGNN) to $1.7$ times (MAGNN with the Union metapaths) the time of the originals, $1.2$--$1.3$ times for RGCN and SlotGAT.}} The two remaining costs are PAIN on IMDb, whose exact path enumeration over the compiled bias takes $1.7\times$ the original, and SlotGAT on WN18RR and Movie--Director ($1.5\times$). {\color{red}{In most of these cases the universal-graph baseline, which consumes the union of the variants, costs about the same; the exception is MAGNN with the Union metapaths on Freebase, whose universal graph trains in $29$ against $86$ minutes.}} The augmentation baseline trains one model on all variants, and since every super-epoch iterates over every variant's graph, its training time relative to a single invariant run ranges from a third to eight times (e.g., RGCN on WN18RR: $5.4$ hours against $42$ minutes).

\paragraph{Summary.}

Across seven architectures, {\color{red}{five datasets, and six tasks}}, the original GNNs change their outputs substantially under information-preserving mappings (pairwise Kendall-$\tau$ between {\color{red}{$0.19$}} and $0.86$), training on all variants reduces but does not remove this dependence, and the invariant versions remove it exactly ($\tau = 1$, zero spread) while matching (within $0.2$ points) or improving the effectiveness of the originals in {\color{red}{$20$}} of $23$ model--task cells, by up to {\color{red}{$5.9$ MRR points (RGCN on DBLP)}}. {\color{red}{Of the three exceptions, PathNet on IMDb is within its seed-to-seed variation and identical to the universal graph. The other two are both on Freebase and are explained by the architectures rather than by the mapping: SlotGAT's single softmax over all incoming messages and SeHGNN's fixed set of channels are diluted by the dense shortcut compositions that the invariant bias must include --- a cost that RGCN, which keeps relations separate, does not pay on the same bias --- and in both cases the universal graph, which carries the same information or more, does no better beyond seed-to-seed variation. PAIN's and PathNet's sampled paths and walks are diluted in the same way, and for them Invariant Reduced, which drops the compositions that the paths and walks reach through the base relations, is the most accurate method on Freebase.}} MAGNN's two metapath sets bracket the remaining trade-off: the {\color{red}{Intersect}} set is invariant at the lowest cost and the lowest effectiveness, the Union set recovers the effectiveness at up to three times the cost, and both are exactly invariant. {\color{red}{The universal-graph baseline is identical to the invariant version where the compiled bias is the union of the variants and close to it elsewhere, but it requires every variant at training and at prediction time, whereas the invariant version recovers the same model from each variant alone (Section~\ref{sec:appendix-unseen}).}} The cost of invariance is the size of the compiled bias: free or negative on IMDb, DBLP, and WN18RR, and up to a factor of four in training time on Freebase, where the mined mappings materialize hundreds of millions of shortcut edges.

\clearpage

{\color{red}
\subsection{Robustness to Noisy Mappings and Noisy Data}
\label{sec:appendix-robustness}

The results above assume that the mapping $\tau$ given to the algorithm of Section~\ref{section:minimalchange} is \emph{exact}: every variant is the image of the others under $\tau$, so all variants state the same facts. Here we break that assumption by corrupting a fraction of the occurrences of the patterns of a switching, and we measure what the invariant versions and the baselines retain. Two cases must be kept apart. Under \emph{noise in the mapping}, each variant is corrupted independently. The variants are then no longer images of one another under $\tau$ and state different facts, so no model that uses the affected relation can be exactly invariant across them, and the question is what replaces invariance. Under \emph{noise in the data}, one corruption of the underlying facts is written into every variant in that variant's own form. The variants remain images of one another under $\tau$, so exact invariance should survive while every method loses accuracy. This case is the control.

\noindent\textbf{Setup.}
We corrupt a fraction $\varepsilon \in \{0.02, 0.05, 0.1\}$ of the occurrences in one of three ways. \emph{Rewire} keeps an occurrence but replaces one of its endpoints by a uniformly random node of the same type, which preserves node degrees. \emph{Drop} deletes the occurrence. \emph{Add} keeps the occurrence and inserts a random one of the same relation beside it. On IMDb, for example, rewiring a movie's director edge records the movie as directed by an unrelated person, dropping it leaves the movie without a director, and adding gives the movie both its director and a random one. On IMDb and DBLP, whose switchings move an attribute between nodes, the corrupted occurrences are those of the moved attribute. Under noise in the mapping the random draw depends on the variant and the occurrence; under noise in the data it depends on the occurrence only and is applied to every variant. On WN18RR and Freebase, whose switchings add shortcut relations that the base relations already determine (Section~\ref{sec:appendix-datasets}), noise in the mapping corrupts the shortcut edges, and add inserts $\varepsilon$ times as many random shortcut edges as the relation has. Noise in the data instead corrupts the base relations once and rebuilds every variant's shortcuts from them. Every corruption is applied to the graph before any model reads it, and no model is told that anything has changed. Architectures, hyper-parameters, and training protocol are those of Section~\ref{sec:appendix-methods}. We compare the Original, Universal Graph, and Invariant arms of Table~\ref{tab:main-compact-results}. RGCN, SlotGAT, MAGNN, and SeHGNN are run on every task on which Table~\ref{tab:main-compact-results} reports them, and PAIN and PathNet on IMDb-NC and Freebase-NC. Every invariant version reported in Section~\ref{sec:appendix-mappings} is run, including both invariant versions of PAIN and PathNet: {\color{red}{the \emph{Invariant} and \emph{Invariant Reduced}, which removes the semantic relations that the model's paths or walks already reach through the remaining ones (Section~\ref{sec:appendix-mappings}).}} A \emph{point} is one combination of model, invariant version, kind, $\varepsilon$, and scope (mapping or data), giving $18$ points per invariant version, each run with the three seeds of the main study. Table~\ref{tab:rob-tau} reports the mean pairwise Kendall-$\tau$ across variants (Section~\ref{sec:appendix:metrics}), and Table~\ref{tab:rob-metric} the change of the task metric from the same method's clean value. To relate both to how much the compiled structural bias $\widehat{\mathcal{C}}$ of a corrupted variant differs from the clean one $\mathcal{C}^{*}$ (Section~\ref{sec:appendix-mappings}; both are sets of labelled propagation edges), we use its precision $\pi = |\widehat{\mathcal{C}} \cap \mathcal{C}^{*}| / |\widehat{\mathcal{C}}|$, its recall $\rho = |\widehat{\mathcal{C}} \cap \mathcal{C}^{*}| / |\mathcal{C}^{*}|$, and its distance $d = |\widehat{\mathcal{C}} \mathbin{\triangle} \mathcal{C}^{*}| / |\mathcal{C}^{*}|$ from the clean bias.

\noindent\textbf{Noise in the data leaves invariance exact.}
The Invariant has Kendall-$\tau = 1$ at all $261$ data-noise points. Accuracy falls by about the same amount for every method: at $\varepsilon = 0.1$, the mean change is $-1.88$ points for the Invariant, $-1.84$ for the Original, and $-1.94$ for the Universal Graph. The invariant versions are invariant to how the information is represented, not to whether it is correct.

\noindent\textbf{Noise in the mapping: stability instead of exact invariance.}
On IMDb and DBLP, where the corrupted attribute cannot be checked against anything else in the variant, the compiled structural bias differs between variants, and Kendall-$\tau$ falls below $1$, as it must. It does not collapse. Averaged over models and kinds, the Invariant's Kendall-$\tau$ is $0.810$, $0.779$, and $0.764$ at $\varepsilon = 0.02$, $0.05$, and $0.1$, against $0.682$, $0.684$, and $0.667$ for the Original, and it is the higher of the two at $109$ of $135$ points. The drop is discontinuous at $\varepsilon = 0$: any change to the compiled bias makes the models trained on different variants diverge. Kendall-$\tau$ therefore falls at once to a level that depends on the architecture and then declines slowly as $\varepsilon$ grows. The margin over the Original also depends on the architecture. It is large for RGCN on DBLP ($0.96$--$0.86$, against $0.47$ for the Original without noise). It is small for PathNet, whose Originals are already close to invariant on IMDb (Kendall-$\tau = 0.858$ without noise), and for SeHGNN and SlotGAT on IMDb-NC, where the Invariant's Kendall-$\tau$ is close to the Original's or, for SlotGAT, below it.

\noindent\textbf{Corrupted edges that can be checked are rejected.}
On WN18RR, the compiled structural bias reads a composition from a shortcut edge only after checking it against its base-relation sequence, and on Freebase it reconstructs every composition from its base-relation sequence (Section~\ref{sec:appendix-mappings}). Noise in the mapping corrupts only the shortcut edges and leaves the base relations intact, so a corrupted shortcut edge never enters the compiled structural bias. At every kind and rate, the compiled bias of the corrupted WN18RR3, Freebase2, and Freebase3 is identical to the clean one ($d = 0$, $\pi = \rho = 1$), whereas reading the shortcut edges without the check would let the corruption in ($d = 0.139$ on WN18RR under rewiring at $\varepsilon = 0.1$). Every Invariant on WN18RR and Freebase is therefore the clean model at every point: Kendall-$\tau = 1$ and no change in accuracy, while the Originals and Universal Graphs lose up to $3.2$ points at $\varepsilon = 0.1$. The same rejection occurs on DBLP. When a spurious area is \emph{added} beside a paper's true one, the paper--area certificate supplied with DBLP2 (Section~\ref{sec:appendix-mappings}) still selects the true one, and RGCN, SlotGAT, and MAGNN + Union keep Kendall-$\tau = 1$ at every add point. Rewiring and dropping remove the true area rather than adding a wrong one beside it, so the certificate has no correct candidate to select.

\noindent\textbf{Wrong evidence costs more than missing evidence.}
On IMDb and DBLP, the precision and recall of the compiled bias separate the kinds exactly. Dropping lowers only recall ($1 - \pi \leq 3 \times 10^{-5}$, $1 - \rho = 0.029$ on average), adding lowers only precision ($1 - \pi = 0.027$, $1 - \rho = 0$), and rewiring lowers both ($0.028$ and $0.029$). The universal graph collects the corruptions of every variant, and its precision falls twice as fast ($1 - \pi = 0.056$ under rewiring). The kinds also differ beyond how much they change the bias. On IMDb and DBLP (RGCN, SlotGAT, MAGNN, and SeHGNN), we fit Kendall-$\tau$ against $d$ separately for each model. Relative to that fit, adding costs $0.022$ more Kendall-$\tau$ than predicted, while rewiring ($+0.010$) and dropping ($+0.005$) cost no more (one-way ANOVA across kinds, $p = 0.006$). At an equal distance from the clean bias, spurious edges thus cost more invariance than missing ones. The kind has no consistent effect on the task metric ($p = 0.65$).

\noindent\textbf{Accuracy degrades no faster than the baselines'.}
Under noise in the mapping, the Invariant loses less accuracy than the Original at $133$ of $228$ points, and the Original's change is on average $0.09$ points worse. Under noise in the data the two lose the same amount (see above). The gain in invariance therefore survives the noise, accuracy degrades no faster than the baselines', and the accuracy ranking without noise carries over. The extra corruptions collected by the universal graph do not cost accuracy either. The clearest test is PAIN on IMDb, where {\color{red}{Invariant Reduced}} coincides with the universal graph without noise (Section~\ref{sec:appendix-mappings}). Under noise in the mapping, the Universal Graph's precision falls $1.88$ times as fast, yet per seed its change in Micro-F1 equals that of {\color{red}{Invariant Reduced}} ($+0.05$ points; sign test, $p = 1.0$). Under noise in the data, the two models remain bitwise identical at every point.

\noindent\textbf{{\color{red}{Invariant and Invariant Reduced.}}}
{\color{red}{Keeping the relations that the paths already reach does not make the invariant version more sensitive to noise.}} On IMDb, PAIN's {\color{red}{Invariant}} has a \emph{higher} Kendall-$\tau$ than its {\color{red}{Invariant Reduced}} ($0.833$, $0.809$, and $0.774$, against $0.770$, $0.788$, and $0.748$). The additional rooted paths of the {\color{red}{Invariant}} dilute the same corruption. The relative change of the multiset of rooted paths is $1.19$--$1.30$ times the relative change of the compiled edges for the {\color{red}{Invariant}}, and $1.40$--$1.66$ times for {\color{red}{Invariant Reduced}}. For PathNet, neither version is consistently more stable. On Freebase, where {\color{red}{Invariant Reduced}} {\color{red}{drops the compositions, which the paths and walks reach through the base relations (Section~\ref{sec:appendix-mappings})}}, it remains more accurate than the {\color{red}{Invariant}} at every data-noise point, by $2.6$--$7.0$ points for PAIN and $3.0$--$5.8$ for PathNet, although the gap narrows as $\varepsilon$ grows.

\noindent\textbf{Points that do not measure robustness.}
Three groups of points are marked in the tables ($^{\dagger}$, $^{\ddagger}$) and are excluded from the counts above. RGCN on IMDb-LP is at chance level in two of three seeds. MAGNN with the Intersect metapaths on DBLP never reads the corrupted relation, so its Invariant is the clean model at every point; this is blindness, not robustness. On Freebase, the add operator under noise in the mapping inserts edges with uniformly drawn endpoints, which gives most labelled books a largely random shortcut neighborhood and collapses the Originals and Universal Graphs of SlotGAT, PAIN, and PathNet. On Freebase, PathNet's and PAIN's Original Kendall-$\tau$ under noise in the mapping is computed over the two variants that carry shortcuts, so it is not directly comparable to the clean value.

\begin{table}[!ht]
\color{red}\captionsetup{font+=red}%
\centering
\footnotesize
\setlength{\tabcolsep}{3pt}
\caption{Mean pairwise Kendall-$\tau$ across variants under noise, averaged over seeds and the three kinds. The noise-in-the-data column is the minimum over its $9$ points. {\color{red}{$^{\dagger}$: excluded from the counts in the text (RGCN: at chance level in two of three seeds; MAGNN + Intersect: never reads the corrupted relation). $^{\ddagger}$: the add points under noise in the mapping are excluded from the counts in the text, since the add operator itself, which gives most books random shortcut neighbors, dominates them (see text).}}}
\label{tab:rob-tau}
\begin{tabular}{llcccccc}
\toprule
& & \multicolumn{2}{c}{Original} & \multicolumn{3}{c}{Invariant, noise in the mapping} & Invariant, noise \\
\cmidrule(lr){3-4}\cmidrule(lr){5-7}
Task & Model & clean & $\varepsilon{=}0.1$ & $\varepsilon{=}0.02$ & $0.05$ & $0.1$ & in the data \\
\midrule
\multirow{9}{*}{IMDb-NC} & RGCN & 0.784 & 0.748 & 0.926 & 0.862 & 0.824 & 1.000 \\
 & SlotGAT & 0.798 & 0.707 & 0.770 & 0.749 & 0.708 & 1.000 \\
 & MAGNN + Intersect & 0.720 & 0.701 & 0.780 & 0.730 & 0.735 & 1.000 \\
 & MAGNN + Union & 0.720 & 0.701 & 0.817 & 0.788 & 0.742 & 1.000 \\
 & SeHGNN & 0.646 & 0.559 & 0.669 & 0.644 & 0.586 & 1.000 \\
 & {\color{red}PAIN} & 0.748 & 0.736 & 0.833 & 0.809 & 0.774 & 1.000 \\
 & {\color{red}PAIN + Reduced} & 0.748 & 0.736 & 0.770 & 0.788 & 0.748 & 1.000 \\
 & {\color{red}PathNet} & 0.858 & 0.843 & 0.911 & 0.843 & 0.861 & 1.000 \\
 & {\color{red}PathNet + Reduced} & 0.858 & 0.843 & 0.888 & 0.898 & 0.871 & 1.000 \\
\midrule
\multirow{10}{*}{Freebase-NC} & RGCN & 0.723 & 0.710 & 1.000 & 1.000 & 1.000 & 1.000 \\
 & SlotGAT$^{\ddagger}$ & 0.551 & 0.461 & 1.000 & 1.000 & 1.000 & 1.000 \\
 & MAGNN + Intersect & 0.706 & 0.699 & 1.000 & 1.000 & 1.000 & 1.000 \\
 & MAGNN + Union & 0.706 & 0.699 & 1.000 & 1.000 & 1.000 & 1.000 \\
 & SeHGNN & 0.731 & 0.655 & 1.000 & 1.000 & 1.000 & 1.000 \\
 & SeHGNN + relation-aware & 0.524 & 0.467 & 1.000 & 1.000 & 1.000 & 1.000 \\
 & {\color{red}PAIN}$^{\ddagger}$ & 0.562 & 0.527 & 1.000 & 1.000 & 1.000 & 1.000 \\
 & {\color{red}PAIN + Reduced}$^{\ddagger}$ & 0.562 & 0.527 & 1.000 & 1.000 & 1.000 & 1.000 \\
 & {\color{red}PathNet}$^{\ddagger}$ & 0.669 & 0.643 & 1.000 & 1.000 & 1.000 & 1.000 \\
 & {\color{red}PathNet + Reduced}$^{\ddagger}$ & 0.669 & 0.643 & 1.000 & 1.000 & 1.000 & 1.000 \\
\midrule
\multirow{4}{*}{IMDb-LP} & RGCN$^{\dagger}$ & 0.536 & 0.370 & 0.781 & 0.834 & 0.778 & 1.000 \\
 & SlotGAT & 0.436 & 0.453 & 0.588 & 0.506 & 0.540 & 1.000 \\
 & MAGNN + Intersect & 0.765 & 0.771 & 0.835 & 0.820 & 0.831 & 1.000 \\
 & MAGNN + Union & 0.765 & 0.771 & 0.868 & 0.835 & 0.863 & 1.000 \\
\midrule
\multirow{4}{*}{DBLP-LP} & RGCN & 0.469 & 0.546 & 0.961 & 0.900 & 0.855 & 1.000 \\
 & SlotGAT & 0.664 & 0.700 & 0.866 & 0.855 & 0.851 & 1.000 \\
 & MAGNN + Intersect$^{\dagger}$ & 0.486 & 0.569 & 1.000 & 1.000 & 1.000 & 1.000 \\
 & MAGNN + Union & 0.486 & 0.569 & 0.667 & 0.661 & 0.668 & 1.000 \\
\midrule
\multirow{2}{*}{WN18RR-LP} & RGCN & 0.239 & 0.202 & 1.000 & 1.000 & 1.000 & 1.000 \\
 & SlotGAT & 0.265 & 0.265 & 1.000 & 1.000 & 1.000 & 1.000 \\
\bottomrule
\end{tabular}
\end{table}

\begin{table}[!ht]
\color{red}\captionsetup{font+=red}%
\centering
\footnotesize
\setlength{\tabcolsep}{4pt}
\caption{Change of the task metric (Micro-F1 or MRR, in points) from the same method's clean value at $\varepsilon = 0.1$, averaged over seeds and the three kinds. Inv = Invariant, Orig = Original (mean over variants), Univ = Universal Graph; the Orig and Univ columns repeat across the invariant versions of a model. Symbols as in Table~\ref{tab:rob-tau}.}
\label{tab:rob-metric}
\begin{tabular}{llccccccc}
\toprule
& & & \multicolumn{3}{c}{Noise in the mapping} & \multicolumn{3}{c}{Noise in the data} \\
\cmidrule(lr){4-6}\cmidrule(lr){7-9}
Task & Model & Inv, clean & Inv & Orig & Univ & Inv & Orig & Univ \\
\midrule
\multirow{9}{*}{IMDb-NC} & RGCN & 65.31 & $-$0.60 & $-$1.13 & $-$1.33 & $-$1.20 & $-$1.34 & $-$1.26 \\
 & SlotGAT & 66.11 & $-$1.24 & $-$1.11 & $-$0.98 & $-$1.61 & $-$1.00 & $-$0.47 \\
 & MAGNN + Intersect & 62.48 & $-$0.40 & $-$0.46 & $-$0.80 & $-$0.76 & $-$0.44 & $-$1.09 \\
 & MAGNN + Union & 63.08 & $-$0.60 & $-$0.46 & $-$0.80 & $-$0.89 & $-$0.44 & $-$1.09 \\
 & SeHGNN & 65.35 & $-$2.56 & $-$1.80 & $-$1.40 & $-$3.27 & $-$1.05 & $-$2.33 \\
 & {\color{red}PAIN} & 56.62 & $-$0.36 & $-$0.54 & $-$1.05 & $-$0.11 & $-$0.31 & $-$0.86 \\
 & {\color{red}PAIN + Reduced} & 58.13 & $-$0.92 & $-$0.54 & $-$1.05 & $-$0.86 & $-$0.31 & $-$0.86 \\
 & {\color{red}PathNet} & 59.97 & $+$0.14 & $-$0.11 & $+$1.22 & $+$0.21 & $-$0.01 & $+$1.40 \\
 & {\color{red}PathNet + Reduced} & 59.29 & $+$0.97 & $-$0.11 & $+$1.22 & $+$1.40 & $-$0.01 & $+$1.40 \\
\midrule
\multirow{10}{*}{Freebase-NC} & RGCN & 68.95 & 0.00 & $-$0.15 & $-$0.47 & $-$2.16 & $-$2.03 & $-$2.77 \\
 & SlotGAT$^{\ddagger}$ & 63.96 & 0.00 & $-$2.80 & $-$3.16 & $-$2.56 & $-$3.36 & $-$2.56 \\
 & MAGNN + Intersect & 60.21 & 0.00 & $-$0.03 & $+$0.23 & $-$1.45 & $-$1.68 & $-$1.45 \\
 & MAGNN + Union & 61.07 & 0.00 & $-$0.03 & $+$0.23 & $-$2.26 & $-$1.68 & $-$1.45 \\
 & SeHGNN & 63.59 & 0.00 & $-$0.25 & $-$0.16 & $-$3.35 & $-$3.71 & $-$3.35 \\
 & SeHGNN + relation-aware & 66.37 & 0.00 & $-$0.87 & $-$0.88 & $-$3.12 & $-$2.82 & $-$2.31 \\
 & {\color{red}PAIN}$^{\ddagger}$ & 53.91 & 0.00 & $-$0.95 & $-$2.87 & $-$1.47 & $-$2.87 & $-$2.39 \\
 & {\color{red}PAIN + Reduced}$^{\ddagger}$ & 61.41 & 0.00 & $-$0.95 & $-$2.87 & $-$5.90 & $-$2.87 & $-$2.39 \\
 & {\color{red}PathNet}$^{\ddagger}$ & 57.11 & 0.00 & $-$2.56 & $-$3.22 & $-$2.94 & $-$3.81 & $-$3.00 \\
 & {\color{red}PathNet + Reduced}$^{\ddagger}$ & 62.08 & 0.00 & $-$2.56 & $-$3.22 & $-$3.94 & $-$3.81 & $-$3.00 \\
\midrule
\multirow{4}{*}{IMDb-LP} & RGCN$^{\dagger}$ & 20.01 & $+$1.18 & $-$2.42 & $-$0.07 & $+$1.42 & $-$2.16 & $+$0.02 \\
 & SlotGAT & 25.14 & $-$0.41 & $-$0.21 & $-$0.88 & $-$0.15 & $-$0.54 & $-$0.20 \\
 & MAGNN + Intersect & 28.11 & $-$0.10 & $+$0.46 & $+$0.02 & $-$0.46 & $+$0.21 & $-$0.32 \\
 & MAGNN + Union & 28.45 & $-$0.02 & $+$0.46 & $+$0.02 & $-$0.35 & $+$0.21 & $-$0.32 \\
\midrule
\multirow{4}{*}{DBLP-LP} & RGCN & 40.24 & $-$0.60 & $-$1.53 & $-$1.88 & $-$2.83 & $-$1.44 & $-$2.83 \\
 & SlotGAT & 55.65 & $-$0.05 & $+$0.07 & $-$0.31 & $-$0.48 & $-$0.04 & $-$0.48 \\
 & MAGNN + Intersect$^{\dagger}$ & 31.81 & 0.00 & $-$2.19 & $-$7.61 & 0.00 & $-$1.29 & $-$7.17 \\
 & MAGNN + Union & 40.14 & $-$2.10 & $-$2.19 & $-$7.61 & $-$7.17 & $-$1.29 & $-$7.17 \\
\midrule
\multirow{2}{*}{WN18RR-LP} & RGCN & 38.02 & 0.00 & $-$0.09 & $+$0.35 & $-$3.97 & $-$4.58 & $-$3.47 \\
 & SlotGAT & 36.62 & 0.00 & $-$0.04 & $+$0.11 & $-$4.16 & $-$4.28 & $-$3.93 \\
\bottomrule
\end{tabular}
\end{table}

\subsection{Training Under a Message Budget}
\label{sec:appendix-budget}

Section~\ref{sec:experiment} reports that the cost of invariance is the size of the compiled structural bias, and that it is large only where the mined mappings materialize hundreds of millions of shortcut edges. Here we ask whether that cost can be reduced without giving up invariance: we bound the number of messages each node receives, and we measure the training time, the accuracy, and the invariance of every method under the bound.

\noindent\textbf{Setup.}
A \emph{message budget} $K$ keeps, for every destination node and every relation, at most $K$ incoming propagation edges; when a node has more, it keeps the $K$ with the smallest value of a fixed pseudo-random function of the seed, the name of the relation, and the two endpoints. $K = \infty$ is the model of Table~\ref{tab:main-compact-results}. The kept set depends only on the compiled structural bias, never on the variant's layout, so it is an instance of rule~(iii) of Section~\ref{sec:appendix-mappings}: every variant compiles the same bias and therefore keeps the same edges, and the invariant versions stay exactly invariant at every $K$. The Original and Universal Graph arms receive the same rule on their own edges. Because the rule uses the name of the relation, a shortcut relation materialized in an Original keeps exactly the edges the Invariant keeps for it, and all arms are compared at the same budget. On Freebase and WN18RR the budget applies to the shortcut relations only; the base relations, which determine the shortcuts (Section~\ref{sec:appendix-datasets}), are never capped. IMDb has no shortcut relations, and its densest relations are base relations (year--movie, and year--link in the {\color{red}{Invariant}}), so on IMDb every relation is capped.

Each architecture is capped in its own unit. SlotGAT, RGCN, and CMPNN propagate along the compiled edges, so $K$ applies to them directly. PAIN enumerates rooted paths: on IMDb it keeps at most $K$ neighbors per node and relation before the paths are enumerated, and on Freebase, where it already samples four neighbors per source and relation and $256$ paths per root (Section~\ref{sec:appendix-methods}), we vary both numbers one at a time. PathNet reads $W = 40$ sampled walks per target in every epoch, so its cost per epoch is set by $W$ and not by the graph. We vary $W$ on both tasks, and on Freebase we also apply $K$ to the graph from which the walks are drawn. RGCN on Freebase samples a fan-out of $F = 4$ neighbors per relation and layer, and we vary $F$ at $K = \infty$ as well. Architectures, hyper-parameters, and the training protocol are otherwise those of Section~\ref{sec:appendix-methods}, and every point is run with the three seeds of the main study. We report both invariant versions of PAIN and PathNet, as in Section~\ref{sec:appendix-robustness}: {\color{red}{the Invariant and Invariant Reduced (Section~\ref{sec:appendix-mappings}).}} On Freebase, PAIN's and PathNet's {\color{red}{Invariant Reduced}} {\color{red}{drops the compositions, which their paths and walks reach through the base relations (Section~\ref{sec:appendix-mappings}), and therefore coincides with the Freebase1 Original}}, which no shortcut cap touches; on IMDb, PathNet's {\color{red}{Invariant Reduced}} coincides with the Universal Graph. Time is seconds per training epoch on one V100. For PAIN and PathNet it is measured in a separate timing run per configuration (one seed); for the other models it is the mean over the training runs {\color{red}{(for PAIN's Invariant on Freebase, which has no timing run, it is the mean over its training runs, which match the timing runs within $1\%$ for the Freebase1 Original)}}.

\noindent\textbf{Invariance holds at every budget.}
At all $48$ points at which an invariant version is trained on more than one variant ($39$ of them under a budget), the variants end with identical checkpoints for every seed, so Kendall-$\tau = 1$. The Originals stay as far from invariant as without the budget: their Kendall-$\tau$ remains between $0.49$ and $0.56$ for SlotGAT on Freebase-NC (Table~\ref{tab:budget-nc}). On PAIN IMDb-NC it falls from $0.748$ to $0.647$--$0.665$, because the capped year relation removes the rooted paths that the four Originals shared. Capping also leaves the coincidences above intact: PAIN's {\color{red}{Invariant Reduced}} and the Universal Graph on IMDb have identical checkpoints at every $K$.

\noindent\textbf{SlotGAT: two orders of magnitude faster, no loss in accuracy.}
SlotGAT computes one attention distribution over all incoming messages of a channel, and on Freebase the shortcut relations give about $45\%$ of the test books $3{,}000$ or more incoming messages. A budget of $K = 512$ keeps $8.0\%$ of SlotGAT's $750.5$ million messages, and $K = 4$ keeps $0.39\%$. Training time per epoch falls from $535$ seconds to $21.3$ ($25\times$) at $K = 512$ and to $1.59$ ($337\times$) at $K = 4$, and peak training memory falls from $9.9$ to about $4.5$ GiB. Accuracy does not fall: the Invariant scores $64.05$--$64.89$ at every budget, at or above its $63.96$ without the budget. The Originals' mean stays between $65.18$ and $65.67$, so the budget neither closes nor widens the gap to them.

\noindent\textbf{PAIN: cheaper and more accurate.}
On IMDb-NC, $K = 4$ reduces the rooted paths of the {\color{red}{Invariant}} from $32.4$ to $2.5$ million and those of {\color{red}{Invariant Reduced}} from $11.2$ to $1.9$ million. Time per epoch falls $13.3\times$ for the {\color{red}{Invariant}} ($107$ to $8.0$ seconds) and $5.9\times$ for {\color{red}{Invariant Reduced}} ($35.7$ to $6.1$). Unlike for SlotGAT, every method also becomes more accurate: at $K = 4$ the Original gains $4.1$ points, {\color{red}{Invariant Reduced}} $3.0$, and the {\color{red}{Invariant}} $7.9$ ($56.62$ to $64.47$). Which of the two invariant versions is more accurate changes with $K$, so we do not rank them. On Freebase-NC, $64$ instead of $256$ paths per root makes PAIN $3.0\times$ faster ($115$ to $38$ seconds per epoch) and every method more accurate (the {\color{red}{Invariant}} $53.91$ to $56.34$, Original $57.11$ to $59.13$), while $1{,}024$ paths cost $1.4\times$ more for no consistent gain. The number of neighbors per relation ($2$ to $16$) barely changes the time ($99$--$115$ seconds) and has no consistent effect on the {\color{red}{Invariant}} ($52.59$--$54.45$), but more neighbors lower {\color{red}{Invariant Reduced}} ($61.41$ at four, $56.30$ and $57.41$ at eight and sixteen). The configuration of Table~\ref{tab:main-compact-results} is therefore not on the efficient frontier for PAIN, and $64$ paths per root improves every method.

\noindent\textbf{PathNet: $W$ sets the time, $K$ does not matter.}
With $W = 10$ instead of $40$ walks per target, an epoch is $3.0\times$ faster on Freebase-NC ($1.84$ to $0.62$ seconds) and $3.2\times$ faster on IMDb-NC ($0.35$ to $0.11$), and the {\color{red}{Invariant}} stays within $0.4$ points of its accuracy at $W = 40$ at every $W$ on both tasks. On Freebase, capping the shortcut relations reduces the walk graph from $375$ to $2.1$ million pairs and the time per epoch by $1.75\times$, but it moves no method by more than $1.4$ points. {\color{red}{Invariant Reduced}} stays $4.3$--$5.9$ points above the {\color{red}{Invariant}} at every budget, so the shortcut relations do not cost PathNet accuracy merely through their density. Without the shortcut relations, the walk graph of Invariant Reduced is also cheaper to train on: $0.90$ seconds per epoch at $W = 40$, about half of the Invariant's $1.84$.

\noindent\textbf{Controls.}
Table~\ref{tab:budget-controls} reports the cells where we expected the budget to change little. RGCN on Freebase-NC already samples four neighbors per relation, so $K$ changes which edges it can draw but not how many: its Invariant stays at $68.05$--$68.93$ at every $K$ (reference $68.70$) and the time per epoch hardly changes. The fan-out $F$ sets the time ($31.3$ seconds at $F = 2$ to $51.5$ at $F = 16$) at no consistent change in accuracy, so $F = 4$ is close to the efficient frontier. For this comparison, all arms of RGCN use a sampler keyed on the relation name, so that every arm draws the same neighbors of a shared relation. The reference row is therefore a rerun of the cell of Table~\ref{tab:main-compact-results} with this sampler: the change of key alone lowers the Universal Graph from $68.64$ to $67.74$ and moves every other arm by at most $0.3$ points. On WN18RR, $90\%$ of the propagation edges of RGCN's and SlotGAT's {\color{red}{Invariant}} belong to shortcut relations, but entity degrees are small, and $K = 8$ keeps $63\%$ of the edges. Accuracy is unchanged or slightly higher (RGCN $38.02$ to $38.66$, SlotGAT $36.62$ to $37.03$), and SlotGAT's time per epoch falls by a third. CMPNN's Invariant on WN18RR stays within its seed-to-seed variation ($41.01$ to $41.96$) while its time per epoch falls by a third at $K = 8$, and its Originals stay at Kendall-$\tau = 0.662$--$0.668$. CMPNN's Invariant Reduced keeps none of the shortcut relations, which its propagation layers recompose from the base relations (Section~\ref{sec:appendix-mappings}), so no budget changes it (we verified that its compiled structural bias is identical at every $K$): it stays at $42.38$.

\begin{table}[!ht]
\color{red}\captionsetup{font+=red}%
\centering
\footnotesize
\setlength{\tabcolsep}{2.5pt}
\caption{Node classification under a message budget. Micro-F1, mean over variants $\pm$ the mean seed-to-seed standard deviation; Kendall-$\tau$ of the Originals across variants (the Invariant has Kendall-$\tau = 1$ at every point); time per training epoch in seconds on one V100. $K$: propagation edges kept per destination node and relation; PAIN on Freebase: neighbors per relation\,/\,paths per root; PathNet: $W$ walks per target. The first row of each block is the configuration of Table~\ref{tab:main-compact-results}, and its values equal that table.}
\label{tab:budget-nc}
\resizebox{\columnwidth}{!}{%
\begin{tabular}{lllccccccc}
\toprule
& & & \multicolumn{4}{c}{Micro-F1 $\uparrow$} & Kendall-$\tau$ $\uparrow$ & \multicolumn{2}{c}{Time (s/epoch) $\downarrow$} \\
\cmidrule(lr){4-7}\cmidrule(lr){8-8}\cmidrule(lr){9-10}
Task & Model & Budget & Orig & Univ & {\color{red}Inv} & {\color{red}Inv Reduced} & Orig & {\color{red}Inv} & {\color{red}Inv Reduced} \\
\midrule
 \multirow{8}{*}{IMDb-NC} & \multirow{4}{*}{PAIN} & $K{=}\infty$ & 56.18\textsubscript{$\pm$0.49} & 58.13\textsubscript{$\pm$0.83} & 56.62\textsubscript{$\pm$0.54} & 58.13\textsubscript{$\pm$0.83} & 0.748 & 107 & 35.7 \\
 &  & $K{=}16$ & 59.61\textsubscript{$\pm$1.32} & 60.73\textsubscript{$\pm$0.15} & 60.93\textsubscript{$\pm$1.33} & 60.73\textsubscript{$\pm$0.15} & 0.647 & 20.6 & 13.2 \\
 &  & $K{=}8$ & 60.04\textsubscript{$\pm$1.69} & 62.00\textsubscript{$\pm$1.73} & 59.97\textsubscript{$\pm$1.66} & 62.00\textsubscript{$\pm$1.73} & 0.649 & 13.3 & 9.42 \\
 &  & $K{=}4$ & 60.27\textsubscript{$\pm$0.70} & 61.16\textsubscript{$\pm$1.75} & 64.47\textsubscript{$\pm$0.68} & 61.16\textsubscript{$\pm$1.75} & 0.665 & 8.04 & 6.05 \\
\cmidrule(lr){2-10}
 & \multirow{4}{*}{PathNet} & $W{=}40$ & 59.91\textsubscript{$\pm$0.50} & 59.29\textsubscript{$\pm$1.18} & 59.97\textsubscript{$\pm$0.78} & 59.29\textsubscript{$\pm$1.18} & 0.858 & 0.35 & {\color{red}0.34} \\
 &  & $W{=}10$ & 59.69\textsubscript{$\pm$0.71} & 60.65\textsubscript{$\pm$0.54} & 59.65\textsubscript{$\pm$0.28} & 60.65\textsubscript{$\pm$0.54} & 0.946 & 0.11 & {\color{red}0.10} \\
 &  & $W{=}20$ & 59.93\textsubscript{$\pm$0.69} & 60.53\textsubscript{$\pm$0.26} & 60.09\textsubscript{$\pm$0.15} & 60.53\textsubscript{$\pm$0.26} & 0.810 & 0.19 & {\color{red}0.17} \\
 &  & $W{=}80$ & 59.85\textsubscript{$\pm$0.32} & 59.65\textsubscript{$\pm$0.25} & 59.97\textsubscript{$\pm$0.23} & 59.65\textsubscript{$\pm$0.25} & 0.948 & 0.69 & {\color{red}0.71} \\
\midrule
 \multirow{21}{*}{Freebase-NC} & \multirow{6}{*}{SlotGAT} & $K{=}\infty$ & 65.50\textsubscript{$\pm$0.95} & 63.96\textsubscript{$\pm$0.61} & \multicolumn{2}{c}{63.96\textsubscript{$\pm$0.61}} & 0.551 & \multicolumn{2}{c}{535} \\
 &  & $K{=}1000$ & 65.26\textsubscript{$\pm$0.64} & 64.36\textsubscript{$\pm$0.49} & \multicolumn{2}{c}{64.36\textsubscript{$\pm$0.49}} & 0.534 & \multicolumn{2}{c}{39.2} \\
 &  & $K{=}512$ & 65.50\textsubscript{$\pm$0.68} & 64.89\textsubscript{$\pm$0.78} & \multicolumn{2}{c}{64.89\textsubscript{$\pm$0.78}} & 0.494 & \multicolumn{2}{c}{21.3} \\
 &  & $K{=}64$ & 65.18\textsubscript{$\pm$0.83} & 64.05\textsubscript{$\pm$0.46} & \multicolumn{2}{c}{64.05\textsubscript{$\pm$0.46}} & 0.530 & \multicolumn{2}{c}{4.77} \\
 &  & $K{=}8$ & 65.67\textsubscript{$\pm$0.79} & 64.76\textsubscript{$\pm$0.90} & \multicolumn{2}{c}{64.76\textsubscript{$\pm$0.90}} & 0.539 & \multicolumn{2}{c}{1.82} \\
 &  & $K{=}4$ & 65.54\textsubscript{$\pm$0.88} & 64.32\textsubscript{$\pm$0.11} & \multicolumn{2}{c}{64.32\textsubscript{$\pm$0.11}} & 0.564 & \multicolumn{2}{c}{1.59} \\
\cmidrule(lr){2-10}
 & \multirow{6}{*}{PAIN} & $4\,/\,256$ & 57.11\textsubscript{$\pm$1.33} & 54.75\textsubscript{$\pm$0.76} & 53.91\textsubscript{$\pm$1.85} & 61.41\textsubscript{$\pm$1.13} & 0.562 & {\color{red}133} & 115 \\
 &  & $4\,/\,64$ & 59.13\textsubscript{$\pm$0.91} & 55.94\textsubscript{$\pm$0.44} & 56.34\textsubscript{$\pm$0.57} & 61.66\textsubscript{$\pm$1.05} & 0.593 & {\color{red}39.4} & 38.0 \\
 &  & $4\,/\,1024$ & 57.49\textsubscript{$\pm$1.09} & 53.15\textsubscript{$\pm$1.49} & 54.51\textsubscript{$\pm$0.39} & 60.57\textsubscript{$\pm$1.08} & 0.572 & {\color{red}259} & 159 \\
 &  & $2\,/\,256$ & 57.71\textsubscript{$\pm$1.25} & 53.17\textsubscript{$\pm$1.13} & 54.08\textsubscript{$\pm$0.98} & 60.21\textsubscript{$\pm$1.03} & 0.606 & {\color{red}132} & 99.4 \\
 &  & $8\,/\,256$ & 55.74\textsubscript{$\pm$1.78} & 54.28\textsubscript{$\pm$1.11} & 52.59\textsubscript{$\pm$0.82} & 56.30\textsubscript{$\pm$2.77} & 0.590 & {\color{red}135} & 115 \\
 &  & $16\,/\,256$ & 55.68\textsubscript{$\pm$1.53} & 52.67\textsubscript{$\pm$1.46} & 54.45\textsubscript{$\pm$2.79} & 57.41\textsubscript{$\pm$1.32} & 0.603 & {\color{red}134} & 115 \\
\cmidrule(lr){2-10}
 & \multirow{9}{*}{PathNet} & $K{=}\infty$, $W{=}40$ & 60.31\textsubscript{$\pm$0.76} & 57.03\textsubscript{$\pm$0.15} & 57.11\textsubscript{$\pm$0.36} & 62.08\textsubscript{$\pm$0.83} & 0.669 & 1.84 & 0.90 \\
 &  & $K{=}1000$ & 59.66\textsubscript{$\pm$0.70} & 56.27\textsubscript{$\pm$0.34} & 56.82\textsubscript{$\pm$0.40} & 62.08\textsubscript{$\pm$0.83} & 0.673 & 1.69 & 0.90 \\
 &  & $K{=}512$ & 59.28\textsubscript{$\pm$0.83} & 55.81\textsubscript{$\pm$0.52} & 56.19\textsubscript{$\pm$0.36} & 62.08\textsubscript{$\pm$0.83} & 0.676 & 1.63 & 0.90 \\
 &  & $K{=}64$ & 60.00\textsubscript{$\pm$0.55} & 56.65\textsubscript{$\pm$0.74} & 56.21\textsubscript{$\pm$0.13} & 62.08\textsubscript{$\pm$0.83} & 0.658 & 1.41 & 0.90 \\
 &  & $K{=}8$ & 60.72\textsubscript{$\pm$0.57} & 56.65\textsubscript{$\pm$0.84} & 57.78\textsubscript{$\pm$0.25} & 62.08\textsubscript{$\pm$0.83} & 0.677 & 1.12 & 0.90 \\
 &  & $K{=}4$ & 60.85\textsubscript{$\pm$0.73} & 58.41\textsubscript{$\pm$0.28} & 57.76\textsubscript{$\pm$0.49} & 62.08\textsubscript{$\pm$0.83} & 0.689 & 1.05 & 0.90 \\
 &  & $W{=}10$ & 59.67\textsubscript{$\pm$0.46} & 57.30\textsubscript{$\pm$0.13} & 56.76\textsubscript{$\pm$0.68} & 62.54\textsubscript{$\pm$0.81} & 0.699 & 0.62 & 0.37 \\
 &  & $W{=}20$ & 60.24\textsubscript{$\pm$0.66} & 57.28\textsubscript{$\pm$0.65} & 57.15\textsubscript{$\pm$1.11} & 62.92\textsubscript{$\pm$1.14} & 0.681 & 1.03 & 0.55 \\
 &  & $W{=}80$ & 60.26\textsubscript{$\pm$0.77} & 57.41\textsubscript{$\pm$0.54} & 57.11\textsubscript{$\pm$0.82} & 62.85\textsubscript{$\pm$0.80} & 0.681 & 3.41 & 1.58 \\
\bottomrule
\end{tabular}
}
\end{table}

\begin{table}[!ht]
\color{red}\captionsetup{font+=red}%
\centering
\footnotesize
\setlength{\tabcolsep}{2.5pt}
\caption{Controls under a message budget: RGCN on Freebase-NC (Micro-F1; $F$: sampled neighbors per relation and layer) and WN18RR-LP (MRR). Columns as in Table~\ref{tab:budget-nc}, with the single invariant version of RGCN and SlotGAT and the Invariant of CMPNN (Inv), whose time is reported. RGCN's Freebase reference row is a rerun of the cell of Table~\ref{tab:main-compact-results} with a sampler keyed on the relation name (see text). In every arm, CMPNN removes the copies of a training query from the message graph (Section~\ref{sec:appendix-methods}).}
\label{tab:budget-controls}
\resizebox{\columnwidth}{!}{%
\begin{tabular}{lllccccc}
\toprule
& & & \multicolumn{3}{c}{Micro-F1 / MRR $\uparrow$} & Kendall-$\tau$ $\uparrow$ & Time $\downarrow$ \\
\cmidrule(lr){4-6}\cmidrule(lr){7-7}\cmidrule(lr){8-8}
Task & Model & Budget & Orig & Univ & Inv & Orig & (s/epoch) \\
\midrule
 \multirow{9}{*}{Freebase-NC} & \multirow{9}{*}{RGCN} & $K{=}\infty$, $F{=}4$ & 68.41\textsubscript{$\pm$0.47} & 67.74\textsubscript{$\pm$0.19} & 68.70\textsubscript{$\pm$0.44} & 0.715 & 34.6 \\
 &  & $K{=}1000$ & 68.47\textsubscript{$\pm$0.34} & 68.41\textsubscript{$\pm$0.19} & 68.62\textsubscript{$\pm$0.58} & 0.702 & 33.6 \\
 &  & $K{=}512$ & 68.47\textsubscript{$\pm$0.39} & 68.68\textsubscript{$\pm$0.21} & 68.05\textsubscript{$\pm$0.52} & 0.697 & 33.8 \\
 &  & $K{=}64$ & 68.28\textsubscript{$\pm$0.33} & 68.05\textsubscript{$\pm$0.33} & 68.93\textsubscript{$\pm$0.56} & 0.706 & 33.6 \\
 &  & $K{=}8$ & 68.52\textsubscript{$\pm$0.39} & 68.59\textsubscript{$\pm$0.43} & 68.59\textsubscript{$\pm$0.60} & 0.719 & 33.1 \\
 &  & $K{=}4$ & 68.41\textsubscript{$\pm$0.50} & 68.24\textsubscript{$\pm$0.51} & 68.49\textsubscript{$\pm$0.75} & 0.712 & 30.9 \\
 &  & $F{=}2$ & 68.80\textsubscript{$\pm$0.47} & 68.36\textsubscript{$\pm$0.38} & 67.94\textsubscript{$\pm$0.41} & 0.721 & 31.3 \\
 &  & $F{=}8$ & 68.22\textsubscript{$\pm$0.78} & 68.74\textsubscript{$\pm$0.43} & 68.55\textsubscript{$\pm$0.36} & 0.693 & 41.6 \\
 &  & $F{=}16$ & 68.82\textsubscript{$\pm$0.54} & 68.51\textsubscript{$\pm$0.00} & 69.01\textsubscript{$\pm$0.29} & 0.707 & 51.5 \\
\midrule
 \multirow{9}{*}{WN18RR-LP} & \multirow{3}{*}{RGCN} & $K{=}\infty$ & 38.20\textsubscript{$\pm$0.41} & 37.61\textsubscript{$\pm$0.25} & 38.02\textsubscript{$\pm$0.19} & 0.239 & 0.93 \\
 &  & $K{=}64$ & 37.93\textsubscript{$\pm$0.46} & 37.47\textsubscript{$\pm$0.70} & 38.20\textsubscript{$\pm$0.13} & 0.272 & 0.96 \\
 &  & $K{=}8$ & 38.22\textsubscript{$\pm$0.59} & 37.81\textsubscript{$\pm$0.77} & 38.66\textsubscript{$\pm$0.38} & 0.269 & 0.86 \\
\cmidrule(lr){2-8}
 & \multirow{3}{*}{SlotGAT} & $K{=}\infty$ & 36.57\textsubscript{$\pm$0.08} & 36.35\textsubscript{$\pm$0.01} & 36.62\textsubscript{$\pm$0.17} & 0.265 & 14.3 \\
 &  & $K{=}64$ & 36.65\textsubscript{$\pm$0.10} & 36.81\textsubscript{$\pm$0.06} & 36.81\textsubscript{$\pm$0.18} & 0.267 & 12.2 \\
 &  & $K{=}8$ & 36.66\textsubscript{$\pm$0.10} & 36.89\textsubscript{$\pm$0.19} & 37.03\textsubscript{$\pm$0.06} & 0.265 & 9.78 \\
\cmidrule(lr){2-8}
 & \multirow{3}{*}{CMPNN} & $K{=}\infty$ & 42.20\textsubscript{$\pm$1.51} & 41.07\textsubscript{$\pm$0.43} & 41.01\textsubscript{$\pm$1.71} & 0.665 & 4967 \\  %
 &  & $K{=}64$ & 42.15\textsubscript{$\pm$1.23} & 41.31\textsubscript{$\pm$0.84} & 41.14\textsubscript{$\pm$0.40} & 0.662 & 4472 \\
 &  & $K{=}8$ & 42.50\textsubscript{$\pm$0.84} & 41.44\textsubscript{$\pm$0.23} & 41.96\textsubscript{$\pm$0.75} & 0.668 & 3215 \\
\bottomrule
\end{tabular}
}
\end{table}

\subsection{Inference on Unseen Variants}
\label{sec:appendix-unseen}

Theorem~\ref{theorem:transform} makes the output of an invariant version a function of the compiled structural bias alone (Section~\ref{sec:appendix-mappings}). A model trained on one variant should therefore apply, with no further training, to any graph whose compiled bias is the same, including graphs that combine the switchings in ways that no variant does. Here we test this directly. We train each invariant version on the first variant only, and we evaluate the trained model on graphs it has never seen.

\noindent\textbf{Setup.}
We use two kinds of unseen graph. A \emph{mixed} graph applies a switching to only some of its occurrences. Starting from each variant, every occurrence of the switching's pattern is rewritten independently with probability $0.5$, using a pseudo-random draw determined by the variant and the occurrence. On IMDb and DBLP, a mixed graph therefore stores the relocated attribute in two places at once: on IMDb some movies keep their directors and actors on the movie and others on the link node, and on DBLP some papers' areas are stored where the variant stores them and others where the switching moves them. On WN18RR and Freebase, a mixed graph materializes a pseudo-randomly chosen half of the edges of every added relation, starting from WN18RR2, WN18RR3, and the universal graph, and from Freebase2, Freebase3, and the universal graph. No variant and no composition of the switchings applied to whole graphs produces a mixed graph, but each occurrence is still rewritten one to one, so the mixed graph contains the same information as the variants (Section~\ref{sec:repindep}). The second kind is the \emph{universal graph}, the union of all variants and the input of the Universal Graph arm, which contains every encoding at once. For each invariant version reported in Section~\ref{sec:appendix-mappings}, we take the model trained on IMDb1, DBLP1, WN18RR1, or Freebase1, compute the compiled structural bias of each unseen graph with the same preprocessing step, and predict the test split. We compare the outputs with those of the same trained model on its own training variant. {\color{red}{Both are computed in the same run.}}

\noindent\textbf{The invariant versions give identical outputs.}
On every mixed graph and on the universal graph, the compiled structural bias equals the one compiled from the training variant, and the outputs are bitwise identical to the outputs on the training variant (Table~\ref{tab:unseen}): the maximum absolute difference of every output probability is $0$, Kendall-$\tau$ is $1$, and the task metric is unchanged. This holds for every architecture and for both invariant structural biases of PAIN, PathNet, and CMPNN. A trained invariant version therefore needs no retraining for a variant it has not seen, and no knowledge of which variant the graph is.

\noindent\textbf{Baselines.}
Of the three baselines, only Augmentation can be evaluated on an unseen graph without further choices. It is trained on every variant, so it has parameters for every relation that a mixed graph contains, but it has never seen the mixture itself. Its outputs move on almost every task: on the mixed graphs its Kendall-$\tau$ against the same variant without mixing falls to $0.833$ for RGCN and {\color{red}$0.735$} for CMPNN on WN18RR-LP, and the task metric changes by up to $3.75$ points (CMPNN on IMDb-LP), although the model has been trained on both encodings that the mixed graph combines. The universal graph, which stores every encoding at once, moves it further: Kendall-$\tau$ against the variants falls to $0.774$ for SlotGAT on Freebase-NC, where Micro-F1 changes by $4.17$ points, and RGCN on DBLP-LP loses $3.11$ points of MRR. The exceptions are MAGNN on IMDb-LP, DBLP-LP, and Freebase-NC and PathNet on IMDb-NC, whose Kendall-$\tau$ stays at $0.995$ or above. On some graphs, Augmentation meets input for which it has no trained parameters, and it can only drop that input ($^{\dagger}$ in Table~\ref{tab:unseen}). SeHGNN's relation-aware channels are sequences of relations, and Augmentation has a parameter for every sequence that occurs in some variant, but a mixed graph creates sequences that occur in none. In every IMDb variant an actor is attached either to the movies or to their link nodes, never to both; in a mixed graph an actor can be attached to one movie directly and to another through its link node, which creates the channel movie--actor--link. Such channels make up $52$ of the $131$ channels of every IMDb mixed graph and of the universal graph, which carries both encodings for every movie, and $86$ channels of the Freebase universal graph. On WN18RR the universal graph contains $1{,}539$ shortcut relations, with $100{,}666$ of its $893{,}629$ edges, that occur in none of the variants Augmentation is trained on. These outputs are what a trained Augmentation model gives on such a graph, but their change combines the change of representation with the loss of the dropped input; the invariant version drops nothing.

\noindent\textbf{Why not the Original and the Universal Graph.}
Neither can be evaluated on an unseen graph in a way that measures what this section asks. The Original is trained on a single variant, and a mixed graph contains relations that this variant does not have; the Original trained on IMDb1, for example, has never seen a director attached to a link node. RGCN, SlotGAT, and CMPNN keep separate parameters for each relation, and MAGNN and SeHGNN fix their metapaths and channels from the training variant's schema, so these architectures have no parameters for the new relations. Augmentation meets this problem only for combinations of encodings, and we drop those ($^{\dagger}$ above). For the Original, dropping would remove the whole encoding that its training variant does not use. On IMDb and DBLP, that is the relocated attribute of about half of the movies or papers, so the change in its outputs would measure the missing information rather than the model's sensitivity to the representation, which Table~\ref{tab:main-compact-results} already measures across the variants. On WN18RR and Freebase, the Original trained on the first variant has parameters for the base relations only, so dropping every other relation reduces each mixed graph and the universal graph to its training graph, and its outputs would be identical although the model is not invariant. Choosing parameters for the new relations instead would make the result reflect that choice. PAIN and PathNet would instead read paths and walks that mix encodings they were never trained on. The Universal Graph arm rewrites every input into the universal graph before the model reads it. Under that protocol its output on a mixed graph is identical by construction, so Kendall-$\tau = 1$ holds trivially, as in Table~\ref{tab:main-compact-results}, and the universal graph is its own training graph, so it is not unseen for this arm. Rewriting a mixed graph into the universal graph also requires applying each switching occurrence by occurrence, which is the work the compiled structural bias already does, and feeding it the mixed graph without the rewrite would test a different protocol from the one in Table~\ref{tab:main-compact-results}.

\begin{table}[!ht]
\color{red}\captionsetup{font+=red}%
\centering
\footnotesize
\setlength{\tabcolsep}{3pt}
\caption{Inference on unseen graphs, without retraining. Inv: the invariant version trained on the first variant, compared with its outputs on that variant; its outputs are bitwise identical in every cell. Aug: the Augmentation baseline, trained on all variants, compared on a mixed graph with the same variant without mixing and on the universal graph with each variant. Mixed graphs (switchings applied to half of their occurrences): $4$ on IMDb-NC, $2$ on IMDb-LP, $3$ on the other tasks. Kendall-$\tau$ and the absolute change of the task metric in points are averaged over graphs and seeds. Aug is one model per architecture, so its values repeat across the invariant versions of a model. $^{\dagger}$: Augmentation has no trained parameters for some channels or relations of the input, which are dropped (see text).}
\label{tab:unseen}
\begin{tabular}{llcccccccc}
\toprule
& & \multicolumn{4}{c}{Mixed graphs} & \multicolumn{4}{c}{Universal graph} \\
\cmidrule(lr){3-6}\cmidrule(lr){7-10}
& & \multicolumn{2}{c}{Inv} & \multicolumn{2}{c}{Aug} & \multicolumn{2}{c}{Inv} & \multicolumn{2}{c}{Aug} \\
\cmidrule(lr){3-4}\cmidrule(lr){5-6}\cmidrule(lr){7-8}\cmidrule(lr){9-10}
Task & Model & $\tau$ & $|\Delta|$ & $\tau$ & $|\Delta|$ & $\tau$ & $|\Delta|$ & $\tau$ & $|\Delta|$ \\
\midrule
\multirow{9}{*}{IMDb-NC} & RGCN & 1.000 & 0.00 & 0.966 & 0.33 & 1.000 & 0.00 & 0.953 & 0.30 \\
 & SlotGAT & 1.000 & 0.00 & 0.955 & 0.75 & 1.000 & 0.00 & 0.869 & 1.25 \\
 & MAGNN + Intersect & 1.000 & 0.00 & 0.948 & 0.78 & 1.000 & 0.00 & 0.943 & 0.75 \\
 & MAGNN + Union & 1.000 & 0.00 & 0.948 & 0.78 & 1.000 & 0.00 & 0.943 & 0.75 \\
 & SeHGNN & 1.000 & 0.00 & 0.889$^{\dagger}$ & 0.99 & 1.000 & 0.00 & 0.886$^{\dagger}$ & 1.29 \\
 & {\color{red}PAIN} & 1.000 & 0.00 & 0.924 & 0.60 & 1.000 & 0.00 & 0.901 & 0.63 \\
 & {\color{red}PAIN + Reduced} & 1.000 & 0.00 & 0.924 & 0.60 & 1.000 & 0.00 & 0.901 & 0.63 \\
 & {\color{red}PathNet} & 1.000 & 0.00 & 0.995 & 0.09 & 1.000 & 0.00 & 0.996 & 0.12 \\
 & {\color{red}PathNet + Reduced} & 1.000 & 0.00 & 0.995 & 0.09 & 1.000 & 0.00 & 0.996 & 0.12 \\
\midrule
\multirow{10}{*}{Freebase-NC} & RGCN & 1.000 & 0.00 & 0.995 & 0.06 & 1.000 & 0.00 & 0.978 & 0.08 \\
 & SlotGAT & 1.000 & 0.00 & 0.965 & 0.38 & 1.000 & 0.00 & 0.774 & 4.17 \\
 & MAGNN + Intersect & 1.000 & 0.00 & 0.996 & 0.05 & 1.000 & 0.00 & 0.995 & 0.07 \\  %
 & MAGNN + Union & 1.000 & 0.00 & 0.996 & 0.05 & 1.000 & 0.00 & 0.995 & 0.07 \\
 & SeHGNN & 1.000 & 0.00 & 0.962 & 0.41 & 1.000 & 0.00 & 0.932 & 0.46 \\
 & SeHGNN + relation-aware & 1.000 & 0.00 & 0.992 & 0.06 & 1.000 & 0.00 & 0.824$^{\dagger}$ & 0.54 \\
 & {\color{red}PAIN} & 1.000 & 0.00 & 0.972 & 0.44 & 1.000 & 0.00 & 0.908 & 2.91 \\
 & {\color{red}PAIN + Reduced} & 1.000 & 0.00 & 0.972 & 0.44 & 1.000 & 0.00 & 0.908 & 2.91 \\
 & {\color{red}PathNet} & 1.000 & 0.00 & 0.935 & 0.57 & 1.000 & 0.00 & 0.857 & 3.12 \\
 & {\color{red}PathNet + Reduced} & 1.000 & 0.00 & 0.935 & 0.57 & 1.000 & 0.00 & 0.857 & 3.12 \\
\midrule
\multirow{6}{*}{IMDb-LP} & RGCN & 1.000 & 0.00 & 0.949 & 0.02 & 1.000 & 0.00 & 0.983 & 0.03 \\
 & SlotGAT & 1.000 & 0.00 & 0.940 & 0.03 & 1.000 & 0.00 & 0.889 & 0.76 \\
 & MAGNN + Intersect & 1.000 & 0.00 & 0.999 & 0.01 & 1.000 & 0.00 & $>$0.999 & 0.00 \\
 & MAGNN + Union & 1.000 & 0.00 & 0.999 & 0.01 & 1.000 & 0.00 & $>$0.999 & 0.00 \\
 & {\color{red}CMPNN} & 1.000 & 0.00 & 0.883 & 3.75 & 1.000 & 0.00 & 0.883 & 3.48 \\
 & {\color{red}CMPNN + Reduced} & 1.000 & 0.00 & 0.883 & 3.75 & 1.000 & 0.00 & 0.883 & 3.48 \\
\midrule
\multirow{5}{*}{DBLP-LP} & RGCN & 1.000 & 0.00 & 0.974 & 0.29 & 1.000 & 0.00 & 0.871 & 3.11 \\
 & SlotGAT & 1.000 & 0.00 & 0.957 & 0.17 & 1.000 & 0.00 & 0.957 & 0.19 \\
 & MAGNN + Intersect & 1.000 & 0.00 & 1.000 & 0.00 & 1.000 & 0.00 & 1.000 & 0.00 \\  %
 & MAGNN + Union & 1.000 & 0.00 & 1.000 & 0.00 & 1.000 & 0.00 & 1.000 & 0.00 \\
 & CMPNN & 1.000 & 0.00 & 0.864 & 0.20 & 1.000 & 0.00 & 0.844 & 0.13 \\
\midrule
\multirow{4}{*}{WN18RR-LP} & RGCN & 1.000 & 0.00 & 0.833 & 0.81 & 1.000 & 0.00 & 0.655$^{\dagger}$ & 1.62 \\
 & SlotGAT & 1.000 & 0.00 & 0.922 & 0.12 & 1.000 & 0.00 & 0.808$^{\dagger}$ & 0.07 \\
 & {\color{red}CMPNN} & 1.000 & 0.00 & {\color{red}0.735} & {\color{red}0.38} & 1.000 & 0.00 & {\color{red}0.432}$^{\dagger}$ & {\color{red}2.24} \\  %
 & {\color{red}CMPNN + Reduced} & 1.000 & 0.00 & {\color{red}0.735} & {\color{red}0.38} & 1.000 & 0.00 & {\color{red}0.432}$^{\dagger}$ & {\color{red}2.24} \\  %
\bottomrule
\end{tabular}
\end{table}

\subsection{Incomplete Mappings}
\label{sec:appendix-incomplete}

The results so far give the algorithm of Section~\ref{section:minimalchange} every switching of the mapping $\tau$. A practitioner may know only some of them: some of the ways a dataset re-encodes its information are documented, others have never been noticed. Here we give the algorithm only a subset $\tau' \subset \tau$ of the switchings, which we call the \emph{known} switchings, and leave the data unchanged. Theorem~\ref{theorem:transform} applies to $\tau'$, so the invariant version is invariant across any two variants that the known switchings relate. We call each class of variants related by the known switchings a \emph{block}. Across blocks there is no guarantee, since variants in different blocks differ by a switching the model is not given. The edges that an unknown switching moves or adds are not removed: a variant that has them keeps them, and they enter its compiled structural bias as relations of their own, like any relation that no switching mentions. We therefore expect the models of a block to be bitwise identical, and models in different blocks to differ as the Originals of different variants do.

\noindent\textbf{Setup.}
The variants, architectures, hyper-parameters, and training protocol are those of Section~\ref{sec:appendix-methods}; only the set of switchings given to the algorithm changes. On every task we give the algorithm each switching alone. On IMDb-NC, the director switching alone relates IMDb1 to IMDb4 and IMDb2 to IMDb3, which agree on where the actor is stored, so the blocks are $\{\text{IMDb1}, \text{IMDb4}\}$ and $\{\text{IMDb2}, \text{IMDb3}\}$; the actor switching alone gives $\{\text{IMDb1}, \text{IMDb3}\}$ and $\{\text{IMDb2}, \text{IMDb4}\}$. On DBLP-LP, the switchings store the paper's area on its venue (DBLP2) and on its authors (DBLP3); we give the venue switching alone, with blocks $\{\text{DBLP1}, \text{DBLP2}\}$ and $\{\text{DBLP3}\}$. On WN18RR-LP, the inverse relations alone give $\{\text{WN18RR1}, \text{WN18RR2}\}$ and $\{\text{WN18RR3}\}$, and the shortcut relations alone give $\{\text{WN18RR1}, \text{WN18RR3}\}$ and $\{\text{WN18RR2}\}$. There, {\color{red}{the invariant versions of RGCN and SlotGAT use the semantic relations that occur in at least one variant: the $11$ base relations, their inverses, and the $526$ shortcut relations of WN18RR3. Their reference values therefore differ from Table~\ref{tab:main-compact-results}, whose invariant versions use all $2{,}087$ compiled relations}}. On Freebase-NC, the two-hop shortcut relations alone give $\{\text{Freebase1}, \text{Freebase2}\}$ and $\{\text{Freebase3}\}$, and the three-hop ones $\{\text{Freebase1}, \text{Freebase3}\}$ and $\{\text{Freebase2}\}$. IMDb-LP is not included: its two variants, IMDb1 and IMDb3, differ by a single switching, so the only incomplete mapping there gives the algorithm no switching at all. Every invariant version of Section~\ref{sec:appendix-mappings} is run on every one of these tasks on which it is reported, with the three seeds of the main study. Within a block, the preprocessing step turns every variant into exactly the same model input: the same propagation edges, labelled by the same semantic relations, the same node features, and the same training labels, which we confirm by comparing them element by element. Since training is deterministic given the input and the seed (Section~\ref{sec:appendix-mappings}), the model trained on one variant of a block is the model that would be trained on any other, so we train it once per block and evaluate it on every variant of the block. For the same reason, when the input of a block is exactly an input on which a model has already been trained in the main study, we reuse that model instead of training it again. For example, when {\color{red}{PAIN + Reduced}} on Freebase-NC is given only the two-hop switching, Freebase3 keeps its three-hop shortcut relations, so its input is Freebase3's own graph and its model is the Original trained on Freebase3. The other reused inputs are the one with every switching known and the universal graph. Table~\ref{tab:incomplete} reports the task metric averaged over variants and the mean pairwise Kendall-$\tau$ across all variants, as in Table~\ref{tab:main-compact-results}.

\noindent\textbf{Invariance holds exactly within blocks.}
Figure~\ref{fig:incomplete-blocks} shows the Kendall-$\tau$ of every pair of variants on IMDb-NC, and Table~\ref{tab:incomplete-blocks} splits it into pairs within and across blocks for every task. The prediction holds in both directions in all {\color{red}$51$} filled cells: the {\color{red}$69$} pairs of variants that the known switchings relate give bitwise identical outputs at every seed, and none of the other {\color{red}$138$} pairs reaches Kendall-$\tau = 1$. For RGCN, SlotGAT, MAGNN, and SeHGNN on IMDb-NC, a separate model is trained on every variant, so the identical outputs are an observation: models trained separately on the variants of a block end up with the same parameters. Elsewhere, one model serves every variant of a block (see the setup above), so the identity follows from the identical inputs, which, as on IMDb-NC and in the main study, give identical models. The blocks move with the known switching: the director switching alone makes IMDb1 identical to IMDb4 and IMDb2 to IMDb3, and the actor switching alone IMDb1 to IMDb3 and IMDb2 to IMDb4. Across blocks, where nothing is guaranteed, the invariant versions behave like the Originals on average: on the same pairs of variants, their Kendall-$\tau$ differs from the Original's by $+0.01$ on average, and by between $-0.16$ and $+0.27$. The {\color{red}{Invariant Reduced}} versions of PAIN and PathNet are the least stable across blocks: they account for the four largest drops below the Original, from $0.12$ to $0.16$. Because of the pairs within blocks, the mean pairwise Kendall-$\tau$ of Table~\ref{tab:incomplete} is above the Original's in {\color{red}$49$ of the $51$} cells; the two exceptions are {\color{red}{PAIN + Reduced}} with the actor switching ($0.734$ against $0.748$) and {\color{red}{PathNet + Reduced}} with the director switching ($0.818$ against $0.858$), both on IMDb-NC, where the drop across blocks outweighs the pairs within them. For RGCN on IMDb-NC it is $0.931$ with the director switching and $0.857$ with the actor switching, against $0.784$. Which switching is missing can be read off the pairwise Kendall-$\tau$: it is exactly $1$ on the pairs of variants the known switchings relate, and below $1$ on the others.

\begin{figure}[!ht]
\color{red}\captionsetup{font+=red}%
\centering
\includegraphics[width=\linewidth]{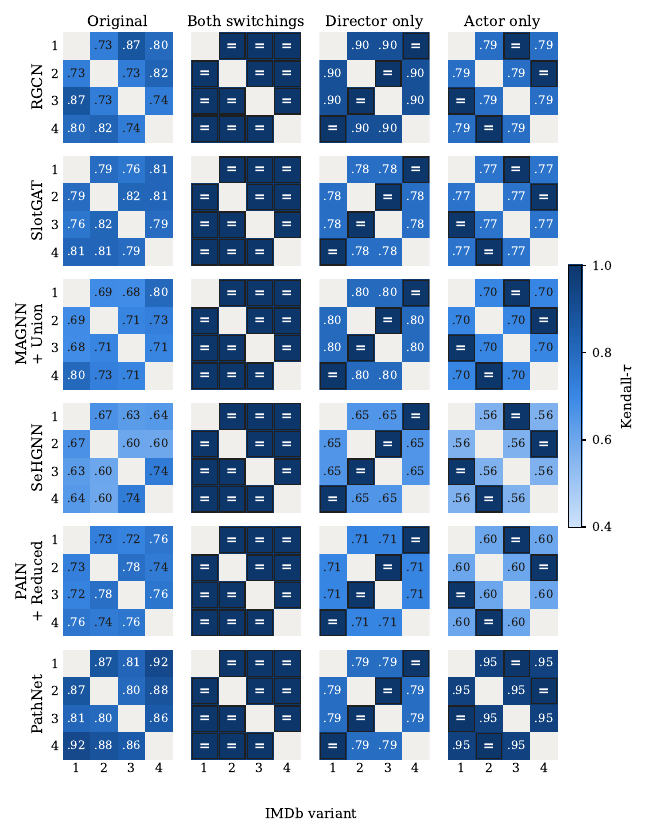}
\caption{Incomplete mappings on IMDb-NC: Kendall-$\tau$ between the models trained on two variants (mean over three seeds) when the algorithm is given both switchings or one of them, with the Original for reference. $=$: bitwise identical outputs at every seed. Outlined: the pairs of variants that the known switchings relate. Rows: the invariant versions of Table~\ref{tab:main-compact-results}; the others are in Table~\ref{tab:incomplete-blocks}. RGCN, SlotGAT, MAGNN, and SeHGNN are trained separately on every variant; PAIN and PathNet once per block.}
\label{fig:incomplete-blocks}
\end{figure}

\noindent\textbf{Accuracy moves toward the Original.}
With one known switching, the task metric lies between the Original's and the Invariant's, or within $0.74$ points of that range, except for RGCN on WN18RR-LP with the shortcut relations alone ($36.56$, against $38.20$ for the Original and $38.78$ with both switchings){\color{red}{ and CMPNN on WN18RR-LP with either switching alone ($40.02$ and $39.98$, against $42.20$ and $41.01$)}}. Where the Invariant is the more accurate arm, part of its gain can survive: RGCN on IMDb-NC reaches $63.76$ with the actor switching alone, against $63.05$ for the Original and $65.31$ with both, although the same switching leaves MAGNN and SeHGNN $0.18$ to $0.36$ points below their Originals. {\color{red}{PAIN + Reduced}} on Freebase-NC, {\color{red}{which drops the compositions that its paths reach through the base relations (Section~\ref{sec:appendix-mappings})}}, reaches $58.73$ and $59.78$ with the two-hop and the three-hop shortcut relations alone, against $57.11$ for the Original and $61.41$ with both: the variant whose shortcut relations are unknown keeps them and is its own Original. On DBLP-LP, the venue switching alone keeps most of RGCN's gain ($39.38$, against $34.37$ and $40.24$), because the block it forms contains DBLP2, whose Original is the least accurate of the three ($32.89$ MRR) and which reaches $40.24$ in that block. Where the Original is the more accurate arm, as for SlotGAT, {\color{red}{PAIN}}, and {\color{red}{PathNet}} on Freebase-NC, the metric moves back toward the Original's with the two-hop shortcut relations alone. With the three-hop ones alone, {\color{red}{PAIN}} and {\color{red}{PathNet}} stay at the Invariant's level ($53.91$ and $56.97$, against $53.91$ and $57.11$ with both): there, the block $\{\text{Freebase1}, \text{Freebase3}\}$ lacks only the six two-hop shortcut relations, and Freebase2 compiles to the full invariant structural bias.

\noindent\textbf{Metapaths and channels that skip a node.}
The invariant versions of SeHGNN and of MAGNN + Intersect replace the variant's own type paths and metapaths by the compiled representatives, in which the link node of IMDb is a skip node. An attribute that a variant stores on the link node therefore reaches the movie only through a switching that relates it to the movie. When that switching is unknown, these versions lose the attribute. Given no switching at all, SeHGNN falls to $57.34$ Micro-F1 on IMDb2, which stores both attributes on the link node (Original $63.88$), and MAGNN + Intersect to $58.13$ (Original $62.72$). MAGNN + Union keeps the long forms of the metapaths, which pass through the link node on every variant, and stays at $62.80$. The same holds on DBLP-LP, where MAGNN + Union reaches $40.88$ with the venue switching alone and MAGNN + Intersect $31.40$; on Freebase-NC, which has no skip node, the two are within $0.1$ points. When the set of switchings is uncertain, the Union metapaths are therefore the safer choice for MAGNN.

\begin{table}[!ht]
\color{red}\captionsetup{font+=red}%
\centering
\footnotesize
\setlength{\tabcolsep}{3pt}
\caption{Incomplete mappings: the algorithm is given only one of the switchings. Task metric (Micro-F1 for node classification, MRR for link prediction), averaged over variants and seeds, and mean pairwise Kendall-$\tau$ across variants. Inv: every switching (Kendall-$\tau = 1$). Switching 1 / 2 given alone: director / actor on IMDb-NC, two-hop / three-hop shortcut relations on Freebase-NC, area on the venue / -- on DBLP-LP, inverse / shortcut relations on WN18RR-LP. --: not run (on DBLP-LP, the author switching alone).}
\label{tab:incomplete}
\begin{tabular}{llccccccc}
\toprule
& & Inv & \multicolumn{2}{c}{Switching 1} & \multicolumn{2}{c}{Switching 2} & \multicolumn{2}{c}{Original} \\
\cmidrule(lr){3-3}\cmidrule(lr){4-5}\cmidrule(lr){6-7}\cmidrule(lr){8-9}
Task & Model & Metric & Metric & $\tau$ & Metric & $\tau$ & Metric & $\tau$ \\
\midrule
\multirow{9}{*}{IMDb-NC} & RGCN & 65.31 & 65.63 & 0.931 & 63.76 & 0.857 & 63.05 & 0.784 \\
 & SlotGAT & 66.11 & 65.51 & 0.857 & 65.75 & 0.844 & 65.52 & 0.798 \\
 & MAGNN + Intersect & 62.48 & 62.34 & 0.800 & 62.02 & 0.832 & 62.20 & 0.720 \\
 & MAGNN + Union & 63.08 & 62.74 & 0.867 & 61.96 & 0.802 & 62.20 & 0.720 \\
 & SeHGNN & 65.35 & 64.21 & 0.769 & 63.48 & 0.710 & 63.84 & 0.646 \\
 & {\color{red}PAIN} & 56.62 & 56.36 & 0.792 & 56.72 & 0.850 & 56.18 & 0.748 \\
 & {\color{red}PAIN + Reduced} & 58.13 & 56.52 & 0.805 & 57.12 & 0.734 & 56.18 & 0.748 \\
 & {\color{red}PathNet} & 59.97 & 59.95 & 0.860 & 60.31 & 0.969 & 59.91 & 0.858 \\
 & {\color{red}PathNet + Reduced} & 59.29 & 59.81 & 0.818 & 60.21 & 0.910 & 59.91 & 0.858 \\
\midrule
\multirow{10}{*}{Freebase-NC} & RGCN & 68.95 & 68.97 & 0.813 & 68.39 & 0.799 & 68.55 & 0.723 \\
 & SlotGAT & 63.96 & 65.12 & 0.693 & 64.51 & 0.779 & 65.50 & 0.551 \\
 & MAGNN + Intersect & 60.21 & 60.47 & 0.797 & 60.31 & 0.836 & 60.77 & 0.706 \\
 & MAGNN + Union & 61.07 & 60.48 & 0.870 & 60.39 & 0.800 & 60.77 & 0.706 \\
 & SeHGNN & 63.59 & 63.82 & 0.808 & 63.43 & 0.931 & 64.04 & 0.731 \\
 & SeHGNN + relation-aware & 66.37 & 67.16 & 0.693 & 65.76 & 0.692 & 67.04 & 0.524 \\
 & {\color{red}PAIN} & 53.91 & 55.93 & 0.766 & 53.91 & 0.833 & 57.11 & 0.562 \\
 & {\color{red}PAIN + Reduced} & 61.41 & 58.73 & 0.627 & 59.78 & 0.667 & 57.11 & 0.562 \\
 & {\color{red}PathNet} & 57.11 & 59.89 & 0.803 & 56.97 & 0.903 & 60.31 & 0.669 \\
 & {\color{red}PathNet + Reduced} & 62.08 & 60.56 & 0.757 & 61.83 & 0.768 & 60.31 & 0.669 \\
\midrule
\multirow{5}{*}{DBLP-LP} & RGCN & 40.24 & 39.38 & 0.554 & -- & -- & 34.37 & 0.469 \\
 & SlotGAT & 55.65 & 55.62 & 0.802 & -- & -- & 55.12 & 0.664 \\
 & MAGNN + Intersect & 31.81 & 31.40 & 0.772 & -- & -- & 35.19 & 0.486 \\
 & MAGNN + Union & 40.14 & 40.88 & 0.653 & -- & -- & 35.19 & 0.486 \\
 & CMPNN & 61.94 & 61.80 & 0.902 & -- & -- & 61.59 & 0.742 \\
\midrule
\multirow{4}{*}{WN18RR-LP} & {\color{red}RGCN} & 38.78 & 39.37 & 0.462 & 36.56 & 0.424 & 38.20 & 0.239 \\
 & {\color{red}SlotGAT} & 36.53 & 36.57 & 0.487 & 36.53 & 0.576 & 36.57 & 0.265 \\
 & {\color{red}CMPNN} & {\color{red}41.01} & {\color{red}40.02} & {\color{red}0.739} & {\color{red}39.98} & {\color{red}0.760} & {\color{red}42.20} & {\color{red}0.665} \\  %
 & {\color{red}CMPNN + Reduced} & 42.38 & {\color{red}41.68} & {\color{red}0.758} & {\color{red}42.90} & {\color{red}0.805} & {\color{red}42.20} & {\color{red}0.665} \\  %
\bottomrule
\end{tabular}
\end{table}

\begin{table}[!ht]
\color{red}\captionsetup{font+=red}%
\centering
\footnotesize
\setlength{\tabcolsep}{3pt}
\caption{Block invariance under incomplete mappings. For each switching given alone: Kendall-$\tau$ of the invariant version over the pairs of variants within a block (1.000: bitwise identical outputs on every such pair at every seed) and over the pairs across blocks, and the Original's Kendall-$\tau$ over the same across-block pairs. Switching 1 / 2 as in Table~\ref{tab:incomplete}. --: not run (on DBLP-LP, the author switching alone).}
\label{tab:incomplete-blocks}
\begin{tabular}{llcccccc}
\toprule
& & \multicolumn{3}{c}{Switching 1} & \multicolumn{3}{c}{Switching 2} \\
\cmidrule(lr){3-5}\cmidrule(lr){6-8}
& & Within & \multicolumn{2}{c}{Across} & Within & \multicolumn{2}{c}{Across} \\
\cmidrule(lr){3-3}\cmidrule(lr){4-5}\cmidrule(lr){6-6}\cmidrule(lr){7-8}
Task & Model & Inv & Inv & Orig & Inv & Inv & Orig \\
\midrule
\multirow{9}{*}{IMDb-NC} & RGCN & 1.000 & 0.897 & 0.792 & 1.000 & 0.786 & 0.752 \\
 & SlotGAT & 1.000 & 0.785 & 0.790 & 1.000 & 0.766 & 0.804 \\
 & MAGNN + Intersect & 1.000 & 0.700 & 0.702 & 1.000 & 0.748 & 0.728 \\
 & MAGNN + Union & 1.000 & 0.800 & 0.702 & 1.000 & 0.704 & 0.728 \\
 & SeHGNN & 1.000 & 0.654 & 0.659 & 1.000 & 0.565 & 0.662 \\
 & {\color{red}PAIN} & 1.000 & 0.688 & 0.736 & 1.000 & 0.775 & 0.758 \\
 & {\color{red}PAIN + Reduced} & 1.000 & 0.708 & 0.736 & 1.000 & 0.602 & 0.758 \\
 & {\color{red}PathNet} & 1.000 & 0.790 & 0.856 & 1.000 & 0.953 & 0.863 \\
 & {\color{red}PathNet + Reduced} & 1.000 & 0.727 & 0.856 & 1.000 & 0.865 & 0.863 \\
\midrule
\multirow{10}{*}{Freebase-NC} & RGCN & 1.000 & 0.719 & 0.728 & 1.000 & 0.699 & 0.726 \\
 & SlotGAT & 1.000 & 0.540 & 0.524 & 1.000 & 0.669 & 0.579 \\
 & MAGNN + Intersect & 1.000 & 0.695 & 0.725 & 1.000 & 0.754 & 0.702 \\
 & MAGNN + Union & 1.000 & 0.805 & 0.725 & 1.000 & 0.700 & 0.702 \\
 & SeHGNN & 1.000 & 0.711 & 0.702 & 1.000 & 0.896 & 0.743 \\
 & SeHGNN + relation-aware & 1.000 & 0.540 & 0.515 & 1.000 & 0.538 & 0.538 \\
 & {\color{red}PAIN} & 1.000 & 0.649 & 0.592 & 1.000 & 0.749 & 0.622 \\
 & {\color{red}PAIN + Reduced} & 1.000 & 0.441 & 0.592 & 1.000 & 0.501 & 0.622 \\
 & {\color{red}PathNet} & 1.000 & 0.705 & 0.677 & 1.000 & 0.855 & 0.685 \\
 & {\color{red}PathNet + Reduced} & 1.000 & 0.636 & 0.677 & 1.000 & 0.652 & 0.685 \\
\midrule
\multirow{5}{*}{DBLP-LP} & RGCN & 1.000 & 0.330 & 0.394 & -- & -- & -- \\
 & SlotGAT & 1.000 & 0.703 & 0.657 & -- & -- & -- \\
 & MAGNN + Intersect & 1.000 & 0.658 & 0.393 & -- & -- & -- \\
 & MAGNN + Union & 1.000 & 0.480 & 0.393 & -- & -- & -- \\
 & CMPNN & 1.000 & 0.854 & 0.770 & -- & -- & -- \\
\midrule
\multirow{4}{*}{WN18RR-LP} & {\color{red}RGCN} & 1.000 & 0.193 & 0.252 & 1.000 & 0.136 & 0.171 \\
 & {\color{red}SlotGAT} & 1.000 & 0.231 & 0.243 & 1.000 & 0.364 & 0.271 \\
 & {\color{red}CMPNN} & {\color{red}1.000} & {\color{red}0.608} & {\color{red}0.644} & {\color{red}1.000} & {\color{red}0.641} & {\color{red}0.679} \\
 & {\color{red}CMPNN + Reduced} & {\color{red}1.000} & {\color{red}0.637} & {\color{red}0.644} & {\color{red}1.000} & {\color{red}0.707} & {\color{red}0.679} \\
\bottomrule
\end{tabular}
\end{table}

\subsection{Permutation Equivariance}
\label{sec:appendix-equivariance}
The mappings of Theorem~\ref{theorem:group:switching:permutation} combine a switching with a renumbering of the nodes. The comparisons across variants in Sections~\ref{sec:appendix:metrics} and~\ref{sec:appendix-results} cover the switching part: the variants share their node ids, so they compare the output for each node across encodings. Here we test the renumbering part directly. For a trained model $f$ with fixed weights and a permutation $P$ of the node ids within each node type, we check that $f(P \cdot G) = P \cdot f(G)$. We relabel every node-indexed array of a variant through $P$ (the edges, the features, the labels, and the training, validation, and test splits), compute the compiled structural bias from the relabelled graph $P \cdot G$ with the unchanged preprocessing, evaluate the trained model on it, and map its output probabilities back through $P^{-1}$. We use the identity and three random permutations, under which at most three nodes of each type keep their id, on two variants of each task, for the Original and the invariant version (Table~\ref{tab:equivariance}).

\noindent{\bf Exactly equivariant models.} RGCN and SeHGNN on IMDb-NC and RGCN on DBLP-LP train and predict on the full graph without sampling. For both the Original and the invariant version, the outputs on $P \cdot G$, mapped back through $P^{-1}$, agree with those on $G$ up to the order of floating-point summation: the maximum absolute difference of the output probabilities is at most $2.7 \times 10^{-7}$ and the mean at most $9.1 \times 10^{-9}$, every predicted class (node classification) and every ranking of the candidates (link prediction) is unchanged, and the identity reproduces the outputs bitwise. The compiled structural bias of $P \cdot G$ is the relabelled compiled structural bias of $G$, edge for edge, so the preprocessing that computes it is itself equivariant. The remaining differences come from summing the same messages in a different order.

\noindent{\bf Models that sample by node position.} PathNet samples its walks with a random generator that is indexed by the position of each target node, and it reads the neighbours of a node in the order of their ids; its maximal-entropy walk distribution is computed by a power iteration started from a random vector over the nodes. Relabelling the nodes therefore changes which walks each node draws, so the model is equivariant in distribution rather than exactly. Table~\ref{tab:equivariance} separates the two sources. With the walks of $G$ relabelled together with the nodes, the outputs on $P \cdot G$ are bitwise identical to those on $G$, so the model is exactly equivariant given its walks. With walks drawn anew on $P \cdot G$, the outputs change by as much as they do when the walks are drawn anew on $G$ itself (for the invariant version, maximum absolute difference $0.161$ against $0.164$, mean $0.0028$ against $0.0029$). Averaged over $32$ walk draws, the mean absolute difference between $P \cdot G$ and $G$ ($0.00050$) is that between two independent averages of $32$ draws on $G$ ($0.00049$). PAIN (sampled paths), MAGNN (sampled metapath instances), and CMPNN (a random boundary condition drawn per node) contain the same kind of position-indexed sampling and are equivariant in distribution in the same sense; keying the samplers on stable node identifiers instead of positions would make them exactly equivariant.

\begin{table}[h]
\color{red}\captionsetup{font+=red}%
\centering
\small
\setlength{\tabcolsep}{3pt}
\resizebox{\textwidth}{!}{%
\begin{tabular}{lllllcccccc}
\toprule
\multirow{2}{*}{Task} & \multirow{2}{*}{Model} & \multirow{2}{*}{Method} & \multirow{2}{*}{Variant} & \multirow{2}{*}{Identity} & \multicolumn{3}{c}{Relabelled ($P \cdot G$ against $G$)} & \multicolumn{2}{c}{Walks resampled on $G$} & Walks relabelled \\
\cmidrule(lr){6-8} \cmidrule(lr){9-10} \cmidrule(lr){11-11}
 & & & & & Max $|\Delta p|$ & Mean $|\Delta p|$ & Unchanged & Max $|\Delta p|$ & Mean $|\Delta p|$ & Max $|\Delta p|$ \\
\midrule
IMDb-NC & RGCN & Original & IMDb1 & bitwise & $1.8 \times 10^{-7}$ & $2.2 \times 10^{-9}$ & 100\% & -- & -- & -- \\
 &  & Original & IMDb3 & bitwise & $2.4 \times 10^{-7}$ & $2.2 \times 10^{-9}$ & 100\% & -- & -- & -- \\
 &  & Invariant & IMDb1 & bitwise & $1.8 \times 10^{-7}$ & $2.2 \times 10^{-9}$ & 100\% & -- & -- & -- \\
 &  & Invariant & IMDb3 & bitwise & $1.8 \times 10^{-7}$ & $2.2 \times 10^{-9}$ & 100\% & -- & -- & -- \\
\midrule
IMDb-NC & SeHGNN & Original & IMDb1 & bitwise & $2.7 \times 10^{-7}$ & $7.2 \times 10^{-9}$ & 100\% & -- & -- & -- \\
 &  & Original & IMDb3 & bitwise & $2.7 \times 10^{-7}$ & $7.9 \times 10^{-9}$ & 100\% & -- & -- & -- \\
 &  & Invariant & IMDb1 & bitwise & $1.5 \times 10^{-7}$ & $9.1 \times 10^{-9}$ & 100\% & -- & -- & -- \\
 &  & Invariant & IMDb3 & bitwise & $1.5 \times 10^{-7}$ & $9.1 \times 10^{-9}$ & 100\% & -- & -- & -- \\
\midrule
DBLP-LP & RGCN & Original & DBLP1 & bitwise & $1.2 \times 10^{-7}$ & $7.7 \times 10^{-9}$ & 100\% & -- & -- & -- \\
 &  & Original & DBLP2 & bitwise & $1.2 \times 10^{-7}$ & $3.8 \times 10^{-9}$ & 100\% & -- & -- & -- \\
 &  & Invariant & DBLP1 & bitwise & $1.2 \times 10^{-7}$ & $1.3 \times 10^{-9}$ & 100\% & -- & -- & -- \\
 &  & Invariant & DBLP2 & bitwise & $1.2 \times 10^{-7}$ & $1.3 \times 10^{-9}$ & 100\% & -- & -- & -- \\
\midrule
IMDb-NC & PathNet & Original & IMDb1 & bitwise & 0.165 & 0.0026 & 99.5\% & 0.149 & 0.0027 & $0$ \\
 &  & Original & IMDb3 & bitwise & 0.054 & 0.0020 & 99.6\% & 0.053 & 0.0020 & $0$ \\
 &  & Invariant & IMDb1 & bitwise & 0.161 & 0.0028 & 99.5\% & 0.164 & 0.0029 & $0$ \\
 &  & Invariant & IMDb3 & bitwise & 0.161 & 0.0028 & 99.5\% & 0.164 & 0.0029 & $0$ \\
\bottomrule
\end{tabular}
}
\caption{Permutation equivariance. For each row, three random permutations $P$ of the node ids within each node type; the compiled structural bias is computed from $P \cdot G$, and the output probabilities on $P \cdot G$, mapped back through $P^{-1}$, are compared with those on $G$. Max and Mean $|\Delta p|$: largest over the three permutations of the maximum and the mean absolute difference over all target nodes (node classification) or candidate pairs (link prediction). Identity: the identity permutation reproduces the outputs bitwise. Unchanged: share of predicted classes (node classification; for PathNet, of test nodes) or candidate rankings (link prediction) that are the same. PathNet samples its walks: ``Relabelled'' draws the walks anew on $P \cdot G$, ``Walks resampled on $G$'' compares two walk draws on $G$ without relabelling, and ``Walks relabelled'' evaluates $P \cdot G$ on the walks of $G$ relabelled through $P$. --: not applicable (no sampling).}
\label{tab:equivariance}
\end{table}

}

\FloatBarrier
\newpage

\end{document}